%% file: main.tex
\documentclass[10pt,twocolumn]{article}

\usepackage[letterpaper,textwidth=6.75in,textheight=9in,columnsep=0.25in,headheight=0pt,headsep=0pt,footskip=25pt]{geometry}
\usepackage{times}
\usepackage{microtype}
\usepackage{graphicx}
\usepackage{subcaption}
\usepackage{booktabs}
\usepackage{array}
\usepackage{xcolor}
\usepackage{url}
\usepackage[round]{natbib}
\usepackage{titlesec}
\usepackage{enumitem}

\usepackage{amsmath}
\usepackage{amssymb}
\usepackage{mathtools}
\usepackage{amsthm}

\definecolor{linkblue}{rgb}{0.05,0.2,0.5}
\usepackage[colorlinks=true,allcolors=linkblue]{hyperref}
\hypersetup{pdftitle={Depth Bounds for 1-Lipschitz Neural Networks},pdfauthor={Yanliang Huang}}

\ifdefined\newcounteralias\else\usepackage{thm-restate}\fi
\usepackage[capitalize,noabbrev]{cleveref}

\makeatletter
\renewcommand\normalsize{\@setfontsize\normalsize\@xpt{11}%
  \abovedisplayskip 7pt plus 2pt minus 5pt
  \belowdisplayskip \abovedisplayskip
  \abovedisplayshortskip 0pt plus 3pt
  \belowdisplayshortskip 4pt plus 3pt minus 3pt}
\renewcommand\small{\@setfontsize\small\@ixpt{10}}
\renewcommand\footnotesize{\@setfontsize\footnotesize\@ixpt{10}}
\makeatother
\normalsize
\titleformat{\section}{\large\bfseries\raggedright}{\thesection}{0.6em}{}
\titleformat{\subsection}{\normalsize\bfseries\raggedright}{\thesubsection}{0.6em}{}
\titlespacing*{\section}{0pt}{5pt plus 2pt minus 1pt}{0pt}
\titlespacing*{\subsection}{0pt}{3pt plus 1.5pt minus 1pt}{0pt}
\setlist{leftmargin=2em,labelsep=5pt,topsep=2pt,partopsep=0pt,itemsep=1pt,parsep=2pt}
\theoremstyle{plain}
\newtheorem{theorem}{Theorem}[section]
\newtheorem{proposition}[theorem]{Proposition}
\newtheorem{lemma}[theorem]{Lemma}
\newtheorem{corollary}[theorem]{Corollary}
\theoremstyle{definition}
\newtheorem{definition}[theorem]{Definition}

\theoremstyle{remark}

\usepackage{thm-restate}

\makeatletter
\@for\@tempa:=theorem,proposition,lemma,corollary,definition,assumption,remark\do{%
  \expandafter\def\csname theH\@tempa\endcsname{\thesection.\arabic{theorem}}}
\makeatother

\begin{document}

\twocolumn[%
\begin{center}
{\Large\bfseries Depth Bounds for 1-Lipschitz Neural Networks\par}
\vspace{12pt}
{\large Yanliang Huang\par}
\vspace{4pt}
{Technical University of Munich, Munich, Germany\par}
{\href{mailto:yanliang.huang@tum.de}{\nolinkurl{yanliang.huang@tum.de}}\par}
\end{center}
\vspace{18pt}
]

\begin{abstract}
Neural networks with spectral-norm-constrained weights provide certified radii. Under this constraint, ReLU networks and MaxMin networks are universal approximators of $1$-Lipschitz functions, but their minimum depth for a given error has not been determined. We prove that, if the decision boundary of a binary classifier satisfies a mild assumption and is not a hyperplane, networks with elementwise monotone activation functions that predict the same classes require a depth of $\Omega(1/\varepsilon)$, regardless of their width, to provide at every input in a sufficiently large ball a certified radius, given by the magnitude of the output, that differs from the largest one by at most $\varepsilon$. For two parallel hyperplanes, we determine the exact minimum depth for these activation functions, which is attained by ReLU. In contrast, MaxMin, the $\mathcal{N}$-activation, and ReLU in residual blocks or sandwich layers require only a fixed depth or a depth that grows logarithmically in $1/\varepsilon$ for two or three parallel hyperplanes on a given ball. If the decision boundary is curved or has a corner, they also require a depth of $\Omega(\log(1/\varepsilon))$. For a sphere, both lower bounds are attained up to constant factors.
\end{abstract}

\section{Introduction}\label{sec:intro}

Hardly perceptible input perturbations can change the prediction of a deep classifier~\citep{szegedy2014intriguing,goodfellow2015explaining}, and many defenses without provable guarantees were later circumvented by new attacks~\citep{athalye2018obfuscated}. A provable guarantee of robustness commonly takes the form of a certified radius at an input, defined as a nonnegative number such that no perturbation with a smaller Euclidean norm changes the predicted class.

A $1$-Lipschitz network provides such a radius directly, because its output changes by at most the Euclidean norm of the perturbation. In binary classification, where the sign of the output determines the class, the magnitude of the output is therefore a certified radius~\citep{tsuzuku2018lipschitz,bethune2022pay}. These networks are commonly constructed by bounding the spectral norm of every weight matrix by $1$ and using $1$-Lipschitz activation functions~\citep{anil2019sorting}. Residual blocks and sandwich layers are also $1$-Lipschitz, although their weight matrices can have spectral norms larger than $1$~\citep{meunier2022dynamical,araujo2023unified,wang2023direct}.

The largest certified radius at an input is its distance to the decision boundary. It is provided at every input by the signed distance function, whose magnitude is this distance and whose sign is the predicted class~\citep{bethune2022pay}. Signed distance functions are also approximated by $1$-Lipschitz networks in one-class classification~\citep{bethune2023robust} and geometry processing~\citep{coiffier2024distance}. The signed distance function is affine if the decision boundary is a hyperplane. If the decision boundary consists of two or three parallel hyperplanes, it corresponds to the absolute value function or to the $\mathcal{N}$-function, respectively, where the $\mathcal{N}$-function is a continuous piecewise linear function with the slopes $1$, $-1$, and $1$ (Section~\ref{sec:mindepth}). Approximating these two functions with error $\varepsilon$ requires the same depth as providing a certified radius within $\varepsilon$ of the largest one on a given ball, where the predicted class may be incorrect at inputs whose distance to the decision boundary is at most $\varepsilon$.

\begin{figure}[t]
\centering
\includegraphics{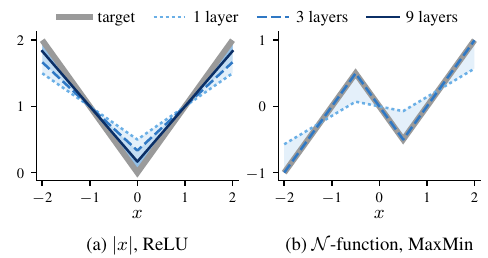}
\caption{Approximation of the two target functions by networks with different numbers of hidden layers under the spectral norm constraint. The shaded areas show the difference between the network and the target function. (a) ReLU networks with the smallest error for each depth. (b) MaxMin networks. With three hidden layers, the error is positive and less than $10^{-3}$.}
\label{fig:targets}
\end{figure}

The spectral norm constraint limits the functions that a network can represent, and this limitation depends on the activation function. ReLU networks cannot exactly represent the absolute value function~\citep{anil2019sorting}. MaxMin sorts its inputs in pairs, and MaxMin networks represent this function exactly~\citep{anil2019sorting,prach2023nactivation}. However, they cannot exactly represent the $\mathcal{N}$-function~\citep{prach2023nactivation}. The $\mathcal{N}$-activation, an activation function with the same slopes, was introduced to overcome this limitation~\citep{prach2023nactivation}. Figure~\ref{fig:targets} shows approximations of both functions by ReLU networks and MaxMin networks.

Although neither ReLU networks nor MaxMin networks exactly represent both functions, both classes of networks are universal approximators of $1$-Lipschitz functions under the spectral norm constraint~\citep{goujon2026universality,murari2026universal}. However, the minimum depth for a given error has not been determined for either class.

Given a decision boundary and an activation function, how many hidden layers does a network require so that the certified radius at every input in a given ball differs from the largest certified radius by at most $\varepsilon$?

\subsection{Related Work}

\textbf{Expressivity of $1$-Lipschitz networks.} \citet{neumayer2023approximation} prove that, for a given weight constraint, piecewise linear functions with three linear regions are optimal among elementwise $1$-Lipschitz activation functions in terms of the functions that networks can approximate. \citet{anil2019sorting} prove that MaxMin networks are universal approximators of $1$-Lipschitz functions when the weights are constrained in other norms, such as the operator norm with respect to the infinity norm. Under the spectral norm constraint, \citet{goujon2026universality} and \citet{murari2026universal} prove the same property for ReLU networks, and \citet{murari2026universal} also prove it for residual networks with ReLU and for MaxMin networks. If the norm of the first weight matrix is not constrained, residual networks with ReLU exactly represent every piecewise linear $1$-Lipschitz function~\citep{murari2025resnets}, including the $\mathcal{N}$-function. Under the spectral norm constraint, they cannot exactly represent this function on $[-R,R]$ for $R>\frac32$ (Section~\ref{sec:nfun}). For a fixed input dimension $d$, \citet{murari2026universal} also prove that a depth of $O(\varepsilon^{-(d+2)})$ is sufficient for MaxMin networks and residual networks to achieve an error of $\varepsilon$ on a bounded set. Under the spectral norm constraint, \citet{anil2019sorting} also prove that a network with elementwise monotone activation functions is linear if its gradient has norm $1$ almost everywhere, so that such networks cannot exactly represent the signed distance function of two parallel hyperplanes. For piecewise linear networks, \citet{leino2023limitations} proves a related limitation of certified radii that are computed from the Lipschitz constant of the network. Neither result states how the certified radius depends on the depth.

\textbf{Depth of neural networks.} Without constraints on the weights, a smaller depth can require an exponentially larger width~\citep{telgarsky2016benefits,eldan2016power,safran2017depth}. With constraints on the operator norm of the weight matrices with respect to the infinity norm, upper and lower bounds on the depth are known for MaxMin networks~\citep{tanielian2021approximating,zhang2022rethinking,gonzalezsanz2026approximation}. A logarithmic lower bound in this setting is proved for functions whose oscillation frequency increases as the error decreases~\citep[Example~3.3]{gonzalezsanz2026approximation}. Under the same constraint, ReLU networks of any depth cannot represent the absolute value function~\citep[Theorem~1]{huster2018limitations}. Unconstrained ReLU networks and MaxMin networks under this constraint exactly represent the absolute value function and the $\mathcal{N}$-function with at most two hidden layers.

\subsection{Contributions}

Table~\ref{tab:depth} summarizes the minimum depths. Our main contributions are as follows.

\begin{table}[t]
\caption{Minimum depth for the signed distance functions of different decision boundaries with error $\varepsilon$. The first two rows refer to the hyperplanes in Section~\ref{sec:mindepth} on the ball with center $0$ and radius $R\ge\frac{65}2$ and to $0<\varepsilon\le\frac18$. The last two rows refer to a sufficiently large ball and sufficiently small $\varepsilon$, and their constants depend on the decision boundary and the ball. In every row, the lower bound $\Omega(1/\varepsilon)$ holds for all elementwise monotone activation functions.}
\label{tab:depth}
\centering
\begin{small}
\begin{tabular}{@{}l@{\hspace{5pt}}c@{\hspace{5pt}}c@{\hspace{5pt}}c@{}}
\toprule
Decision boundary & ReLU & MaxMin & $\mathcal{N}$-activation \\
\midrule
2 parallel hyperplanes & $\Theta(R/\varepsilon)$ & $1$ & $1$ \\
3 parallel hyperplanes & $\Theta(R/\varepsilon)$ & $\Theta(\sqrt R\log\frac1\varepsilon)$ & $1$ \\
Sphere & $\Theta(1/\varepsilon)$ & $\Theta(\log\frac1\varepsilon)$ & $\Theta(\log\frac1\varepsilon)$ \\
Curved or with a corner & $\Omega(1/\varepsilon)$ & $\Omega(\log\frac1\varepsilon)$ & $\Omega(\log\frac1\varepsilon)$ \\
\bottomrule
\end{tabular}
\end{small}
\end{table}

\begin{itemize}
\item For two parallel hyperplanes, we determine the exact minimum depth with elementwise monotone activation functions, both for approximating the signed distance function and for networks that predict the same classes at every input of a ball. It is attained by ReLU in both cases. For three parallel hyperplanes, which correspond to the $\mathcal{N}$-function, ReLU requires a depth of $\Theta(R/\varepsilon)$ for a small error $\varepsilon$ on a sufficiently large ball of radius $R$ (Section~\ref{sec:abs}).
\item If the decision boundary of a binary classifier satisfies a mild assumption and is not a hyperplane, there is an input at which every network of depth $L$ with elementwise monotone activation functions that predicts the same classes provides at most $1-c/(L+2)$ times the largest certified radius, regardless of its width. The input and the constant $c>0$ depend only on the classifier. For networks that predict the same classes in a given ball, the rate $1/L$ cannot be improved for two parallel hyperplanes and for spheres (Section~\ref{sec:general}).
\item With MaxMin, a single hidden layer suffices for two parallel hyperplanes, whereas three parallel hyperplanes require a depth of $\Theta(\sqrt{R}\log(1/\varepsilon))$ for a small error $\varepsilon$ on a sufficiently large ball of radius $R$. For every $R>\frac32$, approximating the $\mathcal{N}$-function on $[-R,R]$ to arbitrary accuracy with bounded depth requires, among elementwise activation functions, one that is neither monotone, convex, nor concave. An example is the $\mathcal{N}$-activation, with which $\lceil(m-1)/2\rceil$ hidden layers suffice for $m\ge2$ parallel hyperplanes on every ball (Section~\ref{sec:nfun}). The results for MaxMin also hold for residual networks and networks of sandwich layers with ReLU (Section~\ref{sec:networks}).
\item If the decision boundary is curved or has a corner, every MaxMin network or network with the $\mathcal{N}$-activation that has depth $L$ and predicts the same classes provides at some input at most $1-c\,q^L$ times the largest certified radius, where $c>0$, $q\in(0,1)$, and the distance from this input to the decision boundary do not depend on the network (Section~\ref{sec:curved}).
\end{itemize}

\section{Problem Setting}\label{sec:setting}

\subsection{Networks and Activation Functions}\label{sec:networks}

We consider networks $f:\mathbb{R}^d\to\mathbb{R}$ of the form
\begin{equation}\label{eq:network}
f = A_{L+1}\circ\sigma_L\circ A_L\circ\cdots\circ\sigma_1\circ A_1,
\end{equation}
where every $A_k(x)=W_kx+b_k$ is an affine map whose weight matrix has spectral norm $\|W_k\|_2\le 1$, and every activation function $\sigma_k$ is $1$-Lipschitz in the Euclidean norm. Therefore, $f$ is $1$-Lipschitz. The \emph{depth} of $f$ is the number $L$ of hidden layers. The width and the biases are not restricted.

We study three classes of activation functions. The first class consists of elementwise monotone activation functions, such as ReLU, leaky ReLU, and tanh, where a monotone function is nondecreasing or nonincreasing. The second class consists of elementwise convex or concave activation functions, such as the absolute value function. In both classes, different neurons can use different functions. The third class is MaxMin, which divides the neurons of a layer into pairs and maps each pair $(u,v)$ to $(\max\{u,v\},\min\{u,v\})$~\citep{anil2019sorting}. The $\mathcal{N}$-activation~\citep{prach2023nactivation} is an elementwise continuous piecewise linear function with the slopes $1$, $-1$, and $1$ whose two breakpoints are parameters of each neuron.

In addition, $1$-Lipschitz networks commonly use ReLU in residual blocks~\citep{meunier2022dynamical,araujo2023unified,murari2025resnets} and in sandwich layers~\citep{wang2023direct}. A \emph{residual block} is the map
\begin{equation}\label{eq:residual}
\Psi(z)=z-V^\top\max\{Vz+c,0\},\qquad \|V\|_2\le\sqrt2,
\end{equation}
where $V$ is a matrix, $c$ is a vector, and the maximum is taken componentwise. A \emph{residual network} is a network of the form~\eqref{eq:network} in which every activation function $\sigma_k$ is a residual block. With ReLU, a \emph{sandwich layer} is the map $z\mapsto2P^\top\max\{Sz+c,0\}$, where the matrices $P$ and $S$ satisfy $PP^\top+SS^\top=I$. Both maps are $1$-Lipschitz (Appendix~\ref{app:residual}).

\begin{proposition}\label{prop:residual}
For every input dimension $d$ and every depth $L\ge1$, the following three classes of networks represent the same functions, namely MaxMin networks of depth $L$, networks of depth $L$ in which every neuron applies the absolute value function or the identity, and residual networks with $L$ residual blocks. On every bounded subset of $\mathbb{R}^d$, networks of depth $L$ in which every $\sigma_k$ is a sandwich layer with ReLU also represent the same functions.
\end{proposition}

Since $2\max\{t,0\}=t+|t|$, residual blocks and sandwich layers can cancel the linear part $t$ and exactly represent the absolute value function, whereas ReLU networks under the spectral norm constraint cannot. Up to orthogonal transformations, MaxMin is equal to the absolute value function at one neuron of each pair and the identity at the other neuron. All depth results for MaxMin in this paper therefore also hold for residual networks and for networks of sandwich layers with ReLU. The proof is given in Appendix~\ref{app:residual}.

\subsection{Decision Boundaries and Certified Radii}\label{sec:segment}

If the sign of a network $f$ of the form~\eqref{eq:network} determines the predicted class, $|f(x)|$ is a certified radius at $x$, since $f$ has the same sign at all inputs whose distance from $x$ is smaller than $|f(x)|$~\citep{tsuzuku2018lipschitz}. We refer to $|f(x)|$ as the certified radius that $f$ provides at $x$. Now consider a binary classifier that predicts both classes, which are denoted by $1$ and $-1$. Its \emph{decision boundary} $B$ is the set of points for which every neighborhood contains inputs of both classes. The signed distance function $g$ is the function whose magnitude $|g(x)|$ is the distance from $x$ to $B$ and whose sign is the predicted class at every input outside $B$. No certified radius at $x$ is larger than $|g(x)|$, because every ball around $x$ with a larger radius contains inputs of the other class. Since $g$ is also $1$-Lipschitz (Appendix~\ref{app:segment}), $|g(x)|$ is itself a certified radius and therefore the largest one~\citep{bethune2022pay}. If $B$ is a single hyperplane that separates the two classes, then $g$ is affine, so that a network without hidden layers attains the largest certified radius at every input.

We assume that every neighborhood of every point in $B$ contains inputs of both classes that do not belong to $B$. This assumption excludes, for example, a class that is predicted only at a single isolated input. A network $f$ \emph{predicts the same class} as the classifier at an input $x\notin B$ if $f(x)g(x)\ge0$, and it \emph{predicts the same classes} if this condition holds at every input $x\notin B$.

\subsection{Minimum Depth}\label{sec:mindepth}

We measure the approximation error in the uniform norm. For a function $g$ on a set $\mathcal{X}\subseteq\mathbb{R}^d$ and an error $\varepsilon>0$, the \emph{minimum depth} of a class of activation functions is the smallest depth of a network of arbitrary width with activation functions from this class that approximates $g$ on $\mathcal{X}$ with error at most $\varepsilon$, and it is infinite if no such network exists. For one-dimensional target functions and for parallel hyperplanes, the constants in $\Theta(\cdot)$ and $\Omega(\cdot)$ do not depend on $\varepsilon$, the depth $L$, the width, or the half-length or radius $R$. For general decision boundaries, they can depend on the classifier and the ball.

If a network $f$ of the form~\eqref{eq:network} approximates the signed distance function $g$ of a binary classifier on $\mathcal{X}$ with error at most $\varepsilon$, then at every input $x\in\mathcal{X}$ with $|g(x)|>\varepsilon$, it predicts the same class as the classifier and provides a certified radius $|f(x)|$ of at least $|g(x)|-\varepsilon$.

For one-dimensional inputs, we consider two target functions on an interval $[-R,R]$ with $R>0$, which are shown in Figure~\ref{fig:targets}. The first is the absolute value function $|x|$. The second is the $\mathcal{N}$-function~\citep{prach2023nactivation}, which is defined by
\begin{equation}\label{eq:nfunction}
\mathcal{N}(x)=
\begin{cases}
x+1, & x\le-\tfrac12,\\
-x, & -\tfrac12\le x\le\tfrac12,\\
x-1, & x\ge\tfrac12.
\end{cases}
\end{equation}

\begin{proposition}\label{prop:segmentmain}
Let $R>0$, $g:\mathbb{R}^d\to\mathbb{R}$, $\mathcal{X}\subseteq\mathbb{R}^d$, $g_1:[-R,R]\to\mathbb{R}$, $x_0\in\mathbb{R}^d$, and $c\in\mathbb{R}$, and let $v\in\mathbb{R}^d$ be a unit vector. Suppose that $\mathcal{X}$ contains the line segment $\{x_0+tv:-R\le t\le R\}$ and that $g(x_0+tv)=g_1(t)+c$ for all $t\in[-R,R]$. Then, for every class of activation functions and every $\varepsilon>0$, the minimum depth for $g$ on $\mathcal{X}$ is at least the minimum depth for $g_1$ on $[-R,R]$. If, in addition, every $x\in\mathcal{X}$ satisfies $|\langle v,x-x_0\rangle|\le R$ and $g(x)=g_1(\langle v,x-x_0\rangle)+c$, then the two minimum depths are equal.
\end{proposition}

The restriction of a network to the line $x_0+tv$ is a network with one-dimensional input and the same depth, because the product of the first weight matrix and the unit vector $v$ has spectral norm at most $1$. Conversely, a network with one-dimensional input can be applied to $\langle v,x-x_0\rangle$ without changing its depth. The proof is given in Appendix~\ref{app:segment}.

Consider a decision boundary that consists of two or three parallel hyperplanes orthogonal to a unit vector $v\in\mathbb{R}^d$, where the predicted class differs on the two sides of every hyperplane. As a function of $\langle v,x\rangle$, the signed distance function is obtained, up to its sign, from the absolute value function or from the $\mathcal{N}$-function by a translation, a scaling of its graph by the same factor in both coordinates, and the addition of a constant (Appendix~\ref{app:segment}). Up to the sign, for example, the hyperplanes $\langle v,x\rangle=\pm1$ have the signed distance function $g(x)=|\langle v,x\rangle|-1$, and the hyperplanes $\langle v,x\rangle=-1$, $\langle v,x\rangle=0$, and $\langle v,x\rangle=1$ have the signed distance function $g(x)=\mathcal{N}(\langle v,x\rangle)$.

\begin{corollary}\label{cor:certified}
Let $R\ge\frac32$ and $0<\varepsilon<\frac12$, let $v\in\mathbb{R}^d$ be a unit vector, and let $g(x)=|\langle v,x\rangle|-1$ or $g(x)=\mathcal{N}(\langle v,x\rangle)$. For a given class of activation functions, consider all networks $f$ with activation functions from this class such that $f(x)$ has the same sign as $g(x)$ and $|f(x)|\ge|g(x)|-\varepsilon$ for every $x\in\mathbb{R}^d$ with $\|x\|\le R$ and $|g(x)|>\varepsilon$. The smallest depth of these networks is equal to the minimum depth on $[-R,R]$ with error $\varepsilon$ for the absolute value function in the first case and for the $\mathcal{N}$-function in the second case. If no network has these properties, both depths are infinite.
\end{corollary}

The reason is that for every input $x=tv$ with $|t|\le R$, the network $f$ has the same sign as $g$ at inputs on both sides of the nearest boundary point whose distances from this point are only slightly larger than $\varepsilon$. Since $f$ is $1$-Lipschitz and satisfies $|f(x)|\ge|g(x)|-\varepsilon$ if $|g(x)|>\varepsilon$, it follows that $|f(x)-g(x)|\le\varepsilon$ (Appendix~\ref{app:segment}).

\subsection{Common Idea of the Lower Bounds}\label{sec:idea}

All lower bounds consider suitable pairs of inputs and, for each pair, the difference between the outputs of a hidden layer at the two inputs. Every layer is $1$-Lipschitz, so that no layer can increase the length of such a difference. If the certified radius is close to the largest certified radius, these lengths must be nearly preserved up to the last hidden layer. Since the output is a single number, any two differences must also have nearly the same or nearly opposite directions at this layer, whereas the angles between them at the input of the network are in general different. The hidden layers must therefore change the angles between the differences while nearly preserving their lengths. Elementwise monotone activation functions can decrease the angle between two differences only by decreasing the length of at least one of them, whereas the absolute value function can change the sign of a component without decreasing its absolute value.

\section{Elementwise Monotone Activation Functions}\label{sec:monotone}

\subsection{Two and Three Parallel Hyperplanes}\label{sec:abs}

For two parallel hyperplanes, the target function is the absolute value function. The following theorem gives the minimum approximation error for every depth $L\ge1$.

\begin{restatable}{theorem}{thmabs}\label{thm:abs}
Let $R>0$ and $L\ge1$. Among all networks of depth $L$ and any width with elementwise monotone activation functions, the minimum error in approximating $|x|$ on $[-R,R]$ is
\begin{equation*}
E_L=
\begin{cases}
\dfrac{R}{L+3}, & L \text{ odd},\\[8pt]
\dfrac{R}{2}\left(1-\sqrt{\dfrac{L}{L+4}}\right), & L \text{ even}.
\end{cases}
\end{equation*}
For every $L$, there is a ReLU network with three neurons in each hidden layer whose error on $[-R,R]$ is exactly $E_L$.
\end{restatable}

The proofs of Theorem~\ref{thm:abs} and the following corollary are given in Appendix~\ref{app:abs}. Theorem~\ref{thm:abs} shows that ReLU is optimal for approximating $|x|$ among all elementwise monotone activation functions at every depth.

\begin{restatable}{corollary}{corabs}\label{cor:absdepth}
\begin{enumerate}
\item[(a)] Let $0<\varepsilon<R/2$. The minimum depth of elementwise monotone activation functions for $|x|$ on $[-R,R]$ is either $\lceil R/\varepsilon\rceil-3$ or $\lceil R/\varepsilon\rceil-2$, and it is attained by ReLU. In particular, it is $\Theta(R/\varepsilon)$.
\item[(b)] Let $R\ge2$ and $0<\varepsilon<R-1$, and let $g(x)=|\langle v,x\rangle|-1$ for a unit vector $v\in\mathbb{R}^d$. Among all networks $f$ with elementwise monotone activation functions that satisfy $f(x)g(x)\ge0$ and $|f(x)|\ge|g(x)|-\varepsilon$ for every $x\in\mathbb{R}^d$ with $\|x\|\le R$, the smallest depth is equal to the minimum depth in part~(a) with $2(R-1)$ in place of $R$, and it is attained by ReLU.
\end{enumerate}
\end{restatable}

In part~(b), the networks must predict the same classes also at inputs close to the two hyperplanes, so that their output is zero on both hyperplanes by continuity. The additive constant that halves the error of the network in Theorem~\ref{thm:abs} is then not available. For $R=32.5$ and $\varepsilon=\frac18$, for example, the depth in part~(b) is $501$, whereas the depth in part~(a) is $257$. The predicted classes alone do not require this depth. A ReLU network with one hidden layer can represent $\frac12g$, which predicts the same classes but provides only half of the largest certified radius at every input.

\begin{figure}[t]
\centering
\includegraphics{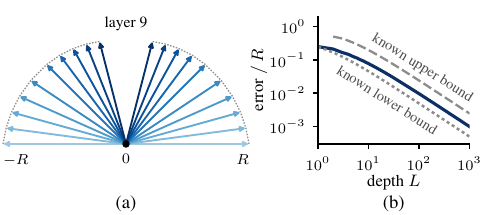}
\caption{Approximation of $|x|$ with elementwise monotone activation functions. (a) Differences $u_k$ and $v_k$ for a ReLU network of depth $9$ that attains the minimum error, shown as vectors from the origin in a plane whose vertical axis has the direction of $u_k+v_k$ for every $k\ge1$. The color changes from light at the input to dark at the last hidden layer. (b) Minimum error from Theorem~\ref{thm:abs} (solid line) and the bounds implied by existing results. The upper bound includes the optimal additive constant.}
\label{fig:abs}
\end{figure}

For the lower bound, let $u_k$ be the output of hidden layer $k$ at $R$ minus its output at $0$, and let $v_k$ be its output at $-R$ minus its output at $0$. At the input of the network, these two differences have length $R$ and opposite directions. For a small error, the last weight matrix must map both differences at the last hidden layer to nearly $R$, so that they must be nearly equal there and have lengths close to $R$. Affine maps do not increase the length of $u_k+v_k$. At every neuron, a monotone activation function changes the sign of the components of both differences or of neither, so that it can increase the length of $u_k+v_k$ only by reducing the length of at least one difference. More precisely, if $\|u_k+v_k\|^2$ increases by $\delta>0$ in one layer, then $\|u_k\|^2+\|v_k\|^2$ decreases by at least a constant multiple of $\delta^2/R^2$. Since $\|u_k+v_k\|^2$ must increase from $0$ to nearly $4R^2$, the Cauchy--Schwarz inequality shows that the total decrease over $L$ layers is at least a constant multiple of $R^2/L$. For an error of $\varepsilon$, this decrease is at most a constant multiple of $R\varepsilon$, so that the error is $\Omega(R/L)$. Figure~\ref{fig:abs}(a) shows the two differences in a network that attains the minimum error.

Existing results on averaged operators~\citep{combettes2015compositions,combettes2020lipschitz} and the ReLU network constructed by \citet{murari2026universal} already imply that the minimum depth is $\Theta(R/\varepsilon)$, but they do not determine its exact value. For $R=1$ and $\varepsilon=0.01$, for example, they show that the minimum depth is between $49$ and $245$, whereas it is equal to $97$ (Figure~\ref{fig:abs}(b) and Appendix~\ref{app:existing}).

Under the spectral norm constraint, \citet{anil2019sorting} train networks with three hidden layers to maximize $\tfrac12(f(1)+f(-1))-f(0)$, whose maximum over all $1$-Lipschitz functions is $1$, and report a value of $0.57$ for ReLU and $0.99$ for MaxMin. For three hidden layers and elementwise monotone activation functions, the proof of the lower bound with $R=1$ shows that this objective is at most $1-2E_3=2/3$. The same factor limits the certified radii at training points. If three training points on a line have a distance of $R$ between adjacent points and the middle point belongs to a different class than the outer points, the smallest certified radius that such a network provides at these points is at most $\frac23\cdot\frac R2$ if it classifies them correctly, whereas a MaxMin network with one hidden layer attains the largest possible value $R/2$ at all three points (Corollary~\ref{cor:threepoints} in Appendix~\ref{app:line}).

\begin{theorem}\label{thm:relu}
Let $R\ge\frac{65}2$ and $0<\varepsilon\le\frac18$. The minimum depth of ReLU for the $\mathcal{N}$-function on $[-R,R]$ is $\Theta(R/\varepsilon)$. The lower bound $\Omega(R/\varepsilon)$ holds for all elementwise nondecreasing activation functions that are convex, concave, or convex on $(-\infty,\theta]$ and concave on $[\theta,\infty)$ for some $\theta\in\mathbb{R}$.
\end{theorem}

The proof is given in Appendix~\ref{app:nfun}. The lower bound considers the four inputs $-R$, $-\frac12$, $\frac12$, and $R$ and the three differences between the outputs of a layer at adjacent inputs, which are the middle difference for $-\frac12$ and $\frac12$ and two outer differences. At the input of the network, all three differences have the same direction, whereas for a small error the middle difference must be nearly opposite to both outer differences at the last hidden layer. At a neuron where their components have the same sign, the activation functions in Theorem~\ref{thm:relu} can reduce the middle component only if they reduce at least one outer component by at least the same proportion. A change of the direction of the middle difference therefore reduces the length of at least one outer difference, except for a part of this change that is proportional to the distance between the two outer differences, which is at most a constant multiple of $\sqrt R$. Since an error of $\varepsilon$ permits only a small total reduction, the Cauchy--Schwarz inequality again yields the lower bound. For the upper bound, the $\mathcal{N}$-function is approximated by a network in which every neuron applies the absolute value function or the identity, and every absolute value function is replaced by a ReLU network from Theorem~\ref{thm:abs}.

The factor $R$ does not occur for all elementwise monotone activation functions. Under the same assumptions, soft-thresholding, which is $0$ on $[-\lambda,\lambda]$ and has slope $1$ outside this interval with a threshold $\lambda\ge0$ for each neuron, has a minimum depth of $\Theta(1/\varepsilon)$ for the $\mathcal{N}$-function, because it can set a component of the middle difference to zero while preserving the outer differences (Proposition~\ref{prop:soft}).

\subsection{General Decision Boundaries}\label{sec:general}

\begin{theorem}\label{thm:boundary}
Let $B$ be the decision boundary of a binary classifier, and let $g$ be its signed distance function.
\begin{enumerate}
\item[(a)] If $B$ is not a hyperplane, there are an input $x\notin B$ and a constant $c>0$, both depending only on the classifier, such that every network $f$ of depth $L\ge1$ and any width with elementwise monotone activation functions that predicts the same classes as the classifier satisfies
\begin{equation*}
|f(x)|\le\Bigl(1-\frac c{L+2}\Bigr)\,|g(x)| .
\end{equation*}
\item[(b)] If the region in which one of the two classes is predicted is bounded, then at every input $x$ of this region with the largest distance to $B$, every such network $f$ satisfies
\begin{equation*}
|f(x)|<\sqrt{\frac{L+1}{L+2}}\;|g(x)| .
\end{equation*}
\end{enumerate}
\end{theorem}

The proof is given in Appendix~\ref{app:boundary}. In part~(b), the factor depends only on $L$ and is less than $95.8\%$ for $10$ hidden layers.

If $B$ is not a hyperplane, the assumption on $B$ and a theorem of Bunt and Motzkin~\citep{aragon2014applications} imply that there is an input $x$ with two different nearest points $p$ and $q$ in $B$. The differences $p-x$ and $q-x$ have the same length $|g(x)|$ and form a positive angle. Because $f$ is continuous and predicts the same classes as the classifier, it satisfies $f(p)=f(q)=0$. For $|f(x)|$ to be close to $|g(x)|$, the network must therefore map both differences to the same number at the output while nearly preserving their lengths. However, elementwise monotone activation functions can reduce the angle between them only by reducing the length of at least one of them (Section~\ref{sec:idea}). In part~(b), two nearest points form an angle larger than $90^\circ$, because otherwise $x$ could be moved within the region such that its distance to $B$ increases.

By the same argument, a network with elementwise monotone activation functions that approximates $g$ with error at most $\varepsilon$ on a set that contains $x$, $p$, and $q$ has a depth of $\Omega(1/\varepsilon)$ for sufficiently small $\varepsilon$. The bound in Theorem~\ref{thm:boundary}(a) also holds for networks that predict the same classes only in an open ball that contains $x$, $p$, and $q$. For such networks, the rate $1/L$ cannot be improved. For two parallel hyperplanes and any given ball, some ReLU network of depth $L$ attains at least $1-2/(L+2)$ times the largest certified radius at every input of this ball (Appendix~\ref{app:boundary}). For a sphere, some network of depth $L$ with elementwise monotone activation functions attains at least $1-C/(L\,|g(x)|)$ times the largest certified radius at every input $x\notin B$ of a larger concentric ball, where $C$ depends only on the dimension and the radius of this ball (Appendix~\ref{app:curved}).

For a sphere in $\mathbb{R}^d$ with $d\ge2$ and center $0$, the signed distance function is the Euclidean norm minus the radius. On every line through $0$, the Euclidean norm is the absolute value function. On a larger concentric ball and for sufficiently small $\varepsilon$, the minimum depth of elementwise monotone activation functions is therefore $\Omega(1/\varepsilon)$ by Proposition~\ref{prop:segmentmain} and Corollary~\ref{cor:absdepth}(a). ReLU networks attain this order, where the constants depend on the dimension and the radius of the ball. They approximate the Euclidean norm by alternating rotations and absolute value functions, where every absolute value function is replaced by a ReLU network from Theorem~\ref{thm:abs} (Appendix~\ref{app:curved}).

\section{MaxMin and the $\mathcal{N}$-Activation}\label{sec:nonmonotone}

Can other activation functions achieve the same error as elementwise monotone activation functions with a smaller depth?

\subsection{Two and Three Parallel Hyperplanes}\label{sec:nfun}

The argument for the lower bound in Theorem~\ref{thm:abs} does not apply to MaxMin, because MaxMin is not elementwise. For the absolute value function, the first weight matrix maps the input $x$ to the pair $(x,-x)/\sqrt2$, and MaxMin maps this pair to $(|x|,-|x|)/\sqrt2$. The two differences considered for Theorem~\ref{thm:abs} therefore have opposite directions before MaxMin and are equal after MaxMin, and both still have length $R$. An output layer with the weight vector $(1,-1)/\sqrt2$ then yields $|x|$, so that a single hidden layer represents the absolute value function exactly.

\begin{theorem}\label{thm:maxmin}
Let $R\ge\frac{33}2$ and $0<\varepsilon\le\frac18$. The minimum depth of MaxMin for the $\mathcal{N}$-function on $[-R,R]$ is $\Theta(\sqrt R\log(1/\varepsilon))$. As $R\to\infty$ and $\varepsilon\to0$, with an arbitrary relation between $R$ and $\varepsilon$, the minimum depth divided by $\sqrt R\ln(1/\varepsilon)$ converges to $\frac1{2\sqrt2}$. Both statements also hold for the class of elementwise convex or concave activation functions.
\end{theorem}

\begin{figure}[t]
\centering
\includegraphics{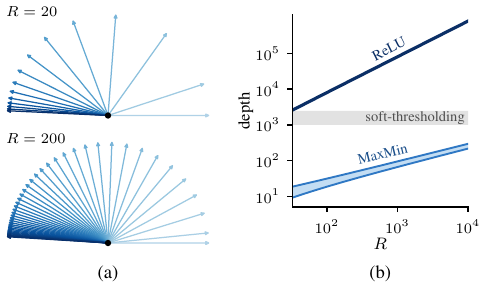}
\caption{Approximation of the $\mathcal{N}$-function on $[-R,R]$. (a) Direction of the middle difference relative to the sum of the outer differences at the input and after every hidden layer of the MaxMin network from the proof of Theorem~\ref{thm:maxmin}, for $R=20$ and $R=200$ and an error of at most $10^{-3}$. (b) Bounds on the minimum depth for $\varepsilon=10^{-3}$. The shaded areas are bounded by the lower and upper bounds for MaxMin and for soft-thresholding. The solid line is the lower bound for ReLU.}
\label{fig:nfun}
\end{figure}

The proof is given in Appendix~\ref{app:nfun}. For fixed $R$, the minimum error of MaxMin networks therefore decreases exponentially with the depth $L$, whereas that of ReLU networks decreases at the rate $1/L$. The proof yields the upper bound $\sqrt{R/8}\,\ln(4/\varepsilon)+2$ on the minimum depth for every $R>\frac32$ and $\varepsilon\le\frac12$, whose leading term agrees with that of the lower bound. For $R=100$ and $\varepsilon=0.001$, the minimum depth of MaxMin is between $19$ and $30$ (Appendix~\ref{app:maxminupper}), whereas ReLU requires at least $8058$ (Figure~\ref{fig:nfun}(b)). The orders in Theorems~\ref{thm:relu} and~\ref{thm:maxmin} also hold for networks that predict the same classes at every input of the ball (Appendix~\ref{app:line}).

As for Theorem~\ref{thm:relu}, the middle difference must change from the direction of the outer differences to the opposite direction. The absolute value function can change the sign of a component of the middle difference without reducing its absolute value, but it cannot decrease the inner product between the middle difference and the outer differences if the two outer differences are equal before and after it is applied. Because the sum of all three differences must have a length of nearly $2R-2$, the distance between the two outer differences is at most a multiple of $\sqrt R$. Relative to their length, this distance is at most a multiple of $1/\sqrt R$, and it must be even smaller if the middle difference is nearly opposite to the outer differences and therefore reduces the length of the sum. One layer therefore multiplies the remaining deviation from the opposite direction by at least $1-c/\sqrt R$ with a positive constant $c$. Since an error of $\varepsilon$ requires a deviation of at most a multiple of $\sqrt\varepsilon$, the depth is $\Omega(\sqrt R\log(1/\varepsilon))$. Figure~\ref{fig:nfun}(a) shows this change of the direction in our construction.

\begin{proposition}\label{prop:mixedmain}
\begin{enumerate}
\item[(a)] For $0<R\le\frac32$, there is a MaxMin network with two hidden layers that exactly represents the $\mathcal{N}$-function on $[-R,R]$.
\item[(b)] For every $R>\frac32$ and $0<\varepsilon\le\frac18$, the minimum depth for the $\mathcal{N}$-function on $[-R,R]$ is $\Theta(\log(1/\varepsilon))$ with constants that depend only on $R$, both for MaxMin and for the class of elementwise activation functions in which the function at every neuron is monotone, convex, or concave.
\item[(c)] For $\frac92\le R\le\frac1\varepsilon$ and $0<\varepsilon\le\frac18$, the minimum depth is $\Theta(\sqrt R\log(1/\varepsilon))$, both for MaxMin and for the class in part~(b).
\end{enumerate}
\end{proposition}

The proof is given in Appendix~\ref{app:nfun}. For $R>\frac32$, networks of bounded depth with elementwise activation functions can therefore approximate the $\mathcal{N}$-function on $[-R,R]$ to arbitrary accuracy only if at least one neuron uses an activation function that is neither monotone, convex, nor concave. An example is the $\mathcal{N}$-activation.

Part~(a) follows from the identity $\mathcal{N}(x)=\bigl||x+\frac12|-1\bigr|-\frac12$ for $|x|\le\frac32$, where one hidden layer represents each absolute value function. For part~(b), each outer difference must be close to $-(R-\frac12)$ times the middle difference at the output. If $R>\frac32$, no layer can establish this relation without reducing the length of a difference. More precisely, the deviation from this relation before a layer, measured by a sum of squared lengths, is at most a constant multiple, depending only on $R$, of the sum of the deviation after the layer and the reductions of the squared lengths in this layer. The relation is violated at the input, whereas an error of $\varepsilon$ permits a deviation at the output and reductions of the squared lengths of at most a multiple of $\varepsilon$, so that the depth is $\Omega(\log(1/\varepsilon))$. Part~(c) combines the arguments for Theorems~\ref{thm:relu} and~\ref{thm:maxmin}.

For $m\ge2$ parallel hyperplanes at any distances, a network with the $\mathcal{N}$-activation and $\lceil(m-1)/2\rceil$ hidden layers represents the signed distance function $g$ exactly on a given ball. The reason is that $g$ has $m-1$ breakpoints along the direction orthogonal to the hyperplanes and that each hidden layer can remove two of them by an argument of \citet{prach2023nactivation} (Appendix~\ref{app:exactrep}).

\subsection{Curved Decision Boundaries}\label{sec:curved}

The decision boundary $B$ is \emph{curved} if its intersection with some open set is a connected hypersurface of class $C^3$ that is not contained in a hyperplane. It has a \emph{corner} if there are a point $p$ of $B$ and two inputs outside $B$ that both have $p$ as a nearest point in $B$ such that $p$ and the two inputs do not lie on a common line. For $V\ge0$, let $\mathcal{A}_V$ be the class of elementwise $1$-Lipschitz activation functions for which the function at every neuron has a derivative that is equal almost everywhere to a function with total variation at most $V$ on $\mathbb{R}$. The class $\mathcal{A}_1$ contains ReLU and leaky ReLU, $\mathcal{A}_2$ contains the absolute value function, soft-thresholding, and tanh, and $\mathcal{A}_4$ contains the $\mathcal{N}$-activation. By Proposition~\ref{prop:residual}, the results for $\mathcal{A}_2$ also apply to MaxMin networks and to residual networks and sandwich layers with ReLU.

\begin{theorem}\label{thm:curvedmain}
For every $V\ge0$, there is a number $q\in(0,1)$ that depends only on $V$ and has the following property. Let $B$ be the decision boundary of a binary classifier, let $g$ be its signed distance function, and suppose that $B$ is curved or has a corner.
\begin{enumerate}
\item[(a)] There are constants $t>0$ and $c\in(0,1]$ that depend only on $V$ and the classifier such that the following holds for every network $f$ of depth $L\ge1$ and any width with activation functions from $\mathcal{A}_V$. If $B$ is curved and $f$ predicts the same class as the classifier at every input $x$ with $|g(x)|=t$, or if $B$ has a corner and $f$ predicts the same classes as the classifier, then there is an input $x$ with $|g(x)|=t$ and
\begin{equation*}
|f(x)|\le\bigl(1-c\,q^L\bigr)\,|g(x)| .
\end{equation*}
\item[(b)] There are a ball that depends only on the classifier and a constant $C>0$ that depends only on $V$ and the classifier such that every network with activation functions from $\mathcal{A}_V$ that approximates $g$ on this ball with error at most $\varepsilon\in(0,\frac12)$ has a depth of at least $\frac1C\log\frac1\varepsilon-C$.
\end{enumerate}
\end{theorem}

The proof is given in Appendix~\ref{app:curved}. Part~(a) shows that no network with these properties attains the largest certified radius at every input, regardless of its depth and width.

The logarithmic order in part~(b), and therefore also the exponential dependence on the depth in part~(a), cannot be improved for a sphere in $\mathbb{R}^d$ with $d\ge2$. On every larger concentric ball and for sufficiently small $\varepsilon$, the minimum depth for its signed distance function is $\Theta(\log(1/\varepsilon))$ for MaxMin networks, residual networks with ReLU, and networks with the $\mathcal{N}$-activation (Appendix~\ref{app:curved}). For the Euclidean norm on the unit disk and an error of $0.01$, for example, three hidden layers suffice with MaxMin, whereas ReLU requires at least $97$ (Appendix~\ref{app:curved}).

For part~(a), consider a curve in a curved part of $B$ along which the unit normal vector of $B$ changes. For each point $p$ on this curve, let $x_+$ and $x_-$ be the two inputs at distance $t$ from $B$, one on each side of $B$, whose nearest point in $B$ is $p$. The difference $x_+-x_-$ has length $2t$, and its direction changes with $p$. If the certified radius is close to $t$ at all these inputs, the outputs at $x_+$ and $x_-$ differ by nearly $2t$, because they have opposite signs. Since the output is a single number, the corresponding differences at the last hidden layer must then be close to the same vector for all $p$, and every layer must nearly preserve their lengths. An elementwise activation function that preserves the length of a difference can only change the signs of its components. For two nearby points $p$ and $p'$, such a change reduces the distance between the two corresponding differences only at components that have opposite signs for $p$ and $p'$ and are therefore close to zero. One layer therefore has only a small effect, unless the components vary rapidly with $p$ close to their zeros. Each layer increases this variation by at most a constant factor that depends only on $V$, which results in the factor $q^L$. If $B$ has a corner $p$, then $f(p)=0$ by continuity, and the same argument applies to the differences $x-p$ for inputs $x$ on a circular arc with center $p$ that all have $p$ as a nearest point in $B$.

The upper bounds on the certified radius in Theorems~\ref{thm:boundary} and~\ref{thm:curvedmain} also hold for networks without weight constraints if $|f(x)|$ is divided by the positive product of the spectral norms of the weight matrices. Under an additional assumption on the regions of the classes, Theorem~\ref{thm:curvedmain}(a) also holds for more than two classes (Appendix~\ref{app:extensions}).

\section{Conclusion}\label{sec:conclusion}

We have shown how the activation function determines the minimum depth of $1$-Lipschitz networks under the spectral norm constraint. Under a mild assumption, if the decision boundary is not a hyperplane, networks with elementwise monotone activation functions that predict the same classes require a depth that is at least proportional to $1/\varepsilon$ to provide a certified radius within $\varepsilon$ of the largest one at every input in a sufficiently large ball. For two or three parallel hyperplanes and a given ball, MaxMin and the $\mathcal{N}$-activation require only a fixed depth or a depth that grows logarithmically in $1/\varepsilon$. If the decision boundary is curved or has a corner, they also require at least logarithmic growth. For ReLU, the growth proportional to $1/\varepsilon$ results from its elementwise application between weight matrices of spectral norm at most $1$, since ReLU in residual blocks or sandwich layers has the same minimum depth as MaxMin. The logarithmic lower bound is attained for spheres. For general curved decision boundaries, the known upper bounds for MaxMin grow polynomially in $1/\varepsilon$, so that the order of the minimum depth remains an open question.

\bibliography{refs}
\bibliographystyle{plainnat}

\newpage
\appendix
\onecolumn
\input{appendix/absolute_value}
\input{appendix/n_function_lower}
\input{appendix/n_function_upper}
\input{appendix/extension_and_networks}
\input{appendix/formal_verification}

\end{document}

%% file: appendix/absolute_value.tex
\section{Preliminaries}\label{app:prelim}

This section introduces the notation that is used in all proofs.

\textbf{Norms.} For vectors, $\|\cdot\|$ denotes the Euclidean norm and $\langle\cdot,\cdot\rangle$ the Euclidean inner product. For matrices, $\|\cdot\|$ denotes the spectral norm, which is written $\|\cdot\|_2$ in Section~\ref{sec:setting}. The identity matrix is denoted by $I$. The unit vectors of the standard basis are denoted by $e_1,e_2,\dots$.

\textbf{Hidden layers.} Let $f$ be a network of the form~\eqref{eq:network} with $L$ hidden layers. Let $m_0=d$, and let $m_k$ be the number of neurons in hidden layer $k$. We define the output of hidden layer $k$ by $h_0(x)=x$ and
\begin{equation}\label{eq:hidden}
h_k(x)=\sigma_k\bigl(W_kh_{k-1}(x)+b_k\bigr),\qquad 1\le k\le L.
\end{equation}
Since $f$ is real-valued, $W_{L+1}$ is a row vector. We write $W_{L+1}=w^\top$ with $w\in\mathbb{R}^{m_L}$ and $\|w\|\le1$. The bias $b_{L+1}$ is a real number. Therefore,
\begin{equation}\label{eq:readout}
f(x)=\langle w,h_L(x)\rangle+b_{L+1} .
\end{equation}

\textbf{Elementwise activation functions.} An activation function $\sigma_k$ is elementwise if there are functions $\varphi_{k,i}:\mathbb{R}\to\mathbb{R}$ such that the $i$th component of $\sigma_k(z)$ is $\varphi_{k,i}(z_i)$. An elementwise function $\sigma_k$ is $1$-Lipschitz in the Euclidean norm if and only if every $\varphi_{k,i}$ is $1$-Lipschitz. If every $\varphi_{k,i}$ is $1$-Lipschitz, summing the inequalities $|\varphi_{k,i}(z_i)-\varphi_{k,i}(z_i')|^2\le|z_i-z_i'|^2$ over $i$ shows that $\sigma_k$ is $1$-Lipschitz. The converse follows by choosing $z$ and $z'$ that differ only in component $i$. A function $\varphi:\mathbb{R}\to\mathbb{R}$ is monotone if it is nondecreasing or nonincreasing. An elementwise activation function is called monotone if every $\varphi_{k,i}$ is monotone. The phrase ``elementwise convex or concave activation function'' means that each $\varphi_{k,i}$ is either convex or concave. Different neurons can use different functions. In particular, a layer can contain both nondecreasing and nonincreasing functions, and it can contain both convex and concave functions.

\textbf{Approximation error.} A network $f$ approximates a function $g$ on a set $\mathcal X\subseteq\mathbb R^d$ with error at most $\varepsilon$ if $|f(x)-g(x)|\le\varepsilon$ for all $x\in\mathcal X$. The minimum depth for $g$ on $\mathcal X$ is defined as in Section~\ref{sec:mindepth}.

\section{Proofs for the Absolute Value Function}\label{app:abs}

For $L\ge1$, let
\begin{equation}\label{eq:TL}
T_L=
\begin{cases}
\Bigl(\dfrac{L+1}{L+3}\Bigr)^2, & L \text{ odd},\\[8pt]
\dfrac{L}{L+4}, & L \text{ even}.
\end{cases}
\end{equation}
Then $0<T_L<1$, and the minimum error in Theorem~\ref{thm:abs} is
\begin{equation}\label{eq:ELTL}
E_L=\frac R2\bigl(1-\sqrt{T_L}\bigr).
\end{equation}
For even $L$, this is the definition of $E_L$. For odd $L$, the identity~\eqref{eq:ELTL} holds because $1-\frac{L+1}{L+3}=\frac{2}{L+3}$. The value $T_L$ is increasing in $L$, since $n(n+2)<(n+1)^2$ yields $T_{2n}=\frac n{n+2}<\frac{(n+1)^2}{(n+2)^2}=T_{2n+1}$ for $n\ge1$, and $(n+1)(n+3)<(n+2)^2$ yields $T_{2n+1}<\frac{n+1}{n+3}=T_{2n+2}$ for $n\ge0$. The minimum error $E_L$ is therefore decreasing in $L$.

Theorem~\ref{thm:abs} consists of two statements. Section~\ref{app:absoutline} gives an outline of the proof. Section~\ref{app:abslower} proves that no network of depth $L$ with elementwise monotone activation functions has an error below $E_L$. Section~\ref{app:absattain} constructs a ReLU network of width $3$ with error $E_L$. Corollary~\ref{cor:absdepth} is proved in Section~\ref{app:absdepth}. Section~\ref{app:existing} derives the two bounds that Section~\ref{sec:abs} attributes to existing results and explains the bound for the experiment with three hidden layers.

\thmabs*

\subsection{Proof Outline}\label{app:absoutline}

The proof that no network of depth $L$ with elementwise monotone activation functions has an error below $E_L$ considers only the inputs $-R$, $0$, and $R$. The output of hidden layer $k$ is the output of its activation function $\sigma_k$. Let $u_k$ denote the output of hidden layer $k$ at $R$ minus its output at $0$, and let $v_k$ denote its output at $-R$ minus its output at $0$. For $k=0$, these are the differences between the inputs, $u_0=R$ and $v_0=-R$, which have length $R$ and opposite directions. If a network $f$ has an error of at most $\varepsilon$, then $f(R)$ and $f(-R)$ are at least $R-\varepsilon$ and $f(0)$ is at most $\varepsilon$, so that $\tfrac12(f(R)+f(-R))-f(0)\ge R-2\varepsilon$. The left-hand side is the product of the last weight matrix and $\tfrac12(u_L+v_L)$. Since the spectral norm of this matrix is at most $1$, it follows that $\tfrac12\|u_L+v_L\|\ge R-2\varepsilon$. Every layer is $1$-Lipschitz, so that $u_k$ and $v_k$ have length at most $R$ for every $k$. For a small error, the two differences at the last hidden layer must therefore have nearly the same direction and lengths close to $R$.

The affine map in layer $k$ multiplies $u_{k-1}$, $v_{k-1}$, and $u_{k-1}+v_{k-1}$ by its weight matrix, since the bias cancels in the differences. This matrix has spectral norm at most $1$ and does not increase the lengths of these vectors. Only the activation functions can therefore increase the length of the sum of the two differences. At each neuron, a monotone $1$-Lipschitz activation function multiplies the components of the two differences by two factors between $0$ and $1$, which can be different, and changes the sign of both components or of neither. No component therefore increases in absolute value. If the two components have the same sign, the absolute value of their sum does not increase. If the two components have opposite signs, the absolute value of their sum increases only if the absolute value of at least one of them is reduced. Hence, if $\|u_k+v_k\|>\|u_{k-1}+v_{k-1}\|$, layer $k$ reduces the length of at least one of the two differences. The proof quantifies this relation with a weighted sum of $\|u_k\|^2+\|v_k\|^2$ and $\|u_k+v_k\|^2$, whose weights are nonnegative, depend on $k$, and are chosen such that this weighted sum does not increase from one layer to the next. Comparing its values at the input and at the last hidden layer yields $\tfrac12\|u_L+v_L\|\le R-2E_L$, and therefore $\varepsilon\ge E_L$.

The bound $E_L$ is attained by a ReLU network with three neurons in each hidden layer. The weight matrix of each hidden layer preserves the lengths and the inner product of the two differences, and it is chosen such that, after the multiplication by this matrix, the components of the two differences have opposite signs at two of the neurons. The biases are chosen such that the arguments of ReLU at these two neurons are zero for the input $0$. At the first of these neurons, the component that corresponds to the input $R$ is positive and the component that corresponds to the input $-R$ is negative, so that ReLU preserves the positive component and maps the negative component to zero. At the second of these neurons, the signs are reversed, and ReLU maps the component that corresponds to the input $R$ to zero. The two components that are set to zero are equal, and their absolute value does not exceed that of the two components that are preserved, which are also equal. At the remaining neuron, the argument of ReLU is nonnegative on $[-R,R]$ because of a suitable bias, so that ReLU acts as the identity. As a result, the length of $u_k+v_k$ increases and the length of $u_k-v_k$ decreases from one hidden layer to the next. Since $u_k$ and $v_k$ have the same length, the angle between them decreases in every hidden layer, as shown in Figure~\ref{fig:abs}(a).

This network also shows why $E_L$ depends on the parity of $L$. The angle between the two differences is $180^\circ$ at the input and $0^\circ$ at the output, where the network has the same value at $R$ and at $-R$. In this construction, the first $L_1=\lceil(L+1)/2\rceil$ hidden layers reduce the angle to $90^\circ$ and multiply the squared length of each difference by $L_1/(L_1+1)$. The remaining $L_2=\lfloor(L+1)/2\rfloor$ layers, which include the output layer, reduce the angle to $0^\circ$ and multiply the squared length of each difference by $L_2/(L_2+1)$. These factors explain why a larger depth yields a smaller error. The total change of the angle is $180^\circ$ at every depth, so that each layer of a deeper network changes the angle by a smaller amount on average. The squared length is also reduced by a smaller proportion in total, since the relative reductions $1/(L_1+1)$ and $1/(L_2+1)$ in the two parts tend to zero as the depth increases. The weight vector of the output layer is the unit vector in the direction of $u_L+v_L$. At the output, both differences therefore have length
\begin{equation*}
R\,\sqrt{\frac{L_1}{L_1+1}\cdot\frac{L_2}{L_2+1}}\,.
\end{equation*}
The corresponding two differences for $|x|$ have length $R$. At every neuron, the argument of ReLU does not change its sign on $[-R,0]$ or on $[0,R]$, so that the network is affine on both intervals. On $[-R,R]$, its output is therefore equal to $|x|$ multiplied by the square root in the displayed formula, plus a constant. With the optimal additive constant, the error is half the difference between $R$ and the length in the displayed formula, and this value is equal to $E_L$. When $L$ is odd, the $L+1$ layers are divided into two parts of equal size, and both factors under the square root are equal to $(L+1)/(L+3)$. When $L$ is even, the first part has one more layer than the second part, so that the two factors differ, and their product is $L/(L+4)$.

For the minimum depth in Corollary~\ref{cor:absdepth}(a), let $0<\varepsilon<R/2$. By Theorem~\ref{thm:abs}, the inequality $E_L\ge R/(L+3)$ holds for every $L\ge1$, with equality if and only if $L$ is odd. This inequality and the condition $E_L\le\varepsilon$ imply $L\ge L_0$ with $L_0=\lceil R/\varepsilon\rceil-3$, so that the minimum depth is at least $L_0$. If $L_0$ is odd, the depth $L_0$ is sufficient, because $E_{L_0}=R/(L_0+3)\le\varepsilon$. For $R=1$ and $\varepsilon=0.1$, for example, $L_0$ is equal to $7$, so that the minimum depth is $7$. If $L_0$ is even, the depth $L_0+1$ is odd and therefore sufficient, whereas the depth $L_0$ is sufficient if and only if $L_0\ge1$ and $E_{L_0}\le\varepsilon$. Proposition~\ref{prop:exactdepth} in Appendix~\ref{app:abs} expresses the condition $E_{L_0}\le\varepsilon$ directly in terms of $R/\varepsilon$.

\subsection{Lower Bound on the Error}\label{app:abslower}

The proof considers only the outputs of the hidden layers at the inputs $-R$, $0$, and $R$. For each hidden layer, the relative positions of its three outputs are described by two vectors. We show that a weighted sum of the squared norms of these two vectors does not increase from one layer to the next if the weights are chosen appropriately.

Throughout Section~\ref{app:abslower}, let $R>0$ and $L\ge1$, and let $f$ be a network with one-dimensional input, $L$ hidden layers, and elementwise monotone activation functions. For $0\le k\le L$, let
\begin{equation}\label{eq:sd}
s_k=\frac{h_k(R)+h_k(-R)-2h_k(0)}{2R},\qquad
d_k=\frac{h_k(R)-h_k(-R)}{2R}.
\end{equation}
With the differences $u_k=h_k(R)-h_k(0)$ and $v_k=h_k(-R)-h_k(0)$ from Section~\ref{app:absoutline}, these vectors are $s_k=(u_k+v_k)/(2R)$ and $d_k=(u_k-v_k)/(2R)$. For all $\lambda,\mu\in\mathbb{R}$,
\begin{equation*}
\lambda\|s_k\|^2+\mu\|d_k\|^2=\frac{\mu}{2R^2}\bigl(\|u_k\|^2+\|v_k\|^2\bigr)+\frac{\lambda-\mu}{4R^2}\|u_k+v_k\|^2,
\end{equation*}
which is the weighted sum mentioned in Section~\ref{app:absoutline}. Since $h_0(x)=x$, we have $s_0=0$ and $d_0=1$.

\begin{lemma}[One hidden layer]\label{lem:layer}
Let $1\le k\le L$, and let $\lambda',\mu'\ge0$.
\begin{enumerate}
\item[(a)] If $\lambda,\mu>0$ satisfy $\lambda'\le\lambda$, $\mu'\le\mu$, and
\begin{equation}\label{eq:cond}
(\lambda'+\mu')\Bigl(\frac1\lambda+\frac1\mu\Bigr)\le4,
\end{equation}
then $\lambda'\|s_k\|^2+\mu'\|d_k\|^2\le\lambda\|s_{k-1}\|^2+\mu\|d_{k-1}\|^2$.
\item[(b)] If $s_{k-1}=0$ and $\mu\ge0$ satisfies $\mu'\le\mu$ and $\lambda'+\mu'\le4\mu$, then $\lambda'\|s_k\|^2+\mu'\|d_k\|^2\le\mu\|d_{k-1}\|^2$.
\end{enumerate}
\end{lemma}

\begin{proof}
\emph{Step 1: affine map.} Let $\bar s=W_ks_{k-1}$ and $\bar d=W_kd_{k-1}$, and let $z(x)=W_kh_{k-1}(x)+b_k$ be the argument of $\sigma_k$. The bias cancels in the differences, so that
\begin{equation}\label{eq:zdiff}
z(R)-z(0)=R(\bar s+\bar d),\qquad z(-R)-z(0)=R(\bar s-\bar d).
\end{equation}
Since $\|W_k\|\le1$, we have $\|\bar s\|\le\|s_{k-1}\|$ and $\|\bar d\|\le\|d_{k-1}\|$. We denote the $i$th components of $\bar s$, $\bar d$, $s_k$, and $d_k$ by $\bar s_i$, $\bar d_i$, $s_{k,i}$, and $d_{k,i}$. It suffices to prove for every neuron $i$ that
\begin{equation}\label{eq:component}
\lambda's_{k,i}^2+\mu'd_{k,i}^2\le
\begin{cases}
\lambda\bar s_i^2+\mu\bar d_i^2 & \text{in case (a)},\\
\mu\bar d_i^2 & \text{in case (b)}.
\end{cases}
\end{equation}
Summing~\eqref{eq:component} over $i$ shows that $\lambda'\|s_k\|^2+\mu'\|d_k\|^2$ is at most $\lambda\|\bar s\|^2+\mu\|\bar d\|^2\le\lambda\|s_{k-1}\|^2+\mu\|d_{k-1}\|^2$ in case~(a) and at most $\mu\|\bar d\|^2\le\mu\|d_{k-1}\|^2$ in case~(b).

\emph{Step 2: activation function.} We fix a neuron $i$ and write $\varphi=\varphi_{k,i}$, $a_+=\bar s_i+\bar d_i$, and $a_-=\bar s_i-\bar d_i$. Let $\omega=1$ if $\varphi$ is nondecreasing, and $\omega=-1$ otherwise. In the second case, $\varphi$ is nonincreasing. We claim that there are $\theta_+,\theta_-\in[0,1]$ with
\begin{equation}\label{eq:slopes}
\varphi(z_i(R))-\varphi(z_i(0))=\omega\theta_+Ra_+,\qquad
\varphi(z_i(-R))-\varphi(z_i(0))=\omega\theta_-Ra_-.
\end{equation}
By~\eqref{eq:zdiff}, $z_i(R)-z_i(0)=Ra_+$. If $a_+=0$, both sides of the first equation are zero for $\theta_+=0$. If $a_+\ne0$, let $\theta_+=\omega\bigl(\varphi(z_i(R))-\varphi(z_i(0))\bigr)/(Ra_+)$. Then $\theta_+\ge0$ because $\omega\varphi$ is nondecreasing, and $\theta_+\le1$ because $\varphi$ is $1$-Lipschitz. The second equation follows analogously with $z_i(-R)-z_i(0)=Ra_-$. The sign $\omega$ is the same in both equations because $\varphi$ is monotone. This is the only step in which monotonicity is used.

Inserting~\eqref{eq:slopes} into~\eqref{eq:sd} yields $s_{k,i}=\omega(\theta_+a_++\theta_-a_-)/2$ and $d_{k,i}=\omega(\theta_+a_+-\theta_-a_-)/2$. The left-hand side of~\eqref{eq:component} is therefore
\begin{equation*}
G(\theta_+,\theta_-)=\tfrac14\bigl(\lambda'(\theta_+a_++\theta_-a_-)^2+\mu'(\theta_+a_+-\theta_-a_-)^2\bigr).
\end{equation*}

\emph{Step 3: maximum over $\theta_+$ and $\theta_-$.} The function $G$ is convex, since it is a linear combination of the squares of two linear functions with the nonnegative coefficients $\lambda'/4$ and $\mu'/4$. A convex function on the square $[0,1]^2$ attains its maximum at a vertex. Since $a_++a_-=2\bar s_i$ and $a_+-a_-=2\bar d_i$, the values at the vertices are
\begin{equation*}
G(0,0)=0,\qquad
G(1,1)=\lambda'\bar s_i^2+\mu'\bar d_i^2,\qquad
G(1,0)=\tfrac14(\lambda'+\mu')a_+^2,\qquad
G(0,1)=\tfrac14(\lambda'+\mu')a_-^2.
\end{equation*}

The value $G(0,0)=0$ does not exceed the right-hand side of~\eqref{eq:component}, which is nonnegative. It remains to compare the other three values with this right-hand side.

\emph{Case (a).} We have $G(1,1)\le\lambda\bar s_i^2+\mu\bar d_i^2$, since $\lambda'\le\lambda$ and $\mu'\le\mu$. The Cauchy--Schwarz inequality yields
\begin{equation*}
(\bar s_i\pm\bar d_i)^2
=\Bigl(\tfrac{1}{\sqrt\lambda}\cdot\sqrt\lambda\,\bar s_i\pm\tfrac{1}{\sqrt\mu}\cdot\sqrt\mu\,\bar d_i\Bigr)^2
\le\Bigl(\frac1\lambda+\frac1\mu\Bigr)\bigl(\lambda\bar s_i^2+\mu\bar d_i^2\bigr).
\end{equation*}
Together with~\eqref{eq:cond}, this inequality implies that $G(1,0)$ and $G(0,1)$ are at most $\lambda\bar s_i^2+\mu\bar d_i^2$.

\emph{Case (b).} Since $s_{k-1}=0$, we have $\bar s_i=0$, $a_+=\bar d_i$, and $a_-=-\bar d_i$. Hence, $G(1,1)=\mu'\bar d_i^2\le\mu\bar d_i^2$ and $G(1,0)=G(0,1)=\tfrac14(\lambda'+\mu')\bar d_i^2\le\mu\bar d_i^2$.
\end{proof}

\begin{lemma}[Weights]\label{lem:weights}
Let $n=\lfloor L/2\rfloor$, $\mu_0=T_L$, and
\begin{equation}\label{eq:weights}
(\lambda_k,\mu_k)=
\begin{cases}
\Bigl(\dfrac{k+2}{k}\,T_L,\;T_L\Bigr), & 1\le k\le n,\\[8pt]
\Bigl(1,\;\dfrac{L-k}{L-k+2}\Bigr), & n+1\le k\le L.
\end{cases}
\end{equation}
Then
\begin{align}
\lambda_1\|s_1\|^2+\mu_1\|d_1\|^2&\le\mu_0\|d_0\|^2, \label{eq:chain1}\\
\lambda_k\|s_k\|^2+\mu_k\|d_k\|^2&\le\lambda_{k-1}\|s_{k-1}\|^2+\mu_{k-1}\|d_{k-1}\|^2,\qquad 2\le k\le L. \label{eq:chaink}
\end{align}
\end{lemma}

\begin{proof}
All weights are nonnegative, and $\lambda_{k-1},\mu_{k-1}>0$ for $2\le k\le L$. If $L=2n$ with $n\ge1$, then $T_L=\frac{n}{n+2}$, so that the first line of~\eqref{eq:weights} for $k=n$ equals $\bigl(1,\frac n{n+2}\bigr)$, which is the value of the second line for $k=n$. For even $L$, the second line is therefore valid for $n\le k\le L$. We distinguish four cases, which cover all $k$ with $1\le k\le L$.

\emph{Case 1: $k=1$.} Since $s_0=0$, we apply Lemma~\ref{lem:layer}(b) with $\mu=\mu_0=T_L$. If $L\ge2$, then $n\ge1$ and $(\lambda_1,\mu_1)=(3T_L,T_L)$, so that $\mu_1=\mu_0$ and $\lambda_1+\mu_1=4\mu_0$. If $L=1$, then $n=0$, $(\lambda_1,\mu_1)=(1,0)$, and $T_1=\frac14$, so that $\mu_1\le\mu_0$ and $\lambda_1+\mu_1=1=4\mu_0$.

In the remaining cases, $k\ge2$, and we apply Lemma~\ref{lem:layer}(a) with $(\lambda,\mu)=(\lambda_{k-1},\mu_{k-1})$ and $(\lambda',\mu')=(\lambda_k,\mu_k)$.

\emph{Case 2: $2\le k\le n$.} We have $\mu_k=\mu_{k-1}$, and $\lambda_k\le\lambda_{k-1}$ because $\frac{k+2}k=1+\frac2k$ decreases in $k$. Moreover,
\begin{equation*}
(\lambda_k+\mu_k)\Bigl(\frac1{\lambda_{k-1}}+\frac1{\mu_{k-1}}\Bigr)
=\frac{2(k+1)}{k}\,T_L\cdot\frac1{T_L}\Bigl(\frac{k-1}{k+1}+1\Bigr)
=\frac{2(k+1)}{k}\cdot\frac{2k}{k+1}=4 .
\end{equation*}

\emph{Case 3: $k\ge2$, and either $k\ge n+2$, or $k=n+1$ and $L$ is even.} Both $(\lambda_{k-1},\mu_{k-1})$ and $(\lambda_k,\mu_k)$ are given by the second line of~\eqref{eq:weights}. With $j=L-k+1\ge1$, we have $\lambda_{k-1}=\lambda_k=1$, $\mu_{k-1}=\frac{j}{j+2}$, and $\mu_k=\frac{j-1}{j+1}$. Then $\mu_k=1-\frac2{j+1}\le1-\frac2{j+2}=\mu_{k-1}$ and
\begin{equation*}
(\lambda_k+\mu_k)\Bigl(\frac1{\lambda_{k-1}}+\frac1{\mu_{k-1}}\Bigr)
=\frac{2j}{j+1}\Bigl(1+\frac{j+2}{j}\Bigr)
=\frac{2j}{j+1}\cdot\frac{2(j+1)}{j}=4 .
\end{equation*}

\emph{Case 4: $k=n+1\ge2$ and $L=2n+1$.} Here, $T_L=\frac{(n+1)^2}{(n+2)^2}$, and therefore
\begin{equation*}
(\lambda_n,\mu_n)=\Bigl(\frac{(n+1)^2}{n(n+2)},\,\frac{(n+1)^2}{(n+2)^2}\Bigr),\qquad
(\lambda_{n+1},\mu_{n+1})=\Bigl(1,\,\frac{n}{n+2}\Bigr).
\end{equation*}
Both $\lambda_{n+1}\le\lambda_n$ and $\mu_{n+1}\le\mu_n$ are equivalent to $n(n+2)\le(n+1)^2$, which holds. Moreover,
\begin{equation*}
(\lambda_{n+1}+\mu_{n+1})\Bigl(\frac1{\lambda_n}+\frac1{\mu_n}\Bigr)
=\frac{2(n+1)}{n+2}\cdot\frac{n(n+2)+(n+2)^2}{(n+1)^2}
=\frac{2(n+1)}{n+2}\cdot\frac{2(n+2)(n+1)}{(n+1)^2}=4. \qedhere
\end{equation*}
\end{proof}

\begin{proposition}\label{prop:threepoints}
Let $R>0$ and $L\ge1$. Every network $f$ of depth $L$ with one-dimensional input and elementwise monotone activation functions satisfies $\|s_L\|^2\le T_L$ and
\begin{equation}\label{eq:threepoints}
\tfrac12\bigl(f(R)+f(-R)\bigr)-f(0)\le R\sqrt{T_L}.
\end{equation}
\end{proposition}

\begin{proof}
For $k=L$, the second line of~\eqref{eq:weights} yields $(\lambda_L,\mu_L)=(1,0)$. By Lemma~\ref{lem:weights} and $\|d_0\|=1$,
\begin{equation*}
\|s_L\|^2=\lambda_L\|s_L\|^2+\mu_L\|d_L\|^2\le\mu_0\|d_0\|^2=T_L .
\end{equation*}
By~\eqref{eq:readout} and~\eqref{eq:sd}, the left-hand side of~\eqref{eq:threepoints} equals $R\langle w,s_L\rangle$, which is at most $R\|w\|\|s_L\|\le R\sqrt{T_L}$.
\end{proof}

\begin{proof}[Proof of Theorem~\ref{thm:abs}, lower bound]
Let $f$ approximate $|x|$ on $[-R,R]$ with error at most $\varepsilon$. Then $f(R)\ge R-\varepsilon$, $f(-R)\ge R-\varepsilon$, and $f(0)\le\varepsilon$. Inserting these inequalities into~\eqref{eq:threepoints} yields $R-2\varepsilon\le R\sqrt{T_L}$. By~\eqref{eq:ELTL}, this inequality is equivalent to $\varepsilon\ge E_L$.
\end{proof}

\textbf{Relation to the proof outline.} Since $\|W_k\|\le1$ and $\theta_+,\theta_-\in[0,1]$ in~\eqref{eq:slopes}, we have $\|u_k\|\le\|u_{k-1}\|$ and $\|v_k\|\le\|v_{k-1}\|$. Since $\|u_0\|=\|v_0\|=R$, both differences have length at most $R$ at every hidden layer. The outline states that every layer with $\|u_k+v_k\|>\|u_{k-1}+v_{k-1}\|$ reduces the length of at least one of the two differences. To verify this, suppose that $\|u_k\|=\|u_{k-1}\|$ and $\|v_k\|=\|v_{k-1}\|$. Then $\theta_+a_+=a_+$ and $\theta_-a_-=a_-$ for every neuron, because otherwise $\|u_k\|<\|W_ku_{k-1}\|$ or $\|v_k\|<\|W_kv_{k-1}\|$. Since the sign $\omega$ is the same in both equations of~\eqref{eq:slopes}, it follows that $\|u_k+v_k\|=\|W_k(u_{k-1}+v_{k-1})\|\le\|u_{k-1}+v_{k-1}\|$.

Section~\ref{sec:abs} states that $\|u_k\|^2+\|v_k\|^2$ decreases by at least a multiple of $\delta^2/R^2$ in every layer in which $\|u_k+v_k\|^2$ increases by $\delta$. To verify this, let $\delta_k=\|s_k\|^2-\|s_{k-1}\|^2$ and $\rho_k=\|s_{k-1}\|^2+\|d_{k-1}\|^2-\|s_k\|^2-\|d_k\|^2$, and suppose that $\delta_k>0$. Since $\|s_k\|^2+\|d_k\|^2=(\|u_k\|^2+\|v_k\|^2)/(2R^2)$ does not increase with $k$ and is equal to $1$ for $k=0$, we have $\rho_k\ge0$, $\|d_{k-1}\|\le1$, and $\delta_k\le\|d_{k-1}\|^2-\|d_k\|^2\le1$. For $0<y<1$, the weights $\lambda=\lambda'=1+y$, $\mu=(1+y)/(1+2y)$, and $\mu'=1-y$ satisfy the conditions of Lemma~\ref{lem:layer}(a), because $(1-y)(1+2y)=1+y-2y^2\le1+y$ and
\begin{equation*}
(\lambda'+\mu')\Bigl(\frac1\lambda+\frac1\mu\Bigr)=2\cdot\frac{2+2y}{1+y}=4 .
\end{equation*}
The inequality in Lemma~\ref{lem:layer}(a) is then equivalent to
\begin{equation*}
(1-y)\,\rho_k\ge2y\,\delta_k-\frac{2y^2}{1+2y}\,\|d_{k-1}\|^2 ,
\end{equation*}
and its right-hand side is at least $2y\delta_k-2y^2$. For $y=\delta_k/2$, it follows that $\rho_k\ge\delta_k^2/2$. Since $\|s_k\|^2=\|u_k+v_k\|^2/(4R^2)$, the decrease of $\|u_k\|^2+\|v_k\|^2$ in layer $k$ is at least $1/(16R^2)$ times the square of the increase of $\|u_k+v_k\|^2$. Since $s_0=0$, the positive numbers among $\delta_1,\dots,\delta_L$ have a sum of at least $\|s_L\|^2$, and $\rho_k\ge0$ in all other layers. By the Cauchy--Schwarz inequality, the sum of $\rho_1,\dots,\rho_L$ is therefore at least $\|s_L\|^4/(2L)$. This sum is at most $1-\|s_L\|^2$, and $\|s_L\|\ge1-2\varepsilon/R$ for every network with an error of at most $\varepsilon$, so that $\varepsilon$ is at least a multiple of $R/L$.

\subsection{ReLU Networks That Attain the Minimum Error}\label{app:absattain}

We construct the hidden layers such that the output of hidden layer $k$ on $[-R,R]$ has the form $h_k(x)=c_k+|x|s_k+xd_k$ with orthogonal vectors $s_k$ and $d_k$. For an output of this form, the vectors defined in~\eqref{eq:sd} are the same vectors $s_k$ and $d_k$. Every layer increases $\|s_k\|$ and decreases $\|d_k\|$. The parameters are chosen such that $\|s_L\|^2=T_L$, which is the largest value that Proposition~\ref{prop:threepoints} permits.

\begin{lemma}[One ReLU layer of width $3$]\label{lem:relulayer}
Let $R>0$ and $k\ge0$. Suppose that $h_k(x)=c_k+|x|s_k+xd_k$ for all $x\in[-R,R]$ with vectors $c_k,s_k,d_k$ and $\langle s_k,d_k\rangle=0$, where $h_0(x)=x$ is the input. Let $\alpha,\beta,p,q\in\mathbb{R}$ satisfy
\begin{equation}\label{eq:parameters}
\alpha\beta=0,\qquad 0\le p\le q,\qquad \alpha^2+2p^2=\|s_k\|^2,\qquad \beta^2+2q^2=\|d_k\|^2 .
\end{equation}
Then there is a hidden layer $k+1$ with three neurons, ReLU activation functions, and a weight matrix of spectral norm at most $1$, such that $h_{k+1}(x)=c_{k+1}+|x|s_{k+1}+xd_{k+1}$ for all $x\in[-R,R]$, where $\langle s_{k+1},d_{k+1}\rangle=0$ and
\begin{equation}\label{eq:newnorms}
\|s_{k+1}\|^2=\alpha^2+\tfrac12(p+q)^2,\qquad
\|d_{k+1}\|^2=\beta^2+\tfrac12(p+q)^2 .
\end{equation}
\end{lemma}

\begin{proof}
\emph{Weight matrix.} Let $S=(\alpha,p,p)^\top$ and $D=(\beta,q,-q)^\top$. By~\eqref{eq:parameters}, $\langle S,D\rangle=\alpha\beta=0$, $\|S\|=\|s_k\|$, and $\|D\|=\|d_k\|$. Let
\begin{equation*}
W_{k+1}=\frac{Ss_k^\top}{\|s_k\|^2}+\frac{Dd_k^\top}{\|d_k\|^2},
\end{equation*}
where the first term is omitted if $s_k=0$ and the second term is omitted if $d_k=0$. Since $\langle s_k,d_k\rangle=0$, we have $W_{k+1}s_k=S$ and $W_{k+1}d_k=D$. These equations also hold if $s_k=0$ or $d_k=0$, because then $S=0$ or $D=0$. For every vector $y$, the orthogonality of $S$ and $D$ yields
\begin{equation*}
\|W_{k+1}y\|^2=\frac{\langle s_k,y\rangle^2}{\|s_k\|^2}+\frac{\langle d_k,y\rangle^2}{\|d_k\|^2}\le\|y\|^2,
\end{equation*}
where the first term is omitted if $s_k=0$, the second term is omitted if $d_k=0$, and the inequality is Bessel's inequality for the orthogonal vectors $s_k$ and $d_k$. Hence, $\|W_{k+1}\|\le1$.

\emph{Bias.} Let $M=R(|\alpha|+|\beta|)$ and $b_{k+1}=Me_1-W_{k+1}c_k$. For $x\in[-R,R]$,
\begin{equation*}
W_{k+1}h_k(x)+b_{k+1}=Me_1+|x|S+xD=
\begin{pmatrix}
M+\alpha|x|+\beta x\\ p|x|+qx\\ p|x|-qx
\end{pmatrix}.
\end{equation*}

\emph{Activation function.} The first component is nonnegative because $|\alpha|x|+\beta x|\le(|\alpha|+|\beta|)|x|\le M$. ReLU does not change it. For the second component, we use
\begin{equation}\label{eq:relupair}
\max\{p|x|+qx,0\}=\tfrac{p+q}2\bigl(|x|+x\bigr).
\end{equation}
If $x\ge0$, both sides equal $(p+q)x$, since $p+q\ge0$. If $x<0$, then $p|x|+qx=(p-q)|x|\le0$, and both sides are zero. Replacing $x$ by $-x$ in~\eqref{eq:relupair} yields $\max\{p|x|-qx,0\}=\frac{p+q}2(|x|-x)$ for the third component. Therefore, $h_{k+1}(x)=c_{k+1}+|x|s_{k+1}+xd_{k+1}$ with
\begin{equation*}
c_{k+1}=Me_1,\qquad
s_{k+1}=\bigl(\alpha,\tfrac{p+q}2,\tfrac{p+q}2\bigr)^\top,\qquad
d_{k+1}=\bigl(\beta,\tfrac{p+q}2,-\tfrac{p+q}2\bigr)^\top .
\end{equation*}
The inner product is $\langle s_{k+1},d_{k+1}\rangle=\alpha\beta=0$, and the squared norms are those in~\eqref{eq:newnorms}.
\end{proof}

\begin{proposition}\label{prop:construction}
Let $R>0$ and $L\ge1$. There are $L$ hidden layers with three neurons each, ReLU activation functions, and weight matrices of spectral norm at most $1$, such that $h_L(x)=c_L+|x|s_L+xd_L$ for all $x\in[-R,R]$, where $\langle s_L,d_L\rangle=0$ and $\|s_L\|^2=T_L$.
\end{proposition}

\begin{proof}
Let $n=\lfloor L/2\rfloor$ and $\tau=\frac{1}{2(n+1)(n+2)}$. Let $K=n$ if $L$ is even, and $K=n+1$ if $L$ is odd, so that $L=K+n$. All layers are obtained from Lemma~\ref{lem:relulayer}. The input $h_0(x)=x$ has the required form with $c_0=s_0=0$ and $d_0=1$.

\emph{First phase.} We prove by induction that, for $0\le k\le K$, there are $k$ hidden layers with $h_k(x)=c_k+|x|s_k+xd_k$ for all $x\in[-R,R]$, $\langle s_k,d_k\rangle=0$, and
\begin{equation}\label{eq:phase1}
\|s_k\|^2=k^2\tau,\qquad \|d_k\|^2=1-k(k+2)\tau .
\end{equation}
For $k=0$, \eqref{eq:phase1} holds for the input. Let $0\le k<K$, and suppose that \eqref{eq:phase1} holds for $k$. We apply Lemma~\ref{lem:relulayer} with
\begin{equation*}
\alpha=0,\qquad p=k\sqrt{\tau/2},\qquad q=(k+2)\sqrt{\tau/2},\qquad \beta=\sqrt{1-2(k+1)(k+2)\tau}.
\end{equation*}
The argument of the last square root is nonnegative because $k+1\le K\le n+1$ implies $2(k+1)(k+2)\tau\le2(n+1)(n+2)\tau=1$. The conditions~\eqref{eq:parameters} hold, since $\alpha\beta=0$, $0\le p\le q$, $\alpha^2+2p^2=k^2\tau$, and
\begin{equation*}
\beta^2+2q^2=1-2(k+1)(k+2)\tau+(k+2)^2\tau=1-k(k+2)\tau .
\end{equation*}
Since $\frac12(p+q)^2=\frac12(2k+2)^2\cdot\frac\tau2=(k+1)^2\tau$, \eqref{eq:newnorms} yields $\|s_{k+1}\|^2=(k+1)^2\tau$ and
\begin{equation*}
\|d_{k+1}\|^2=1-2(k+1)(k+2)\tau+(k+1)^2\tau=1-(k+1)(k+3)\tau .
\end{equation*}
This is \eqref{eq:phase1} for $k+1$.

\emph{Values after the first phase.} Let $\xi=\|s_K\|^2$ and $\eta=\|d_K\|^2$. Inserting $K$ and $\tau$ into~\eqref{eq:phase1} yields
\begin{align}
\xi&=\frac{n^2}{2(n+1)(n+2)}, & \eta&=\frac{n+2}{2(n+1)} & &\text{if } L=2n, \label{eq:abeven}\\
\xi&=\frac{n+1}{2(n+2)}, & \eta&=\frac{n+1}{2(n+2)} & &\text{if } L=2n+1. \label{eq:abodd}
\end{align}
In both cases,
\begin{equation}\label{eq:ab}
\xi\ge\frac{n^2}{(n+2)^2}\,\eta,
\end{equation}
with equality for $L=2n$. If $n=0$, then $L=K=1$, and no further layer is required.

\emph{Second phase.} We prove by induction that, for $0\le\nu\le n$ and $j=n-\nu$, there are $K+\nu$ hidden layers with $h_{K+\nu}(x)=c_{K+\nu}+|x|s_{K+\nu}+xd_{K+\nu}$ for all $x\in[-R,R]$, $\langle s_{K+\nu},d_{K+\nu}\rangle=0$, and
\begin{equation}\label{eq:phase2}
\|s_{K+\nu}\|^2=\xi+\frac{(n+1)^2-(j+1)^2}{(n+2)^2}\,\eta,\qquad
\|d_{K+\nu}\|^2=\frac{(j+2)^2}{(n+2)^2}\,\eta .
\end{equation}
For $\nu=0$, we have $j=n$, and \eqref{eq:phase2} holds by the definition of $\xi$ and $\eta$. Let $0\le \nu<n$, and suppose that \eqref{eq:phase2} holds for $\nu$. Then $1\le j\le n$. We apply Lemma~\ref{lem:relulayer} with
\begin{equation*}
\beta=0,\qquad p=\frac{j}{n+2}\sqrt{\frac\eta2},\qquad q=\frac{j+2}{n+2}\sqrt{\frac\eta2},\qquad
\alpha=\sqrt{\|s_{K+\nu}\|^2-2p^2}.
\end{equation*}
The argument of the last square root is nonnegative. By~\eqref{eq:phase2}, \eqref{eq:ab}, and $j\le n$,
\begin{equation*}
\|s_{K+\nu}\|^2-2p^2=\xi+\frac{(n+1)^2-(j+1)^2-j^2}{(n+2)^2}\,\eta
\ge\frac{(n^2-j^2)+\bigl((n+1)^2-(j+1)^2\bigr)}{(n+2)^2}\,\eta\ge0 .
\end{equation*}
The conditions~\eqref{eq:parameters} hold, since $\alpha\beta=0$, $0\le p\le q$, $\alpha^2+2p^2=\|s_{K+\nu}\|^2$, and $\beta^2+2q^2=\frac{(j+2)^2}{(n+2)^2}\eta=\|d_{K+\nu}\|^2$. Since $\frac12(p+q)^2=\frac12\cdot\frac{(2j+2)^2}{(n+2)^2}\cdot\frac\eta2=\frac{(j+1)^2}{(n+2)^2}\eta$, \eqref{eq:newnorms} yields
\begin{equation*}
\|s_{K+\nu+1}\|^2=\|s_{K+\nu}\|^2+\frac{(j+1)^2-j^2}{(n+2)^2}\,\eta=\xi+\frac{(n+1)^2-j^2}{(n+2)^2}\,\eta,\qquad
\|d_{K+\nu+1}\|^2=\frac{(j+1)^2}{(n+2)^2}\,\eta .
\end{equation*}
This is \eqref{eq:phase2} for $\nu+1$, where $j$ is replaced by $j-1$.

\emph{Final value.} For $\nu=n$, we have $j=0$ and $K+\nu=L$. Therefore,
\begin{equation*}
\|s_L\|^2=\xi+\frac{(n+1)^2-1}{(n+2)^2}\,\eta=\xi+\frac{n}{n+2}\,\eta .
\end{equation*}
If $L=2n$, \eqref{eq:abeven} yields
\begin{equation*}
\|s_L\|^2=\frac{n^2}{2(n+1)(n+2)}+\frac{n}{2(n+1)}=\frac{n(2n+2)}{2(n+1)(n+2)}=\frac{n}{n+2}=\frac{L}{L+4}=T_L .
\end{equation*}
If $L=2n+1$, \eqref{eq:abodd} yields
\begin{equation*}
\|s_L\|^2=\frac{n+1}{2(n+2)}\Bigl(1+\frac n{n+2}\Bigr)=\Bigl(\frac{n+1}{n+2}\Bigr)^2=\Bigl(\frac{L+1}{L+3}\Bigr)^2=T_L. \qedhere
\end{equation*}
\end{proof}

\begin{proof}[Proof of Theorem~\ref{thm:abs}, attainment]
We use the hidden layers from Proposition~\ref{prop:construction}. Since $T_L>0$, the vector $s_L$ is not zero. Let $w=s_L/\|s_L\|$ and $b_{L+1}=\frac R2(1-\sqrt{T_L})-\langle w,c_L\rangle$. Then $\|w\|=1$, $\langle w,s_L\rangle=\sqrt{T_L}$, and $\langle w,d_L\rangle=0$. By~\eqref{eq:readout}, for all $x\in[-R,R]$,
\begin{equation*}
f(x)=\sqrt{T_L}\,|x|+\frac R2\bigl(1-\sqrt{T_L}\bigr),\qquad
f(x)-|x|=\bigl(1-\sqrt{T_L}\bigr)\Bigl(\frac R2-|x|\Bigr).
\end{equation*}
Since $0\le|x|\le R$ and $T_L<1$, it follows that $\bigl|f(x)-|x|\bigr|\le\frac R2(1-\sqrt{T_L})=E_L$.
\end{proof}

\textbf{Relation to Figure~\ref{fig:abs}(a) and to the proof outline.} In terms of $u_k$ and $v_k$, the construction has the following interpretation. In the proof of Lemma~\ref{lem:relulayer}, the arguments of ReLU at the second and the third neuron are zero for $x=0$. For $x=R$, they are $R(p+q)$ and $R(p-q)$, respectively, and for $x=-R$, they are $R(p-q)$ and $R(p+q)$, respectively. Since $p\le q$, ReLU replaces $R(p-q)$ by zero. Hence, the third neuron sets one component of the difference between the arguments of ReLU at $R$ and at $0$ to zero, and the second neuron sets a component of the same absolute value of the difference between the arguments of ReLU at $-R$ and at $0$ to zero. The first neuron acts as the identity on $[-R,R]$. Since $\langle s_k,d_k\rangle=0$, we have $\|u_k\|=\|v_k\|=R(\|s_k\|^2+\|d_k\|^2)^{1/2}$, and the cosine of the angle between $u_k$ and $v_k$ is $(\|s_k\|^2-\|d_k\|^2)/(\|s_k\|^2+\|d_k\|^2)$ for every $k$. By~\eqref{eq:phase1} and~\eqref{eq:phase2}, $\|s_k\|$ increases and $\|d_k\|$ decreases in every layer, so that the angle decreases in every layer. The lengths $\|u_k\|=\|v_k\|$ also decrease in every layer, since $\|s_k\|^2+\|d_k\|^2$ equals $1-2k\tau$ in the first phase and decreases by $2\eta/(n+2)^2$ per layer in the second phase. Figure~\ref{fig:abs}(a) shows $u_k$ and $v_k$ for the network of depth $9$ and for all $k$ with $0\le k\le9$. For $k\ge1$, every pair is drawn in the plane that it spans, with $s_k$ pointing upward and $d_k$ pointing to the right. For $k=0$, $u_0$ and $v_0$ are the numbers $R$ and $-R$.

\textbf{The two parts in the proof outline.} Let $L_1=\lceil(L+1)/2\rceil$ and $L_2=\lfloor(L+1)/2\rfloor$, so that $L_1+L_2=L+1$ and $L_1\le L$. With $n=\lfloor L/2\rfloor$, we have $L_1=n+1$ for every $L$, whereas $L_2=n+1$ if $L$ is odd and $L_2=n$ if $L$ is even. We show that
\begin{equation}\label{eq:halfway}
\|s_{L_1}\|^2=\|d_{L_1}\|^2=\frac12\cdot\frac{L_1}{L_1+1},\qquad
T_L=\frac{L_1}{L_1+1}\cdot\frac{L_2}{L_2+1}.
\end{equation}
If $L=2n+1$, then $L_1=K$, and the first statement is~\eqref{eq:abodd}. If $L=2n$, then $n\ge1$ and $L_1=K+1$. By~\eqref{eq:phase2} with $\nu=1$ and $j=n-1$, and by the equality in~\eqref{eq:ab}, $\|s_{L_1}\|^2=\frac{n^2+(n+1)^2-n^2}{(n+2)^2}\,\eta=\frac{(n+1)^2}{(n+2)^2}\,\eta=\|d_{L_1}\|^2$, and~\eqref{eq:abeven} yields $\frac{(n+1)^2}{(n+2)^2}\,\eta=\frac{n+1}{2(n+2)}$. The second statement follows from~\eqref{eq:TL}, since $\frac{L_1}{L_1+1}=\frac{L_2}{L_2+1}=\frac{L+1}{L+3}$ for odd $L$ and $\frac{n+1}{n+2}\cdot\frac n{n+1}=\frac n{n+2}=\frac L{L+4}$ for even $L$.

By~\eqref{eq:halfway}, $\langle u_{L_1},v_{L_1}\rangle=R^2(\|s_{L_1}\|^2-\|d_{L_1}\|^2)=0$ and $\|u_{L_1}\|^2=\|v_{L_1}\|^2=R^2\frac{L_1}{L_1+1}$. At the output of the network, the differences $f(R)-f(0)$ and $f(-R)-f(0)$ are both equal to $R\sqrt{T_L}$, whose square is $R^2\frac{L_1}{L_1+1}\cdot\frac{L_2}{L_2+1}$. The first $L_1$ hidden layers therefore decrease the angle from $180^\circ$ to $90^\circ$ and multiply the squared lengths by $\frac{L_1}{L_1+1}$. The remaining $L_2-1$ hidden layers and the output layer decrease the angle to $0^\circ$ and multiply the squared lengths by $\frac{L_2}{L_2+1}$. If $L$ is even, these two parts differ from the two phases in the proof of Proposition~\ref{prop:construction}, where the first phase ends one layer earlier.

\subsection{Minimum Depth}\label{app:absdepth}

\corabs*

The following proposition states which of the two values in part~(a) is the minimum depth. It implies part~(a).

\begin{proposition}\label{prop:exactdepth}
Let $0<\varepsilon<R/2$, $t=R/\varepsilon$, and $\ell=\lceil t\rceil-3$. The minimum depth of elementwise monotone activation functions for $|x|$ on $[-R,R]$ is
\begin{equation*}
\begin{cases}
\ell, & \text{if } \ell \text{ is odd, or if } \ell \text{ is even and } \ell\ge\dfrac{(t-2)^2}{t-1},\\[8pt]
\ell+1, & \text{otherwise}.
\end{cases}
\end{equation*}
ReLU networks of width $3$ attain it. Moreover, the minimum depth is at least $t/4$ and less than $t$.
\end{proposition}

\begin{proof}
\emph{Depth $0$.} A network $f$ without hidden layers is an affine function, so that $\frac12(f(R)+f(-R))=f(0)$. If its error is at most $\varepsilon'$, then $R-\varepsilon'\le\frac12(f(R)+f(-R))=f(0)\le\varepsilon'$ and hence $\varepsilon'\ge R/2>\varepsilon$. Therefore, depth $0$ is not sufficient.

\emph{Depth $L\ge1$.} By Theorem~\ref{thm:abs}, a network of depth $L$ with error at most $\varepsilon$ exists if and only if $E_L\le\varepsilon$, and if such a network exists, there is also a ReLU network of depth $L$ and width $3$ with error at most $\varepsilon$. If $L$ is odd,
\begin{equation}\label{eq:oddcond}
E_L\le\varepsilon\iff\frac R{L+3}\le\varepsilon\iff L\ge t-3 .
\end{equation}
If $L$ is even, then $E_L\le\varepsilon$ is equivalent to $\sqrt{L/(L+4)}\ge1-2/t$. Since $t>2$, both sides are nonnegative, and squaring yields the equivalent inequality
\begin{equation*}
1-\frac4{L+4}\ge\Bigl(1-\frac2t\Bigr)^2=1-\frac{4(t-1)}{t^2} .
\end{equation*}
This inequality is equivalent to $L+4\ge t^2/(t-1)$. Therefore,
\begin{equation}\label{eq:evencond}
E_L\le\varepsilon\iff L\ge\frac{t^2}{t-1}-4=\frac{(t-2)^2}{t-1}=t-3+\frac1{t-1} .
\end{equation}

\emph{Minimum.} Since $t>2$, we have $\ell\ge0$. By~\eqref{eq:oddcond} and~\eqref{eq:evencond}, every sufficient depth $L\ge1$ satisfies $L\ge t-3$. Since $L$ is an integer, this inequality implies $L\ge\lceil t-3\rceil=\ell$.

If $\ell$ is odd, then $\ell\ge t-3$ and~\eqref{eq:oddcond} show that depth $\ell$ is sufficient, so that $\ell$ is the minimum depth. If $\ell$ is even and $\ell\ge(t-2)^2/(t-1)$, then $\ell>0$ because $t>2$, and depth $\ell$ is sufficient by~\eqref{eq:evencond}. If $\ell$ is even and $\ell<(t-2)^2/(t-1)$, then depth $\ell$ is not sufficient. For $\ell\ge2$, this statement follows from~\eqref{eq:evencond}, and for $\ell=0$, it is shown above. However, the depth $\ell+1$ is odd and satisfies $\ell+1\ge t-3$, so that it is sufficient by~\eqref{eq:oddcond}.

\emph{Asymptotic bounds.} The minimum depth is at most $\ell+1=\lceil t\rceil-2<t-1$. It is at least $1$ and at least $\ell\ge t-3$. If $t\le4$, then $1\ge t/4$. If $t>4$, then $t-3>t/4$.
\end{proof}

\begin{proof}[Proof of Corollary~\ref{cor:absdepth}(a)]
By Proposition~\ref{prop:exactdepth}, the minimum depth is $\ell=\lceil R/\varepsilon\rceil-3$ or $\ell+1=\lceil R/\varepsilon\rceil-2$ and is attained by ReLU networks of width $3$. The last statement of the proposition shows that the minimum depth is $\Theta(R/\varepsilon)$.
\end{proof}

For $R=1$ and $\varepsilon=0.01$, we have $t=100$ and $\ell=97$, which is odd. The minimum depth is therefore $97$.

\begin{proof}[Proof of Corollary~\ref{cor:absdepth}(b)]
Let $T_L$ be the number in~\eqref{eq:TL}. We show that a network of depth $L\ge1$ with the properties in part~(b) exists if and only if
\begin{equation}\label{eq:exactclasses}
(R-1)\bigl(1-\sqrt{T_L}\bigr)\le\varepsilon .
\end{equation}
By~\eqref{eq:ELTL}, the left-hand side is the minimum error $E_L$ for $|x|$ on the interval $[-2(R-1),2(R-1)]$. We also show that a ReLU network of depth $L$ has these properties if~\eqref{eq:exactclasses} holds.

\emph{Necessity.} Let $f$ be a network with the properties in part~(b), and let $\varphi(t)=f(tv)$, which is the output of a network with one-dimensional input, the same depth, and elementwise monotone activation functions. Since $f(x)g(x)\ge0$ for $\|x\|\le R$ and the sign of $g(tv)=|t|-1$ changes at $t=1$ and at $t=-1$, the continuity of $\varphi$ implies $\varphi(1)=\varphi(-1)=0$. Moreover, $g(\pm Rv)=R-1>\varepsilon$ yields $\varphi(R)\ge R-1-\varepsilon$ and $\varphi(-R)\ge R-1-\varepsilon$. Let $h_k(t)$ be the output of hidden layer $k$ of the network $\varphi$, and let
\begin{align*}
s_k&=\frac{(h_k(R)-h_k(1))+(h_k(-R)-h_k(-1))}{2(R-1)},\\
d_k&=\frac{(h_k(R)-h_k(1))-(h_k(-R)-h_k(-1))}{2(R-1)} .
\end{align*}
Since $h_0(t)=t$, we have $s_0=0$ and $d_0=1$. Lemmas~\ref{lem:layer} and~\ref{lem:weights} hold for these vectors with the same proofs, in which $z_i(R)-z_i(0)$ and $z_i(-R)-z_i(0)$ are replaced by $z_i(R)-z_i(1)$ and $z_i(-R)-z_i(-1)$, and the factor $R$ in~\eqref{eq:zdiff} and~\eqref{eq:slopes} is replaced by $R-1$. The proofs only require that a monotone $1$-Lipschitz function multiplies each of these two differences by a factor in $[0,1]$ and changes the signs of both or of neither. As in the proof of Proposition~\ref{prop:threepoints}, it follows that $\|s_L\|^2\le T_L$ and
\begin{equation*}
R-1-\varepsilon\le\tfrac12\bigl(\varphi(R)-\varphi(1)\bigr)+\tfrac12\bigl(\varphi(-R)-\varphi(-1)\bigr)=(R-1)\langle w,s_L\rangle\le(R-1)\sqrt{T_L} ,
\end{equation*}
which is~\eqref{eq:exactclasses}.

\emph{Sufficiency.} By Proposition~\ref{prop:construction} and a suitable output layer, there is a ReLU network of depth $L$ and width $3$ whose output is equal to $\sqrt{T_L}\,(|t|-1)$ for $t\in[-R,R]$. Applied to $\langle v,x\rangle$ as in Proposition~\ref{prop:segment}(b), it yields a network $f$ of depth $L$ with $f(x)=\sqrt{T_L}\,g(x)$ for $\|x\|\le R$. This network predicts the same classes at all these inputs, and $|g(x)|\le\max\{1,R-1\}=R-1$ because $R\ge2$. If~\eqref{eq:exactclasses} holds, then $|g(x)|-|f(x)|=(1-\sqrt{T_L})|g(x)|\le\varepsilon$.

\emph{Minimum.} A network $f$ of depth $0$ is affine, so that $\varphi(1)=\varphi(-1)=0$ implies $\varphi=0$, which contradicts $\varphi(R)\ge R-1-\varepsilon>0$. The smallest depth in part~(b) is therefore the smallest $L\ge1$ that satisfies~\eqref{eq:exactclasses}. By Theorem~\ref{thm:abs} and the proof of Proposition~\ref{prop:exactdepth}, it is equal to the minimum depth for $|x|$ on $[-2(R-1),2(R-1)]$ with error $\varepsilon$, where $\varepsilon<R-1$ is the condition in part~(a). By part~(a), this depth is either $\lceil2(R-1)/\varepsilon\rceil-3$ or $\lceil2(R-1)/\varepsilon\rceil-2$.
\end{proof}

For $R=32.5$ and $\varepsilon=\frac18$, for example, the minimum depth in part~(a) is $257$, and the depth in part~(b) is $501$.

\subsection{Bounds Implied by Existing Results}\label{app:existing}

\textbf{Outline of the two bounds.} For the lower bound, every nondecreasing $1$-Lipschitz function is the average of the identity and a $1$-Lipschitz function, and the negative of a nonincreasing $1$-Lipschitz function is nondecreasing and therefore has the same property. An averaged operator is a convex combination of the identity and a $1$-Lipschitz map in which the identity has a positive weight. Up to a sign in each component, elementwise monotone activation functions are therefore averaged operators in which this weight is $\tfrac12$~\citep{combettes2020lipschitz}. A composition of $L$ averaged operators in which the identity has the weight $\tfrac12$ is an averaged operator in which the identity has the weight $\tfrac1{L+1}$~\citep{combettes2015compositions}. The identity does not contribute to $\tfrac12(f(R)+f(-R))-f(0)$, so that this quantity is at most $\tfrac L{L+1}R$ for such a composition $f$, whereas an error of at most $\varepsilon$ requires it to be at least $R-2\varepsilon$. In a network, affine maps with weight matrices of spectral norm at most $1$ are also applied between the activation functions. The argument can be extended to networks, and this extension shows that the error is at least $R/(2(L+1))$. For the upper bound, the ReLU network constructed by \citet{murari2026universal} has an error of $R(1-\cos^L(\pi/L))$ for $L\ge2$. The output of this network does not exceed $|x|$ on $[-R,R]$, and the difference between $|x|$ and the output takes all values between $0$ and this error, so that adding half of this error to the output halves the error.

\textbf{Lower bound from averaged operators.} A map $Q$ is averaged with constant $\kappa\in(0,1)$ if $\|Q(y)-Q(y')\|^2+\frac{1-\kappa}\kappa\|(y-Q(y))-(y'-Q(y'))\|^2\le\|y-y'\|^2$ for all $y,y'$~\citep[Proposition~2.1]{combettes2015compositions}. Up to a change of sign in each component, elementwise monotone activation functions have this property with $\kappa=\frac12$~\citep[Proposition~3.1 and Remark~3.9]{combettes2020lipschitz}. For $L\ge2$, the composition of $L$ maps that are averaged with constant $\frac12$ is averaged with constant $\frac L{L+1}$, which is a special case of Proposition~2.5 of \citet{combettes2015compositions}. A map $P$ that is averaged with the constant $\frac L{L+1}$ satisfies $\frac12\|P(y)+P(-y)-2P(0)\|\le\frac L{L+1}\|y\|$ for all $y$, since the map $\frac{L+1}L\bigl(P-\frac1{L+1}I\bigr)$ is $1$-Lipschitz. For the vectors in~\eqref{eq:sd}, this inequality corresponds to the bound $\|s_L\|\le\frac L{L+1}$, which yields the following lower bound on the error. In a network, there are also affine maps between the activation functions, and they are not averaged in general, so that the result for compositions does not apply directly. The proof therefore applies the argument for compositions to the numbers $\|s_k\|$ and $\|d_k\|$, and it holds for all weight matrices with spectral norm at most $1$.

\begin{proposition}\label{prop:averaged}
Let $R>0$ and $L\ge1$. Every network of depth $L$ with one-dimensional input and elementwise monotone activation functions that approximates $|x|$ on $[-R,R]$ with error at most $\varepsilon$ satisfies $\varepsilon\ge\frac{R}{2(L+1)}$.
\end{proposition}

\begin{proof}
Let $f$ be such a network, let $s_k$ and $d_k$ be the vectors in~\eqref{eq:sd}, and let $p_k=(\|s_k\|,\|d_k\|)\in\mathbb R^2$.

\emph{Step 1: one hidden layer.} Let $1\le k\le L$, and let $z_i(x)$ be the $i$th component of $W_kh_{k-1}(x)+b_k$. Let $\omega_i=1$ if $\varphi_{k,i}$ is nondecreasing, and $\omega_i=-1$ otherwise. Since $\omega_i\varphi_{k,i}$ is nondecreasing and $1$-Lipschitz, $(\varphi_{k,i}(a)-\varphi_{k,i}(b))^2\le\omega_i(\varphi_{k,i}(a)-\varphi_{k,i}(b))(a-b)$ for all $a,b\in\mathbb R$. We substitute $a=z_i(R)$ and $a=z_i(-R)$ with $b=z_i(0)$ into this inequality, add the two resulting inequalities, and sum over $i$. Let $\Omega$ be the diagonal matrix with the entries $\omega_i$. Since $h_k(\pm R)-h_k(0)=R(s_k\pm d_k)$, the result divided by $2R^2$ is
\begin{equation*}
\|s_k\|^2+\|d_k\|^2\le\langle\Omega s_k,W_ks_{k-1}\rangle+\langle\Omega d_k,W_kd_{k-1}\rangle\le\|s_k\|\|s_{k-1}\|+\|d_k\|\|d_{k-1}\| .
\end{equation*}
Hence, $\|p_k\|^2\le\langle p_k,p_{k-1}\rangle$, which is equivalent to
\begin{equation}\label{eq:firm}
\|p_k\|^2+\|p_{k-1}-p_k\|^2\le\|p_{k-1}\|^2 .
\end{equation}

\emph{Step 2: all hidden layers.} We have $p_0=(0,1)$. Summing~\eqref{eq:firm} over $k=1,\dots,L$ yields $\|p_L\|^2+\sum_{k=1}^L\|p_{k-1}-p_k\|^2\le1$. By the Cauchy--Schwarz inequality, $\|p_0-p_L\|^2\le L\sum_{k=1}^L\|p_{k-1}-p_k\|^2$. Therefore,
\begin{equation}\label{eq:composition}
\|p_L\|^2+\frac1L\|p_0-p_L\|^2\le1 .
\end{equation}
We substitute $\|p_0-p_L\|^2=\|p_L\|^2-2\|d_L\|+1$ into~\eqref{eq:composition}. Multiplying the resulting inequality by $\frac L{L+1}$ and completing the square yields
\begin{equation*}
\|s_L\|^2+\Bigl(\|d_L\|-\frac1{L+1}\Bigr)^2\le\frac{L-1}{L+1}+\frac1{(L+1)^2}=\Bigl(\frac L{L+1}\Bigr)^2 .
\end{equation*}

\emph{Step 3: error.} As in the proofs of Proposition~\ref{prop:threepoints} and of the lower bound in Theorem~\ref{thm:abs}, we have $R-2\varepsilon\le R\|s_L\|$, and Step~2 yields $R\|s_L\|\le\frac{RL}{L+1}$. Hence, $2\varepsilon\ge R-\frac{RL}{L+1}=\frac R{L+1}$.
\end{proof}

For $L=1$, the bound of Proposition~\ref{prop:averaged} equals $E_1=\frac R4$. For $R=1$ and $\varepsilon=0.01$, the inequality $\frac1{2(L+1)}\le0.01$ holds if and only if $L\ge49$.

\textbf{Upper bound from an existing construction.} \citet[Appendix~A]{murari2026universal} construct a ReLU network with $L\ge2$ hidden layers of width $2$ and weight matrices of spectral norm $1$ that approximates $|x|$ on $[-R,R]$. They show that its output is
\begin{equation*}
f(x)=\gamma_Lx\ \text{ for } x\ge0,\qquad f(x)=-x\ \text{ for } x<0,\qquad \gamma_L=\cos^L(\pi/L),
\end{equation*}
and that $1-\gamma_L\le\frac{\pi^2}{2L}$. The difference $f(x)-|x|$ takes all values in $[-R(1-\gamma_L),0]$. The error of the network is therefore $R(1-\gamma_L)$. The optimal constant that can be added to the output is $\frac R2(1-\gamma_L)$, and it reduces the error to $\frac R2(1-\gamma_L)$. For $R=1$, evaluating $\gamma_L$ for all $2\le L\le492$ shows that $L=492$ is the smallest depth with $1-\gamma_L\le0.01$ and that $L=245$ is the smallest depth with $\frac12(1-\gamma_L)\le0.01$. At these depths and at the preceding depths, we have
\begin{equation*}
1-\gamma_{491}>0.0100002,\qquad 1-\gamma_{492}<0.0099801,\qquad
\tfrac12(1-\gamma_{244})>0.0100110,\qquad \tfrac12(1-\gamma_{245})<0.0099706 .
\end{equation*}

\textbf{Asymptotic bounds on the minimum depth.} The lower bound in Proposition~\ref{prop:averaged} and the upper bound $R(1-\gamma_L)$ on the error of the construction by \citet{murari2026universal} imply that the minimum depth of elementwise monotone activation functions and that of ReLU are $\Theta(R/\varepsilon)$ for $0<\varepsilon<R/2$, as stated in Section~\ref{sec:abs}. Let $t=R/\varepsilon>2$, and let $L$ be an integer with $L\ge\pi^2t/2$. Then $L\ge2$ and $1-\gamma_L\le\frac{\pi^2}{2L}\le\frac1t$. The error $R(1-\gamma_L)$ is therefore at most $\varepsilon$, so that both minimum depths are at most $\lceil\pi^2t/2\rceil<\frac{\pi^2t}2+1<\frac{(\pi^2+1)t}2$. For the lower bound, depth $0$ is not sufficient, as shown in the proof of Proposition~\ref{prop:exactdepth}, and Proposition~\ref{prop:averaged} yields $L\ge\frac t2-1$ for every sufficient depth $L\ge1$. Both minimum depths are therefore at least $\max\{1,\frac t2-1\}\ge\frac t4$.

\textbf{Experiment with three hidden layers.} \citet[Appendix~H.1]{anil2019sorting} train networks with three hidden layers of width $128$ to estimate the Wasserstein distance between the point mass at $0$ and the uniform distribution on $\{-1,1\}$, which means that they maximize $\frac12(f(1)+f(-1))-f(0)$ over these networks $f$. For elementwise monotone activation functions, Proposition~\ref{prop:threepoints} with $R=1$ and $L=3$ bounds this quantity by $\sqrt{T_3}=\frac23$. For MaxMin, the maximum value $1$ over all $1$-Lipschitz functions is attained with one hidden layer, since MaxMin represents $|x|$ exactly. The weight matrix $(1/\sqrt2,-1/\sqrt2)^\top$ maps $x$ to the pair $(x/\sqrt2,-x/\sqrt2)$, MaxMin maps this pair to $(|x|/\sqrt2,-|x|/\sqrt2)$, and the output weight matrix $(1/\sqrt2,-1/\sqrt2)$ yields $|x|$. All weight matrices have spectral norm $1$.

%% file: appendix/n_function_lower.tex
\section{Proofs for the $\mathcal{N}$-Function}\label{app:nfun}

Section~\ref{app:nstatements} states the results with explicit constants, and Section~\ref{app:nfunoutline} gives outlines of the proofs. Sections~\ref{app:fourpoints} to~\ref{app:mixed} prove the lower bounds in Theorem~\ref{thm:maxminexplicit}(a), Theorem~\ref{thm:reluexplicit}(a), and Proposition~\ref{prop:mixed}, and Section~\ref{app:fixed} proves Proposition~\ref{prop:fixed}. Sections~\ref{app:compute}, \ref{app:maxminupper}, and~\ref{app:reluupper} contain the constructions for MaxMin and ReLU, and Section~\ref{app:constant} proves Theorem~\ref{thm:maxminexplicit}(c). Section~\ref{app:soft} proves Proposition~\ref{prop:soft}, and Section~\ref{app:residual} proves Proposition~\ref{prop:residual}. Apart from the notation of Section~\ref{app:prelim}, the symbols in this section are independent of those in Section~\ref{app:abs}. Symbols that are introduced in a proof are used only in that proof. The letter $\mu$ is redefined in Section~\ref{app:compute}, where $r$ without an index denotes $1/\sqrt\ell$. The letter $\zeta$ is redefined in Section~\ref{app:reluupper}, and $\rho$ and $\psi$ are redefined in Section~\ref{app:soft}. In Sections~\ref{app:relulower} and~\ref{app:mixed}, $m_1$, $m_2$, and $m_3$ denote slopes. The letter $k$ denotes the index of a hidden layer in Sections~\ref{app:nstatements}, \ref{app:relulower}, \ref{app:mixed}, and~\ref{app:soft}, and it denotes the factor in~\eqref{eq:module} in Sections~\ref{app:compute} to~\ref{app:reluupper}.

\subsection{Statements}\label{app:nstatements}

Throughout Section~\ref{app:nfun}, let $\ell=R-\frac12$. On $[-R,R]$, the $\mathcal N$-function consists of two outer line segments, on which the input varies by $\ell$, and of the middle segment on $[-\frac12,\frac12]$.

\begin{theorem}[MaxMin and convex or concave activation functions]\label{thm:maxminexplicit}\mbox{}
\begin{enumerate}
\item[(a)] Let $R\ge\frac92$, $0<\varepsilon\le\frac14$, and $q=1-\sqrt{2/\ell}-1/\ell>0$. Every network of depth $L$ with MaxMin, or with elementwise convex or concave activation functions, that approximates $\mathcal N$ on $[-R,R]$ with error at most $\varepsilon$ satisfies
\begin{equation}\label{eq:maxminpower}
q^{2L}\le\Bigl(2+\frac2{\sqrt\ell}+\frac1\ell\Bigr)\varepsilon .
\end{equation}
In particular,
\begin{equation}\label{eq:maxminlower}
L\ge\Bigl(\sqrt{\tfrac{\ell}{8}}-\tfrac34\Bigr)\ln\frac1{4\varepsilon}.
\end{equation}
\item[(b)] Let $R>\frac32$ and $0<\varepsilon\le\frac12$. There is a MaxMin network with six neurons per hidden layer that approximates $\mathcal N$ on $[-R,R]$ with error at most $\varepsilon$ and has a depth of at most
\begin{equation}\label{eq:maxminupper}
\sqrt{\tfrac\ell8}\,\ln\frac4\varepsilon+2.
\end{equation}
The same statement holds for networks with three neurons per hidden layer, two of which apply the absolute value function and one of which applies the identity.
\item[(c)] If $R\to\infty$ and $\varepsilon\to0$, with an arbitrary relation between $R$ and $\varepsilon$, the minimum depth of MaxMin for $\mathcal N$ on $[-R,R]$ divided by $\sqrt R\ln(1/\varepsilon)$ converges to $\frac1{2\sqrt2}$. The same limit holds for elementwise convex or concave activation functions.
\end{enumerate}
\end{theorem}

\begin{theorem}[ReLU]\label{thm:reluexplicit}\mbox{}
\begin{enumerate}
\item[(a)] Let $R\ge\frac32$ and $0<\varepsilon\le\frac18$. Consider networks with elementwise activation functions for which every function $\varphi_{k,i}$ or its negative $-\varphi_{k,i}$ is nondecreasing and is either convex, or concave, or convex on $(-\infty,\theta]$ and concave on $[\theta,\infty)$ for some number $\theta$. Every such network of depth $L$ that approximates $\mathcal N$ on $[-R,R]$ with error at most $\varepsilon$ satisfies
\begin{equation}\label{eq:relulower}
L\ge\frac{4\,(1-4\varepsilon)^2}{49}\cdot\frac\ell\varepsilon\ge\frac{\ell}{49\,\varepsilon}.
\end{equation}
\item[(b)] Let $R\ge\frac{65}2$ and $0<\varepsilon\le\frac18$. There is a ReLU network with seven neurons per hidden layer that approximates $\mathcal N$ on $[-R,R]$ with error at most $\varepsilon$ and has a depth of at most $213\,\ell/\varepsilon$.
\end{enumerate}
\end{theorem}

The class in part~(a) contains ReLU and leaky ReLU, which are convex, and $\tanh$, which is convex on $(-\infty,0]$ and concave on $[0,\infty)$.

The soft-thresholding function with threshold $\lambda\ge0$ is $\varphi_\lambda(t)=\min\{t+\lambda,0\}+\max\{t-\lambda,0\}$. It is nondecreasing and $1$-Lipschitz, and $\varphi_0$ is the identity. In a network with soft-thresholding, every neuron has its own threshold. For $\lambda>0$, the slope of $\varphi_\lambda$ is $1$ on $(-\infty,-\lambda)$, $0$ on $(-\lambda,\lambda)$, and $1$ on $(\lambda,\infty)$. This function is therefore neither convex nor concave. It also does not have the third shape in Theorem~\ref{thm:reluexplicit}(a), since convexity on $(-\infty,\theta]$ requires $\theta\le-\lambda$ and concavity on $[\theta,\infty)$ requires $\theta\ge\lambda$. Since $-\varphi_\lambda$ is not nondecreasing, $\varphi_\lambda$ with $\lambda>0$ does not belong to the class in Theorem~\ref{thm:reluexplicit}(a).

\begin{proposition}[Soft-thresholding]\label{prop:soft}\mbox{}
\begin{enumerate}
\item[(a)] Let $0<\varepsilon<1$. There is a network of depth $\lceil\pi^2/(4\varepsilon)\rceil$ with two neurons per hidden layer and soft-thresholding that approximates $\mathcal N$ on $\mathbb R$ with error at most $\varepsilon$.
\item[(b)] Let $R\ge\frac32$ and $0<\varepsilon<\frac12$. Every network of depth $L$ with elementwise monotone activation functions that approximates $\mathcal N$ on $[-R,R]$ with error at most $\varepsilon$ satisfies $L\ge\frac1\varepsilon-3$.
\item[(c)] Let $R>0$ and $L\ge1$. There is a network of depth $L$ with three neurons per hidden layer and soft-thresholding that approximates $|x|$ on $[-R,R]$ with the minimum error $E_L$ from Theorem~\ref{thm:abs}. For $0<\varepsilon<R/2$, the minimum depth of soft-thresholding for $|x|$ on $[-R,R]$ is therefore equal to that of ReLU, which is given in Proposition~\ref{prop:exactdepth}.
\end{enumerate}
\end{proposition}

\begin{proposition}[Different activation functions in one network]\label{prop:mixed}
Let $R\ge\frac92$, $L\ge1$, and $q=1-\sqrt{2/\ell}-1/\ell>0$. Consider networks with elementwise activation functions in which every function $\varphi_{k,i}$ is monotone, convex, or concave. Every such network $f$ of depth $L$ satisfies
\begin{equation}\label{eq:mixed}
\max_{|x|\le R}|f(x)-\mathcal N(x)|\ge\frac{q^{4L}}{10L} .
\end{equation}
\end{proposition}

\begin{proposition}[Threshold for exact representation]\label{prop:fixed}
Consider MaxMin networks and networks with elementwise activation functions in which every function $\varphi_{k,i}$ is monotone, convex, or concave.
\begin{enumerate}
\item[(a)] Let $0<R\le\frac32$. There is a MaxMin network with two hidden layers that is equal to $\mathcal N$ on $[-R,R]$.
\item[(b)] Let $R>\frac32$, $L\ge1$, and
\begin{equation}\label{eq:fixedconstant}
K=2\Bigl(2\ell+\frac{3\ell}{\ell-1}\Bigr)^2 .
\end{equation}
Every network $f$ of depth $L$ from the above two classes satisfies
\begin{equation}\label{eq:fixed}
\max_{|x|\le R}|f(x)-\mathcal N(x)|\ge\tfrac25\,K^{-(2L+1)} .
\end{equation}
\item[(c)] Let $\frac92\le R\le\frac1\varepsilon$. The minimum depth for $\mathcal N$ on $[-R,R]$ with error $\varepsilon$, both for MaxMin and for the class of elementwise activation functions that are monotone, convex, or concave, is at least $\frac1{100}\sqrt R\ln\frac1\varepsilon$ and at most $2\sqrt R\ln\frac1\varepsilon$.
\end{enumerate}
\end{proposition}

\textbf{Asymptotic form.} Theorems~\ref{thm:maxminexplicit} and~\ref{thm:reluexplicit} and Propositions~\ref{prop:soft} and~\ref{prop:fixed}(c) yield the asymptotic statements with constants that do not depend on $R$ or $\varepsilon$. The lower bounds in Theorem~\ref{thm:maxminexplicit}(a), Theorem~\ref{thm:reluexplicit}(a), and Proposition~\ref{prop:soft}(b) include the depth $L=0$.

Let $R\ge\frac{33}2$ and $\varepsilon\le\frac18$. Then $\ell\ge16$ and $\sqrt\ell\ge0.98\sqrt R$, so that $\sqrt{\ell/8}-\frac34\ge\bigl(\frac1{\sqrt8}-\frac3{16}\bigr)\sqrt\ell\ge0.16\sqrt R$. Moreover, $\ln\frac1{4\varepsilon}\ge\frac13\ln\frac1\varepsilon$, since this is equivalent to $\ln\frac1\varepsilon\ge\frac32\ln4=\ln8$. The lower bound~\eqref{eq:maxminlower} is therefore at least $0.05\sqrt R\ln\frac1\varepsilon$. Since $\ln\frac4\varepsilon\le\frac53\ln\frac1\varepsilon$, $\ln\frac1\varepsilon\ge2$, and $\sqrt R\ge4$, the upper bound~\eqref{eq:maxminupper} is at most $\sqrt R\ln\frac1\varepsilon\,\bigl(\frac5{3\sqrt8}+\frac14\bigr)\le0.9\sqrt R\ln\frac1\varepsilon$. The minimum depth of MaxMin and that of elementwise convex or concave activation functions are therefore $\Theta(\sqrt R\log(1/\varepsilon))$.

Let $R\ge\frac{65}2$ and $\varepsilon\le\frac18$. Since $0.98R\le\ell\le R$, the minimum depth of ReLU is between $\frac{R}{50\,\varepsilon}$ and $\frac{213R}{\varepsilon}$, which is $\Theta(R/\varepsilon)$.

Let $R\ge\frac32$ and $\varepsilon\le\frac14$. Then $\frac1\varepsilon-3\ge\frac1{4\varepsilon}$ and $\lceil\pi^2/(4\varepsilon)\rceil\le\frac{\pi^2}{4\varepsilon}+\frac1{4\varepsilon}\le\frac3\varepsilon$, so that the minimum depth of soft-thresholding for $\mathcal N$ on $[-R,R]$ is $\Theta(1/\varepsilon)$.

Let $R>\frac32$ be fixed, let $0<\varepsilon\le\frac18$, and consider MaxMin networks or networks with elementwise activation functions that are monotone, convex, or concave. By~\eqref{eq:fixed}, the depth $L\ge1$ of a network with an error of at most $\varepsilon$ satisfies $2L+1\ge\ln\frac2{5\varepsilon}/\ln K$. A network of depth $0$ is an affine function $a_1x+a_0$, and since $\mathcal N$ is odd, its error is at least that of $a_1x$, which is at least $\frac{1+a_1}2\ge\frac12$ at $x=\frac12$ if $a_1\ge0$ and at least $R-1>\frac12$ at $x=R$ if $a_1<0$. The minimum depth is therefore at least $1$ and at least a positive constant multiple of $\ln\frac1\varepsilon$, where the constant depends only on $R$. The upper bound follows from Theorem~\ref{thm:maxminexplicit}(b). By Proposition~\ref{prop:residual}, the function of this network is also represented by a network of the same depth in which every neuron applies the absolute value function or the identity, which are convex. The minimum depth is therefore $\Theta(\log(1/\varepsilon))$ with constants that depend only on $R$. In particular, networks of bounded depth with elementwise activation functions can approximate $\mathcal N$ on $[-R,R]$ to arbitrary accuracy only if at least one function $\varphi_{k,i}$ is neither monotone nor convex nor concave.

\textbf{Range of $R$ in part~(c) of Proposition~\ref{prop:mixedmain}.} The statement no longer holds if $R$ is too large relative to $1/\varepsilon$. For a fixed $\varepsilon\le\frac18$, the minimum depth of MaxMin, which is $\Theta(\sqrt R\log(1/\varepsilon))$ by Theorem~\ref{thm:maxmin}, grows without bound as $R$ increases, whereas the minimum depth of soft-thresholding is $\Theta(1/\varepsilon)$ for every $R\ge\frac32$. For sufficiently large $R$, soft-thresholding therefore requires a smaller depth than MaxMin.

\subsection{Proof Outlines}\label{app:nfunoutline}

\textbf{Lower bound in Theorem~\ref{thm:maxmin}.} The proof considers only the four inputs $-R$, $-\frac12$, $\frac12$, and $R$. At every layer, subtracting the output at each of these inputs from the output at the next larger input yields three differences. The middle difference is the output of the layer at $\frac12$ minus its output at $-\frac12$. The two outer differences are the output at $-\frac12$ minus the output at $-R$ and the output at $R$ minus the output at $\frac12$. At the input, all three differences have the same direction, the middle difference has length $1$, and each outer difference has length $R-\frac12$. The $\mathcal{N}$-function maps the four inputs to values whose consecutive differences are $R-\frac12$, $-1$, and $R-\frac12$. Every layer is $1$-Lipschitz and does not increase the length of any difference. For a small error, the lengths of all three differences must therefore be nearly preserved up to the last hidden layer, and the middle difference at this layer must have a direction nearly opposite to the directions of both outer differences. The inner product $\Gamma$ between the middle difference and the sum of the outer differences must therefore decrease from $2R-1$ to nearly $-(2R-1)$. More precisely, for an error of $\varepsilon$, the reductions of the squared length over all layers have a sum of at most $4R\varepsilon$ for each outer difference and of at most $4\varepsilon$ for the middle difference. If $W$ is a matrix of spectral norm at most $1$, then $I-W^\top W$ is positive semidefinite. The Cauchy--Schwarz inequality for the bilinear form defined by $I-W^\top W$ therefore shows that $W$ decreases the inner product of two vectors by at most the product of the square roots of the amounts by which $W$ reduces their squared lengths. By the Cauchy--Schwarz inequality and the two bounds on the reductions, all affine maps of the network together therefore decrease $\Gamma$ by at most $8\sqrt R\,\varepsilon$. The remaining decrease must result from the activation functions.

MaxMin is equal to an orthogonal transformation, followed by the absolute value function at one neuron of each pair and the identity at the other neuron, followed by an orthogonal transformation. This representation follows from $\max\{s,t\}=\frac12(s+t+|s-t|)$ and $\min\{s,t\}=\frac12(s+t-|s-t|)$. Orthogonal transformations preserve lengths and inner products. At the four inputs, every elementwise convex or concave activation function is equal to an affine map, followed by one layer in which every neuron applies the absolute value function or the identity, followed by an affine map. The layer between the two affine maps can have more neurons than the original layer. This representation exists because, at four given arguments, a convex or concave $1$-Lipschitz function is equal to a linear combination of two functions of the form $t\mapsto|t-\theta|$ and the identity, plus a constant. The absolute values of the three coefficients have a sum of at most $1$, because the average slopes of the function between adjacent arguments are in $[-1,1]$ and are nondecreasing for a convex function and nonincreasing for a concave function. Each coefficient is written as the product of two factors whose absolute values are equal to the square root of the absolute value of the coefficient. The factor in the first affine map is nonnegative, because the absolute value function does not preserve a negative sign, and the factor in the second affine map has the sign of the coefficient. The matrices of both affine maps therefore have spectral norm at most $1$. It is therefore sufficient for both classes to consider the absolute value function and the identity. Consider first the case in which the two outer differences are equal before and after the absolute value functions are applied. In this case, $\Gamma$ cannot decrease. At a neuron where the components of the middle difference and of the outer differences have the same sign, the absolute value function preserves all three components or changes the sign of all three components, since otherwise the two outer components would not be equal after the function is applied. The product of the middle component and each outer component therefore does not change. At a neuron where the sign of the middle component is opposite to the sign of the outer components, the product of the middle component and each outer component is negative. This product does not decrease, because the absolute value function does not increase the absolute value of any component.

In general, a case analysis according to the signs of the arguments shows that the contribution of a neuron to the decrease of $\Gamma$ is at most the absolute value of the component of the middle difference, multiplied by the sum of the distances between the two outer components before and after the function is applied. Moreover, this contribution is positive only if the component of the middle difference has the same sign as the component of at least one outer difference. The second property yields a smaller bound if the middle difference is nearly opposite to the outer differences. Let $m$ denote the middle difference before the functions are applied, and let $e$ denote the sum of the two outer differences divided by $2R-1$. The vector $e$ has length at most $1$, because each outer difference has length at most $R-\frac12$. At every neuron with a positive contribution, consider an outer difference whose component has the same sign as the component of $m$. Adding this outer component, divided by $R-\frac12$, to the component of $m$ does not decrease the absolute value of the component of $m$. After the division by $R-\frac12$, this outer component differs from the component of $e$ by the distance between the two outer components divided by $2R-1$. The absolute value of the component of $m$ is therefore at most the absolute value of the component of $m+e$ plus the distance between the two outer components divided by $2R-1$. By the Cauchy--Schwarz inequality, the decrease of $\Gamma$ in one layer is therefore bounded by the product of two factors. The first factor is the sum of the distances between the two outer differences before and after the functions are applied. The second factor is the length of $m+e$ plus the distance between the two outer differences divided by $2R-1$. The vector $m+e$ is short if the middle difference is nearly opposite to the sum of the outer differences.

Both factors are bounded in terms of the quantity $Q=(2+\Gamma/(R-\frac12)+4\varepsilon)^{1/2}$, which decreases together with $\Gamma$. For the first factor, consider the difference between the outputs at $R$ and at $-R$, which is the sum of the three differences. At the output of the network, the length of this sum is at least $2R-2-2\varepsilon$, and since no layer increases this length, the same lower bound holds at every layer. The lengths of the outer differences are at most $R-\frac12$, and the length of the middle difference is at most $1$. The length of their sum can satisfy this lower bound only if the two outer differences are close to each other. If the middle difference is nearly opposite to the outer differences, it reduces the length of the sum, so that the two outer differences must be even closer. More precisely, the distance between the two outer differences is at most $\sqrt{2R-1}\,Q$. If the activation functions of a layer decrease $\Gamma$, they also decrease $Q$, so that both distances in the first factor satisfy this bound with the value of $Q$ before the activation functions are applied. For the second factor, since $m$ and $e$ have length at most $1$ and twice their inner product is equal to $\Gamma/(R-\frac12)$, the length of $m+e$ is at most $Q$. The activation functions of one layer therefore decrease $\Gamma$ by at most a multiple of $\sqrt R\,Q^2$. After division by $R-\frac12$, it follows that they decrease $Q^2$ by at most a multiple of $Q^2/\sqrt R$. Hence, they multiply $Q$ by at least $1-c/\sqrt R$, where the explicit constants in the proof show that $c$ approaches $\sqrt2$ as $R$ increases. At the input, $\Gamma$ is equal to $2R-1$, so that $Q$ is at least $2$. If the error is at most $\varepsilon$, then $\Gamma$ at the output is at most $-(2R-1)$ plus a multiple of $R\varepsilon$, so that $Q^2$ at the output is at most a multiple of $\varepsilon$. All affine maps together decrease $Q^2$ by at most a multiple of $\varepsilon/\sqrt R$. Even if this amount is added to the value of $Q^2$ at the output, the sum is at most a multiple of $\varepsilon$. The activation functions must therefore decrease $Q$ from at least $2$ to at most a multiple of $\sqrt\varepsilon$. The depth is therefore $\Omega(\sqrt R\log(1/\varepsilon))$, where the factor $\sqrt R$ results from the bound on the distance between the two outer differences and the factor $\log(1/\varepsilon)$ results from the repeated multiplication. The constant $1/(2\sqrt2)$ in the lower bound results from the exponent $1/2$ of $\varepsilon$ in $\sqrt\varepsilon$ and the limit $\sqrt2$ of $c$.

\textbf{Upper bound in Theorem~\ref{thm:maxmin}.} The upper bound follows from a construction in which, after every hidden layer, the distance between the two outer differences has the maximum value that the preceding argument permits for $\varepsilon=0$. It is sufficient to bound the error at the four inputs, because both the constructed network and the $\mathcal{N}$-function are affine on each of the three segments $[-R,-\frac12]$, $[-\frac12,\frac12]$, and $[\frac12,R]$. Let $Q_0=(2+\Gamma/(R-\frac12))^{1/2}$, which is the quantity $Q$ without the term $4\varepsilon$. Since the hidden layers of this construction preserve the lengths of all three differences, the error is at most $\varepsilon$ if $Q_0$ is at most $2\sqrt\varepsilon$ at the last hidden layer. The value of $Q_0$ after every hidden layer is given by an explicit formula. After $n$ hidden layers, $Q_0$ is equal to a number less than $2$ divided by $\cosh(u_1+(n-1)\vartheta)$, where the numbers $u_1\ge0$ and $\vartheta>0$ depend only on $R$. As $R$ increases, $\vartheta\sqrt R$ approaches $\sqrt2$, and $\vartheta$ is at least $\sqrt2\,(R-\frac12)^{-1/2}$ for every $R>\frac32$. Since $\cosh u\ge\frac12e^u$, the number $Q_0$ is at most $4e^{-(n-1)\vartheta}$, so that a depth of at most $(\frac18(R-\frac12))^{1/2}\ln\frac4\varepsilon+2$ is sufficient. The construction therefore attains the constant $1/(2\sqrt2)$ in the limit.

\textbf{Lower bound in Theorem~\ref{thm:relu}.} The proof considers the same four inputs. At every neuron, the arguments of the activation function at these four inputs define the components of the three differences, which are called the middle component and the two outer components. If these three components have the same sign, the arguments at the four inputs are in increasing or decreasing order, so that they define three adjacent intervals, and the interval of the middle difference lies between the intervals of the two outer differences. For the activation functions in Theorem~\ref{thm:relu}, the average slope on the middle interval is then at least the smaller of the average slopes on the two outer intervals. Hence, at least one of the two outer components is reduced by a proportion that is at least as large as the proportion by which the middle component is reduced. Consider such an outer component. In its product with the middle component, the decrease caused by the reduction of the middle component is at most the decrease caused by the reduction of the outer component. The other outer component differs from this outer component by the distance between the two outer components. In the product of the other outer component with the middle component, the decrease caused by the reduction of the middle component therefore exceeds the corresponding decrease in the first product by at most the reduction of the middle component multiplied by this distance. The contribution of the neuron to the decrease of $\Gamma$ is therefore at most a constant multiple of the sum of two terms. In the first term, the reductions of the absolute values of the two outer components are multiplied by the absolute value of the middle component. In the second term, the reduction of the absolute value of the middle component is multiplied only by the distance between the two outer components. If the signs are not all equal, a direct calculation yields a bound of the same form. The bound for one layer follows from the sum over all neurons and the Cauchy--Schwarz inequality. Let $r_1$ and $r_3$ be the amounts by which the activation functions of the layer reduce the squared lengths of the two outer differences, and let $r_2$ be the amount by which they reduce the squared length of the middle difference. The activation functions of this layer decrease $\Gamma$ by at most $2(\sqrt{r_1}+\sqrt{r_3})+3\sqrt{R\,r_2}$, where the factor $\sqrt R$ results from the distance between the two outer differences, which is at most a multiple of $\sqrt R$ by the argument for Theorem~\ref{thm:maxmin}. As stated above, an error of $\varepsilon$ permits a total reduction of the squared length over all layers of at most $4R\varepsilon$ for each outer difference and of at most $4\varepsilon$ for the middle difference. By the Cauchy--Schwarz inequality, the activation functions of all $L$ layers therefore decrease $\Gamma$ by at most $14\sqrt{LR\varepsilon}$. The affine maps decrease $\Gamma$ by at most $8\sqrt R\,\varepsilon$, as in the argument for Theorem~\ref{thm:maxmin}. Since $\Gamma$ must decrease by nearly $4R-2$, the depth is $\Omega(R/\varepsilon)$.

\textbf{Upper bound in Theorem~\ref{thm:relu}.} The upper bound follows from the construction for MaxMin by replacing every absolute value function with an optimal ReLU network from Section~\ref{sec:abs}. For every $\eta\in(0,\frac12]$, such a network with at most $2/\eta$ hidden layers is equal to $(1-\eta)|x|$ on a given bounded interval, up to a constant. In each difference, the replacement therefore multiplies the components to which an absolute value function is applied by $1-\eta$ and does not change the other components. In this construction, the absolute values of the components to which an absolute value function is applied are at most a multiple of $\sqrt R\,Q_0$ for each outer difference and at most a multiple of $Q_0$ for the middle difference. The squared length of each outer difference therefore decreases by at most a multiple of $\eta R\,Q_0^2$, and the squared length of the middle difference decreases by at most a multiple of $\eta\,Q_0^2$. Since the length of each outer difference is $\Theta(R)$ and the length of the middle difference is $\Theta(1)$, the length of each difference decreases by at most a multiple of $\eta\,Q_0^2$. The subsequent layers are chosen for the differences that result from the replacement, so that only these reductions of the lengths contribute to the error. The contribution of one layer of the construction to the error is therefore also at most a multiple of $\eta\,Q_0^2$. For every layer, the number $\eta$ is chosen proportional to $\varepsilon/(\sqrt R\,Q_0)$, so that this contribution is at most a multiple of $\varepsilon\,Q_0/\sqrt R$ and the ReLU network that replaces the layer has a depth of at most a multiple of $\sqrt R\,Q_0/\varepsilon$. The error and the total depth are therefore bounded in terms of the sum of $Q_0$ over all layers of the construction, which is at most a multiple of $\sqrt R$ for the following reason. The number of layers with an angle of at most $90^\circ$ between the middle difference and the sum of the outer differences is at most a multiple of $\sqrt R$, and $Q_0$ is at most $2$. Every other layer multiplies $Q_0$ by at most $1-c''/\sqrt R$ with a constant $c''>0$, so that the sum of $Q_0$ over these layers is bounded by a geometric series. With a suitable constant in the choice of $\eta$, the error is therefore at most $\varepsilon$, and the total depth is at most a multiple of $R/\varepsilon$.

\textbf{Upper bound for soft-thresholding.} As stated in Section~\ref{sec:abs}, soft-thresholding can set one component of the middle difference to zero while the outer differences are preserved. In a construction with $n$ layers, the component in each layer is chosen such that the direction of the middle difference changes by the angle $180^\circ/n$, and the length of the middle difference is then multiplied by $\cos(180^\circ/n)$. After $n$ layers, the middle difference has the opposite direction, and its length is reduced by at most a multiple of $1/n$. Since the constructed network is affine on each of the three segments, its error is also at most a multiple of $1/n$. A depth proportional to $1/\varepsilon$ is therefore sufficient for an error of $\varepsilon$, and this depth does not depend on $R$.

\textbf{Lower bound in Proposition~\ref{prop:mixedmain}(b).} The proof considers the four inputs $-R$, $-\frac12$, $\frac12$, and $R$ and the three resulting differences. For the values of the $\mathcal{N}$-function, both outer differences are equal to $R-\frac12$, and the middle difference is equal to $-1$, so that the sum of each outer difference and $R-\frac12$ times the middle difference is zero. For every layer of the network, let $H$ be the sum of the squared lengths of the two vectors that result from adding $R-\frac12$ times the middle difference to each of the two outer differences. At the input of the network, both outer differences are equal to $R-\frac12$, and the middle difference is equal to $1$, so that $H$ is equal to $8(R-\frac12)^2$. If the error is $\varepsilon$, the value of $H$ at the output is at most a multiple of $\varepsilon^2$. As shown for Theorem~\ref{thm:maxmin}, MaxMin and every elementwise convex or concave activation function are equal, at the four inputs, to an affine map, followed by one layer in which every neuron applies the absolute value function or the identity, followed by an affine map. It is therefore sufficient to consider networks that consist of affine maps and of elementwise functions that are monotone or absolute value functions, up to a translation of the argument. The proof bounds the decrease of $H$ in every map of such a network. The value of $H$ before the map is at most $K$ times the sum of the value of $H$ after the map and the reductions of the squared lengths of the three differences in this map, where the constant $K$ depends only on $R$. Since consecutive affine maps are combined into one, a network of depth $L$ consists of $L+1$ affine maps and $L$ elementwise functions, and all reductions of the squared lengths have a sum of at most a multiple of $\varepsilon$. Applying the inequality to all $2L+1$ maps therefore shows that $8(R-\frac12)^2$ is at most a multiple of $K^{2L+1}\varepsilon$, which yields a depth of $\Omega(\log(1/\varepsilon))$.

The condition $R>\frac32$ is not required in this inequality for affine maps and for monotone functions. An affine map can decrease $H$ only if it reduces the length of at least one of the three differences. At every neuron, a monotone function multiplies the absolute values of the three components by factors between $0$ and $1$, and it changes the signs of all three components or of none. Changing all three signs does not change $H$. The condition $R>\frac32$ is required only for the absolute value function, for the following reason. Consider a neuron whose contribution to $H$ is zero after the absolute value function is applied, and suppose that the middle component $s$ of this neuron is not zero after the function is applied. Both outer components are then equal to $-(R-\frac12)s$. One of the outputs of this neuron at the inputs $-\frac12$ and $\frac12$ therefore exceeds the output at $-R$ or at $R$ by $(R-\frac12)|s|$. Since the absolute value function is nonnegative, this output is at least $(R-\frac12)|s|$. The other of these two outputs differs from it by $|s|$, so that both outputs are at least $(R-\frac32)|s|$, which is positive for $R>\frac32$. If the arguments of the absolute value function at $-\frac12$ and $\frac12$ have opposite signs, the function reduces the absolute value of the middle component by twice the smaller of these two outputs, and therefore by at least $2(R-\frac32)|s|$. If these two arguments have the same sign and the argument at $-R$ or at $R$ has the opposite sign, the function reduces the absolute value of an outer component. If all four arguments have the same sign, the function changes the signs of all three components or of none, so that the contribution of this neuron to $H$ is also zero before the function is applied. If $s$ is zero, both outer components are also zero, and every component that is not zero before the function is applied is reduced to zero. For $R>\frac32$, the absolute value function can therefore decrease a positive contribution to $H$ to zero only by reducing the absolute value of at least one component. The proof extends this argument to contributions that are not zero after the function is applied and yields a constant $K$ that increases without bound as $R$ approaches $\frac32$. For $R\le\frac32$, in contrast, one of the outputs of the neuron at $-\frac12$ and $\frac12$ can be zero. In this case, the absolute value function can change the sign of the middle component relative to the outer components without reducing the absolute value of any component. This case occurs for $R=\frac32$ in the formula for part~(a), in which the second absolute value function has the output zero at the input $\frac12$.

\textbf{Lower bound in Proposition~\ref{prop:mixedmain}(c).} The proof combines the arguments for the lower bounds in Theorems~\ref{thm:maxmin} and~\ref{thm:relu}. For MaxMin, it is sufficient to consider the absolute value function and the identity, as shown for Theorem~\ref{thm:maxmin}. Every activation function $\sigma_k$ of a network from the class in part~(b) is the composition of two maps. The first map applies the convex or concave functions to the corresponding neurons and leaves the other neurons unchanged. The second map applies the monotone functions to the remaining neurons and leaves the other neurons unchanged. For $R\ge\frac92$, the argument for Theorem~\ref{thm:maxmin} shows that the first map multiplies the quantity $Q=(2+\Gamma/(R-\frac12)+4\varepsilon)^{1/2}$ by at least $\kappa=1-\sqrt2\,(R-\frac12)^{-1/2}-(R-\frac12)^{-1}$, which is a positive number that depends only on $R$. For the second map, the property of the average slopes that is used for Theorem~\ref{thm:relu} does not hold for all monotone activation functions. However, as stated above, every monotone function multiplies the absolute values of the three components at a neuron by factors between $0$ and $1$, and it changes the signs of all three components or of none. The decrease of the product of two components is therefore at most the absolute value of this product multiplied by the sum of the proportions by which the absolute values of the two components are reduced. The sum over all neurons and the Cauchy--Schwarz inequality yield a bound of the same form as in the proof of Theorem~\ref{thm:relu}. In this bound, the square root of the reduction of the squared length of the middle difference is multiplied by the lengths of the outer differences, which are at most $R$, so that the factor $\sqrt R$, which results from the distance between the two outer differences, is replaced by a multiple of $R$. As stated above, an error of $\varepsilon$ permits a total reduction of the squared length of at most $4R\varepsilon$ for each outer difference and of at most $4\varepsilon$ for the middle difference. By the Cauchy--Schwarz inequality, the second maps of all $L$ layers together therefore decrease $\Gamma$ by at most a multiple of $R\sqrt{L\varepsilon}$, and they decrease $Q^2$ by at most a multiple of $\sqrt{L\varepsilon}$.

At the input, $Q$ is at least $2$, and the first maps of all $L$ layers together multiply $Q^2$ by at least $\kappa^{2L}$. Since $\kappa$ is less than $1$, the value of $Q^2$ at the output is therefore at least $4\kappa^{2L}$ minus the total decrease of $Q^2$ in the second maps and in the affine maps, which is at most a multiple of $\sqrt{L\varepsilon}$. Since an error of $\varepsilon$ requires $Q^2$ to be at most a multiple of $\varepsilon$ at the output, $\kappa^{2L}$ is at most a multiple of $\sqrt{L\varepsilon}$, and $\kappa^{4L}$ is at most a multiple of $L\varepsilon$. The number $\log(1/\kappa)$ is at most a multiple of $1/\sqrt R$. A bound on $\kappa^{4L}$ by a multiple of $\varepsilon$ would imply that the depth is $\Omega(\sqrt R\log(1/\varepsilon))$. The condition $R\le\frac1\varepsilon$ ensures that the additional factor $L$ changes only the constant in this lower bound. It is sufficient to consider depths $L$ of at most $\sqrt R\log(1/\varepsilon)$. For these depths, $L\varepsilon$ is at most $\sqrt\varepsilon\log(1/\varepsilon)$, so that $\log(1/(L\varepsilon))$ is at least a constant multiple of $\log(1/\varepsilon)$ for small $\varepsilon$. For all other values of $\varepsilon$, the condition $R\le\frac1\varepsilon$ implies that $\sqrt R\log(1/\varepsilon)$ is bounded, so that the lower bound holds because the depth is at least $1$.

\subsection{Four Points}\label{app:fourpoints}

The proofs of Theorem~\ref{thm:maxminexplicit}(a), Theorem~\ref{thm:reluexplicit}(a), and Proposition~\ref{prop:mixed} consider only the four inputs $x_0=-R$, $x_1=-\frac12$, $x_2=\frac12$, and $x_3=R$. For four points $y=(y_0,y_1,y_2,y_3)$ in $\mathbb R^m$, let
\begin{equation}\label{eq:quad}
\delta_i(y)=y_i-y_{i-1}\quad(1\le i\le3),\qquad
\Gamma(y)=\langle\delta_1(y)+\delta_3(y),\delta_2(y)\rangle .
\end{equation}
We apply a map to $y$ by applying it to each of the four points. For the four inputs, $\delta_1=\delta_3=\ell$, $\delta_2=1$, and $\Gamma=2\ell$. The $\mathcal N$-function maps them to $1-R$, $\frac12$, $-\frac12$, and $R-1$. If a network $f$ approximates $\mathcal N$ on $[-R,R]$ with error at most $\varepsilon$, the outputs $o=(f(x_0),\dots,f(x_3))$ therefore satisfy
\begin{equation}\label{eq:quadout}
\delta_1(o)\ge\ell-2\varepsilon,\qquad \delta_2(o)\le-(1-2\varepsilon),\qquad \delta_3(o)\ge\ell-2\varepsilon,\qquad
|o_3-o_0|\ge2\ell-1-2\varepsilon .
\end{equation}

We call $y$ \emph{admissible} if $\|\delta_1(y)\|\le\ell$, $\|\delta_2(y)\|\le1$, $\|\delta_3(y)\|\le\ell$, and $\|y_3-y_0\|\ge2\ell-1-2\varepsilon$. Suppose that $f=f_2\circ f_1$ on the four inputs with $1$-Lipschitz maps $f_1$ and $f_2$. Then the images of the four inputs under $f_1$ are admissible. The bounds on the three lengths hold because $f_1$ is $1$-Lipschitz, and the last inequality follows from~\eqref{eq:quadout} because $f_2$ is $1$-Lipschitz. In particular, the images of the four inputs after every affine map and after every activation function of the network $f$ are admissible.

For admissible $y$, the Cauchy--Schwarz inequality yields $|\Gamma(y)|\le2\ell$.

\begin{lemma}[Outer segments]\label{lem:opening}
Let $\varepsilon>0$ and $2\ell-1-2\varepsilon\ge0$. If $y$ is admissible, then
\begin{equation*}
\|\delta_3(y)-\delta_1(y)\|^2\le4\ell+2\Gamma(y)+8\ell\varepsilon .
\end{equation*}
\end{lemma}

\begin{proof}
We write $\delta_i$ for $\delta_i(y)$. Since $y_3-y_0=\delta_1+\delta_2+\delta_3$, we have $\|\delta_1+\delta_3\|^2=\|y_3-y_0\|^2-2\Gamma(y)-\|\delta_2\|^2$. Together with the parallelogram law, this yields
\begin{equation*}
\|\delta_3-\delta_1\|^2=2\|\delta_1\|^2+2\|\delta_3\|^2-\|\delta_1+\delta_3\|^2
\le4\ell^2+2\Gamma(y)+1-(2\ell-1-2\varepsilon)^2 .
\end{equation*}
The claim follows from $(2\ell-1-2\varepsilon)^2=(2\ell-1)^2-4\varepsilon(2\ell-1)+4\varepsilon^2\ge4\ell^2-4\ell+1-8\ell\varepsilon$.
\end{proof}

\begin{lemma}[Affine maps]\label{lem:quadaffine}
Let $\|W\|\le1$ and $z_i=Wy_i+b$ for $0\le i\le3$. Then, for every $\mu>0$,
\begin{equation*}
\Gamma(y)-\Gamma(z)\le\frac\mu2\bigl(\|\delta_1(y)\|^2-\|\delta_1(z)\|^2+\|\delta_3(y)\|^2-\|\delta_3(z)\|^2\bigr)+\frac1\mu\bigl(\|\delta_2(y)\|^2-\|\delta_2(z)\|^2\bigr).
\end{equation*}
\end{lemma}

\begin{proof}
Let $u$ and $v$ be vectors. The inequality $\|W(\sqrt\mu\,u-v/\sqrt\mu)\|^2\le\|\sqrt\mu\,u-v/\sqrt\mu\|^2$ can be written as
\begin{equation*}
\langle u,v\rangle-\langle Wu,Wv\rangle\le\frac\mu2\bigl(\|u\|^2-\|Wu\|^2\bigr)+\frac1{2\mu}\bigl(\|v\|^2-\|Wv\|^2\bigr).
\end{equation*}
Since $\delta_i(z)=W\delta_i(y)$, the claim is the sum of this inequality for $(u,v)=(\delta_1(y),\delta_2(y))$ and for $(u,v)=(\delta_3(y),\delta_2(y))$.
\end{proof}

\begin{lemma}[Total decreases]\label{lem:decrease}
Let $\ell\ge1$ and $0<\varepsilon\le\frac14$, and let $f$ approximate $\mathcal N$ on $[-R,R]$ with error at most $\varepsilon$. Suppose that, on the four inputs, $f$ is the composition of $1$-Lipschitz maps $F_1,\dots,F_p$, which are applied in this order. Let $y^{(0)}$ be the four inputs, and let $y^{(j)}$ be the images of $y^{(j-1)}$ under $F_j$ for $1\le j\le p$.
\begin{enumerate}
\item[(a)] The numbers $r_{i,j}=\|\delta_i(y^{(j-1)})\|^2-\|\delta_i(y^{(j)})\|^2$ are nonnegative for $1\le i\le3$ and $1\le j\le p$. Their sum over $j$ is at most $4\ell\varepsilon$ for $i\in\{1,3\}$ and at most $4\varepsilon$ for $i=2$.
\item[(b)] For every affine map $F_j$, there is a number $c_j\ge0$ with $\Gamma(y^{(j-1)})-\Gamma(y^{(j)})\le c_j$ such that the sum of all these numbers is at most $8\sqrt\ell\,\varepsilon$.
\end{enumerate}
\end{lemma}

\begin{proof}
Since $F_j$ is $1$-Lipschitz, $r_{i,j}\ge0$. The sum of $r_{i,j}$ over $j$ is the difference between the values of $\|\delta_i\|^2$ at the inputs and at the outputs. By~\eqref{eq:quadout}, it is at most $\ell^2-(\ell-2\varepsilon)^2\le4\ell\varepsilon$ for $i\in\{1,3\}$ and at most $1-(1-2\varepsilon)^2\le4\varepsilon$ for $i=2$. For an affine map $F_j$, Lemma~\ref{lem:quadaffine} with $\mu=1/\sqrt\ell$ yields the inequality in~(b) with $c_j=\frac1{2\sqrt\ell}(r_{1,j}+r_{3,j})+\sqrt\ell\,r_{2,j}$. By~(a), the sum of the numbers $c_j$ over all affine maps $F_j$ is at most $\frac1{2\sqrt\ell}\cdot8\ell\varepsilon+\sqrt\ell\cdot4\varepsilon=8\sqrt\ell\,\varepsilon$.
\end{proof}

\subsection{Reduction to the Absolute Value Function}\label{app:reduction}

\begin{lemma}\label{lem:reduction}
Let $\sigma:\mathbb R^m\to\mathbb R^m$ be MaxMin or an elementwise activation function each component of which is $1$-Lipschitz and either convex or concave. For all $y_0,\dots,y_3\in\mathbb R^m$, there are matrices $U$ and $V$ with $\|U\|\le1$ and $\|V\|\le1$, a vector $v$, and an elementwise function $\psi$, each component of which is the identity or a function $t\mapsto|t-\theta|$ with $\theta\in\mathbb R$, such that
\begin{equation*}
\sigma(y_i)=V\psi(Uy_i)+v,\qquad 0\le i\le3 .
\end{equation*}
\end{lemma}

\begin{proof}
\emph{MaxMin.} The orthogonal matrix $M=\frac1{\sqrt2}\begin{pmatrix}1&1\\1&-1\end{pmatrix}$ maps a pair $(t_1,t_2)$ to $\bigl(\frac{t_1+t_2}{\sqrt2},\frac{t_1-t_2}{\sqrt2}\bigr)$. We apply the identity to the first component, the absolute value function to the second component, and the matrix $M$ to the resulting pair. The result is $\bigl(\frac{t_1+t_2+|t_1-t_2|}2,\frac{t_1+t_2-|t_1-t_2|}2\bigr)=(\max\{t_1,t_2\},\min\{t_1,t_2\})$. The matrices $U$ and $V$ consist of one block $M$ for every pair of neurons, and $v=0$.

\emph{One convex function.} Let $\varphi$ be convex and $1$-Lipschitz, and let $t_0\le t_1\le t_2\le t_3$. There are slopes $-1\le q_0\le q_1\le q_2\le1$ with $\varphi(t_{i+1})-\varphi(t_i)=q_i(t_{i+1}-t_i)$ for $0\le i\le2$. If $t_i<t_{i+1}$, the slope $q_i$ is determined by this equation, and the slopes on intervals of positive length are nondecreasing because $\varphi$ is convex. If $t_i=t_{i+1}$, every value of $q_i$ satisfies the equation, and we choose the slope of the nearest interval of positive length on the left or, if there is none, on the right. If all four points are equal, we choose $q_0=q_1=q_2=0$. Let $p_1=\frac{q_1-q_0}2\ge0$, $p_2=\frac{q_2-q_1}2\ge0$, and $q=\frac{q_0+q_2}2$. The function $p_1|t-t_1|+p_2|t-t_2|+qt$ has the slopes $q_0$, $q_1$, and $q_2$ on $(-\infty,t_1]$, $[t_1,t_2]$, and $[t_2,\infty)$. It therefore differs from $\varphi$ by the same constant at all four points. Moreover,
\begin{equation*}
p_1+p_2+|q|=\frac{q_2-q_0}2+\frac{|q_0+q_2|}2=\max\{q_2,-q_0\}\le1 .
\end{equation*}

\emph{Elementwise activation functions.} We consider neuron $j$ with function $\varphi$ and apply the previous step to the $j$th components of $y_0,\dots,y_3$ in nondecreasing order, which are denoted by $t_0\le\dots\le t_3$. If $\varphi$ is concave, we apply the previous step to $-\varphi$. At these four numbers, $\varphi(t)$ is equal to
\begin{equation*}
\pm\sqrt{p_1}\,\bigl|\sqrt{p_1}\,t-\sqrt{p_1}\,t_1\bigr|\pm\sqrt{p_2}\,\bigl|\sqrt{p_2}\,t-\sqrt{p_2}\,t_2\bigr|\pm\sqrt{|q|}\cdot\sqrt{|q|}\,t
\end{equation*}
plus a constant, where the signs do not depend on $t$. Without the constant, this expression is the composition of three maps. The first is the linear map $t\mapsto(\sqrt{p_1}\,t,\sqrt{p_2}\,t,\sqrt{|q|}\,t)$, the second is an elementwise function whose components are two functions of the form $|\cdot-\theta|$ and the identity, and the third is the linear map given by a row vector with the entries $\pm\sqrt{p_1}$, $\pm\sqrt{p_2}$, and $\pm\sqrt{|q|}$. Both linear maps have norm $\sqrt{p_1+p_2+|q|}\le1$. The matrices $U$ and $V$ consist of these blocks for all neurons, so that $\|U\|\le1$ and $\|V\|\le1$.
\end{proof}

\subsection{Lower Bound for MaxMin and for Convex or Concave Activation Functions}\label{app:maxminlower}

We first consider a single component of an elementwise function as in Lemma~\ref{lem:reduction}.

\begin{lemma}[One neuron]\label{lem:foldneuron}
Let $\psi$ be the identity or $\psi(t)=|t-\theta|$, and let $t_0,\dots,t_3\in\mathbb R$. Let $\delta_i=t_i-t_{i-1}$, $\delta_i'=\psi(t_i)-\psi(t_{i-1})$, and $D=(\delta_1+\delta_3)\delta_2-(\delta_1'+\delta_3')\delta_2'$. Then
\begin{equation}\label{eq:foldneuron}
D\le\bigl(|\delta_3-\delta_1|+|\delta_3'-\delta_1'|\bigr)\,|\delta_2| .
\end{equation}
If $D>0$, then $\delta_1\delta_2>0$ or $\delta_3\delta_2>0$.
\end{lemma}

\begin{proof}
If $\psi$ is the identity, then $D=0$. Let $\psi(t)=|t-\theta|$. A translation of all points allows us to assume $\theta=0$. The statement does not change if $t_i$ is replaced by $-t_i$ for all $i$. We can therefore assume that $t_1,t_2\ge0$ or $t_1<0<t_2$. Let $\Delta=\delta_3-\delta_1$ and $\Delta'=\delta_3'-\delta_1'$. We write $t^+=\max\{t,0\}$ and $t^-=\max\{-t,0\}$, so that $|t|=t+2t^-$.

\emph{Case 1: $t_1,t_2\ge0$.} Then $\delta_2'=\delta_2$, $\delta_1'=\delta_1-2t_0^-$, and $\delta_3'=\delta_3+2t_3^-$. Therefore, $D=2(t_0^--t_3^-)\delta_2$ and $\Delta'-\Delta=2(t_0^-+t_3^-)$, which yields $|D|\le(\Delta'-\Delta)|\delta_2|$. Suppose that $D>0$. If $\delta_2>0$, then $t_0^->0$, so that $t_0<0\le t_1$ and $\delta_1>0$. If $\delta_2<0$, then $t_3^->0$, so that $t_3<0\le t_2$ and $\delta_3<0$.

\emph{Case 2: $t_1<0<t_2$.} Then $\delta_2=t_2+|t_1|>0$ and $\delta_2'=t_2-|t_1|$, so that
\begin{equation*}
D=t_2\bigl((\delta_1-\delta_1')+(\delta_3-\delta_3')\bigr)+|t_1|\bigl((\delta_1+\delta_1')+(\delta_3+\delta_3')\bigr).
\end{equation*}
From $\delta_1=t_1-t_0$, $\delta_1'=|t_1|-|t_0|$, $\delta_3=t_3-t_2$, and $\delta_3'=|t_3|-t_2$, we obtain
\begin{equation*}
\delta_1-\delta_1'=2(t_0^--|t_1|)\le2\delta_1^+,\quad
\delta_3-\delta_3'=-2t_3^-\le0,\quad
\delta_1+\delta_1'=-t_0-|t_0|\le0,\quad
\delta_3+\delta_3'=2(t_3^+-t_2)\le2\delta_3^+ .
\end{equation*}
The first inequality is an equality if $t_0<0$ and $\delta_1\ge0$, and its left-hand side is negative otherwise. The last inequality holds because $t_3^+-t_2$ is equal to $\delta_3$ if $t_3\ge0$ and negative otherwise. It follows that $D\le2t_2\delta_1^++2|t_1|\delta_3^+\le2\max\{\delta_1^+,\delta_3^+\}\,\delta_2$. In particular, $D>0$ implies $\delta_1>0$ or $\delta_3>0$. It remains to show that $2\max\{\delta_1^+,\delta_3^+\}\le|\Delta|+|\Delta'|$. If $\delta_1>0$, then $t_0<t_1<0$, so that $\delta_1'=-\delta_1$ and $\Delta'-\Delta=(\delta_3'-\delta_3)+2\delta_1\ge2\delta_1$. If $\delta_3>0$, then $t_3>t_2>0$, so that $\delta_3'=\delta_3$ and $\Delta'+\Delta=2\delta_3-(\delta_1+\delta_1')\ge2\delta_3$.
\end{proof}

\begin{lemma}[One layer]\label{lem:foldlayer}
Let $\ell\ge4$ and $0<\varepsilon\le\frac14$, and let $\psi$ be an elementwise function as in Lemma~\ref{lem:reduction}. For four points $y$, let
\begin{equation*}
u(y)=2+\frac{\Gamma(y)}\ell+4\varepsilon,\qquad\text{and let}\qquad q=1-\sqrt{\frac2\ell}-\frac1\ell .
\end{equation*}
Then $0<q\le1$. If $y$ and $z=\psi(y)$ are admissible, then $u(z)\ge q^2u(y)$.
\end{lemma}

\begin{proof}
The inequality $q>0$ follows from $\ell\ge4$. Let $\delta_i=\delta_i(y)$, $\Delta(y)=\delta_3(y)-\delta_1(y)$, and $p=\delta_2+\frac1{2\ell}(\delta_1+\delta_3)$. For component $j$, let $D_j$ be the quantity $D$ of Lemma~\ref{lem:foldneuron}, so that $\Gamma(y)-\Gamma(z)=\sum_jD_j$. We show for every $j$ that
\begin{equation}\label{eq:foldcomponent}
D_j\le\bigl(|\Delta(y)_j|+|\Delta(z)_j|\bigr)\Bigl(|p_j|+\frac{|\Delta(y)_j|}{2\ell}\Bigr).
\end{equation}
If $D_j\le0$, this inequality holds because its right-hand side is nonnegative. If $D_j>0$, Lemma~\ref{lem:foldneuron} shows that $\delta_{2,j}$ has the same sign as $\delta_{1,j}$ or as $\delta_{3,j}$. In the first case, $|\delta_{2,j}|\le|\delta_{2,j}+\delta_{1,j}/\ell|=|p_j-\Delta(y)_j/(2\ell)|$. In the second case, $|\delta_{2,j}|\le|\delta_{2,j}+\delta_{3,j}/\ell|=|p_j+\Delta(y)_j/(2\ell)|$. In both cases, \eqref{eq:foldcomponent} follows from~\eqref{eq:foldneuron}. By the Cauchy--Schwarz inequality and the triangle inequality,
\begin{equation}\label{eq:foldsum}
\Gamma(y)-\Gamma(z)\le\bigl(\|\Delta(y)\|+\|\Delta(z)\|\bigr)\Bigl(\|p\|+\frac{\|\Delta(y)\|}{2\ell}\Bigr).
\end{equation}

We now bound the right-hand side in terms of $u(y)$ and $u(z)$. Since $|\Gamma(y)|\le2\ell$ and $|\Gamma(z)|\le2\ell$, both $u(y)$ and $u(z)$ are positive. Since $y$ is admissible,
\begin{equation*}
\|p\|^2=\|\delta_2\|^2+\frac{\Gamma(y)}\ell+\frac{\|\delta_1+\delta_3\|^2}{4\ell^2}\le2+\frac{\Gamma(y)}\ell\le u(y).
\end{equation*}
We have $2\ell-1-2\varepsilon\ge0$, so that Lemma~\ref{lem:opening} yields $\|\Delta(y)\|^2\le2\ell\,u(y)$ and $\|\Delta(z)\|^2\le2\ell\,u(z)$. Inserting these bounds into~\eqref{eq:foldsum} yields
\begin{equation*}
\ell\,\bigl(u(y)-u(z)\bigr)\le\sqrt{2\ell}\,\bigl(\sqrt{u(y)}+\sqrt{u(z)}\bigr)\Bigl(1+\frac1{\sqrt{2\ell}}\Bigr)\sqrt{u(y)} .
\end{equation*}
Division by $\ell\bigl(\sqrt{u(y)}+\sqrt{u(z)}\bigr)$ yields $\sqrt{u(y)}-\sqrt{u(z)}\le\bigl(\sqrt{2/\ell}+1/\ell\bigr)\sqrt{u(y)}$, that is, $\sqrt{u(z)}\ge q\sqrt{u(y)}$.
\end{proof}

\begin{proof}[Proof of Theorem~\ref{thm:maxminexplicit}(a)]
Here, $\ell\ge4$ and $\varepsilon\le\frac14$. Let $f$ be a network as in the theorem, and let $u$ and $q$ be as in Lemma~\ref{lem:foldlayer}. By Lemma~\ref{lem:reduction}, every hidden layer acts on the images of the four inputs as the composition of an affine map, an elementwise function $\psi$, and a second affine map. On the four inputs, $f$ is therefore the composition of affine maps and $L$ functions $\psi$. All of these maps are $1$-Lipschitz, so that the images of the four inputs before and after every map are admissible by Section~\ref{app:fourpoints}.

\emph{All layers.} For the four inputs, $u=4+4\varepsilon\ge4$. Every function $\psi$ multiplies $u$ by at least $q^2$ by Lemma~\ref{lem:foldlayer}. By Lemma~\ref{lem:decrease}(b), every affine map $F_j$ decreases $u$ by at most $c_j/\ell$, and the sum of the numbers $c_j/\ell$ is at most $8\varepsilon/\sqrt\ell$. Since $q^2\le1$ and $c_j\ge0$, induction over the maps shows that the outputs $o$ satisfy $u(o)\ge4q^{2L}-8\varepsilon/\sqrt\ell$.

\emph{Outputs.} By~\eqref{eq:quadout}, $\Gamma(o)\le-2(\ell-2\varepsilon)(1-2\varepsilon)$, so that
\begin{equation}\label{eq:foldoutput}
u(o)\le2-2\Bigl(1-\frac{2\varepsilon}\ell\Bigr)(1-2\varepsilon)+4\varepsilon\le4\varepsilon\Bigl(2+\frac1\ell\Bigr)\le9\varepsilon .
\end{equation}
Therefore, $4q^{2L}\le4\varepsilon\bigl(2+\frac1\ell\bigr)+8\varepsilon/\sqrt\ell$, and division by $4$ yields~\eqref{eq:maxminpower}. Since $\ell\ge4$, the right-hand side of~\eqref{eq:maxminpower} is at most $\frac{13}4\varepsilon\le4\varepsilon$, so that
\begin{equation}\label{eq:foldpower}
q^L\le2\sqrt\varepsilon .
\end{equation}

\emph{Depth.} Let $\bar q=1-q=\sqrt{2/\ell}+1/\ell$. Then $\ln\frac1q\le\frac1q-1=\frac{\bar q}{1-\bar q}$, and~\eqref{eq:foldpower} yields $L\cdot\frac{\bar q}{1-\bar q}\ge\frac12\ln\frac1{4\varepsilon}$. Since $\ln\frac1{4\varepsilon}\ge0$ and
\begin{equation*}
\frac{1-\bar q}{2\bar q}=\frac1{2\sqrt{2/\ell}\,\bigl(1+\frac1{\sqrt{2\ell}}\bigr)}-\frac12\ge\sqrt{\frac\ell8}\,\Bigl(1-\frac1{\sqrt{2\ell}}\Bigr)-\frac12=\sqrt{\frac\ell8}-\frac34,
\end{equation*}
this implies~\eqref{eq:maxminlower}.
\end{proof}

\subsection{Lower Bound for ReLU}\label{app:relulower}

\begin{lemma}[One neuron]\label{lem:sneuron}
Let $\varphi$ be $1$-Lipschitz, and let $\varphi$ or $-\varphi$ be nondecreasing with one of the shapes in Theorem~\ref{thm:reluexplicit}(a). For $t_0,\dots,t_3\in\mathbb R$, let $\delta_i=t_i-t_{i-1}$, $\delta_i'=\varphi(t_i)-\varphi(t_{i-1})$, and $r_i=\delta_i^2-\delta_i'^2\ge0$. Then
\begin{equation*}
(\delta_1+\delta_3)\delta_2-(\delta_1'+\delta_3')\delta_2'\le2|\delta_2|\bigl(\sqrt{r_1}+\sqrt{r_3}\bigr)+\sqrt{r_2}\,|\delta_3-\delta_1| .
\end{equation*}
\end{lemma}

\begin{proof}
Replacing $\varphi$ by $-\varphi$ does not change the products $\delta_i'\delta_j'$. We can therefore assume that $\varphi$ is nondecreasing. Then there are $m_i\in[0,1]$ with $\delta_i'=m_i\delta_i$, where $m_i=1$ if $\delta_i=0$. Let $g_i=\sqrt{1-m_i^2}$, so that $\sqrt{r_i}=g_i|\delta_i|$. With $X=\delta_1\delta_2$ and $Z=\delta_3\delta_2$, the claim is
\begin{equation}\label{eq:slopes3}
(1-m_1m_2)X+(1-m_2m_3)Z\le2g_1|X|+2g_3|Z|+g_2|Z-X| .
\end{equation}
For $m\in[0,1]$ and $g=\sqrt{1-m^2}$, we use the inequalities
\begin{equation}\label{eq:slopeineq}
1-m\le g,\qquad 2-m(1+m)\le2g .
\end{equation}
The first inequality follows from $(1-m)^2\le(1-m)(1+m)$. With $\tau=1-m$, the second inequality is $\tau(3-\tau)\le2\sqrt{\tau(2-\tau)}$. It holds because $4(2-\tau)-\tau(3-\tau)^2=(1-\tau)(\tau^2-5\tau+8)\ge0$.

\emph{Case 1: $X\le0$ and $Z\le0$.} The left-hand side of~\eqref{eq:slopes3} is not positive.

\emph{Case 2: $X\le0<Z$ or $Z\le0<X$.} By symmetry, we may assume that $X\le0<Z$. Then $Z\le|Z-X|$ and $1-m_2m_3\le(1-m_2)+(1-m_3)\le g_2+g_3$. The left-hand side of~\eqref{eq:slopes3} is therefore at most $(1-m_2m_3)Z\le g_2|Z-X|+g_3Z$.

\emph{Case 3: $X>0$ and $Z>0$.} The three differences $\delta_1,\delta_2,\delta_3$ have the same sign, so that $t_0,\dots,t_3$ is a strictly monotone sequence, and $m_1$, $m_2$, and $m_3$ are the average slopes of $\varphi$ on three adjacent intervals. We show that $m_2\ge\min\{m_1,m_3\}$. Let $J$ denote the middle interval. If $\varphi$ is convex on an interval that contains $J$ and the interval to the left of $J$, then $m_2$ is at least the average slope on the left interval. If $\varphi$ is concave on an interval that contains $J$ and the interval to the right of $J$, then $m_2$ is at least the average slope on the right interval. For the third shape with the point $\theta$, one of these two statements applies if $\theta$ is not in the interior of $J$. If $\theta$ is in the interior of $J$, the average slope on the part of $J$ to the left of $\theta$ is at least that on the left interval, and the average slope on the part of $J$ to the right of $\theta$ is at least that on the right interval. Since $m_2$ is a convex combination of the average slopes on the two parts of $J$, we obtain $m_2\ge\min\{m_1,m_3\}$.

By symmetry, we may assume that $m_1\le m_2$. Since $Z\le X+|Z-X|$ and $1-m_2m_3\le(1-m_2)+(1-m_3)$, we obtain
\begin{equation*}
(1-m_2m_3)Z\le(1-m_2)X+(1-m_2)|Z-X|+(1-m_3)Z\le(1-m_2)X+g_2|Z-X|+g_3Z .
\end{equation*}
Moreover, $(1-m_1m_2)X+(1-m_2)X=(2-m_2(1+m_1))X\le(2-m_1(1+m_1))X\le2g_1X$ by~\eqref{eq:slopeineq}. The sum of these inequalities implies~\eqref{eq:slopes3}.
\end{proof}

\begin{proof}[Proof of Theorem~\ref{thm:reluexplicit}(a)]
Here, $\ell\ge1$ and $\varepsilon\le\frac18$, so that $2\ell-1-2\varepsilon\ge0$, as required in Lemma~\ref{lem:opening}. On the four inputs, $f$ is the composition of $L+1$ affine maps and $L$ activation functions. Let $\hat y^{(k)}$ be the images of the four inputs before the activation function of hidden layer $k$, and let $\hat z^{(k)}$ be the images after it. All of these images are admissible. For $1\le i\le3$, let $\hat r_{i,k}=\|\delta_i(\hat y^{(k)})\|^2-\|\delta_i(\hat z^{(k)})\|^2$. These are the numbers in Lemma~\ref{lem:decrease} that correspond to the activation functions. By this lemma, in which all numbers are nonnegative, the sum of $\hat r_{i,k}$ over $k$ is at most $4\ell\varepsilon$ for $i\in\{1,3\}$ and at most $4\varepsilon$ for $i=2$.

\emph{Activation functions.} We sum the inequality of Lemma~\ref{lem:sneuron} over the neurons of hidden layer $k$ and apply the Cauchy--Schwarz inequality to the sums over the neurons. Since $\|\delta_2(\hat y^{(k)})\|\le1$, this yields
\begin{equation*}
\Gamma(\hat y^{(k)})-\Gamma(\hat z^{(k)})\le2\bigl(\sqrt{\hat r_{1,k}}+\sqrt{\hat r_{3,k}}\bigr)+\sqrt{\hat r_{2,k}}\;\|\delta_3(\hat y^{(k)})-\delta_1(\hat y^{(k)})\| .
\end{equation*}
By Lemma~\ref{lem:opening} and $\Gamma\le2\ell$, the last norm is at most $\sqrt{8\ell+8\ell\varepsilon}\le3\sqrt\ell$. We insert this bound into the previous inequality, sum over $k$, and use $\sum_{k=1}^L\sqrt{\hat r_{i,k}}\le\bigl(L\sum_{k=1}^L\hat r_{i,k}\bigr)^{1/2}$. The total decrease of $\Gamma$ in the activation functions is therefore at most
\begin{equation*}
2\cdot2\sqrt{4L\ell\varepsilon}+3\sqrt\ell\cdot\sqrt{4L\varepsilon}=14\sqrt{L\ell\varepsilon}.
\end{equation*}

\emph{Affine maps.} By Lemma~\ref{lem:decrease}(b), the total decrease of $\Gamma$ in the affine maps is at most $8\sqrt\ell\,\varepsilon$.

\emph{Depth.} At the input, $\Gamma=2\ell$, and at the output, $\Gamma\le-2(\ell-2\varepsilon)(1-2\varepsilon)\le-2\ell+4\varepsilon+4\ell\varepsilon$. Hence,
\begin{equation*}
14\sqrt{L\ell\varepsilon}\ge4\ell-4\varepsilon-4\ell\varepsilon-8\sqrt\ell\,\varepsilon\ge4\ell\,(1-4\varepsilon),
\end{equation*}
where we used $1\le\sqrt\ell\le\ell$. Since $\varepsilon\le\frac18$, the right-hand side is positive, and squaring yields $196L\ell\varepsilon\ge16\ell^2(1-4\varepsilon)^2$. This is the first inequality in~\eqref{eq:relulower}. The second inequality holds because $1-4\varepsilon\ge\frac12$.
\end{proof}

\subsection{Lower Bound for Different Activation Functions in One Network}\label{app:mixed}

\begin{proof}[Proof of Proposition~\ref{prop:mixed}]
Here, $\ell\ge4$, and $q$ is the number from Lemma~\ref{lem:foldlayer}, so that $0<q\le1$. Since the right-hand side of~\eqref{eq:mixed} is less than $\frac14$, we can assume that the left-hand side is less than $\frac14$. It suffices to show that $q^{4L}\le10L\varepsilon$ for every $\varepsilon\in(0,\frac14]$ such that $f$ approximates $\mathcal N$ on $[-R,R]$ with error at most $\varepsilon$, since $\varepsilon$ can be chosen arbitrarily close to the left-hand side. The proof extends that of Theorem~\ref{thm:maxminexplicit}(a). Every activation function $\sigma_k$ is the composition of two elementwise functions. The first function applies $\varphi_{k,i}$ to the neurons for which $\varphi_{k,i}$ is convex or concave, and it applies the identity to all other neurons. The second function applies $\varphi_{k,i}$ to the remaining neurons, for which $\varphi_{k,i}$ is monotone, and the identity to all other neurons. Since the identity is convex, the first function applies a convex or concave function to every neuron. By Lemma~\ref{lem:reduction}, the first function acts on the images of the four inputs as the composition of an affine map, an elementwise function $\psi$, and a second affine map. Hence, on the four inputs, $f$ is the composition of affine maps, $L$ functions $\psi$, and $L$ elementwise monotone functions. All of these maps are $1$-Lipschitz, so that the images of the four inputs before and after each map are admissible. Let $u$ be as in Lemma~\ref{lem:foldlayer}.

\emph{Monotone functions.} Let $z$ be the images of $y$ under one of the $L$ elementwise monotone functions, and let $r_i=\|\delta_i(y)\|^2-\|\delta_i(z)\|^2\ge0$. We first consider a single neuron. Let $\delta_i$ and $\delta_i'$ be the components of $\delta_i(y)$ and $\delta_i(z)$ that correspond to this neuron. Since its function is $1$-Lipschitz and either nondecreasing or nonincreasing, there are numbers $m_i\in[0,1]$ and a common sign $\omega\in\{1,-1\}$ with $\delta_i'=\omega m_i\delta_i$ for $1\le i\le3$. With $g_i=\sqrt{1-m_i^2}$, \eqref{eq:slopeineq} yields $1-m_im_2\le(1-m_i)+(1-m_2)\le g_i+g_2$ for $i\in\{1,3\}$, and therefore
\begin{equation*}
\delta_i\delta_2-\delta_i'\delta_2'\le g_i|\delta_i||\delta_2|+g_2|\delta_2||\delta_i| .
\end{equation*}
We sum these inequalities over $i\in\{1,3\}$ and over the neurons. For fixed $i$, the sum of $g_i^2\delta_i^2=\delta_i^2-\delta_i'^2$ over the neurons is $r_i$. Since $\|\delta_2(y)\|\le1$, $\|\delta_1(y)\|\le\ell$, and $\|\delta_3(y)\|\le\ell$, the Cauchy--Schwarz inequality yields $\Gamma(y)-\Gamma(z)\le\sqrt{r_1}+\sqrt{r_3}+2\ell\sqrt{r_2}$. By Lemma~\ref{lem:decrease}(a), in which all numbers are nonnegative, the sums of $r_1$, $r_3$, and $r_2$ over the $L$ monotone functions are at most $4\ell\varepsilon$, $4\ell\varepsilon$, and $4\varepsilon$, respectively. By the Cauchy--Schwarz inequality, the sum of the upper bounds $\sqrt{r_1}+\sqrt{r_3}+2\ell\sqrt{r_2}$ over the $L$ monotone functions is therefore at most $4\sqrt{L\ell\varepsilon}+4\ell\sqrt{L\varepsilon}\le6\ell\sqrt{L\varepsilon}$, where we used $\sqrt\ell\le\frac\ell2$.

\emph{Conclusion.} The functions $\psi$ and the affine maps are treated as in the proof of Theorem~\ref{thm:maxminexplicit}(a). In addition, each of the $L$ monotone functions decreases $u=2+\Gamma/\ell+4\varepsilon$ by at most $(\sqrt{r_1}+\sqrt{r_3}+2\ell\sqrt{r_2})/\ell$, and the sum of these bounds is at most $6\sqrt{L\varepsilon}$. The induction from the proof of Theorem~\ref{thm:maxminexplicit}(a) therefore shows that the outputs $o$ satisfy $u(o)\ge4q^{2L}-8\varepsilon/\sqrt\ell-6\sqrt{L\varepsilon}\ge4q^{2L}-4\varepsilon-6\sqrt{L\varepsilon}$, and $u(o)\le9\varepsilon$ holds by~\eqref{eq:foldoutput}. Since $\varepsilon\le\frac12\sqrt\varepsilon\le\frac12\sqrt{L\varepsilon}$, we obtain $4q^{2L}\le13\varepsilon+6\sqrt{L\varepsilon}\le12.5\sqrt{L\varepsilon}$. Squaring yields $q^{4L}\le\frac{12.5^2}{16}L\varepsilon\le10L\varepsilon$.
\end{proof}

\subsection{Threshold for Exact Representation}\label{app:fixed}

The following lemma considers four points before and after one map. For four points $y$, let
\begin{equation}\label{eq:defh}
H(y)=\|\delta_1(y)+\ell\,\delta_2(y)\|^2+\|\delta_3(y)+\ell\,\delta_2(y)\|^2 .
\end{equation}
For the values of $\mathcal N$ at the four inputs, $\delta_1=\delta_3=\ell$ and $\delta_2=-1$, so that $H=0$. For the four inputs themselves, $H=8\ell^2$.

\begin{lemma}\label{lem:fixedstep}
Let $\ell>1$, and let $K$ be the number in~\eqref{eq:fixedconstant}. Let $z$ be the images of $y$ under an affine map whose matrix has norm at most $1$, or under an elementwise function each component of which is a monotone $1$-Lipschitz function or a function $t\mapsto|t-\theta|$ with $\theta\in\mathbb R$. Let $r_i=\|\delta_i(y)\|^2-\|\delta_i(z)\|^2$ for $1\le i\le3$ and $r=r_1+r_2+r_3$. Then $r_i\ge0$ and
\begin{equation*}
H(y)\le K\,\bigl(H(z)+r\bigr).
\end{equation*}
\end{lemma}

\begin{proof}
Since the maps are $1$-Lipschitz, $r_i\ge0$. We write $\delta_i=\delta_i(y)$ and $\delta_i'=\delta_i(z)$. Let $k_0=2\ell+\frac{3\ell}{\ell-1}$, so that $K=2k_0^2\ge8\ell^2$.

\emph{Affine maps.} Let $W$ be the matrix of the affine map. The matrix $I-W^\top W$ is positive semidefinite, so that $|v|_*=\langle v,(I-W^\top W)v\rangle^{1/2}$ is a seminorm with $|\delta_i|_*^2=r_i$. Therefore,
\begin{equation*}
H(y)-H(z)=|\delta_1+\ell\delta_2|_*^2+|\delta_3+\ell\delta_2|_*^2\le2(r_1+r_3)+4\ell^2r_2\le Kr .
\end{equation*}

\emph{Elementwise functions.} Since $H(y)$, $H(z)$, and $r_i$ are sums over the components, and since every component of $r_i$ is nonnegative, it suffices to consider one component. We therefore assume that $y_i$ and $z_i$ are real numbers. Let $a=\sqrt{H(z)}$ and $b=\sqrt r$. We show that
\begin{equation}\label{eq:fixedonecomponent}
\sqrt{H(y)}\le k_0(a+b) ,
\end{equation}
which yields the claim because $(a+b)^2\le2(a^2+b^2)$. By the triangle inequality in $\mathbb R^2$, for all real numbers $\alpha_1,\alpha_2,\alpha_3$,
\begin{equation}\label{eq:fixedtriangle}
\bigl((\alpha_1+\ell\alpha_2)^2+(\alpha_3+\ell\alpha_2)^2\bigr)^{1/2}\le(\alpha_1^2+\alpha_3^2)^{1/2}+\sqrt2\,\ell|\alpha_2| .
\end{equation}

\emph{Monotone functions.} Replacing $z$ by $-z$ does not change $H(z)$ or $r$, so that we can assume that the function is nondecreasing. Then $\delta_i\delta_i'\ge0$ and $|\delta_i'|\le|\delta_i|$, and therefore $|\delta_i-\delta_i'|=|\delta_i|-|\delta_i'|\le\sqrt{r_i}$. With $\alpha_i=\delta_i-\delta_i'$ in~\eqref{eq:fixedtriangle},
\begin{equation*}
\sqrt{H(y)}\le a+\sqrt{r_1+r_3}+\sqrt2\,\ell\sqrt{r_2}\le a+\sqrt{1+2\ell^2}\,b\le a+2\ell b .
\end{equation*}

\emph{Absolute value functions.} A translation allows us to assume that $z_i=|y_i|$. Let $\mu=\min\{z_1,z_2\}$. We first show that
\begin{equation}\label{eq:fixedmiddle}
(\ell-1)|\delta_2'|\le\mu+a .
\end{equation}
If $\delta_2'\ge0$, then $\mu=z_1$. Since $|\delta_3'+\ell\delta_2'|\le a$ and $z_3\ge0$, we have $\ell\delta_2'\le a-\delta_3'=a+z_2-z_3\le a+z_1+\delta_2'$. If $\delta_2'<0$, then $\mu=z_2$. Since $|\delta_1'+\ell\delta_2'|\le a$ and $z_0\ge0$, we have $\ell|\delta_2'|\le a+\delta_1'=a+z_1-z_0\le a+z_2+|\delta_2'|$. This proves~\eqref{eq:fixedmiddle}.

If $\mu\le b$, then $|\delta_2'|\le\frac{a+b}{\ell-1}$. Since $|\delta_i|=(\delta_i'^2+r_i)^{1/2}$, we have $(\delta_1^2+\delta_3^2)^{1/2}\le(\delta_1'^2+\delta_3'^2)^{1/2}+\sqrt{r_1+r_3}$ and $|\delta_2|\le|\delta_2'|+\sqrt{r_2}$, and~\eqref{eq:fixedtriangle} with $\alpha_1=\delta_1'+\ell\delta_2'$, $\alpha_3=\delta_3'+\ell\delta_2'$, and $\alpha_2=-\delta_2'$ yields $(\delta_1'^2+\delta_3'^2)^{1/2}\le a+\sqrt2\,\ell|\delta_2'|$. Therefore,
\begin{equation*}
\sqrt{H(y)}\le(\delta_1^2+\delta_3^2)^{1/2}+\sqrt2\,\ell|\delta_2|\le a+2\sqrt2\,\ell|\delta_2'|+\sqrt{r_1+r_3}+\sqrt2\,\ell\sqrt{r_2}\le a+\frac{3\ell}{\ell-1}(a+b)+2\ell b ,
\end{equation*}
which implies~\eqref{eq:fixedonecomponent} because $2\ell\ge1$.

If $\mu>b$, then $y_1$ and $y_2$ have the same sign, because otherwise $r_2=(z_1+z_2)^2-(z_1-z_2)^2=4z_1z_2>b^2\ge r_2$. Since $H(y)$, $z$, and $r$ do not change if $y$ is replaced by $-y$, we can assume that $y_1,y_2>0$, so that $\delta_2'=\delta_2$. If $y_0\ge0$, then $\delta_1'=\delta_1$. If $y_0<0$, then $r_1=(z_1+z_0)^2-(z_1-z_0)^2=4z_0z_1$, so that $z_0\le\frac{b^2}{4\mu}\le\frac b4$ and $|\delta_1-\delta_1'|=2z_0\le\frac b2$. The same argument yields $|\delta_3-\delta_3'|\le\frac b2$. The triangle inequality yields $\sqrt{H(y)}\le a+b$, which implies~\eqref{eq:fixedonecomponent}.
\end{proof}

\begin{proof}[Proof of Proposition~\ref{prop:fixed}]
(a) For $|x|\le\frac32$, we have $\mathcal N(x)=\bigl||x+\frac12|-1\bigr|-\frac12$, since the right-hand side is equal to $x+1$ on $[-\frac32,-\frac12]$, to $-x$ on $[-\frac12,\frac12]$, and to $x-1$ on $[\frac12,\frac32]$. This formula defines a network with two hidden layers in which every neuron applies the absolute value function, and the claim follows from Proposition~\ref{prop:residual}.

(b) Since the right-hand side of~\eqref{eq:fixed} is less than $\frac14$, we can assume that the left-hand side is less than $\frac14$. It suffices to show that $K^{2L+1}\varepsilon\ge\frac25$ for every $\varepsilon\in(0,\frac14]$ such that $f$ approximates $\mathcal N$ on $[-R,R]$ with error at most $\varepsilon$, since $\varepsilon$ can be chosen arbitrarily close to the left-hand side. We first show that every activation function $\sigma_k$ acts on the images of the four inputs as a composition of an affine map, an elementwise function as in Lemma~\ref{lem:fixedstep}, and a second affine map, where the matrices of both affine maps have norm at most $1$. For MaxMin, this statement is Lemma~\ref{lem:reduction}. If $\sigma_k$ acts elementwise, we apply the construction in the proof of Lemma~\ref{lem:reduction} to the neurons for which $\varphi_{k,i}$ is convex or concave, whereas every other neuron is preserved by both affine maps, and its function $\varphi_{k,i}$ is applied between them. The matrices of both affine maps are block diagonal. Their blocks are the matrices from the proof of Lemma~\ref{lem:reduction} and an identity matrix for the other neurons, so that their norms are at most $1$. The function between the two affine maps acts elementwise, and each of its components is monotone or has the form $t\mapsto|t-\theta|$. On the four inputs, $f$ is therefore the composition of $2L+1$ maps, namely $L$ elementwise functions as in Lemma~\ref{lem:fixedstep} and $L+1$ affine maps, since consecutive affine maps are combined into one affine map. All of these maps are $1$-Lipschitz.

Let $y^{(0)}$ be the four inputs, let $y^{(j)}$ be their images after the first $j$ maps, and let $r_{i,j}$ be the numbers in Lemma~\ref{lem:decrease}. By Lemma~\ref{lem:fixedstep}, $H(y^{(j-1)})\le K\bigl(H(y^{(j)})+r_{1,j}+r_{2,j}+r_{3,j}\bigr)$ for $1\le j\le2L+1$. Since $K\ge1$, induction and Lemma~\ref{lem:decrease}(a) yield
\begin{equation*}
8\ell^2=H(y^{(0)})\le K^{2L+1}\bigl(H(o)+(8\ell+4)\varepsilon\bigr),
\end{equation*}
where $o$ are the outputs. The values of $\mathcal N$ at the four inputs satisfy $\delta_1+\ell\delta_2=\delta_3+\ell\delta_2=0$, and the error of $f$ changes every $\delta_i$ by at most $2\varepsilon$, so that $H(o)\le8(1+\ell)^2\varepsilon^2\le2(1+\ell)^2\varepsilon$. Since $\ell\ge1$, we have $2(1+\ell)^2+8\ell+4\le20\ell^2$. Therefore, $8\ell^2\le20\ell^2K^{2L+1}\varepsilon$, which proves the claim.

(c) Let $X=\ln\frac1\varepsilon$, so that $X\ge\ln\frac92$ and $\ln R\le X$. An affine function has an error of at least $\frac12>\varepsilon$, as shown in Section~\ref{app:nstatements}, so that the depth $L$ is at least $1$.

\emph{Lower bound.} By Proposition~\ref{prop:residual}, every MaxMin network represents the same function as a network of the same depth in which every neuron applies the absolute value function or the identity. It therefore suffices to consider elementwise activation functions. Let $L$ be the depth of a network with an error of at most $\varepsilon$, and let $q$ be as in Proposition~\ref{prop:mixed}. By~\eqref{eq:mixed}, $X\le4L\ln\frac1q+\ln(10L)$. With $s=1/\sqrt\ell\in(0,\frac12]$, we have $q=1-\sqrt2\,s-s^2$. Since $-\ln(1-w)/w$ is increasing in $w\in(0,1)$ and $(\sqrt2\,s+s^2)/s$ is increasing in $s$, the quotient $\ln\frac1q/s$ is at most its value at $s=\frac12$, which is less than $6.3$. Since $\ell\ge\frac89R$, it follows that $4L\ln\frac1q\le27L/\sqrt R$. Suppose that $L\le\frac1{100}\sqrt R\,X$. Then $\ln(10L)\le\ln\frac1{10}+\frac12\ln R+\ln X\le-2.3+\frac12X+\ln X$, so that $X\le0.27X+0.5X-2.3+\ln X$, that is, $0.23X+2.3\le\ln X$. This is a contradiction, because $\ln X\le0.23X-1-\ln0.23<0.23X+0.5$.

\emph{Upper bound.} Theorem~\ref{thm:maxminexplicit}(b) yields a MaxMin network whose depth is at most $\sqrt{R/8}\,(X+\ln4)+2$. Since $X\ge\ln\frac92>1.5$ and $\sqrt R>2.1$, we have $\ln4\le0.93X$ and $2\le0.64\sqrt R\,X$, so that this depth is at most $\sqrt R\,X\bigl(\frac{1.93}{\sqrt8}+0.64\bigr)<2\sqrt R\,X$. By Proposition~\ref{prop:residual}, the same upper bound holds for the class of elementwise activation functions, because the absolute value function and the identity are convex.
\end{proof}

%% file: appendix/n_function_upper.tex
\subsection{Constructions with Absolute Value Functions}\label{app:compute}

\textbf{Computed functions.} Let a class of activation functions be given. We say that $L$ hidden layers \emph{compute} a map $F$ on a set $\mathcal X$ if there are $L$ hidden layers of the form~\eqref{eq:hidden} with $\|W_1\|,\dots,\|W_L\|\le1$ and activation functions from this class, together with an affine map $y\mapsto Wy+b$ with $\|W\|\le1$, such that $Wh_L(x)+b=F(x)$ for all $x\in\mathcal X$. For $L=0$, we have $h_0(x)=x$. This definition has four consequences.
\begin{enumerate}
\item[(i)] If $L$ hidden layers compute $F$ on $\mathcal X$, and $g$ is an affine map whose matrix has spectral norm at most $1$, then $L$ hidden layers compute $g\circ F$ on $\mathcal X$.
\item[(ii)] If $L$ hidden layers compute $F$ on $\mathcal X$ and $L'$ hidden layers compute $F'$ on a set that contains $F(\mathcal X)$, then $L+L'$ hidden layers compute $F'\circ F$ on $\mathcal X$. The affine map after the first $L$ hidden layers is composed with the first affine map that is used to compute $F'$, and the product of the two matrices has spectral norm at most $1$. The widths of the hidden layers do not change.
\item[(iii)] If $L$ hidden layers compute $F$ on $\mathcal X$ and $L$ hidden layers compute $F'$ on $\mathcal X'$, then $L$ hidden layers compute $(x,x')\mapsto(F(x),F'(x'))$ on $\mathcal X\times\mathcal X'$. In the resulting construction, the matrices are block diagonal, and the widths of the corresponding hidden layers are added.
\item[(iv)] If $L$ hidden layers compute a real-valued function $F$ on $\mathcal X$, there is a network of depth $L$ that is equal to $F$ on $\mathcal X$.
\end{enumerate}
In~(iii), we assume that two activation functions from the class, applied to different neurons of one layer, together form an activation function from the class. This assumption holds for all classes in this paper.

\textbf{Parameters.} Every $x\in\mathbb R$ is the sum of
\begin{equation*}
c(x)=\max\bigl\{-\tfrac12,\min\{x,\tfrac12\}\bigr\}\qquad\text{and}\qquad a(x)=x-c(x).
\end{equation*}
By~\eqref{eq:nfunction}, $\mathcal N(x)=a(x)-c(x)$. For $x\in[-R,R]$, one of three cases applies. On the right outer segment, $c=\frac12$ and $0\le a\le\ell$. On the middle segment, $a=0$ and $|c|\le\frac12$. On the left outer segment, $c=-\frac12$ and $-\ell\le a\le0$. For numbers $A>0$, $s\ge0$, $G\in\mathbb R$, and $H\ge0$, let
\begin{equation}\label{eq:config}
P(x)=\bigl(Aa(x)+Gc(x),\;s|a(x)|,\;Hc(x)\bigr)\in\mathbb R^3 .
\end{equation}
The map $P$ is affine on each of the three segments. The outer segments are mapped to line segments with the directions $(A,\pm s,0)$, and the middle segment is mapped to a line segment with the direction $(G,0,H)$. We say that $L$ hidden layers \emph{realize} the parameters $(A,s,G,H)$ if they compute $P$ on $[-R,R]$. Since $x\mapsto(x,0,0)$ is an isometry, zero hidden layers realize $(1,0,1,0)$. The first component of $P$ is equal to $\mathcal N$ if $A=1$ and $G=-1$.

\begin{lemma}[One step]\label{lem:stage}
Let $0<k\le1$, $\nu=1-k^2$, and $L_k\ge1$. Suppose that, for every $B>0$, $L_k$ hidden layers compute the map
\begin{equation}\label{eq:module}
(v_1,v_2,v_3)\mapsto(k|v_1|,k|v_2|,v_3)
\end{equation}
on $[-B,B]^3$, and that $L$ hidden layers realize $(A,s,G,H)$. Let $\omega\ge0$ and $\kappa>0$ with $\omega^2+\kappa^2=1$, and let $\hat s=\omega A$ and $\chi=\omega G+\kappa H$. If $\chi\ge0$ and
\begin{equation}\label{eq:stagecond}
\ell\,(s-\hat s)\le\chi ,
\end{equation}
then $L+L_k$ hidden layers realize parameters $(A',k\hat s,G',H')$ with
\begin{align}
A'G'&=AG-(s+\hat s)\chi+\nu s\chi, \label{eq:stage1}\\
A'^2+(k\hat s)^2&=A^2+s^2-\nu(s^2+\hat s^2), \label{eq:stage2}\\
G'^2+H'^2&=G^2+H^2-\nu\chi^2. \label{eq:stage3}
\end{align}
\end{lemma}

\begin{proof}
Let $\tau=\omega H-\kappa G$, so that $\chi^2+\tau^2=G^2+H^2$. We write $a=a(x)$, $c=c(x)$, and $P(x)=(P_1,P_2,P_3)$.

\emph{Step 1: orthogonal map.} We apply to $P(x)$ the affine map
\begin{equation*}
v_1=\frac{\omega P_1+\kappa P_3-P_2}{\sqrt2}+\frac\chi{2\sqrt2},\qquad
v_2=\frac{\omega P_1+\kappa P_3+P_2}{\sqrt2}-\frac\chi{2\sqrt2},\qquad
v_3=-\kappa P_1+\omega P_3 ,
\end{equation*}
whose matrix is orthogonal. Inserting~\eqref{eq:config} yields $\omega P_1+\kappa P_3=\hat sa+\chi c$ and $v_3=-\kappa Aa+\tau c$.

\emph{Step 2: absolute values.} We show that, for all $x\in[-R,R]$,
\begin{equation}\label{eq:absvalues}
\sqrt2\,|v_1|=\hat s|a|-sa+\chi\bigl(c+\tfrac12\bigr),\qquad
\sqrt2\,|v_2|=\hat s|a|+sa-\chi\bigl(c-\tfrac12\bigr).
\end{equation}
On the middle segment, $a=0$, $\sqrt2v_1=\chi(c+\frac12)\ge0$, and $\sqrt2v_2=\chi(c-\frac12)\le0$. On the right outer segment, $c=\frac12$, $a\ge0$, $\sqrt2v_1=\chi-(s-\hat s)a$, and $\sqrt2v_2=(s+\hat s)a\ge0$. On the left outer segment, $c=-\frac12$, $a\le0$, $\sqrt2v_1=-(s+\hat s)|a|\le0$, and $\sqrt2v_2=(s-\hat s)|a|-\chi$. Since $|a|\le\ell$ and $\chi\ge0$, \eqref{eq:stagecond} implies $(s-\hat s)|a|\le\chi$. Hence, $v_1\ge0$ on the right outer segment and $v_2\le0$ on the left outer segment. In all cases, \eqref{eq:absvalues} follows.

\emph{Step 3: hidden layers.} As functions of $x\in[-R,R]$, $v_1$, $v_2$, and $v_3$ are bounded. By assumption and~(ii), $L+L_k$ hidden layers compute $(k|v_1|,k|v_2|,v_3)$ on $[-R,R]$. We apply the orthogonal map that sends this vector to
\begin{equation*}
\Bigl(\frac k{\sqrt2}\bigl(|v_2|-|v_1|\bigr),\;\frac k{\sqrt2}\bigl(|v_1|+|v_2|\bigr),\;v_3\Bigr)
=\Bigl(k(sa-\chi c),\;k\hat s|a|+\frac{k\chi}2,\;-\kappa Aa+\tau c\Bigr)
\end{equation*}
and subtract the constant $\frac{k\chi}2$ from the second component.

\emph{Step 4: orthogonal map.} In the plane of the first and the third component, the coefficient vector of $a$ is $(ks,-\kappa A)$, and the coefficient vector of $c$ is $(-k\chi,\tau)$. The first vector is not zero because $\kappa A>0$. An orthogonal map of this plane sends the first vector to $(A',0)$ with $A'>0$ and the second vector to $(G',H')$ with $H'\ge0$. The result is $P$ with the parameters $(A',k\hat s,G',H')$. Orthogonal maps preserve norms and inner products, so that
\begin{equation*}
A'^2=k^2s^2+\kappa^2A^2,\qquad G'^2+H'^2=k^2\chi^2+\tau^2,\qquad A'G'=-k^2s\chi-\kappa A\tau .
\end{equation*}
The first equation and $\omega^2+\kappa^2=1$ yield $A'^2+k^2\hat s^2=(1-\nu)s^2+\kappa^2A^2+(1-\nu)\omega^2A^2=s^2+A^2-\nu(s^2+\hat s^2)$. The second equation yields~\eqref{eq:stage3}. Since $\kappa A\tau=\omega A\cdot\kappa H-\kappa^2AG=\hat s(\chi-\omega G)-\kappa^2AG=\hat s\chi-AG$, the third equation yields~\eqref{eq:stage1}.
\end{proof}

\textbf{Steps with equality in~\eqref{eq:stagecond}.} Let $r=1/\sqrt\ell$. For parameters $(A,s,G,H)$, we write $s=r\xi$ with $\xi\ge0$ and define
\begin{equation}\label{eq:alphabeta}
\alpha^2=A^2+s^2,\qquad\beta^2=G^2+H^2,\qquad\mu=\xi^2-AG .
\end{equation}
The numbers $\alpha$ and $\beta$ are the factors by which the map $P$ changes the lengths of the outer segments and of the middle segment, respectively. For the initial parameters $(1,0,1,0)$, which are realized by zero hidden layers, $\alpha=\beta=1$. By~\eqref{eq:stage2} and~\eqref{eq:stage3}, $\alpha$ and $\beta$ do not increase in any step of Lemma~\ref{lem:stage}. All parameters that are obtained from the initial parameters by such steps therefore satisfy $\alpha\le1$ and $\beta\le1$, and hence $A\le1$ and $|G|\le1$. Moreover, \eqref{eq:alphabeta} yields
\begin{equation}\label{eq:AHgeneral}
(AH)^2=A^2\beta^2-(AG)^2 .
\end{equation}

\begin{lemma}[Steps with equality]\label{lem:equality}
Let $k$, $\nu$, and $L_k$ be as in Lemma~\ref{lem:stage}, and suppose that $L$ hidden layers realize the parameters $(A,r\xi,G,H)$ with $r\xi<A$ and $rH\le\xi$. For $t\in[0,\xi]$, let $\omega=rt/A$, $\kappa=\sqrt{1-\omega^2}$, and $\chi(t)=\omega G+\kappa H$, and suppose that $\chi(t)\ge0$ for all $t\in[0,\xi]$. Then there is a number $t\in[0,\xi]$ with $\xi-t=r\chi$ for $\chi=\chi(t)$, such that $L+L_k$ hidden layers realize parameters $(A',r\xi',G',H')$ with $\xi'=kt$ and
\begin{align}
\mu'&=\mu-\nu\,(\xi^2+t^2-\xi t), & \alpha'^2&=\alpha^2-\nu r^2(\xi^2+t^2), \label{eq:relustep1}\\
\beta'^2&=\beta^2-\nu\chi^2, & A'G'&=AG-r\chi\,(\xi+t-\nu\xi). \label{eq:relustep2}
\end{align}
\end{lemma}

\begin{proof}
The function $\Phi(t)=\xi-t-r\chi(t)$ is continuous on $[0,\xi]$ with $\Phi(0)=\xi-rH\ge0$ and $\Phi(\xi)=-r\chi(\xi)\le0$. By the intermediate value theorem, there is a number $t$ with $\Phi(t)=0$. We apply Lemma~\ref{lem:stage} with the values of $\omega$ and $\kappa$ that correspond to this $t$. We have $\hat s=\omega A=rt$, $\kappa>0$ because $rt\le r\xi<A$, and $\ell(s-\hat s)=\ell r(\xi-t)=\ell r^2\chi=\chi$, so that~\eqref{eq:stagecond} holds. The formulas for $\alpha'^2$, $\beta'^2$, and $A'G'$ are~\eqref{eq:stage2}, \eqref{eq:stage3}, and~\eqref{eq:stage1}. Since $r\chi=\xi-t$, we have $r\chi(\xi+t)=\xi^2-t^2$ and
\begin{equation*}
\mu'=k^2t^2-A'G'=(1-\nu)t^2-AG+\xi^2-t^2-\nu\xi(\xi-t)=\mu-\nu\,(\xi^2+t^2-\xi t). \qedhere
\end{equation*}
\end{proof}

\subsection{Upper Bound for MaxMin}\label{app:maxminupper}

We use Lemma~\ref{lem:stage} with $k=1$ and $\nu=0$.

\begin{lemma}\label{lem:maxminmodule}
One hidden layer of six neurons with MaxMin computes $(v_1,v_2,v_3)\mapsto(|v_1|,|v_2|,v_3)$ on $\mathbb R^3$. One hidden layer of three neurons that apply the absolute value function, the absolute value function, and the identity also computes this map.
\end{lemma}

\begin{proof}
The second statement holds with identity matrices as weight matrices and zero biases. For MaxMin, we map $(v_1,v_2,v_3)$ to the three pairs $\frac1{\sqrt2}(v_1,-v_1)$, $\frac1{\sqrt2}(v_2,-v_2)$, and $\frac1{\sqrt2}(v_3,v_3)$. This linear map is an isometry. MaxMin maps the pairs to $\frac1{\sqrt2}(|v_1|,-|v_1|)$, $\frac1{\sqrt2}(|v_2|,-|v_2|)$, and $\frac1{\sqrt2}(v_3,v_3)$. The linear map that sends each of the first two pairs to $\frac1{\sqrt2}$ times the difference between its first and its second entry, and the third pair to $\frac1{\sqrt2}$ times the sum of its entries, is given by a matrix with orthonormal rows and yields $(|v_1|,|v_2|,v_3)$.
\end{proof}

For $\ell>1$, we have $0<r<1$. We consider parameters $(A,s,G,H)$ for which there is a number $\xi>0$ with
\begin{equation}\label{eq:curve}
s=r\xi,\qquad AG=\xi^2-1,\qquad A^2+s^2=1,\qquad G^2+H^2=1 .
\end{equation}
For these parameters, $\mu=\alpha=\beta=1$ in~\eqref{eq:alphabeta}. Let $\gamma=\sqrt{2-r^2}$, and let $\vartheta>0$ be the number with $\cosh\vartheta=1/(1-r^2)$.

\begin{lemma}[Steps for MaxMin]\label{lem:tight}
Let $\ell>1$ and $u\ge0$. Suppose that $L$ hidden layers realize parameters that satisfy~\eqref{eq:curve} with $\xi=\gamma/\cosh u$ and that one hidden layer computes the map~\eqref{eq:module} with $k=1$ on $[-B,B]^3$ for every $B>0$. Then $L+1$ hidden layers realize parameters that satisfy~\eqref{eq:curve} with $\gamma/\cosh(u+\vartheta)$ in place of $\xi$.
\end{lemma}

\begin{proof}
Let $\lambda=\cosh\vartheta$, $p=\cosh u\ge1$, $q=\cosh(u+\vartheta)\ge\lambda$, and $t=\gamma/q$. Since $\lambda>1$ and $q>p$, we have $0<t<\xi$. The addition theorem yields $q-\lambda p=\sinh\vartheta\sinh u$, and squaring this equation yields
\begin{equation}\label{eq:addition}
p^2+q^2+\lambda^2-1=2\lambda pq .
\end{equation}
The definitions of $\lambda$ and $\gamma$ imply $r^2=1-\frac1\lambda$ and $\gamma^2=1+\frac1\lambda$, so that $r^2\gamma^2=(\lambda^2-1)/\lambda^2$.

\emph{Square roots.} By~\eqref{eq:AHgeneral} and~\eqref{eq:curve}, $(AH)^2=A^2-(AG)^2=1-r^2\xi^2-(\xi^2-1)^2=\xi^2(\gamma^2-\xi^2)$. Since $A>0$ and $H\ge0$, it follows that $AH=\gamma^2\sqrt{p^2-1}/p^2$. Let $D=A^2-r^2t^2=1-r^2\xi^2-r^2t^2$. By~\eqref{eq:addition},
\begin{equation*}
D=1-\frac{\lambda^2-1}{\lambda^2}\Bigl(\frac1{p^2}+\frac1{q^2}\Bigr)
=\frac{\lambda^2p^2q^2-(\lambda^2-1)(2\lambda pq-\lambda^2+1)}{\lambda^2p^2q^2}
=\Bigl(\frac{\lambda pq-\lambda^2+1}{\lambda pq}\Bigr)^2 .
\end{equation*}
Since $\lambda pq\ge\lambda^2$, the number in parentheses is positive, so that it is equal to $\sqrt D$. With $r\gamma=\sqrt{\lambda^2-1}/\lambda$ and $\sqrt{(\lambda^2-1)(p^2-1)}=\sinh\vartheta\sinh u=q-\lambda p$, we obtain
\begin{equation}\label{eq:rootproduct}
r\sqrt D\,AH=\frac{\gamma\,(q-\lambda p)(\lambda pq-\lambda^2+1)}{\lambda^2p^3q}
=\gamma\,\frac{\lambda^2p^2q-(\lambda^2-1)q-\lambda p^3}{\lambda^2p^3q}
=\xi(1-r^2\xi^2)-(1-r^2)t .
\end{equation}
The second equation holds because the numerator on its right-hand side minus the product $(q-\lambda p)(\lambda pq-\lambda^2+1)$ is equal to $\lambda p\,(2\lambda pq-p^2-q^2-\lambda^2+1)$, which is zero by~\eqref{eq:addition}.

\emph{Step.} Let $\omega=rt/A$ and $\kappa=\sqrt D/A$, so that $\omega\ge0$, $\kappa>0$, and $\omega^2+\kappa^2=1$. In Lemma~\ref{lem:stage}, we then have $\hat s=rt$ and $\chi=\omega G+\kappa H$. By~\eqref{eq:curve} and~\eqref{eq:rootproduct},
\begin{equation*}
rA^2\chi=r^2t\,(\xi^2-1)+r\sqrt D\,AH=(1-r^2\xi^2)(\xi-t)=A^2(\xi-t),
\end{equation*}
so that $r\chi=\xi-t>0$. Therefore, $\chi>0$ and $\ell(s-\hat s)=\ell r(\xi-t)=\ell r^2\chi=\chi$, so that~\eqref{eq:stagecond} holds. Lemma~\ref{lem:stage} with $k=1$, $\nu=0$, and $L_k=1$ shows that $L+1$ hidden layers realize parameters $(A',rt,G',H')$ with $A'^2+(rt)^2=1$, $G'^2+H'^2=1$, and $A'G'=AG-r(\xi+t)\chi=\xi^2-1-(\xi^2-t^2)=t^2-1$.
\end{proof}

\begin{proof}[Proof of Theorem~\ref{thm:maxminexplicit}(b)]
Lemma~\ref{lem:maxminmodule} provides the hidden layer that is required in Lemma~\ref{lem:stage} with $k=1$ and $L_k=1$ and in Lemma~\ref{lem:tight}, for both classes of networks. Since $R>\frac32$, we have $\ell>1$.

\emph{Hidden layers.} Let $\xi_1=\sqrt{2/(1+r^2)}$. Zero hidden layers realize the parameters $(1,0,1,0)$. For these parameters and $\omega=r\xi_1$, which is less than $1$ because $r<1$, we have $\hat s=\chi=r\xi_1$, so that~\eqref{eq:stagecond} holds and Lemma~\ref{lem:stage} applies. By~\eqref{eq:stage1}, $A'G'=1-r^2\xi_1^2=\xi_1^2-1$. One hidden layer therefore realizes parameters that satisfy~\eqref{eq:curve} with $\xi=\xi_1$. Since $\gamma^2/\xi_1^2=\frac12(2-r^2)(1+r^2)=1+\frac12r^2(1-r^2)\ge1$, there is a number $u_1\ge0$ with $\xi_1=\gamma/\cosh u_1$. By Lemma~\ref{lem:tight}, $n$ hidden layers realize, for every $n\ge1$, parameters that satisfy~\eqref{eq:curve} with
\begin{equation}\label{eq:xin}
\xi=\xi_n=\frac{\sqrt{2-r^2}}{\cosh\bigl(u_1+(n-1)\vartheta\bigr)},\qquad
\cosh\vartheta=\frac1{1-r^2},\qquad
\cosh^2u_1=\frac{(2-r^2)(1+r^2)}2 .
\end{equation}

\emph{Depth.} Since $2^j\le(2j)!$ for every integer $j\ge0$, we have
\begin{equation*}
\cosh(\sqrt2\,r)=\sum_{j=0}^\infty\frac{2^jr^{2j}}{(2j)!}\le\sum_{j=0}^\infty r^{2j}=\frac1{1-r^2}=\cosh\vartheta ,
\end{equation*}
so that $\vartheta\ge\sqrt2\,r=\sqrt{2/\ell}$. With $\cosh u\ge\frac12e^u$ and $u_1\ge0$, it follows that
\begin{equation*}
\xi_n^2\le8\,e^{-2(n-1)\vartheta}\le8\exp\bigl(-(n-1)\sqrt{8/\ell}\,\bigr) .
\end{equation*}
Hence, $\xi_n^2\le2\varepsilon$ for every integer $n\ge1$ with $n-1\ge\sqrt{\ell/8}\,\ln\frac4\varepsilon$. The smallest integer with this property is less than $\sqrt{\ell/8}\,\ln\frac4\varepsilon+2$, which yields the depth in~\eqref{eq:maxminupper}.

\emph{Error.} Let the parameters satisfy~\eqref{eq:curve} with $\xi^2\le2\varepsilon\le1$. The output is the first component $f(x)=Aa(x)+Gc(x)$ of $P(x)$. Its error is
\begin{equation}\label{eq:readouterror}
f(x)-\mathcal N(x)=-(1-A)\,a(x)+(1+G)\,c(x).
\end{equation}
We have $0<A\le1$ and $1+G\ge0$. On the middle segment, $a(x)=0$ and $|c(x)|\le\frac12$. On the outer segments, $a(x)$ and $c(x)$ have the same sign, $|a(x)|\le\ell$, and $|c(x)|=\frac12$, so that the two terms in~\eqref{eq:readouterror} have opposite signs. Therefore,
\begin{equation*}
|f(x)-\mathcal N(x)|\le\max\bigl\{\tfrac12(1+G),\;\ell(1-A)-\tfrac12(1+G)\bigr\}\qquad\text{for all }x\in[-R,R].
\end{equation*}
Since $AG=\xi^2-1\le0$ and $A\le1$, we have $-G\ge-AG=1-\xi^2$ and hence $\frac12(1+G)\le\frac12\xi^2$. For the second number, $1-A^2=r^2\xi^2$ yields $\ell(1-A)=\xi^2/(1+A)$ and, since $r<1$, also $1-A\le\xi^2/(1+A)$. Therefore,
\begin{equation*}
1+G=\frac{\xi^2-(1-A)}A\ge\frac{\xi^2}A\Bigl(1-\frac1{1+A}\Bigr)=\frac{\xi^2}{1+A}\ge\frac{\xi^2(1-A)}{1+A}=2\ell(1-A)-\xi^2 ,
\end{equation*}
so that $\ell(1-A)-\frac12(1+G)\le\frac12\xi^2$. The error is therefore at most $\frac12\xi^2\le\varepsilon$.
\end{proof}

For $R=100$ and $\varepsilon=0.001$, the minimum depth of MaxMin is between $19$ and $30$. For $n=30$, \eqref{eq:xin} yields $\xi_n^2<0.0018$, so that $30$ hidden layers are sufficient by the last part of the proof. For the lower bound, the right-hand side of~\eqref{eq:maxminpower} is less than $0.0023$, whereas $q^{36}>0.0026$. A depth of at most $18$ is therefore not sufficient.

\subsection{Limit of the Constant}\label{app:constant}

\begin{proof}[Proof of Theorem~\ref{thm:maxminexplicit}(c)]
For $R\to\infty$ and $\varepsilon\to0$, we have $\ell/R\to1$, and $\ln\frac1{4\varepsilon}$ and $\ln\frac4\varepsilon$ divided by $\ln\frac1\varepsilon$ converge to $1$. The lower bound~\eqref{eq:maxminlower} and the upper bound~\eqref{eq:maxminupper}, divided by $\sqrt R\ln\frac1\varepsilon$, therefore both converge to $\frac1{\sqrt8}=\frac1{2\sqrt2}$. The lower bound applies both to MaxMin and to elementwise convex or concave activation functions. The upper bound also applies to the latter class, because the absolute value function and the identity are convex.
\end{proof}

\subsection{Upper Bound for ReLU}\label{app:reluupper}

By Theorem~\ref{thm:abs}, ReLU networks cannot represent $|x|$ exactly, and they compute the map~\eqref{eq:module} only with a factor $k<1$. Every step therefore reduces the lengths of the three segments, so that $\alpha$ and $\beta$ in~\eqref{eq:alphabeta} decrease. In the steps of Lemma~\ref{lem:equality}, $\mu$ decreases as well. We choose $k$ in every step such that the total decreases are at most proportional to $\varepsilon$.

\begin{lemma}\label{lem:relumodule}
Let $0<\eta\le\frac12$ and $k=1-\eta$. There is an integer $1\le L_k\le\frac2\eta$ such that, for every $B>0$, $L_k$ hidden layers of seven ReLU neurons compute the map~\eqref{eq:module} on $[-B,B]^3$.
\end{lemma}

\begin{proof}
Let $n=\lceil\frac1\eta-2\rceil\ge0$ and $L_k=2n+1$. Since $n<\frac1\eta-1$, we have $L_k<\frac2\eta-1$. By Proposition~\ref{prop:construction} with $R=B$ and $L=2n+1$, there are $L_k$ hidden layers of three ReLU neurons with the output $c_L+|x|s_L+xd_L$ on $[-B,B]$, where $\langle s_L,d_L\rangle=0$ and $\|s_L\|=\frac{L+1}{L+3}=\frac{n+1}{n+2}$. The vector $w=\frac k{\|s_L\|^2}s_L$ satisfies $\langle w,s_L\rangle=k$ and $\langle w,d_L\rangle=0$. Its norm is $k\,\frac{n+2}{n+1}\le1$, because $n\ge\frac1\eta-2$ is equivalent to $\frac1{n+2}\le\eta$, that is, $k\le\frac{n+1}{n+2}$. Hence, $L_k$ hidden layers compute $k|x|$ on $[-B,B]$. A single neuron per hidden layer computes the identity on $[-B,B]$, since $\max\{x+B,0\}-B=x$. By~(iii), the hidden layers for $v_1$, $v_2$, and $v_3$ are combined into hidden layers of $3+3+1=7$ neurons.
\end{proof}

In the remainder of this subsection, $\ell\ge32$ and $0<\varepsilon\le\frac18$, so that $r^2\le\frac1{32}$ and $r\le0.177$. For parameters $(A,r\xi,G,H)$ with $AG\le1$, let
\begin{equation*}
\zeta=1-AG,\qquad \rho=\sqrt2+\tfrac32\sqrt\zeta-\xi .
\end{equation*}
By~\eqref{eq:alphabeta}, $\xi^2+\zeta=1+\mu$. If $\mu\le1$, it follows that $\xi\le\sqrt2$, $\zeta\le2$, and $\rho\le\frac5{\sqrt2}\le3.54$. We show below that $\rho$ increases by at least $r\xi$ in every step after the first step, and we bound the numbers $1-\mu$, $1-\alpha^2$, and $1-\beta^2$ in terms of $\rho$ and $\zeta$. For this purpose, we consider the inequalities
\begin{equation}\label{eq:reluinv}
1-\mu\le\frac{\varepsilon\rho}{15},\qquad 1-\alpha^2\le\frac{2\varepsilon r^2\rho}{15},\qquad 1-\beta^2\le\frac{2\varepsilon\zeta\rho}{25} .
\end{equation}

\begin{lemma}[Bounds on $\chi$]\label{lem:chirelu}
Let $(A,r\xi,G,H)$ be parameters that satisfy $\mu\le1$, $\alpha\le1$, $\beta\le1$, $\zeta\ge1.93\,r^2$, $\xi^2>\frac{3\varepsilon}2$, and~\eqref{eq:reluinv}. Then $r\xi\le\frac14<A$ and $rH\le\xi$. For every $t\in[0,\xi]$, the number $\chi(t)$ from Lemma~\ref{lem:equality} satisfies
\begin{equation}\label{eq:chirelu}
0\le\chi(t)\le1.48\,\xi\sqrt\zeta\qquad\text{and}\qquad r\chi(t)\le0.27\,\xi .
\end{equation}
\begin{enumerate}
\item[(a)] If $\zeta>1$, then $\xi<1$, and every $t\in[0,\xi]$ satisfies $\chi(t)\ge0.72\,\xi\sqrt\zeta$ and $\chi(t)^2\le1.2\,\zeta\xi^2$.
\item[(b)] If $\zeta\le1$, then $\mu\ge0.98$ and $\xi^2\ge0.97$, and every $t\in[0,\xi]$ satisfies $A^2\chi(t)^2\le2Ar\xi\chi(t)+1.017\,\zeta\xi^2$.
\item[(c)] If $\frac14\le\zeta\le1$, then $\chi(t)\ge0.86\,\xi\sqrt\zeta$ for every $t\in[0,\xi]$.
\item[(d)] If $\zeta<\frac14$, then $r\chi(t)\le0.131\,\xi$ for every $t\in[0,\xi]$, and $\chi(t)\ge0.92\,\xi\sqrt\zeta$ for every $t\in[0.869\,\xi,\xi]$.
\end{enumerate}
\end{lemma}

\begin{proof}
Since $\mu\le1$, we have $\xi^2\le2$, $0<\zeta\le2$, and $\rho\le3.54$. Since $\varepsilon\le\frac18$ and $\varepsilon<\frac23\xi^2$, \eqref{eq:reluinv} yields
\begin{equation}\label{eq:relusmall}
\begin{aligned}
1-\mu&\le0.0295, & 1-\alpha^2&\le0.059\,r^2,\\
1-\mu&\le0.158\,\xi^2, & 1-\alpha^2&\le0.315\,r^2\xi^2, & 1-\beta^2&\le0.189\,\zeta\xi^2 .
\end{aligned}
\end{equation}
Since $A^2=\alpha^2-r^2\xi^2$, we have $A^2\ge1-\frac{2.059}{32}\ge0.935$. Moreover, $r\xi\le\sqrt{2/32}=\frac14<A$. For $t\in[0,\xi]$, the definition of $\omega$ and $\kappa$ yields $(\kappa A)^2=A^2-r^2t^2\ge\alpha^2-2r^2\xi^2$.

\emph{Bounds on $AH$.} We have $A^2\beta^2\le A^2\le1-r^2\xi^2$, $AG=1-\zeta$, and $1-(1-\zeta)^2=\zeta(2-\zeta)=\zeta(\xi^2+1-\mu)$. By~\eqref{eq:AHgeneral},
\begin{equation}\label{eq:AHupper}
r^2\xi^2+(AH)^2\le\zeta\,(\xi^2+1-\mu) .
\end{equation}
Since $A\le1$ and $\beta\le1$, we also have $A^2\beta^2\ge A^2+\beta^2-1=1-(1-\alpha^2)-r^2\xi^2-(1-\beta^2)$, so that
\begin{equation}\label{eq:AHlower}
(AH)^2\ge\zeta\xi^2-r^2\xi^2-(1-\alpha^2)-(1-\beta^2) .
\end{equation}

\emph{Proof of~(a) and of the remaining bounds for $\zeta>1$.} Suppose that $\zeta>1$. Then $AG<0$ and $\xi^2=\mu+AG<1$. Since $G<0$, we have $\chi(t)\le\kappa H\le H$. Since $\beta\le1$ and $A\le1$, $H^2=\beta^2-G^2\le1-(AG)^2=\zeta(\xi^2+1-\mu)\le1.158\,\zeta\xi^2$. This yields $\chi(t)\le1.48\,\xi\sqrt\zeta$ and, since $\chi(t)\ge0$ as shown below, $\chi(t)^2\le1.2\,\zeta\xi^2$. Since $\zeta\le2$, the bound on $H^2$ also yields $rH\le0.177\cdot1.522\,\xi\le0.27\,\xi$, so that $rH\le\xi$ and $r\chi(t)\le0.27\,\xi$. For the lower bound, $\zeta>1$, $r^2\le\frac1{32}$, \eqref{eq:relusmall}, and~\eqref{eq:AHlower} yield $(AH)^2\ge\bigl(1-0.189-\frac{1.315}{32}\bigr)\zeta\xi^2\ge0.769\,\zeta\xi^2$ and $(\kappa A)^2\ge1-\frac{0.059}{32}-\frac2{32}\ge0.935$. Therefore, $\kappa A\cdot AH\ge\sqrt{0.935\cdot0.769}\;\xi\sqrt\zeta\ge0.847\,\xi\sqrt\zeta$. Since $1<\zeta\le2$, we have $\frac\zeta2-(\zeta-1)^2=\frac12(2\zeta-1)(2-\zeta)\ge0$, so that $|AG|=\zeta-1\le\sqrt{\zeta/2}$ and $r|AG|\le\frac18\sqrt\zeta$. It follows that
\begin{equation*}
A^2\chi(t)=rt\cdot AG+\kappa A\cdot AH\ge(0.847-0.125)\,\xi\sqrt\zeta\ge0.72\,\xi\sqrt\zeta .
\end{equation*}
Since $A\le1$, the same lower bound holds for $\chi(t)$. In particular, $\chi(t)\ge0$.

\emph{Proof of~(b) and of the remaining bounds for $\zeta\le1$.} Suppose that $\zeta\le1$. Then $AG\ge0$, so that $G\ge0$ and $\chi(t)\ge\kappa H\ge0$. Moreover, $\xi^2=\mu+AG\ge\mu\ge0.97$, which yields $\xi\ge0.984$ and $\rho\le\sqrt2+\frac32-0.984\le1.931$. By~\eqref{eq:reluinv} and $\varepsilon\le\frac18$,
\begin{equation}\label{eq:relusmaller}
1-\mu\le0.0161\le0.017\,\xi^2,\qquad 1-\alpha^2\le0.033\,r^2\le0.0341\,r^2\xi^2,\qquad 1-\beta^2\le0.0194\,\zeta\le0.02\,\zeta\xi^2 .
\end{equation}
In particular, $\mu\ge0.98$. By~\eqref{eq:AHupper}, $r^2\xi^2+(AH)^2\le1.017\,\zeta\xi^2$, and hence $H^2\le1.09\,\xi^2$ and $rH\le\xi$. Since $0\le G\le1$ and $0\le\kappa\le1$, we have $A\chi(t)=rtG+\kappa AH\le r\xi+AH$. Therefore, $(A\chi(t))^2\le2\bigl(r^2\xi^2+(AH)^2\bigr)\le2.034\,\zeta\xi^2$, and division by $A^2\ge0.935$ yields $\chi(t)\le1.48\,\xi\sqrt\zeta$ and $r\chi(t)\le0.262\,\xi\sqrt\zeta\le0.27\,\xi$. If $A\chi(t)\ge r\xi$, then $(A\chi(t)-r\xi)^2\le(AH)^2\le1.017\,\zeta\xi^2-r^2\xi^2$, which implies the inequality in~(b). If $A\chi(t)<r\xi$, then $A^2\chi(t)^2\le Ar\xi\chi(t)$, which also implies this inequality.

\emph{Proof of~(c) and~(d).} Let $\zeta\le1$. By~\eqref{eq:AHlower} and~\eqref{eq:relusmaller}, $(AH)^2\ge\bigl(0.98-1.0341\,\frac{r^2}\zeta\bigr)\zeta\xi^2$ and $(\kappa A)^2\ge1-\frac{0.033}{32}-\frac4{32}\ge0.87$. Since $A\le1$, it follows that
\begin{equation*}
\kappa H\ge\kappa A\cdot AH\ge\sqrt{0.87\Bigl(0.98-1.0341\,\frac{r^2}\zeta\Bigr)}\;\xi\sqrt\zeta .
\end{equation*}
If $\zeta\ge\frac14$, then $\frac{r^2}\zeta\le\frac18$, and $\chi(t)\ge\kappa H\ge0.86\,\xi\sqrt\zeta$. If $\zeta<\frac14$, then $r\chi(t)\le0.262\cdot\frac12\,\xi=0.131\,\xi$. For $t\ge0.869\,\xi$, we have $\omega G=rt\cdot AG/A^2\ge rt\,(1-\zeta)\ge0.65\,r\xi$. With $z=r/\sqrt\zeta\le1/\sqrt{1.93}\le0.72$, we obtain
\begin{equation*}
\chi(t)=\omega G+\kappa H\ge\Bigl(0.65\,z+\sqrt{0.87\,(0.98-1.0341\,z^2)}\Bigr)\,\xi\sqrt\zeta .
\end{equation*}
The factor in parentheses is a concave function of $z\in[0,0.72]$. It is therefore at least the minimum of its values at $z=0$ and at $z=0.72$, which are larger than $0.92$.
\end{proof}

\begin{lemma}[Growth of $\rho$]\label{lem:growthrelu}
Let the assumptions of Lemma~\ref{lem:chirelu} hold, and let $\eta=\frac{\varepsilon r}{30\,\xi}$ and $k=1-\eta$. Then $\eta<\frac12$ and $0\le\nu\le\frac{\varepsilon r}{15\,\xi}$, and the assumptions of Lemma~\ref{lem:equality} on the parameters hold. Let $t$, $\chi$, and the new parameters be as in Lemma~\ref{lem:equality}, and let $\zeta'=1-A'G'$ and $\rho'=\sqrt2+\frac32\sqrt{\zeta'}-\xi'$. Then
\begin{equation}\label{eq:rhogrowth}
\zeta'\ge\zeta,\qquad \chi^2\le1.2\,\zeta'\xi^2,\qquad \rho'-\rho\ge r\xi .
\end{equation}
\end{lemma}

\begin{proof}
Since $\varepsilon<\frac23\xi^2$ and $\varepsilon\le\frac18$, we have $\frac\varepsilon\xi\le\sqrt{\tfrac23\varepsilon}\le0.289$, so that $\eta<\frac12$ and $0\le\nu\le2\eta\le0.0035$. Lemma~\ref{lem:chirelu} provides the assumptions of Lemma~\ref{lem:equality}. By~\eqref{eq:relustep2}, $\zeta'-\zeta=r\chi\,(\xi+t-\nu\xi)$ with $t=\xi-r\chi$. By~\eqref{eq:chirelu},
\begin{equation}\label{eq:zetagrowth}
1.72\,r\xi\chi\le\zeta'-\zeta\le2\,r\xi\chi .
\end{equation}
If $\zeta<\frac14$, the factor $1.72$ can be replaced by $1.86$, since $r\chi\le0.131\,\xi$ by Lemma~\ref{lem:chirelu}(d). Since $\chi\ge0$, we have $\zeta'\ge\zeta$.

\emph{Bound on $\chi^2$.} If $\zeta>1$, the bound follows from Lemma~\ref{lem:chirelu}(a) and $\zeta'\ge\zeta$. If $\zeta\le1$, Lemma~\ref{lem:chirelu}(b) and $A^2\ge0.935$ yield $\chi^2\le2.07\,r\xi\chi+1.09\,\zeta\xi^2$. Since $\xi^2\ge0.97$, \eqref{eq:zetagrowth} yields $1.2\,\zeta'\xi^2\ge1.2\,\zeta\xi^2+2\,r\xi\chi$. The bound follows because $0.07\,r\xi\chi\le0.07\cdot1.48\cdot\frac r{\sqrt\zeta}\,\zeta\xi^2\le0.11\,\zeta\xi^2$, where we used~\eqref{eq:chirelu} and $\frac r{\sqrt\zeta}\le0.72$.

\emph{Growth of $\rho$.} Let $c=1.86$ if $\zeta<\frac14$ and $c=1.72$ otherwise, and let $D=c\,r\xi\chi$. By~\eqref{eq:zetagrowth}, $\zeta'\ge\zeta+D$ and $D\le2r\xi\chi$. Since $\sqrt{\zeta+D}\le\sqrt\zeta+\frac D{2\sqrt\zeta}$,
\begin{equation*}
\sqrt{\zeta'}-\sqrt\zeta\ge\frac D{\sqrt{\zeta+D}+\sqrt\zeta}\ge\frac{c\,r\xi\chi}{2\sqrt\zeta+r\xi\chi/\sqrt\zeta} .
\end{equation*}
Moreover, $\xi'=kt\le t$ yields $\xi-\xi'\ge r\chi$. Let $y>0$ be a number with $\chi\ge y\,\xi\sqrt\zeta$. The right-hand side of the lower bound on $\sqrt{\zeta'}-\sqrt\zeta$ is nondecreasing in $\chi$, so that
\begin{equation}\label{eq:rhoratio}
\frac{\rho'-\rho}{r\xi}\ge\frac32\cdot\frac{c\,y\,\xi}{2+\frac r{\sqrt\zeta}\,y\,\xi^2}+y\sqrt\zeta .
\end{equation}
The fraction on the right-hand side is nondecreasing in $\xi$ as long as $\frac r{\sqrt\zeta}\,y\,\xi^2\le2$, which holds in all three of the following cases because $\frac r{\sqrt\zeta}\le0.72$, $y<1$, and $\xi^2\le2$.

If $\zeta<\frac14$, then $t=\xi-r\chi\ge0.869\,\xi$, and Lemma~\ref{lem:chirelu}(d) permits $y=0.92$. We have $\frac r{\sqrt\zeta}\le0.72$ and $\xi^2=1+\mu-\zeta\ge1.73$, so that $\xi\ge1.31$. The first term in~\eqref{eq:rhoratio} is at least $\frac{1.5\cdot1.86\cdot0.92\cdot1.31}{2+0.72\cdot0.92\cdot1.31^2}\ge1.07$. If $\frac14\le\zeta\le1$, we can choose $y=0.86$ by Lemma~\ref{lem:chirelu}, and $\frac r{\sqrt\zeta}\le0.354$ and $\xi\ge0.984$ hold, so that the first term is at least $\frac{1.5\cdot1.72\cdot0.86\cdot0.984}{2+0.354\cdot0.86\cdot0.984^2}\ge0.95$, and the second term is at least $0.43$. If $\zeta>1$, we can choose $y=0.72$ by Lemma~\ref{lem:chirelu}, and $\frac r{\sqrt\zeta}\le0.177$ and $\xi<1$ hold, so that the first term is at least $\frac{1.5\cdot1.72\cdot0.72}{2.13}\,\xi\ge0.72\,\xi$. The sum of both terms is therefore at least $0.72\,(\xi+\sqrt\zeta)\ge0.72\sqrt{\xi^2+\zeta}=0.72\sqrt{1+\mu}\ge0.72\sqrt{1.97}\ge1$. In all cases, $\rho'-\rho\ge r\xi$.
\end{proof}

\begin{proof}[Proof of Theorem~\ref{thm:reluexplicit}(b)]
The construction consists of steps with the hidden layers from Lemma~\ref{lem:relumodule}. All parameters in the construction satisfy $\alpha\le1$ and $\beta\le1$. We show that the inequalities
\begin{equation}\label{eq:reluinv2}
\mu\le1,\qquad \zeta\ge1.93\,r^2,\qquad L\le\frac{60\,\rho}{\varepsilon r^2}
\end{equation}
and~\eqref{eq:reluinv} hold after every step, where $L$ is the total number of hidden layers.

\emph{First step.} Let $\eta=\frac{\varepsilon r}{30}$ and $k=1-\eta$, so that $0\le\nu\le2\eta=\frac{\varepsilon r}{15}$. The parameters of the input are $(1,0,1,0)$. For $\omega\in(0,1)$, Lemma~\ref{lem:stage} with $\hat s=\chi=\omega$ applies, since~\eqref{eq:stagecond} is $-\ell\omega\le\omega$. With $\zeta=\omega^2$, it yields parameters with
\begin{equation*}
AG=1-\zeta,\qquad \alpha^2=\beta^2=1-\nu\zeta,\qquad r^2\xi^2=(1-\nu)\zeta,\qquad \mu=\frac{(1-\nu)\zeta}{r^2}-1+\zeta .
\end{equation*}
We choose $\zeta=\frac{2r^2}{1-\nu+r^2}$, so that $\mu=1$. Since $\nu\le0.0015$ and $r^2\le\frac1{32}$, we have $1.93\,r^2\le\zeta\le2.01\,r^2<1$. Moreover, $\xi^2=2-\zeta\le2$ yields $\rho\ge\frac32\sqrt\zeta\ge2r$. Therefore, $1-\alpha^2=1-\beta^2=\nu\zeta\le\frac{\varepsilon r\zeta}{15}\le\frac{2\varepsilon\zeta\rho}{25}$. This number is also at most $0.134\,\varepsilon r^3\le\frac{2\varepsilon r^2\rho}{15}$. Finally, $L\le\frac2\eta=\frac{60}{\varepsilon r}\le\frac{60\,\rho}{\varepsilon r^2}$.

\emph{Further steps.} Suppose that~\eqref{eq:reluinv} and~\eqref{eq:reluinv2} hold and that $\xi^2>\frac{3\varepsilon}2$. We apply Lemma~\ref{lem:growthrelu}. By~\eqref{eq:relustep1}, \eqref{eq:relustep2}, $0\le\xi^2+t^2-\xi t\le\xi^2$, $\nu\xi\le\frac{\varepsilon r}{15}$, and~\eqref{eq:rhogrowth}, the numbers $\mu$, $\alpha^2$, and $\beta^2$ do not increase, and their decreases satisfy
\begin{align*}
\mu-\mu'&\le\nu\xi^2\le\frac{\varepsilon r\xi}{15}\le\frac{\varepsilon\,(\rho'-\rho)}{15},\\
\alpha^2-\alpha'^2&\le2\nu r^2\xi^2\le\frac{2\varepsilon r^2\cdot r\xi}{15}\le\frac{2\varepsilon r^2(\rho'-\rho)}{15},\\
\beta^2-\beta'^2&=\nu\chi^2\le1.2\,\nu\zeta'\xi^2\le\frac{2\varepsilon\zeta'\cdot r\xi}{25}\le\frac{2\varepsilon\zeta'\,(\rho'-\rho)}{25} .
\end{align*}
The number of hidden layers increases by at most $\frac2\eta=\frac{60\,r\xi}{\varepsilon r^2}\le\frac{60\,(\rho'-\rho)}{\varepsilon r^2}$. Together with $\zeta'\ge\zeta$, these bounds imply~\eqref{eq:reluinv} and~\eqref{eq:reluinv2} for the new parameters.

\emph{Number of hidden layers.} We repeat these steps until $\xi^2\le\frac{3\varepsilon}2$. By~\eqref{eq:rhogrowth}, every step after the first step increases $\rho$ by at least $r\sqrt{3\varepsilon/2}$. Since $\rho\le\frac5{\sqrt2}$ after every step, the construction terminates after finitely many steps, and the number of hidden layers is at most
\begin{equation*}
\frac{60}{\varepsilon r^2}\cdot\frac5{\sqrt2}\le\frac{213\,\ell}\varepsilon .
\end{equation*}

\emph{Error.} After the last step, $\xi^2\le\frac{3\varepsilon}2$, and~\eqref{eq:reluinv} with $\rho\le3.54$ yields $1-\mu\le0.236\,\varepsilon$ and $1-\alpha^2\le0.472\,\varepsilon r^2$. In particular, $AG=\xi^2-\mu<0$. The output is the first component $f(x)=Aa(x)+Gc(x)$ of $P(x)$, and its error is given by~\eqref{eq:readouterror}. Since $\ell r^2=1$,
\begin{equation*}
0\le\ell(1-A^2)=\frac{1-\alpha^2}{r^2}+\xi^2\le1.972\,\varepsilon .
\end{equation*}
This implies $1-A^2\le1.972\,\varepsilon r^2\le0.01$ and hence $A\ge0.99$, so that $0\le\ell(1-A)=\frac{\ell(1-A^2)}{1+A}\le\varepsilon$. Since $\beta\le1$, we have $1+G\ge0$. Since $A\le1$ and $G<0$, we have $-G\ge-AG=\mu-\xi^2\ge1-1.74\,\varepsilon$, so that $1+G\le1.74\,\varepsilon$. On the outer segments, the two terms in~\eqref{eq:readouterror} have opposite signs, and their absolute values are at most $\varepsilon$ and $0.87\,\varepsilon$. On the middle segment, the first term is zero, and the second term has an absolute value of at most $0.87\,\varepsilon$. Therefore, $|f(x)-\mathcal N(x)|\le\varepsilon$ for all $x\in[-R,R]$.
\end{proof}

\subsection{Soft-Thresholding}\label{app:soft}

\begin{proof}[Proof of Proposition~\ref{prop:soft}(a)]
Let $n=\lceil\pi^2/(4\varepsilon)\rceil$ and $\psi=\frac\pi n$. Since $\varepsilon<1$, we have $n\ge3$ and $\psi\le\frac\pi3$. We show by induction that, for $0\le k\le n$, $k$ hidden layers with two neurons compute
\begin{equation*}
Z_k(x)=\bigl(a(x)+\cos^k(\psi)\,c(x)\cos(k\psi),\;\cos^k(\psi)\,c(x)\sin(k\psi)\bigr)
\end{equation*}
on $\mathbb R$. For $k=0$, $Z_0(x)=(x,0)$. Let $0\le k<n$, and suppose that the claim holds for $k$. Let
\begin{equation*}
S=\sin((k+1)\psi)\ge0,\qquad T=\cos((k+1)\psi),\qquad Q=\begin{pmatrix}-S&T\\T&S\end{pmatrix}.
\end{equation*}
The matrix $Q$ is orthogonal and symmetric, so that $Q^2=I$. We write $a=a(x)$, $c=c(x)$, and $\rho=\cos^k(\psi)\ge0$. Since $T\sin(k\psi)-S\cos(k\psi)=-\sin\psi$ and $T\cos(k\psi)+S\sin(k\psi)=\cos\psi$,
\begin{equation*}
QZ_k(x)=\bigl(-Sa-\rho\sin(\psi)\,c,\;Ta+\rho\cos(\psi)\,c\bigr).
\end{equation*}
The next hidden layer applies the function $\varphi_\lambda$ with $\lambda=\frac12\rho\sin\psi\ge0$ to the first component and $\varphi_0$, which is the identity, to the second component. We claim that the first component becomes $-Sa$. If $a=0$, the argument of $\varphi_\lambda$ has an absolute value of at most $\lambda$, so that the result is zero. If $a>0$, then $c=\frac12$, the argument is $-Sa-\lambda\le-\lambda$, and the result is $-Sa$. If $a<0$, then $c=-\frac12$, the argument is $-Sa+\lambda\ge\lambda$, and the result is $-Sa$. Applying $Q$ yields
\begin{equation*}
Q\begin{pmatrix}-Sa\\Ta+\rho\cos(\psi)\,c\end{pmatrix}
=\begin{pmatrix}a+\rho\cos(\psi)\,c\,T\\\rho\cos(\psi)\,c\,S\end{pmatrix}=Z_{k+1}(x).
\end{equation*}

For $k=n$, we have $\cos(n\psi)=-1$, so that the first component of $Z_n$ is $f(x)=a(x)-\cos^n(\psi)\,c(x)$. By~(iv), $f$ is equal to a network of depth $n$. Since $\cos\psi\ge1-\frac{\psi^2}2\ge0$, Bernoulli's inequality yields $\cos^n(\psi)\ge1-\frac{n\psi^2}2=1-\frac{\pi^2}{2n}$. Hence, for all $x\in\mathbb R$,
\begin{equation*}
|f(x)-\mathcal N(x)|=\bigl(1-\cos^n(\psi)\bigr)|c(x)|\le\frac12\cdot\frac{\pi^2}{2n}\le\varepsilon . \qedhere
\end{equation*}
\end{proof}

\begin{proof}[Proof of Proposition~\ref{prop:soft}(b)]
For $|t|\le1$, \eqref{eq:nfunction} yields $\mathcal N(t-\frac12)=\frac12-|t|$. Since $R\ge\frac32$, the point $t-\frac12$ is in $[-R,R]$. Let $f$ be a network as in the proposition. The function $t\mapsto\frac12-f(t-\frac12)$ is a network of the same depth with the same activation functions, and it approximates $|t|$ on $[-1,1]$ with error at most $\varepsilon$. By Proposition~\ref{prop:exactdepth} with $R=1$, its depth is at least $\lceil\frac1\varepsilon\rceil-3\ge\frac1\varepsilon-3$.
\end{proof}

\begin{proof}[Proof of Proposition~\ref{prop:soft}(c)]
For $\lambda\ge0$ and $t\ge-2\lambda$, we have $\varphi_\lambda(t+\lambda)=\max\{t,0\}$. Let $f$ be the ReLU network of depth $L$ and width $3$ from Theorem~\ref{thm:abs}. On $[-R,R]$, the arguments of all activation functions are bounded from below by a number $-2\lambda$ with $\lambda\ge0$. We replace ReLU by $\varphi_\lambda$ and add $\lambda$ to every bias of the hidden layers. By induction on the layers, the outputs of all hidden layers on $[-R,R]$ remain unchanged. The resulting network has the error $E_L$. Since soft-thresholding is elementwise monotone, Theorem~\ref{thm:abs} implies that no network of depth $L$ with soft-thresholding has a smaller error. The minimum depth is determined by the values $E_L$ and by the error $\frac R2$ for depth $0$, as in the proof of Proposition~\ref{prop:exactdepth}.
\end{proof}

\subsection{Residual Networks and Sandwich Layers}\label{app:residual}

\begin{proof}[Proof of Proposition~\ref{prop:residual}, first statement]
We show that every layer of one of the three classes is the composition of an affine map, a layer of another class, and a second affine map, where the matrices of both affine maps have spectral norm at most $1$. In a network, these affine maps are composed with the affine maps before and after the layer. The products of the matrices have spectral norm at most $1$, and the number $L$ of layers does not change. For a vector $v$, the expressions $|v|$ and $\max\{v,0\}$ are defined componentwise.

\emph{From MaxMin to the absolute value function and the identity.} The proof of Lemma~\ref{lem:reduction} shows that MaxMin is, on every pair of neurons, the composition of the linear map with the orthogonal matrix $M$, the function that applies the identity to the first component and the absolute value function to the second component, and again the linear map with the matrix $M$.

\emph{From the absolute value function and the identity to residual blocks.} Let $\psi$ apply the absolute value function to the neurons with indices in a set $I$ and the identity to all other neurons. If $I$ is empty, $\psi$ is the residual block with $V=0$ and $c=0$. Otherwise, let $V$ be the matrix with the rows $-\sqrt2\,e_i^\top$ for $i\in I$, where $e_i$ is the $i$th standard basis vector, and let $c=0$. Then $\|V\|=\sqrt2$. For $i\in I$, component $i$ of $z-V^\top\max\{Vz,0\}$ is $z_i+\sqrt2\max\{-\sqrt2\,z_i,0\}=z_i+2\max\{-z_i,0\}=|z_i|$, and for $i\notin I$, component $i$ is $z_i$. Hence, $\psi$ is a residual block.

\emph{From residual blocks to the absolute value function and the identity.} Let $\Psi(z)=z-V^\top\max\{Vz+c,0\}$ with $\|V\|\le\sqrt2$. Let $A=V/\sqrt2$, so that $\|A\|\le1$, and let $Q=(I-A^\top A)^{1/2}$. Since $\max\{t,0\}=\frac12(t+|t|)$,
\begin{equation}\label{eq:residualabs}
\Psi(z)=z-\tfrac12V^\top(Vz+c)-\tfrac12V^\top|Vz+c|
=-A^\top\Bigl|Az+\frac c{\sqrt2}\Bigr|+Q\cdot Qz-\frac{A^\top c}{\sqrt2} .
\end{equation}
Therefore, $\Psi$ is the composition of the affine map $z\mapsto\bigl(Az+\frac c{\sqrt2},\,Qz\bigr)$, a function that applies the absolute value function to the components of the first vector and the identity to the components of the second vector, and the affine map $(v,w)\mapsto-A^\top v+Qw-\frac{A^\top c}{\sqrt2}$. The matrices of these affine maps have spectral norm $1$, since
\begin{equation*}
\begin{pmatrix}A\\Q\end{pmatrix}^{\!\top}\begin{pmatrix}A\\Q\end{pmatrix}=A^\top A+Q^2=I
\qquad\text{and}\qquad
\begin{pmatrix}-A^\top&Q\end{pmatrix}\begin{pmatrix}-A^\top&Q\end{pmatrix}^{\!\top}=A^\top A+Q^2=I .
\end{equation*}

\emph{From the absolute value function and the identity to MaxMin.} As in the proof of Lemma~\ref{lem:maxminmodule}, a neuron $v$ with the absolute value function is replaced by the pair $\frac1{\sqrt2}(v,-v)$, and a neuron $v$ with the identity is replaced by the pair $\frac1{\sqrt2}(v,v)$. MaxMin maps these pairs to $\frac1{\sqrt2}(|v|,-|v|)$ and $\frac1{\sqrt2}(v,v)$. The matrix that maps the neurons to the pairs is an isometry, and the matrix that computes $|v|$ or $v$ from every pair has orthonormal rows.
\end{proof}

\begin{proof}[Proof of Proposition~\ref{prop:residual}, second statement]
A sandwich layer with ReLU is the map
\begin{equation}\label{eq:sandwich}
z\mapsto2P^\top\max\{Sz+c,0\},\qquad PP^\top+SS^\top=I .
\end{equation}
As in the proof of the first statement, it suffices to write every layer of one of the two classes as the composition of an affine map, a layer of the other class, and a second affine map, where the matrices of both affine maps have spectral norm at most $1$. The other class consists of the networks in which every neuron applies the absolute value function or the identity.

\emph{From sandwich layers to the absolute value function and the identity.} Since $PP^\top+SS^\top=I$, the rows of the matrix $\begin{pmatrix}S&P\end{pmatrix}$ are orthonormal. Hence, there are matrices $X$ and $Y$ such that
\begin{equation*}
U=\begin{pmatrix}S&P\\X&Y\end{pmatrix}
\end{equation*}
is an orthogonal matrix. The columns of $U$ are orthonormal, so that $S^\top S+X^\top X=I$, $P^\top P+Y^\top Y=I$, and $P^\top S+Y^\top X=0$. With $2\max\{t,0\}=t+|t|$, it follows that
\begin{equation}\label{eq:sandwichabs}
2P^\top\max\{Sz+c,0\}=P^\top|Sz+c|+P^\top Sz+P^\top c=P^\top|Sz+c|-Y^\top Xz+P^\top c .
\end{equation}
Therefore, the sandwich layer is the composition of the affine map $z\mapsto(Sz+c,\,Xz)$, a function that applies the absolute value function to the components of the first vector and the identity to the components of the second vector, and the affine map $(v,w)\mapsto P^\top v-Y^\top w+P^\top c$. The matrices of these affine maps have spectral norm $1$ because of $S^\top S+X^\top X=I$ and $P^\top P+Y^\top Y=I$. This representation holds for all $z$, and it shows that the sandwich layer is $1$-Lipschitz.

\emph{From the absolute value function and the identity to sandwich layers.} On a bounded subset of $\mathbb R^d$, the inputs of all neurons are bounded. Let $\rho>0$ be an upper bound on the absolute values of the inputs of all neurons in one hidden layer. For a neuron that applies the absolute value function, let
\begin{equation*}
S=\frac1{\sqrt2}\begin{pmatrix}1\\-1\end{pmatrix},\qquad P=\frac12\begin{pmatrix}1&1\\1&1\end{pmatrix},\qquad c=0 .
\end{equation*}
These matrices satisfy $PP^\top+SS^\top=I$, and the sandwich layer maps $t$ to $\frac1{\sqrt2}(|t|,|t|)$. The product of the row vector $\frac1{\sqrt2}(1,1)$ and this vector is $|t|$. For a neuron that applies the identity, let $S=P=\frac1{\sqrt2}$ and $c=\frac\rho{\sqrt2}$. For $|t|\le\rho$, the sandwich layer maps $t$ to $\sqrt2\max\bigl\{\frac{t+\rho}{\sqrt2},0\bigr\}=t+\rho$, and the second affine map subtracts $\rho$. The block diagonal matrices with these blocks yield a sandwich layer for the entire hidden layer.
\end{proof}

The second statement does not hold on $\mathbb R^d$ for any $L\ge1$. Let $f$ be a network with $L$ sandwich layers, let $v\in\mathbb R^d$ be a unit vector, and let $a=W_1v$, where $W_1$ is the first weight matrix. For $t>0$, the outputs of the first sandwich layer for the network inputs $tv$ and $-tv$ differ from $2P^\top\max\{tSa,0\}$ and $2P^\top\max\{-tSa,0\}$, respectively, by vectors whose norms are bounded independently of $t$. The difference between these two vectors is $2tP^\top Sa$, whose norm is at most $t$, because $\|a\|\le1$ and $\|P^\top S\|^2=\|S^\top(I-SS^\top)S\|=\|S^\top S-(S^\top S)^2\|\le\frac14$. Since all other maps in the network are $1$-Lipschitz, there is a constant $C$ with $|f(tv)-f(-tv)|\le t+C$ for all $t>0$. For the function $x\mapsto\langle v,x\rangle$, which every other network class in Proposition~\ref{prop:residual} represents, this difference is $2t$.

\textbf{Residual blocks in previous work.} The following three residual blocks with ReLU are special cases of~\eqref{eq:residual}, because $\max\{\lambda t,0\}=\lambda\max\{t,0\}$ for $\lambda>0$. The residual block $z-\tau W^\top\max\{Wz+b,0\}$ with $\|W\|\le1$ and $0\le\tau\le2$~\citep{murari2025resnets} is equal to~\eqref{eq:residual} with $V=\sqrt\tau\,W$ and $c=\sqrt\tau\,b$. The residual block $z-2WT^{-1}\max\{W^\top z+b,0\}$ with a nonsingular diagonal matrix $T$ for which $T-W^\top W$ is positive semidefinite~\citep[Theorem~1]{araujo2023unified} is equal to~\eqref{eq:residual} with $V=\sqrt2\,T^{-1/2}W^\top$ and $c=\sqrt2\,T^{-1/2}b$. Since $T$ is nonsingular and $T-W^\top W$ is positive semidefinite, the diagonal entries of $T$ are positive, and $\|V\|^2=2\,\|T^{-1/2}W^\top WT^{-1/2}\|\le2$. The convex potential layer $z-\frac2{\|W\|^2}W^\top\max\{Wz+b,0\}$~\citep{meunier2022dynamical} is equal to~\eqref{eq:residual} with $V=\frac{\sqrt2}{\|W\|}W$ and $c=\frac{\sqrt2}{\|W\|}b$. \citet{murari2026universal} show that MaxMin networks and residual networks exactly represent each hidden layer of a network in which every neuron applies the absolute value function or the identity, with a number of layers that is bounded by a constant independent of the width. Proposition~\ref{prop:residual} shows that a single layer is sufficient for each hidden layer and that the converse representations also hold, so that the three classes of networks represent the same functions at the same depth, where the widths can be different. The second class in Proposition~\ref{prop:residual} includes networks with the activation function of \citet{hu2026lipnext}, which applies the absolute value function to a subset of the neurons and the identity to all other neurons. This activation function is used in $1$-Lipschitz networks for image classification.

\textbf{Sandwich layers in previous work.} For a general elementwise activation function $\sigma$, \citet{wang2023direct} define the sandwich layer $z\mapsto\sqrt2A^\top D\,\sigma(\sqrt2D^{-1}Bz+b)$, where $AA^\top+BB^\top=I$ and $D$ is a diagonal matrix with positive diagonal entries. For ReLU, it is equal to~\eqref{eq:sandwich} with $P=A$, $S=B$, and $c=\frac1{\sqrt2}Db$, because $\max\{\lambda t,0\}=\lambda\max\{t,0\}$ for $\lambda>0$. Their networks do not contain affine maps between consecutive sandwich layers. This restriction does not change the functions that the networks represent. For a matrix $W$ with $\|W\|\le1$, let $S'=SW$ and $P'=(I-S'S'^\top)^{1/2}$. Since $PP^\top=I-SS^\top$ and $S'S'^\top=SWW^\top S^\top$, the matrix $P'^2-PP^\top=S(I-WW^\top)S^\top$ is positive semidefinite. Every vector $y$ therefore satisfies $\|P^\top y\|\le\|P'y\|$, so that there is a matrix $C$ with $\|C\|\le1$ and $P^\top=CP'$, which maps $P'y$ to $P^\top y$ and is zero on the orthogonal complement of the range of $P'$. Hence,
\begin{equation*}
2P^\top\max\{S(Wz+b)+c,0\}=C\cdot2P'\max\{S'z+Sb+c,0\} .
\end{equation*}
We apply this identity to all hidden layers, starting with the first one, and combine $C$ with the next affine map in every step. The last matrix $C$ is combined with the affine map after the last hidden layer.

\citet[Theorem~3.1]{wang2023direct} prove that networks of sandwich layers represent exactly those feedforward networks whose weights satisfy a semidefinite condition that guarantees a given bound on the Lipschitz constant. If the weights of a ReLU network with $L$ hidden layers satisfy this condition for the bound $1$, a MaxMin network of depth $L$ therefore represents the same function. Conversely, on every bounded set, every MaxMin network of depth $L$ represents the same function as such a ReLU network. The lower bounds on the depth of MaxMin networks in this paper therefore also hold for these ReLU networks.

\textbf{Residual networks without affine maps between the blocks.} Under the assumptions of Theorem~\ref{thm:maxmin}, the minimum depth for the $\mathcal N$-function is also $\Theta(\sqrt R\log(1/\varepsilon))$ if all affine maps between consecutive residual blocks are the identity. The lower bound holds because these networks are residual networks of the form in Proposition~\ref{prop:residual}. For the upper bound, we consider the network with three neurons per hidden layer from the proof of Theorem~\ref{thm:maxminexplicit}(b). Each of its hidden layers applies the absolute value function to two neurons and the identity to one neuron, and it is therefore a residual block. By Steps~1, 3, and~4 in the proof of Lemma~\ref{lem:stage}, the affine maps between consecutive hidden layers have the form $z\mapsto Oz+q$ with an orthogonal matrix $O$. For a residual block $\Psi$ with the matrix $V$ and the vector $c$, we have
\begin{equation*}
\Psi(Oz+q)=Oz+q-V^\top\max\{VOz+Vq+c,0\}=O\,\Psi'(z)+q ,
\end{equation*}
where $\Psi'$ is the residual block with the matrix $VO$ and the vector $Vq+c$. We apply this identity to all of these affine maps, starting with the first one. As a result, all of them are applied after the last residual block, where they are composed with the last affine map of the network.

%% file: appendix/extension_and_networks.tex
\section{Proofs for Certified Radii and General Decision Boundaries}\label{app:segment}

Section~\ref{app:segoutline} gives outlines of the proofs. Section~\ref{app:line} proves Proposition~\ref{prop:segmentmain} and Corollary~\ref{cor:certified}, Section~\ref{app:boundary} proves Theorem~\ref{thm:boundary}, Section~\ref{app:curved} proves Theorem~\ref{thm:curvedmain}, and Section~\ref{app:extensions} considers networks without weight constraints and with several outputs.

\subsection{Proof Outlines}\label{app:segoutline}

\textbf{Corollary~\ref{cor:certified}.} The proof shows that every network $f$ with the property in the corollary approximates $g$ with error at most $\varepsilon$ on the line segment of the inputs $x=tv$ with $-R\le t\le R$. By Proposition~\ref{prop:segmentmain}, the depth of $f$ is then at least the minimum depth for the target function. To derive the approximation of $g$, let $x$ be an input on this line segment with $g(x)>0$, and let $p$ be a point of the decision boundary that is nearest to $x$. On the other side of $p$, the value of $g$ is $-s$ at the input of the line segment whose distance from $p$ is $s\le\frac12$. The line segment contains this input for every such $s$ because $R\ge\frac32$. If $s$ is larger than $\varepsilon$, the assumption of the corollary applies to such an input, so that $f$ is negative there. Since $\varepsilon<\frac12$, the distance $s$ can be chosen arbitrarily close to $\varepsilon$. The distance from this input to $x$ is $g(x)+s$, and $f$ is $1$-Lipschitz, so that $f(x)\le g(x)+\varepsilon$. The inequality $f(x)\ge g(x)-\varepsilon$ holds by assumption if $g(x)>\varepsilon$. If $g(x)\le\varepsilon$, consider the input of the line segment that is on the same side of $p$ as $x$ and whose distance from $p$ is $s\in(\varepsilon,\frac12]$, where $s$ can again be chosen arbitrarily close to $\varepsilon$. The value of $g$ at this input is $s$, so that $f$ is positive there. The distance from this input to $x$ is $s-g(x)$, and it follows that $f(x)\ge g(x)-\varepsilon$. The case $g(x)<0$ is analogous, and the case $g(x)=0$ follows from the continuity of $f$ and $g$. Conversely, every network that approximates $g$ with error at most $\varepsilon$ on the ball $\|x\|\le R$ has the property in the corollary, and by Proposition~\ref{prop:segmentmain}, the minimum depth for $g$ on this ball is equal to the minimum depth for the target function.

\textbf{Theorem~\ref{thm:boundary}.} The proof uses the fact that the decision boundary $B$ is a closed set, which follows from its definition. By a classical theorem of Bunt and Motzkin, a closed set is convex if every input has a unique nearest point in this set~\citep{aragon2014applications}. By the assumption on $B$ in Section~\ref{sec:segment}, it does not contain an open ball, and a convex set with this property is contained in a hyperplane. If a convex decision boundary $B$ were not the entire hyperplane that contains it, its complement would be connected, so that $B$ could not separate the regions of the two classes. A convex decision boundary is therefore a hyperplane, as shown in Appendix~\ref{app:boundary}. If $B$ is not a hyperplane, there is therefore an input $x$ with two different nearest points $p$ and $q$ in $B$. Along the line segments from $x$ to $p$ and from $x$ to $q$, both of which have length $|g(x)|$, the magnitude of $g$ decreases from $|g(x)|$ to $0$, so that it decreases at rate $1$ in two different directions. As in Section~\ref{sec:abs}, we consider the difference between the outputs of a hidden layer at $p$ and at $x$ and the difference between its outputs at $q$ and at $x$. At the input of the network, these two differences are $p-x$ and $q-x$, which both have length $|g(x)|$ and form an angle $\theta>0$. By the continuity of $f$ and the assumption on $B$, we have $f(p)=f(q)=0$. If $f(x)=0$, the bound in part~(a) holds. If $f(x)\ne0$, the two differences at the output of the network are equal and not zero, so that the angle between the differences must decrease from $\theta$ to $0$. As shown in Section~\ref{sec:abs}, layers with elementwise monotone activation functions can reduce the angle between two differences only by reducing the length of at least one of them. The same argument yields $|f(x)|\le|g(x)|\sqrt{1-(1-\cos\theta)/(L+2)}$. Since $\sqrt{1-y}\le1-y/2$ for $0\le y\le1$, this inequality implies part~(a) with $c=(1-\cos\theta)/2$. In part~(b), there are two nearest points of $x$ for which the angle $\theta$ is larger than $90^\circ$, because otherwise $x$ could be moved to an input of the same region with a larger distance to $B$. Therefore, $\cos\theta<0$, and inserting this inequality into the bound on $|f(x)|$ yields part~(b).

\textbf{Theorem~\ref{thm:curvedmain}(a).} The certified radius is reduced because the direction to the nearest point of $B$ changes along a curved part of $B$. Suppose that $B$ is curved, and consider a curve in this part along which the unit normal vector of $B$ changes. Let $t$ be a sufficiently small positive number, so that for every point $p$ on the curve there are two inputs $x_+$ and $x_-$, one on each side of $B$, that are at distance $t$ from $B$, have $p$ as their nearest point in $B$, and belong to different classes. The difference $x_+-x_-$ always has length $2t$ and points in the direction of the normal vector of $B$ at $p$, so that its direction changes as $p$ moves along the curve. As in Section~\ref{sec:abs}, we consider the difference between the outputs of each hidden layer at $x_+$ and at $x_-$. Suppose that $|f|$ is close to $t$ at all these inputs. Since the network predicts the same class as the classifier at these inputs, $f(x_+)$ and $f(x_-)$ have opposite signs, so that $|f(x_+)-f(x_-)|$ is close to $2t$. The difference $f(x_+)-f(x_-)$ is the product of the last weight matrix and the difference at the last hidden layer. Because each hidden layer is $1$-Lipschitz, the latter difference has length at most $2t$. The last weight matrix is a row vector $w^\top$ of norm at most $1$, so that the difference at the last hidden layer must be close to $2t\,w$ or to $-2t\,w$. Since the inputs $x_+$ belong to the same class for all $p$ on the curve, the sign of $f(x_+)$ does not depend on $p$, so that the difference is close to the same one of these two vectors for all $p$. The hidden layers must therefore map the differences $x_+-x_-$, which have varying directions, to nearly the same vector while nearly preserving their lengths.

We compare the differences at a hidden layer that belong to two nearby points $p$ and $p'$. The difference that belongs to $p$ is the output of this layer at $x_+$ minus its output at $x_-$, where $x_+$ and $x_-$ are the two inputs corresponding to $p$, and the difference that belongs to $p'$ is defined in the same way. The comparison considers the case in which the lengths of both differences are preserved exactly, whereas the proof also covers lengths that are only nearly preserved. A weight matrix $W$ of spectral norm at most $1$ preserves the length of a vector $a$ if and only if $W^\top Wa=a$, and the vectors with this property form a linear subspace. If an affine map with the weight matrix $W$ preserves the lengths of both differences, it therefore also preserves the distance between them. An activation function is applied separately to the outputs of the preceding affine map at $x_+$ and at $x_-$. Since it acts elementwise and is $1$-Lipschitz, no component of the difference that belongs to $p$ increases in absolute value. If the length of this difference is preserved, the absolute value of every component is therefore preserved, so that the activation function can change only the signs of the components. If the sign of a component is changed in both differences or in neither of them, the distance between the two values of this component is unchanged. If the sign is changed in only one of the two differences, this distance becomes smaller only if the component has opposite signs in the two differences. The activation function therefore reduces the distance between the two differences only if a component has opposite signs for $p$ and for $p'$, so that this component is zero for some point between $p$ and $p'$. If the distance between $p$ and $p'$ is small, both points are then close to a zero of this component. The changes of sign therefore have only a small effect on the average of the squared distance between the two differences, taken over all pairs of points $p$ and $p'$ with a given small distance, unless a large part of the variation of the components occurs close to their zeros. In this case, the derivatives of the components with respect to the position of $p$ on the curve are larger close to the zeros than at other points, so that these derivatives change rapidly.

To bound how rapidly these derivatives change, the proof applies a fractional Sobolev seminorm of order $\frac14$ to them. The proof considers a closed path that runs along the curve and back. The square of the seminorm is an integral over all pairs of positions on this path. The integrand is the squared distance between the values of the derivative at the two positions, divided by the distance between the two positions along the path to the power $\frac32$, so that the seminorm is large if the derivative changes substantially over short distances. The mean of the derivative over this path is zero, so that the seminorm also bounds the mean of the squared norm of the derivative. The activation functions can introduce jumps in the derivative. The order $\frac14$ is used because such a seminorm remains finite for functions with jumps if its order is less than $\frac12$. The seminorm is bounded separately for the outputs of a hidden layer at $x_+$ and at $x_-$. For each of these two outputs, every layer multiplies the seminorm by at most a constant that depends only on $V$. This constant does not depend on the width, because a weight matrix of spectral norm at most $1$ does not increase the seminorm and an activation function acts on every neuron separately. By the triangle inequality, the seminorm for the difference of the two outputs therefore grows at most exponentially with the depth $L$.

The factor $q^L$ results from this growth. Let $\eta$ be the largest relative reduction of the certified radius over all inputs $x_+$ and $x_-$ that belong to points $p$ on the curve, and let $S$ be a number that bounds the seminorm at the input and at every hidden layer. For pairs of positions on the path with a small distance $\delta$, consider the root mean square of the distance between the two differences that belong to such a pair. At the input of the network, this value is at least a multiple of $\delta$, because the unit normal vector changes along the curve. At the last hidden layer, it is at most a multiple of $\sqrt\eta$, because all differences are close to the same vector. The proof shows that the changes of sign in all layers together reduce this value by at most a multiple of $L\,S\,\delta^{5/4}$ and that the reductions of the lengths reduce it by at most a multiple of $\sqrt{L\eta}$. All constants in these bounds depend only on $V$ and the classifier. If $\delta$ is chosen as a sufficiently small multiple of $(LS)^{-4}$, the changes of sign reduce the root mean square by at most half of its value at the input. The number $\sqrt{L\eta}$ is therefore at least a multiple of $\delta$, so that $\eta$ is at least a multiple of $L^{-1}(LS)^{-8}$. Since $S$ grows at most exponentially with $L$, this lower bound on $\eta$ decreases at most exponentially with $L$.

If $B$ has a corner $p$, then $f(p)=0$, because the network predicts the same classes as the classifier and $f$ is continuous. With $p$ fixed, the same argument applies to the difference between an input $x$ and $p$, while $x$ moves on a circular arc with center $p$ whose points all have $p$ as a nearest point in $B$ and belong to the same class. Such an arc exists for the following reason. If $p$ is a nearest point in $B$ for two inputs, it is also a nearest point for every input on the line segment between them and for every input on the line segment from $p$ to such an input. These inputs form a triangle, which contains a circular arc with center $p$. Since every input in this triangle except $p$ has a positive distance from $B$, the arc does not intersect $B$, so that all of its points belong to the same class.

\textbf{Piecewise linear networks.} The assumption in Theorem~\ref{thm:curvedmain}(a) for a curved $B$ concerns only the inputs at distance $t$ from $B$. This weaker assumption is relevant for MaxMin networks for the following reason. Since a MaxMin network is piecewise linear, the inputs at which its output is zero form a finite union of polyhedra. If the network predicts the same class as the classifier at every input outside $B$, its output is zero on $B$ by continuity, so that this union contains $B$. A polyhedron without interior points is contained in a hyperplane, whereas a curved $B$ is not contained in any finite union of hyperplanes, as shown in Appendix~\ref{app:curved}. At least one of the polyhedra that contain points of $B$ therefore has interior points, so that the output of the network is zero on an entire region that intersects $B$. Part~(a) also applies to networks without such a region.

\textbf{Networks without weight constraints.} Theorem~\ref{thm:boundary} and part~(a) of Theorem~\ref{thm:curvedmain} also hold for networks whose weight matrices have arbitrary positive spectral norms if the certified radius is computed from the product of these spectral norms. Let $f$ be such a network with the structure in~\eqref{eq:network}, and let $K>0$ be this product. Then $f$ is $K$-Lipschitz, so that $|f(x)|/K$ is a certified radius at $x$~\citep{tsuzuku2018lipschitz}. The function $f/K$ is a network of the same depth and width whose weight matrices are the original weight matrices divided by their spectral norms. Its activation function in layer $k$ has the form $z\mapsto\sigma(sz)/s$, where $\sigma$ is the original activation function and $s>0$ is the product of the spectral norms of the first $k$ weight matrices. The bias of layer $k$ is divided by the same number. The activation functions of $f/K$ belong to the same class as the original ones, for example to the class of elementwise monotone activation functions or to $\mathcal{A}_V$. Therefore, both results apply to $f/K$, and their upper bounds on the certified radius hold for $|f(x)|/K$. The proof is given in Section~\ref{app:extensions}.

\textbf{Several classes.} Part~(a) of Theorem~\ref{thm:curvedmain} also extends to classifiers with more than two classes. For such a classifier, the largest certified radius at an input is the distance from this input to the set of inputs for which another class is predicted. Let $F$ be a network of the form~\eqref{eq:network} with activation functions from $\mathcal{A}_V$ whose output has one component for each class. It predicts the class with the largest component, and we assume that it predicts the same classes as the given classifier. Because $F$ is $1$-Lipschitz, the difference of two components of $F$ changes by at most $\sqrt2$ times the norm of a perturbation of the input. The smallest difference between the largest component and the other components, divided by $\sqrt2$, is therefore a certified radius of $F$~\citep{tsuzuku2018lipschitz}. Suppose that the regions of two classes meet along a curved part of their boundaries and that no other class is predicted in a neighborhood of this part. For inputs that are sufficiently close to this part, the largest certified radius is then the distance to this part. The difference of the two corresponding components of $F$, divided by $\sqrt2$, is a network of the form~\eqref{eq:network} with the same depth and a single output. At inputs near this part, this output is nonnegative if the first of the two classes is predicted and nonpositive if the second class is predicted. At an input for which one of these two classes is predicted, the certified radius of $F$ does not exceed the absolute value of this output. The proof of Theorem~\ref{thm:curvedmain} therefore applies to this network and yields an input at which the certified radius of $F$ is at most $1-c\,q^L$ times the largest certified radius. In contrast, Theorem~\ref{thm:boundary} does not extend to more than two classes under the sole assumption that the boundaries of the regions are not hyperplanes. For example, consider three classes, three-dimensional inputs, and the network $F(x)=x$ without hidden layers. If class $i$ is predicted at $x$, then for each of the other two classes $j$, the distance from $x$ to the half-space of the inputs whose $j$th component is at least as large as their $i$th component is $(x_i-x_j)/\sqrt2$. The smaller of these two distances is the largest certified radius at $x$, and it is also the certified radius that $F$ provides, so that $F$ attains the largest certified radius at every input. However, no region has a hyperplane as its boundary, since the boundary of every region consists of parts of two different hyperplanes. The precise statement and its proof are given in Section~\ref{app:extensions}.

\subsection{Line Segments and Certified Radii}\label{app:line}

The following proposition relates networks with $d$ inputs to networks with one-dimensional input. Proposition~\ref{prop:segmentmain} follows from its two parts. Corollary~\ref{cor:certified} is proved afterwards and is followed by a corollary on three training points.

\begin{proposition}\label{prop:segment}
Let $R>0$, let $g:\mathbb R^d\to\mathbb R$, and let $g_1:[-R,R]\to\mathbb R$. Let $x_0\in\mathbb R^d$ be a point, $v\in\mathbb R^d$ a unit vector, and $c\in\mathbb R$ a constant.
\begin{enumerate}
\item[(a)] Suppose that $g(x_0+tv)=g_1(t)+c$ for all $t\in[-R,R]$. If a network $f:\mathbb R^d\to\mathbb R$ of depth $L$ satisfies $|f(x_0+tv)-g(x_0+tv)|\le\varepsilon$ for all $t\in[-R,R]$, then there is a network $f_1:\mathbb R\to\mathbb R$ of depth $L$ with the same activation functions that approximates $g_1$ on $[-R,R]$ with error at most $\varepsilon$.
\item[(b)] Suppose that $\mathcal X\subseteq\mathbb R^d$ is a set such that $|\langle v,x-x_0\rangle|\le R$ and $g(x)=g_1(\langle v,x-x_0\rangle)+c$ for all $x\in\mathcal X$. If a network $f_1:\mathbb R\to\mathbb R$ of depth $L$ approximates $g_1$ on $[-R,R]$ with error at most $\varepsilon$, then there is a network $f:\mathbb R^d\to\mathbb R$ of depth $L$ with the same activation functions that approximates $g$ on $\mathcal X$ with error at most $\varepsilon$.
\end{enumerate}
\end{proposition}

\begin{proof}
(a) Let $f_1(t)=f(x_0+tv)-c$. The first affine map of $f$ is $A_1(x)=W_1x+b_1$, and $A_1(x_0+tv)=(W_1v)\,t+(W_1x_0+b_1)$ is an affine function of $t$. Its weight matrix $W_1v$ has a spectral norm of at most $\|W_1\|\|v\|\le1$. All other affine maps and all activation functions remain unchanged, except that $c$ is subtracted from the last bias. Hence, $f_1$ is a network of depth $L$ with the same activation functions. For $t\in[-R,R]$, we have $|f_1(t)-g_1(t)|=|f(x_0+tv)-g(x_0+tv)|\le\varepsilon$.

(b) Let $f(x)=f_1(\langle v,x-x_0\rangle)+c$. The first affine map of $f_1$ is $A_1(t)=W_1t+b_1$, where $W_1$ has one column, and $A_1(\langle v,x-x_0\rangle)=(W_1v^\top)x+(b_1-W_1\langle v,x_0\rangle)$ is an affine function of $x$. Its weight matrix $W_1v^\top$ has a spectral norm of at most $\|W_1\|\|v\|\le1$. All other affine maps and all activation functions remain unchanged, except that $c$ is added to the last bias. Hence, $f$ is a network of depth $L$ with the same activation functions. For $x\in\mathcal X$, let $t=\langle v,x-x_0\rangle$. Since $t\in[-R,R]$, we have $|f(x)-g(x)|=|f_1(t)-g_1(t)|\le\varepsilon$.
\end{proof}

\begin{proof}[Proof of Proposition~\ref{prop:segmentmain}]
Let $f$ be a network of depth $L$ with activation functions from the given class that approximates $g$ on $\mathcal X$ with error at most $\varepsilon$. Since $\mathcal X$ contains the line segment $\{x_0+tv:-R\le t\le R\}$, Proposition~\ref{prop:segment}(a) yields a network of depth $L$ with activation functions from the same class that approximates $g_1$ on $[-R,R]$ with error at most $\varepsilon$. The minimum depth for $g$ on $\mathcal X$ is therefore at least the minimum depth for $g_1$ on $[-R,R]$. Under the additional assumption of the second statement, Proposition~\ref{prop:segment}(b) yields the reverse inequality.
\end{proof}

\textbf{Signed distance functions.} The following properties are used in Sections~\ref{sec:segment} and~\ref{sec:mindepth}. Consider a binary classifier on $\mathbb R^d$ that predicts both classes, and let $B$ be its decision boundary, which is the set of points $x\in\mathbb R^d$ such that every neighborhood of $x$ contains inputs of both classes. The set $B$ is closed. It is also nonempty, because otherwise the regions of the two classes would be two nonempty open sets that partition $\mathbb R^d$, which is impossible because $\mathbb R^d$ is connected. Every point outside $B$ has a neighborhood in which only one class is predicted, so that the predicted class is constant on every connected component of $\mathbb R^d\setminus B$. Let $g(x)=\pm\operatorname{dist}(x,B)$, where the sign is determined by the predicted class at $x$.

\emph{The function $g$ is $1$-Lipschitz.} If $g(x)$ and $g(y)$ do not have opposite signs, then $|g(x)-g(y)|=|\operatorname{dist}(x,B)-\operatorname{dist}(y,B)|\le\|x-y\|$. If they have opposite signs, then $x$ and $y$ are in different connected components of $\mathbb R^d\setminus B$, and the line segment between $x$ and $y$ contains a point $p\in B$. Hence, $|g(x)-g(y)|=\operatorname{dist}(x,B)+\operatorname{dist}(y,B)\le\|x-p\|+\|p-y\|=\|x-y\|$.

\emph{Certified radii.} Let $x\notin B$, and let $p\in B$ be a point with $\|x-p\|=|g(x)|$. Since every neighborhood of $p$ contains inputs of both classes, every ball around $x$ with a radius larger than $|g(x)|$ contains an input whose class differs from the class at $x$. No certified radius at $x$ is therefore larger than $|g(x)|$. Now let $f$ be a $1$-Lipschitz function, and suppose that $|f(x)-g(x)|\le\varepsilon<|g(x)|$. Then $f(x)$ has the same sign as $g(x)$, and $|f(x)|\ge|g(x)|-\varepsilon>0$. For every $y$ with $\|y-x\|<|f(x)|$, we have $|f(y)-f(x)|<|f(x)|$, so that $f(y)$ has the same sign as $f(x)$. Hence, $|f(x)|$ is a certified radius at $x$ for the classifier that is given by the sign of $f$. For $f=g$, this radius is equal to $|g(x)|$.

\emph{Parallel hyperplanes.} Let $v$ be a unit vector, and let $B=\{x:\langle v,x\rangle\in T\}$ for a finite set $T\subset\mathbb R$. Suppose that the predicted class differs on the two sides of every hyperplane $\langle v,x\rangle=\tau$ with $\tau\in T$. We have $\operatorname{dist}(x,B)=\min_{\tau\in T}|\langle v,x\rangle-\tau|$. For $t=\langle v,x\rangle$ and $T=\{-1,1\}$, this minimum is $||t|-1|$, and $|t|-1$ changes its sign at $t=-1$ and $t=1$. For $T=\{-1,0,1\}$, this minimum is $|\mathcal N(t)|$, since $\mathcal N(t)=t+1$ for $t\le-\frac12$, $\mathcal N(t)=-t$ for $-\frac12\le t\le\frac12$, and $\mathcal N(t)=t-1$ for $t\ge\frac12$. These formulas also show that $\mathcal N$ changes its sign at $-1$, $0$, and $1$. Up to the sign of $g$, we therefore have $g(x)=|\langle v,x\rangle|-1$ for $T=\{-1,1\}$ and $g(x)=\mathcal N(\langle v,x\rangle)$ for $T=\{-1,0,1\}$.

For arbitrary distances between the hyperplanes, $g$ is a continuous and piecewise linear function of $t$ with slopes in $\{-1,1\}$. The slope changes only at the midpoints between adjacent numbers in $T$, since $g$ changes its sign at every $\tau\in T$. For $T=\{\tau_1,\tau_2\}$ with $\tau_1<\tau_2$, we have $g(x)=|t-m|-\frac{\tau_2-\tau_1}2$ with $m=\frac{\tau_1+\tau_2}2$, up to the sign of $g$. For $T=\{\tau_1,\tau_2,\tau_3\}$ with $\tau_1<\tau_2<\tau_3$, let $\theta_1=\frac{\tau_1+\tau_2}2$, $\theta_2=\frac{\tau_2+\tau_3}2$, $m=\frac{\theta_1+\theta_2}2$, and $s=\theta_2-\theta_1>0$. Up to the sign of $g$, the slope is $1$ for $t<\theta_1$, $-1$ for $\theta_1<t<\theta_2$, and $1$ for $t>\theta_2$. The function $s\,\mathcal N((t-m)/s)$ has the same slopes, so that $g(x)$ is equal to $s\,\mathcal N((t-m)/s)$ plus a constant. By the definition of the $\mathcal N$-activation in Section~\ref{app:exactrep}, a network with one hidden layer and a single neuron with this activation function therefore represents $g$ exactly for three hyperplanes. For two hyperplanes, such a network represents $g$ exactly on every given ball, because the first breakpoint can be chosen smaller than all values of $t$ on this ball.

\emph{The sign of $g$.} If a network approximates $g$, then the network whose last affine map is multiplied by $-1$ approximates $-g$ with the same error, the same depth, and the same activation functions. The minimum depth for $-g$ is therefore equal to the minimum depth for $g$.

The proof of Corollary~\ref{cor:certified} uses the following lemma, which concerns the restrictions of a $1$-Lipschitz function and of $g$ to the line through the origin in the direction $v$.

\begin{lemma}\label{lem:certified}
Let $R\ge\frac32$ and $0<\varepsilon<\frac12$. Let $g_1(t)=|t|-1$ and $T=\{-1,1\}$, or let $g_1(t)=\mathcal N(t)$ and $T=\{-1,0,1\}$. Let $h:[-R,R]\to\mathbb R$ be a $1$-Lipschitz function such that $h(t)$ has the same sign as $g_1(t)$ and $|h(t)|\ge|g_1(t)|-\varepsilon$ for every $t\in[-R,R]$ with $|g_1(t)|>\varepsilon$. Then $|h(t)-g_1(t)|\le\varepsilon$ for all $t\in[-R,R]$.
\end{lemma}

\begin{proof}
Let $\varepsilon<\delta\le\frac12$, and let $t\in[-R,R]$. Since $|g_1(t)|=\min_{\tau\in T}|t-\tau|$, there is a point $\tau\in T$ with $|g_1(t)|=|t-\tau|$. Let $p$ and $q$ be the two points $\tau\pm\delta$, where $p$ is on the same side of $\tau$ as $t$. If $t=\tau$, either choice is permitted. Both points are in $[-R,R]$ because $|\tau|+\delta\le\frac32\le R$. Since the distance between different points of $T$ is at least $1$, we have $|g_1(p)|=|g_1(q)|=\delta$. The function $g_1$ changes its sign at $\tau$ and has no zero between $\tau$ and any of the points $t$, $p$, and $q$. With the sign $s\in\{-1,1\}$ of $g_1(p)$, we therefore have $s\,g_1(t)=|g_1(t)|$ and $s\,g_1(q)=-\delta$. Because $\delta>\varepsilon$, the assumption on $h$ yields $s\,h(p)>0$ and $s\,h(q)<0$.

The distance between $t$ and $q$ is $|g_1(t)|+\delta$. Since $h$ is $1$-Lipschitz, $s\,h(t)\le s\,h(q)+|g_1(t)|+\delta<s\,g_1(t)+\delta$. For the opposite inequality, we distinguish two cases. If $|g_1(t)|>\varepsilon$, the assumption on $h$ yields $s\,h(t)=|h(t)|\ge|g_1(t)|-\varepsilon>s\,g_1(t)-\delta$. If $|g_1(t)|\le\varepsilon$, the distance between $t$ and $p$ is $\delta-|g_1(t)|$, so that $s\,h(t)\ge s\,h(p)-\delta+|g_1(t)|>s\,g_1(t)-\delta$. In both cases, $|h(t)-g_1(t)|<\delta$. This holds for every $\delta$ with $\varepsilon<\delta\le\frac12$, which proves the claim.
\end{proof}

\begin{proof}[Proof of Corollary~\ref{cor:certified}]
Let $g_1(t)=|t|-1$ or $g_1(t)=\mathcal N(t)$, so that $g(x)=g_1(\langle v,x\rangle)$, and let $\mathcal X=\{x\in\mathbb R^d:\|x\|\le R\}$. Let $f$ be a network that satisfies the conditions in Corollary~\ref{cor:certified}. For $t\in[-R,R]$, the input $tv$ belongs to $\mathcal X$ and satisfies $g(tv)=g_1(t)$. The function $h(t)=f(tv)$ is $1$-Lipschitz and satisfies the assumptions of Lemma~\ref{lem:certified}, so that $|f(tv)-g_1(t)|\le\varepsilon$ for all $t\in[-R,R]$. We apply Proposition~\ref{prop:segment}(a) with $x_0=0$ to the absolute value function with $c=-1$ or to the $\mathcal N$-function with $c=0$. The depth of $f$ is therefore at least the minimum depth on $[-R,R]$ with error $\varepsilon$ for the absolute value function if $g(x)=|\langle v,x\rangle|-1$ and for the $\mathcal N$-function if $g(x)=\mathcal N(\langle v,x\rangle)$.

Conversely, suppose that this minimum depth is finite, and consider a network of this depth that approximates the same function on $[-R,R]$ with error at most $\varepsilon$. Every $x\in\mathcal X$ satisfies $|\langle v,x\rangle|\le R$. By Proposition~\ref{prop:segment}(b) with the same $x_0$ and $c$, there is a network $f$ of the same depth and with the same activation functions such that $|f(x)-g(x)|\le\varepsilon$ for all $x\in\mathcal X$. For every $x\in\mathcal X$ with $|g(x)|>\varepsilon$, it follows that $f(x)$ has the same sign as $g(x)$ and that $|f(x)|\ge|g(x)|-\varepsilon$.
\end{proof}

\textbf{Networks that predict the same classes at every input.} Corollary~\ref{cor:certified} does not restrict the predicted class at inputs with $|g(x)|\le\varepsilon$. Now consider networks with $f(x)g(x)\ge0$ and $|f(x)|\ge|g(x)|-\varepsilon$ for every $x$ with $\|x\|\le R$. For two parallel hyperplanes and elementwise monotone activation functions, Corollary~\ref{cor:absdepth}(b) gives the smallest depth, and MaxMin represents $g$ exactly with one hidden layer. For three parallel hyperplanes, that is, for $g(x)=\mathcal N(\langle v,x\rangle)$, and for $0<\varepsilon\le\frac18$, the smallest depth is $\Theta(R/\varepsilon)$ for ReLU if $R\ge\frac{65}2$ and $\Theta(\sqrt R\log(1/\varepsilon))$ for MaxMin if $R\ge\frac{33}2$, as in Theorems~\ref{thm:relu} and~\ref{thm:maxmin}. The lower bounds follow from Corollary~\ref{cor:certified}.

For the upper bounds, let $R'=1.01R$ and $\ell'=R'-\frac12$, and consider the network for the interval $[-R',R']$ from the proof of Theorem~\ref{thm:maxminexplicit}(b) with $\xi^2\le\varepsilon$ or from the proof of Theorem~\ref{thm:reluexplicit}(b). Its depth has the stated order, and its output on this interval is $f_1(y)=Aa(y)+Gc(y)$. For MaxMin, $\xi^2\le\varepsilon$ yields $0\le\ell'(1-A)\le\varepsilon$ and $0\le1+G\le\varepsilon$, as shown in that proof. For ReLU, the proof of Theorem~\ref{thm:reluexplicit}(b) yields $0\le\ell'(1-A)\le\varepsilon$ and $0\le1+G\le1.74\,\varepsilon$. In both cases, $A\ge0.99$ and $-1\le G<-0.78$. The function $f_1$ is odd, and for $y\ge0$, it is equal to $Gy$ for $y\le\frac12$ and to $A(y-y_0)$ for $y\ge\frac12$, where $y_0=\frac12+\frac{|G|}{2A}$. We have $0.89\le y_0\le1.01$. Since MaxMin and ReLU are positively homogeneous, dividing all biases of the network by $y_0$ yields a network with the same weight matrices and the output $f_2(x)=f_1(y_0x)/y_0$. For $0\le x\le R$, we have $y_0x\le R'$ and
\begin{equation*}
f_2(x)=\begin{cases}Gx,&x\le\frac1{2y_0},\\A(x-1),&x\ge\frac1{2y_0}.\end{cases}
\end{equation*}
Since $f_1$ is continuous, $f_2(x)=\max\{Gx,A(x-1)\}$ for $0\le x\le R$, whereas $\mathcal N(x)=\max\{-x,x-1\}$. For $0\le x\le1$, it follows that $\mathcal N(x)\le f_2(x)\le0$. The difference $f_2(x)-\mathcal N(x)$ is at most $(1+G)x\le\frac{1+G}{2y_0}\le\varepsilon$ if $x\le\frac1{2y_0}$, and at most $(1-A)(1-x)\le\varepsilon$ otherwise. For $1\le x\le R$, we have $0\le f_2(x)\le\mathcal N(x)$ and $\mathcal N(x)-f_2(x)=(1-A)(x-1)\le(1-A)\ell'\le\varepsilon$. Since both functions are odd, the network $x\mapsto f_2(\langle v,x\rangle)$ has the required properties. By Proposition~\ref{prop:residual}, the result for MaxMin also holds for residual networks and networks of sandwich layers with ReLU.

\textbf{Three training points.} The condition in Corollary~\ref{cor:certified} concerns every input in a ball, whereas the proof of the lower bound in Theorem~\ref{thm:abs} uses only three inputs. This proof therefore also limits the certified radii that a network can provide at three training points. Consider three training points on a line in $\mathbb{R}^d$ such that the distance between adjacent points is $R$, the middle point belongs to one class, and the two outer points belong to the other class. The class that a network $f$ predicts at an input $x$ is given by the sign of $f(x)$, and since $f$ is $1$-Lipschitz, $|f(x)|$ is a certified radius at every correctly classified training point $x$. When all three training points are classified correctly, the values of $f$ at adjacent points have opposite signs and differ by at most $R$, so that the smallest of the three certified radii is at most $R/2$ for every $1$-Lipschitz function.

\begin{corollary}\label{cor:threepoints}
Let $R>0$, $L\ge1$, and $x_0\in\mathbb{R}^d$, and let $v\in\mathbb{R}^d$ be a unit vector. Suppose that the training point $x_0$ belongs to one class and that the training points $x_0-Rv$ and $x_0+Rv$ belong to the other class. Among all networks $f$ of depth $L$ and any width that have elementwise monotone activation functions and classify all three training points correctly, the largest possible value of the smallest certified radius $|f(x)|$ at the three training points is $R/2-E_L$, where $E_L$ is the minimum error in Theorem~\ref{thm:abs}. This value is attained by a ReLU network. With MaxMin, the largest possible value is $R/2$ for every $L\ge1$.
\end{corollary}

The upper bound for elementwise monotone activation functions is obtained as follows. If a network $f$ classifies all three training points correctly and provides a certified radius of at least $m$ at each of them, we can assume that $f$ is negative at the middle point $x_0$, since $f$ can otherwise be replaced by $-f$. The quantity $\frac12(f(x_0+Rv)+f(x_0-Rv))-f(x_0)$ is then at least $2m$. However, the proof of Theorem~\ref{thm:abs} shows that this quantity is at most $R-2E_L$ for every network of depth $L$ with elementwise monotone activation functions, which implies that $m$ is at most $R/2-E_L$.

For odd $L$, the value $R/2-E_L$ is the fraction $(L+1)/(L+3)$ of the value $R/2$ that a MaxMin network attains. For example, a ReLU network with three hidden layers attains at most $2/3$ of $R/2$, and a ReLU network with nine hidden layers attains at most $5/6$ of $R/2$, whereas a MaxMin network with a single hidden layer attains $R/2$. The fraction $(L+1)/(L+3)$ does not depend on $R$, on the input dimension $d$, or on the width of the network. With elementwise monotone activation functions, it can therefore be increased only by increasing the depth.

\begin{proof}[Proof of Corollary~\ref{cor:threepoints}]
Multiplying the last affine map of a network by $-1$ preserves its depth, its activation functions, and the magnitude of its output. We can therefore assume that the correct class is given by a negative output at $x_0$ and by a positive output at $x_0-Rv$ and $x_0+Rv$. Let $f$ be a $1$-Lipschitz function that classifies the three training points correctly, and let $m>0$ be the smallest value of $|f(x)|$ at these points, so that $f(x_0\pm Rv)\ge m$ and $f(x_0)\le-m$.

\emph{Upper bounds.} Since $f$ is $1$-Lipschitz, $2m\le f(x_0+Rv)-f(x_0)\le R$ and hence $m\le\frac R2$. Now let $f$ be a network of depth $L$ with elementwise monotone activation functions. As shown in the proof of Proposition~\ref{prop:segment}(a), the function $f_1(t)=f(x_0+tv)$ is a network of depth $L$ with one-dimensional input and the same activation functions. Proposition~\ref{prop:threepoints} and~\eqref{eq:ELTL} therefore yield
\begin{equation*}
2m\le\tfrac12\bigl(f_1(R)+f_1(-R)\bigr)-f_1(0)\le R\sqrt{T_L}=R-2E_L ,
\end{equation*}
which implies $m\le\frac R2-E_L$. The number $\frac R2-E_L$ is positive because $T_L>0$.

\emph{Networks that attain the bounds.} By Theorem~\ref{thm:abs}, there is a ReLU network $h$ of depth $L$ with $\bigl|h(t)-|t|\bigr|\le E_L$ for all $t\in[-R,R]$. As shown in the proof of Proposition~\ref{prop:segment}(b), the function $f(x)=h(\langle v,x-x_0\rangle)-\frac R2$ is a ReLU network of depth $L$. It satisfies $f(x_0\pm Rv)=h(\pm R)-\frac R2\ge\frac R2-E_L$ and $f(x_0)=h(0)-\frac R2\le-\bigl(\frac R2-E_L\bigr)$. It therefore classifies the three training points correctly, and $|f(x)|\ge\frac R2-E_L$ at all of them. With MaxMin, let $h$ be the network of depth $L$ that maps $t$ to $(t,0,0)$, computes the map in Lemma~\ref{lem:maxminmodule} in every hidden layer, and outputs the first component. Since the absolute value function is equal to the identity on $[0,\infty)$, we have $h(t)=|t|$, and the same argument with $E_L$ replaced by $0$ yields $|f(x)|\ge\frac R2$ at the three training points.
\end{proof}

\subsection{Decision Boundaries That Are Not Hyperplanes}\label{app:boundary}

\textbf{Three inputs.} Let $x,p,q\in\mathbb R^d$ with $\|p-x\|=\|q-x\|=r>0$, and let $\theta\in[0,\pi]$ be the angle between $p-x$ and $q-x$. Let $f$ be a network of depth $L\ge0$ with elementwise monotone activation functions, and let $h_k$ be the output of hidden layer $k$ as in~\eqref{eq:hidden}, where $h_0(y)=y$. For $0\le k\le L$, let
\begin{equation}\label{eq:sdgeneral}
s_k=\frac{h_k(p)+h_k(q)-2h_k(x)}{2r},\qquad d_k=\frac{h_k(p)-h_k(q)}{2r}.
\end{equation}
Lemma~\ref{lem:layer}(a) also holds for these vectors. Its proof uses the inputs $R$, $-R$, and $0$ only through the differences of the outputs at $R$ and $0$ and at $-R$ and $0$, and the proof remains valid if these inputs are replaced by $p$, $q$, and $x$ and the factor $R$ is replaced by $r$.

\begin{proposition}\label{prop:threeinputs}
Under the above assumptions on $x$, $p$, $q$, and $f$,
\begin{equation}\label{eq:threeinputs}
f(x)-\tfrac12\bigl(f(p)+f(q)\bigr)\le r\sqrt{1-\frac{1-\cos\theta}{L+2}}.
\end{equation}
If $L\ge1$ and $\theta\le\frac\pi2$, there is a ReLU network $f$ of depth $L$ with three neurons in each hidden layer such that equality holds in~\eqref{eq:threeinputs} and $f(p)=f(q)$.
\end{proposition}

\begin{proof}
\emph{Upper bound.} Since $s_0=\frac{(p-x)+(q-x)}{2r}$ and $d_0=\frac{(p-x)-(q-x)}{2r}$, we have $\|s_0\|^2=\cos^2\frac\theta2$, $\|d_0\|^2=\sin^2\frac\theta2$, and $\langle s_0,d_0\rangle=0$. For $0\le k\le L$, let $\lambda_k=1$ and $\mu_k=\frac{L-k}{L-k+2}$. We claim that
\begin{equation}\label{eq:chaingeneral}
\|s_k\|^2+\mu_k\|d_k\|^2\le\|s_{k-1}\|^2+\mu_{k-1}\|d_{k-1}\|^2,\qquad 1\le k\le L.
\end{equation}
With $j=L-k+1\ge1$, we have $\mu_{k-1}=\frac j{j+2}>0$ and $\mu_k=\frac{j-1}{j+1}=1-\frac2{j+1}\le1-\frac2{j+2}=\mu_{k-1}$. Moreover,
\begin{equation*}
(1+\mu_k)\Bigl(1+\frac1{\mu_{k-1}}\Bigr)=\frac{2j}{j+1}\cdot\frac{2(j+1)}j=4,
\end{equation*}
so that~\eqref{eq:chaingeneral} follows from Lemma~\ref{lem:layer}(a). Since $\mu_L=0$ and $\mu_0=\frac L{L+2}$,
\begin{equation*}
\|s_L\|^2\le\|s_0\|^2+\tfrac L{L+2}\|d_0\|^2=1-\tfrac2{L+2}\sin^2\tfrac\theta2=1-\frac{1-\cos\theta}{L+2}.
\end{equation*}
For $L=0$, this also holds because $\|s_0\|^2=\cos^2\frac\theta2=1-\frac{1-\cos\theta}2$. By~\eqref{eq:readout}, the left-hand side of~\eqref{eq:threeinputs} equals $-r\langle w,s_L\rangle$, which is at most $r\|s_L\|$ because $\|w\|\le1$.

\emph{Equality.} Let $L\ge1$ and $\theta\le\frac\pi2$, and let $a=\cos^2\frac\theta2$ and $b=\sin^2\frac\theta2$, so that $a\ge b$. Let $y_0=x$, $y_1=p$, and $y_{-1}=q$, so that $y_t$ is defined for $t\in\{-1,0,1\}$. Then $y_t=x+|t|\,rs_0+t\,rd_0$. The proof of Lemma~\ref{lem:relulayer} considers every input separately. The lemma therefore also applies to the three inputs $y_t$ with $h_k(y_t)=c_k+|t|\,rs_k+t\,rd_k$ in place of $h_k(x)=c_k+|x|s_k+xd_k$. We construct $L$ hidden layers for which $\langle s_k,d_k\rangle=0$ and, with $j=L-k$,
\begin{equation}\label{eq:normsgeneral}
\|s_k\|^2=a+\frac{(L+1)^2-(j+1)^2}{(L+2)^2}\,b,\qquad\|d_k\|^2=\frac{(j+2)^2}{(L+2)^2}\,b .
\end{equation}
For $k=0$, \eqref{eq:normsgeneral} holds. Suppose that it holds for some $k<L$, so that $j\ge1$. We apply Lemma~\ref{lem:relulayer} with
\begin{equation*}
\beta=0,\qquad p'=\frac j{L+2}\sqrt{\frac b2},\qquad q'=\frac{j+2}{L+2}\sqrt{\frac b2},\qquad\alpha=\sqrt{\|s_k\|^2-2p'^2},
\end{equation*}
where $p'$ and $q'$ take the places of $p$ and $q$ in this lemma. The argument of the last square root is $a+\frac{(L+1)^2-(j+1)^2-j^2}{(L+2)^2}b\ge a-\frac{L^2}{(L+2)^2}b\ge0$, since $j\le L$ and $a\ge b$. The conditions~\eqref{eq:parameters} hold, and~\eqref{eq:newnorms} yields $\|d_{k+1}\|^2=\frac12(p'+q')^2=\frac{(j+1)^2}{(L+2)^2}b$ and $\|s_{k+1}\|^2=\|s_k\|^2+\frac{(j+1)^2-j^2}{(L+2)^2}b$, so that~\eqref{eq:normsgeneral} holds for $k+1$. For $k=L$, we have $j=0$ and $\|s_L\|^2=a+\frac{(L+1)^2-1}{(L+2)^2}b=a+\frac L{L+2}b$, which is equal to $1-\frac{1-\cos\theta}{L+2}$. With $w=-s_L/\|s_L\|$ and $\langle s_L,d_L\rangle=0$, the resulting network $f$ satisfies $f(p)=f(q)$ and $f(x)-f(p)=r\|s_L\|$.
\end{proof}

\textbf{Two nearest points.} Let $B$, $\Omega_+$, $\Omega_-$, and $g$ be as in Section~\ref{sec:segment}. The regions $\Omega_+$ and $\Omega_-$ are nonempty, disjoint, and open, $B$ is the complement of their union, and every point of $B$ belongs to the closures of both regions. A network $f$ predicts the same classes as the classifier on an open set $U$ if $f\ge0$ on $U\cap\Omega_+$ and $f\le0$ on $U\cap\Omega_-$.

\begin{lemma}\label{lem:twonearest}
Let $x\notin B$, and let $p,q\in B$ be two different points with $\|p-x\|=\|q-x\|=|g(x)|$. Let $\theta\in(0,\pi]$ be the angle between $p-x$ and $q-x$. If a network $f$ of depth $L\ge0$ has elementwise monotone activation functions and predicts the same classes as the classifier on an open set that contains $p$ and $q$, then
\begin{equation}\label{eq:twonearest}
|f(x)|\le|g(x)|\sqrt{1-\frac{1-\cos\theta}{L+2}}\le\Bigl(1-\frac{1-\cos\theta}{2(L+2)}\Bigr)|g(x)| .
\end{equation}
\end{lemma}

\begin{proof}
Every neighborhood of $p$ contains points of $\Omega_+$ at which $f\ge0$ and points of $\Omega_-$ at which $f\le0$. Since $f$ is continuous, $f(p)=0$. The same argument yields $f(q)=0$. Proposition~\ref{prop:threeinputs} with $r=|g(x)|$ yields the first inequality with $f(x)$ in place of $|f(x)|$. It also yields this inequality with $-f(x)$ in place of $|f(x)|$, since $-f$ is a network of the same depth with the same activation functions. The second inequality follows from $\sqrt{1-y}\le1-\frac y2$ for $0\le y\le1$.
\end{proof}

\begin{proof}[Proof of Theorem~\ref{thm:boundary}]
\emph{Part (a).} By Lemma~\ref{lem:twonearest}, it suffices to find a point $x\notin B$ that has two different nearest points $p$ and $q$ in $B$. The claim then holds with $c=\frac{1-\cos\theta}2\in(0,1]$ and with an open ball around the origin that contains $p$ and $q$. Suppose, for a contradiction, that every $x\notin B$ has only one nearest point in $B$. The set $B$ is closed, and it is nonempty because $\mathbb R^d$ is connected. Every point of $B$ is its own nearest point. Hence, every point of $\mathbb R^d$ has a unique nearest point in $B$, and $B$ is convex by the theorem of Bunt and Motzkin~\citep[Theorem~3.2]{aragon2014applications}. The interior of $B$ is empty, since every point of $B$ belongs to the closure of $\Omega_+$. Since a convex set with empty interior is contained in a hyperplane, $B$ is contained in a hyperplane $H$. Suppose that there is a point $h\in H\setminus B$. Every point outside $H$ is connected to $h$ by a line segment that meets $H$ only at $h$, and every point of $H\setminus B$ has a neighborhood that is contained in $\mathbb R^d\setminus B$ and contains points outside $H$. The set $\mathbb R^d\setminus B$ is therefore connected, which contradicts $\mathbb R^d\setminus B=\Omega_+\cup\Omega_-$. Hence, $B=H$, which contradicts the assumption that $B$ is not a hyperplane.

\emph{Part (b).} Let $x\in\Omega_+$ be an input at which $g$ attains its maximum $\rho$ over $\Omega_+$. Such an input exists because the closure of $\Omega_+$ is compact, $\operatorname{dist}(\cdot,B)$ is continuous, and the boundary of $\Omega_+$ is contained in $B$. Let $N$ be the compact set of the points in $B$ that are nearest to $x$. We show that $x$ belongs to the convex hull of $N$. Otherwise, there are a unit vector $v$ and a number $\eta>0$ with $\langle v,p-x\rangle\le-\eta$ for all $p\in N$. The set $V=\{p:\langle v,p-x\rangle<-\frac\eta2\}$ is an open set that contains $N$. For $p\in B\cap V$ and $t>0$,
\begin{equation*}
\|x+tv-p\|^2=\|x-p\|^2-2t\langle v,p-x\rangle+t^2\ge\rho^2+t\eta .
\end{equation*}
The closed set $B\setminus V$ contains no point of $N$, so that there is a number $\kappa>0$ with $\|x-p\|\ge\rho+\kappa$ for all $p\in B\setminus V$. For all sufficiently small $t>0$, the point $x+tv$ therefore belongs to $\Omega_+$ and has a distance larger than $\rho$ from $B$, which contradicts the choice of $x$.

Hence, there are points $p_1,\dots,p_m\in N$ and numbers $c_1,\dots,c_m>0$ with $\sum_ic_i(p_i-x)=0$. Taking the inner product of both sides with $p_1-x$ yields $\sum_{i\ge2}c_i\langle p_i-x,p_1-x\rangle=-c_1\rho^2<0$, so that $\langle p_i-x,p_1-x\rangle<0$ for some $i\ge2$. The angle $\theta$ between $p_i-x$ and $p_1-x$ satisfies $\cos\theta<0$. Since $p_1$ and $p_i$ belong to the closure of $\Omega_+$, Lemma~\ref{lem:twonearest} yields $|f(x)|\le\rho\sqrt{1-\frac{1-\cos\theta}{L+2}}<\rho\sqrt{\frac{L+1}{L+2}}$.
\end{proof}

\textbf{Minimum depth for the signed distance function.} Let $B$ be a decision boundary that is not a hyperplane, let $x$, $p$, $q$, and $\theta$ be as in the proof of Theorem~\ref{thm:boundary}(a), and let $r=|g(x)|$. We can assume $x\in\Omega_+$, since otherwise $f$ and $g$ can be replaced by $-f$ and $-g$. If a network $f$ approximates $g$ with error at most $\varepsilon$ on a set that contains $x$, $p$, and $q$, then $f(x)\ge r-\varepsilon$, $f(p)\le\varepsilon$, and $f(q)\le\varepsilon$. Proposition~\ref{prop:threeinputs} therefore yields $r-2\varepsilon\le r\bigl(1-\frac{1-\cos\theta}{2(L+2)}\bigr)$, which is equivalent to
\begin{equation*}
L\ge\frac{r(1-\cos\theta)}{4\varepsilon}-2 .
\end{equation*}

\textbf{Rate for two parallel hyperplanes.} Let $v$ be a unit vector, and let $g(x)=|\langle v,x\rangle|-1$ be the signed distance function for the two hyperplanes $\langle v,x\rangle=\pm1$. Let $R>1$ and $L\ge1$. By Proposition~\ref{prop:construction} and a suitable output layer, there is a ReLU network with the output $\sqrt{T_L}\,(|t|-1)$ for $t\in[-R,R]$. As shown in the proof of Proposition~\ref{prop:segment}(b), $f(x)=\sqrt{T_L}\,g(x)$ for $\|x\|\le R$ is then the output of a ReLU network of depth $L$. This network predicts the same classes on the ball $\{\|x\|<R\}$. Moreover, $\sqrt{T_L}\ge\frac L{L+2}$. For odd $L$, this holds because $\frac{L+1}{L+3}\ge\frac L{L+2}$. For even $L$, the inequality $\sqrt{T_L}\ge\frac L{L+2}$ is equivalent to $(L+2)^2\ge L(L+4)$. Therefore, $|f(x)|\ge\bigl(1-\frac2{L+2}\bigr)|g(x)|$ for all $\|x\|\le R$, and the rate $1/L$ in Theorem~\ref{thm:boundary}(a) cannot be improved.

\input{appendix/curved_boundaries}

\input{appendix/extensions}

\section{Networks in Section~\ref{sec:intro}}\label{app:intro}

\subsection{Networks in Figure~\ref{fig:targets}}\label{app:figone}

\textbf{ReLU networks.} Figure~\ref{fig:targets}(a) shows the networks from the proof of Theorem~\ref{thm:abs} for $R=2$ and $L\in\{1,3,9\}$. Their outputs are $\sqrt{T_L}\,|x|+1-\sqrt{T_L}$, where $\sqrt{T_L}=\frac{L+1}{L+3}$.

\textbf{MaxMin network with one hidden layer.} Figure~\ref{fig:targets}(b) shows the function
\begin{equation*}
f(x)=\tfrac37x+\tfrac27\bigl|x-\tfrac12\bigr|-\tfrac27\bigl|x+\tfrac12\bigr| .
\end{equation*}
By Lemma~\ref{lem:maxminmodule}, one hidden layer of six neurons with MaxMin computes this function. The input is mapped to $v_1=\sqrt{\frac27}(x-\frac12)$, $v_2=\sqrt{\frac27}(x+\frac12)$, and $v_3=\sqrt{\frac37}x$, and the output is $\sqrt{\frac27}|v_1|-\sqrt{\frac27}|v_2|+\sqrt{\frac37}v_3$. The linear parts of these two affine maps have norm $1$.

\textbf{MaxMin network with three hidden layers.} Let
\begin{equation*}
J=\begin{pmatrix}1&0&0\\-1&0&0\\0&1&0\\0&-1&0\\0&0&1\\0&0&1\end{pmatrix},\qquad
N_1=\begin{pmatrix}0.446420514\\0.446420514\\-0.318421272\end{pmatrix},\qquad
N_4=\begin{pmatrix}-0.116183601\\0.116183601\\-0.687739602\end{pmatrix}^{\!\top},
\end{equation*}
\begin{equation*}
N_2=\begin{pmatrix}-0.03578&-0.464215&-0.18226\\0.464215&0.03578&-0.18226\\-0.18226&0.18226&-0.428435\end{pmatrix},\qquad
N_3=\begin{pmatrix}-0.16128&-0.338715&0.33054\\0.338715&0.16128&0.33054\\0.33054&-0.33054&-0.177435\end{pmatrix}.
\end{equation*}
The weight matrices of the network are $W_1=JN_1$, $W_2=JN_2J^\top$, $W_3=JN_3J^\top$, and $W_4=N_4J^\top$. Its biases are $b_k=\tau_kJ(1,-1,0)^\top$ for $k\in\{1,2,3\}$ and $b_4=0$, where $\tau_1=0.223217328$, $\tau_2=0.472519575$, and $\tau_3=0.32038701$. Every hidden layer consists of six neurons with MaxMin, which acts on the pairs of neurons $(1,2)$, $(3,4)$, and $(5,6)$.

\begin{proposition}\label{prop:figone}
The weight matrices $W_1,\dots,W_4$ have spectral norms of at most $1$. The output $f$ of the network satisfies $\max_{|x|\le2}|f(x)-\mathcal N(x)|<10^{-3}$ and $f\ne\mathcal N$ on $[-2,2]$.
\end{proposition}

\begin{proof}
All entries are rational numbers, and all computations in this proof can be carried out in exact arithmetic.

\emph{Spectral norms.} Since $J^\top J=2I$, we have $\|W_1\|=\sqrt2\,\|N_1\|$, $\|W_2\|=2\|N_2\|$, $\|W_3\|=2\|N_3\|$, and $\|W_4\|=\sqrt2\,\|N_4\|$. Direct computation yields $2\|N_1\|^2<0.99995$ and $2\|N_4\|^2<0.99997$. For $i\in\{2,3\}$, the three leading principal minors of $I-4N_i^\top N_i$ are positive, so that $\|2N_i\|<1$.

\emph{Error.} MaxMin maps a vector $J(v_1,v_2,v_3)^\top$ to $J(|v_1|,|v_2|,v_3)^\top$. The network therefore computes $v^{(1)}=N_1x+\tau_1(1,-1,0)^\top$, $v^{(k)}=2N_k(|v^{(k-1)}_1|,|v^{(k-1)}_2|,v^{(k-1)}_3)^\top+\tau_k(1,-1,0)^\top$ for $k\in\{2,3\}$, and $f(x)=2N_4(|v^{(3)}_1|,|v^{(3)}_2|,v^{(3)}_3)^\top$. The function $f$ is piecewise linear. It is odd, because replacing $x$ by $-x$ exchanges $|v^{(k)}_1|$ and $|v^{(k)}_2|$ and changes the sign of $v^{(k)}_3$ for every $k$. On $[0,2]$, it has three breakpoints, which are equal to $0.5000137$, $0.5000158$, and $0.5000482$ up to an error of $10^{-7}$. The difference $f-\mathcal N$ is therefore linear between the consecutive points $0$, $\frac12$, the three breakpoints, and $2$. Its values at these points are, up to an error of $10^{-7}$,
\begin{equation*}
0,\qquad 0.0007536,\qquad 0.0007262,\qquad 0.0007241,\qquad 0.0007220,\qquad -0.0008142 .
\end{equation*}
Since a linear function on an interval attains its maximum and minimum at the endpoints and $f-\mathcal N$ is odd, $|f-\mathcal N|<10^{-3}$ on $[-2,2]$, and $f\ne\mathcal N$.
\end{proof}

The small error of a MaxMin network with three hidden layers in Figure~\ref{fig:targets}(b) is consistent with the image classification experiments of \citet{prach2023nactivation}, in which the certified robust accuracies of networks with the $\mathcal{N}$-activation and networks with MaxMin differ by less than one percentage point in all nine settings.

\subsection{Exact Representations}\label{app:exactrep}

We verify the statements in Section~\ref{sec:intro} on exact representations with one or two hidden layers. The representation of $|x|$ by one hidden layer with MaxMin is given at the end of Section~\ref{app:existing}.

\textbf{ReLU without constraints on the weights.} For all $x\in\mathbb R$,
\begin{align*}
|x|&=\max\{x,0\}+\max\{-x,0\},\\
\mathcal N(x)&=-\max\{-x-\tfrac12,0\}-\max\{x+\tfrac12,0\}+2\max\{x-\tfrac12,0\}+\tfrac12 .
\end{align*}
For $x\le-\frac12$, the right-hand side of the second equation is $x+\frac12+\frac12=x+1$. For $-\frac12\le x\le\frac12$, it is $-x-\frac12+\frac12=-x$. For $x\ge\frac12$, it is $-x-\frac12+2x-1+\frac12=x-1$.

\textbf{MaxMin with constraints based on the infinity norm.} Let the operator norm of every weight matrix with respect to the infinity norm be at most $1$, which means that the absolute values of the entries in every row have a sum of at most $1$. One hidden layer computes $|x|=\max\{x,-x\}$ from the pair $(x,-x)$. Furthermore,
\begin{equation*}
\mathcal N(x)=\min\bigl\{\max\{-x,x-1\},\,x+1\bigr\} .
\end{equation*}
For $x\le\frac12$, the maximum is $-x$, and the minimum is $x+1$ if $x\le-\frac12$ and $-x$ otherwise. For $x\ge\frac12$, the maximum is $x-1$, which is less than $x+1$. The first hidden layer applies MaxMin to the pairs $(-x,x-1)$ and $(x+1,x+1)$, the second hidden layer applies MaxMin to the pair $(\max\{-x,x-1\},x+1)$, and the output is the second component of the resulting pair. All rows of the weight matrices contain a single nonzero entry, which is $1$ or $-1$.

\textbf{$\mathcal N$-activation.} For $\theta_1\le\theta_2$, the $\mathcal N$-activation of~\citet{prach2023nactivation} is the continuous function with slope $1$ on $(-\infty,\theta_1]$, slope $-1$ on $[\theta_1,\theta_2]$, and slope $1$ on $[\theta_2,\infty)$ that has the value $-\theta_1$ at $\theta_1$ and the value $-\theta_2$ at $\theta_2$. It is the $\mathcal N$-function for $\theta_1=-\frac12$ and $\theta_2=\frac12$, and it is equal to $|x|$ on $[-R,R]$ for $\theta_1=-R$ and $\theta_2=0$. One hidden layer with a single neuron and weights equal to $1$ therefore represents both functions exactly on $[-R,R]$.

\textbf{$\mathcal N$-activation for parallel hyperplanes.} Let $g$ be the signed distance function for $m\ge2$ parallel hyperplanes that are orthogonal to a unit vector $v$, where the distances between adjacent hyperplanes are arbitrary and the predicted class differs on the two sides of every hyperplane. We show that on every ball, a network with $\lceil(m-1)/2\rceil$ hidden layers, one neuron in each hidden layer, and the $\mathcal N$-activation is equal to $g$. Since $g(x)$ depends only on $\langle v,x\rangle$ and the first weight matrix can be $v^\top$, it suffices to consider a one-dimensional input on a bounded interval. As a function of $\langle v,x\rangle$, $g$ is continuous and piecewise linear, its slopes alternate between $1$ and $-1$, and its breakpoints are the $m-1$ midpoints between adjacent hyperplanes. If $m-1$ is odd, we add a breakpoint outside the interval, so that the number of breakpoints is $2l$ with $l=\lceil(m-1)/2\rceil$. After replacing $g$ by $-g$ if necessary, the first and the last slope are $1$.

Let $h:\mathbb R\to\mathbb R$ be a continuous piecewise linear function with $2l$ breakpoints whose slopes alternate between $1$ and $-1$ and whose first and last slopes are $1$. We show by induction on $l$ that $h$ is, up to an additive constant, a composition of translations and $l$ functions of the form of the $\mathcal N$-activation. The induction step is the one in the proof of Lemma~3 of \citet{prach2023nactivation}. For $l=0$, $h$ is the sum of the identity and a constant. For $l\ge1$, let $a$ be a local maximizer of $h$ with the largest value, and let $b$ be a local minimizer to the right of $a$ with the smallest value, which exists because the last slope is $1$. Since the first and the last slope of $h$ are $1$, we have $h\le h(a)$ on $(-\infty,a]$, $h(b)\le h\le h(a)$ on $[a,b]$, and $h\ge h(b)$ on $[b,\infty)$. Let $\tilde h$ be equal to $h-2h(a)$ on $(-\infty,a]$, to $-h$ on $[a,b]$, and to $h-2h(b)$ on $[b,\infty)$. This function is continuous and has slope $1$ on both sides of $a$ and on both sides of $b$. Therefore, its breakpoints are the $2l-2$ breakpoints of $h$ other than $a$ and $b$, its slopes alternate between $1$ and $-1$, and its first and last slopes are $1$. In addition, $\tilde h\le-h(a)$ on $(-\infty,a]$, $-h(a)\le\tilde h\le-h(b)$ on $[a,b]$, and $\tilde h\ge-h(b)$ on $[b,\infty)$. Since $h(b)\le h(a)$, the $\mathcal N$-activation with $\theta_1=-h(a)\le\theta_2=-h(b)$ therefore maps $\tilde h(x)$ to $h(x)$ for every $x$. By the induction hypothesis, $\tilde h$ is obtained with $l-1$ hidden layers, so that $h$ is obtained with $l$ hidden layers.

%% file: appendix/curved_boundaries.tex
\subsection{Decision Boundaries With Varying Normals}\label{app:curved}

This section considers networks with activation functions from a larger class. For $V\ge0$, let $\mathcal A_V$ be the set of all $1$-Lipschitz functions $\varphi:\mathbb R\to\mathbb R$ whose derivative agrees almost everywhere with a function of total variation at most $V$ on $\mathbb R$. The total variation of the derivative is $0$ for the identity, $1$ for ReLU, at most $1$ for leaky ReLU, and $4$ for the $\mathcal N$-activation. For the absolute value function, soft-thresholding, and tanh, it is $2$. By Proposition~\ref{prop:residual}, MaxMin networks and residual networks represent the same functions as networks of the same depth in which every neuron applies the absolute value function or the identity, so that the results for $\mathcal A_2$ apply to them. The first part of the proof for sandwich layers in Section~\ref{app:residual} shows that these results also apply to networks with sandwich layers and ReLU.

\begin{definition}\label{def:varying}
A closed set $B\subseteq\mathbb R^d$ has \emph{varying normals} if there are $\ell>0$, $t>0$, an exponent $\alpha\in(\frac14,1]$, and continuously differentiable functions $p:[0,\ell]\to B$ and $n:[0,\ell]\to\mathbb R^d$ whose derivatives are H\"older continuous with exponent $\alpha$ such that $\|n(r)\|=1$ and $\operatorname{dist}(p(r)+t\,n(r),B)=t$ for all $r\in[0,\ell]$, and $n$ is not constant.
\end{definition}

\begin{lemma}\label{lem:varying}
Let $B\subseteq\mathbb R^d$ be closed. Each of the following conditions implies that $B$ has varying normals.
\begin{enumerate}
\item[(a)] There are an open set $O\subseteq\mathbb R^d$ and a connected hypersurface $S$ of class $C^3$ without boundary in $O$ such that $B\cap O=S$ and $S$ is not contained in a hyperplane.
\item[(b)] There are a point $b\in B$, radii $t_1,t_2>0$, and unit vectors $n_1,n_2$ with $n_2\ne\pm n_1$ such that $\operatorname{dist}(b+t_in_i,B)=t_i$ for $i=1,2$.
\end{enumerate}
\end{lemma}

\begin{proof}
(a) Locally, $S$ has a unit normal field of class $C^2$. If every such field were constant, $S$ would be contained in a hyperplane, because $S$ is connected. Hence, there are a curve $p:[0,\ell]\to S$ of class $C^2$ and a nonconstant unit normal field $n$ of class $C^2$ along $p$. Since $B\cap O=S$ and $S$ is of class $C^2$, every point of the compact set $p([0,\ell])$ has a neighborhood with the following property. There is a number $t_0>0$ such that, for all $t\in(0,t_0]$ and all $r$ for which $p(r)$ is in this neighborhood, the point $p(r)+t\,n(r)$ has $p(r)$ as its unique nearest point in $B$. By compactness, one value of $t>0$ is sufficient for all $r\in[0,\ell]$.

(b) If $\operatorname{dist}(b+t_in_i,B)=t_i$, then $\operatorname{dist}(b+t'n_i,B)=t'$ for all $0<t'\le t_i$, because the open ball with center $b+t'n_i$ and radius $t'$ is contained in the open ball with center $b+t_in_i$ and radius $t_i$. We can therefore assume that $t_1=t_2$. Let $x_i=b+t_1n_i$ and $x=\lambda x_1+(1-\lambda)x_2$ with $\lambda\in[0,1]$. For every $y\in B$,
\begin{equation*}
\|y-x\|^2-\|b-x\|^2=\lambda\bigl(\|y-x_1\|^2-\|b-x_1\|^2\bigr)+(1-\lambda)\bigl(\|y-x_2\|^2-\|b-x_2\|^2\bigr)\ge0 ,
\end{equation*}
where the equality holds because $\|y-x\|^2-\|b-x\|^2$ is an affine function of $x$. Hence, $\operatorname{dist}(x,B)=\|x-b\|$. Since $n_2\ne-n_1$, the segment from $x_1$ to $x_2$ does not contain $b$. Let $t>0$ be the minimum of $\|x-b\|$ on this segment, and let $n(r)$ be the unit vector in the direction of $x-b$ as $x$ moves along this segment with constant speed. By the first statement of this part, $\operatorname{dist}(b+t\,n(r),B)=t$. The function $n$ is infinitely differentiable, it is not constant because $n_1\ne n_2$, and $p(r)=b$ is constant.
\end{proof}

\begin{theorem}\label{thm:curved}
For every $V\ge0$, there is a number $q\in(0,1)$ that depends only on $V$ and has the following property. Let $B$ be the decision boundary of a binary classifier, let $g$ be its signed distance function, suppose that $B$ has varying normals, and let $\ell$, $t$, $p$, and $n$ be as in Definition~\ref{def:varying}.
\begin{enumerate}
\item[(a)] There is a constant $c\in(0,1]$ that depends only on $V$, the classifier, and the choice of $\ell$, $t$, $p$, and $n$ such that for every $L\ge1$ and every network $f$ of depth $L$ and any width with activation functions from $\mathcal A_V$ that predicts the same classes as the classifier, there is an input $x\in\{p(r)+t\,n(r):0\le r\le\ell\}$, which therefore satisfies $|g(x)|=t$, with
\begin{equation}\label{eq:curved}
|f(x)|\le\bigl(1-c\,q^L\bigr)\,|g(x)| .
\end{equation}
\item[(b)] There is a constant $C>0$ that depends only on $V$, the classifier, and the choice of $\ell$, $t$, $p$, and $n$ such that every network of depth $L\ge1$ with activation functions from $\mathcal A_V$ that approximates $g$ on the compact set $\{p(r),\,p(r)+t\,n(r):0\le r\le\ell\}$ with error at most $\varepsilon\in(0,\frac12)$ satisfies $L\ge\frac1C\ln\frac1\varepsilon-C$.
\item[(c)] Suppose that $B$ satisfies the condition in Lemma~\ref{lem:varying}(a) and that every neighborhood of every point in $B$ contains inputs of both classes that do not belong to $B$. Then $\ell$, $t$, $p$, and $n$ can be chosen such that $g(p(r)+t\,n(r))=t$ and $g(p(r)-t\,n(r))=-t$ for all $r\in[0,\ell]$, or such that the same holds for $-g$ in place of $g$. For this choice, there is a constant $c\in(0,1]$ that depends only on $V$, the classifier, and the choice of $\ell$, $t$, $p$, and $n$ such that for every $L\ge1$ and every network $f$ of depth $L$ and any width with activation functions from $\mathcal A_V$ that satisfies $f(x)g(x)\ge0$ at all inputs $x$ in the set $\{p(r)+t\,n(r),\,p(r)-t\,n(r):0\le r\le\ell\}$, inequality~\eqref{eq:curved} holds at an input $x$ in this set.
\end{enumerate}
\end{theorem}

Part~(c) requires the correct class only at inputs whose distance to $B$ is $t$, so that the network can predict a different class at inputs that are closer to $B$. This property is relevant for piecewise linear networks. Suppose that $B$ contains a hypersurface as in Lemma~\ref{lem:varying}(a), and let $f$ be a network that is piecewise linear with finitely many linear regions and predicts the same classes at all inputs outside $B$. Then $f=0$ on $B$. One of the linear regions contains points of $B$ that do not lie in a common hyperplane, because a connected hypersurface of class $C^1$ that is contained in a finite union of hyperplanes is contained in one of them. Hence, $f=0$ on this entire region, which contains inputs that do not belong to $B$. A MaxMin network whose output does not vanish identically on any linear region therefore predicts a different class at some inputs close to $B$. Part~(c) still applies to such a network if it predicts the correct class at the inputs considered in part~(c).

Theorem~\ref{thm:curvedmain} follows from Theorem~\ref{thm:curved} and Lemma~\ref{lem:varying}. If $B$ is curved, Theorem~\ref{thm:curvedmain}(a) is Theorem~\ref{thm:curved}(c), and if $B$ has a corner, it is Theorem~\ref{thm:curved}(a). In both cases, $B$ has varying normals, one choice of $\ell$, $t$, $p$, and $n$ is fixed for each classifier, and the compact set in Theorem~\ref{thm:curved}(b) is contained in a ball. A network of depth $0$ is also a network of depth $1$ whose activation functions are the identity, so that Theorem~\ref{thm:curved}(b) with $C+1$ in place of $C$ also holds for $L=0$.

\textbf{Functions on the circle.} Let $\mathbb T=\mathbb R/2\pi\mathbb Z$ with the distance $d(s,r)=\min_{k\in\mathbb Z}|s-r+2\pi k|$. For $v\in L^2(\mathbb T)$, let
\begin{equation*}
[v]^2=\int_{\mathbb T}\int_{\mathbb T}\frac{|v(s)-v(r)|^2}{d(s,r)^{3/2}}\,ds\,dr\in[0,\infty],
\end{equation*}
which is the square of a seminorm. For $v:\mathbb T\to\mathbb R^m$, we use the same definition with the Euclidean norm, so that $[v]^2$ is the sum of $[v_i]^2$ over the components.

\begin{lemma}\label{lem:hardy}
There is an absolute constant $C_1\ge1$ with the following property. Let $u:\mathbb T\to\mathbb R$ be Lipschitz continuous, and suppose that the set $Z=\{s:u(s)=0\}$ is not empty. Then
\begin{equation*}
\int_{\mathbb T}\frac{|u'(s)|^2}{\operatorname{dist}(s,Z)^{1/2}}\,ds\le C_1[u']^2 ,
\end{equation*}
where the integrand is defined to be $0$ on $Z$.
\end{lemma}

\begin{proof}
The set $\mathbb T\setminus Z$ is a countable union of disjoint open arcs whose end points belong to $Z$. If $I$ is such an arc, then $\int_Iu'=0$, and $\operatorname{dist}(s,Z)$ is equal to the distance from $s$ to the end points of $I$ for $s\in I$. It suffices to show that for every interval $I=(0,\lambda)$ and every $v\in L^2(I)$ with $\int_Iv=0$,
\begin{equation}\label{eq:hardyinterval}
\int_I\frac{|v(s)|^2}{\min\{s,\lambda-s\}^{1/2}}\,ds\le C_1J(I,I),\qquad J(I',I'')=\int_{I'}\int_{I''}\frac{|v(s)-v(r)|^2}{|s-r|^{3/2}}\,ds\,dr ,
\end{equation}
because $d(s,r)\le|s-r|$ on $I$ and the sum of $J(I,I)$ over all arcs is at most $[u']^2$. By scaling, we can assume that $\lambda=1$, and by symmetry, it suffices to bound the integral over $(0,\frac12)$. Let $I_k=(2^{-k-1},2^{-k})$ for $k\ge0$, let $m_k$ be the mean of $v$ on $I_k$, and let $w_k=|I_k|^{1/2}=2^{-(k+1)/2}$. Since $|s-r|\le|I_k|$ for $s,r\in I_k$,
\begin{equation*}
\int_{I_k}|v-m_k|^2\le\frac1{|I_k|}\int_{I_k}\int_{I_k}|v(s)-v(r)|^2\,ds\,dr\le|I_k|^{1/2}J(I_k,I_k).
\end{equation*}
On $I_k$, the weight $s^{-1/2}$ is at most $|I_k|^{-1/2}$. Therefore,
\begin{equation}\label{eq:hardyone}
\int_{I_k}\frac{|v|^2}{s^{1/2}}\,ds\le2J(I_k,I_k)+2w_km_k^2 .
\end{equation}
For $k\ge1$, we have $|I_{k-1}|=2|I_k|$ and $|s-r|\le3|I_k|$ for $s\in I_k$ and $r\in I_{k-1}$, so that
\begin{equation*}
|m_k-m_{k-1}|^2\le\frac1{|I_k||I_{k-1}|}\int_{I_k}\int_{I_{k-1}}|v(s)-v(r)|^2\,dr\,ds\le\frac{3^{3/2}}{2}|I_k|^{-1/2}J(I_k,I_{k-1}).
\end{equation*}
Let $a_k=w_k^{1/2}|m_k|$. Since $w_k^{1/2}=2^{-1/4}w_{k-1}^{1/2}$, it follows that $a_k\le2^{-1/4}a_{k-1}+(3J(I_k,I_{k-1}))^{1/2}$ for $k\ge1$. By the triangle inequality in the space of square-summable sequences,
\begin{equation*}
(1-2^{-1/4})\Bigl(\sum_{k\ge0}a_k^2\Bigr)^{1/2}\le a_0+\Bigl(3\sum_{k\ge1}J(I_k,I_{k-1})\Bigr)^{1/2},
\end{equation*}
where the inequality is first proved for finite sums. Since $v$ has mean $0$ on $I$, we have $m_0^2\le\frac1{|I_0|}\int_{I_0}\int_I|v(s)-v(r)|^2\,dr\,ds\le2J(I,I)$. Hence, $\sum_ka_k^2$ is at most an absolute constant times $J(I,I)$, and summing~\eqref{eq:hardyone} over $k\ge1$ proves~\eqref{eq:hardyinterval}.
\end{proof}

The following lemma bounds the effect of one neuron on this seminorm. On the real line, the corresponding inequality for $s\mapsto|u(s)|$ and for functions $\varphi$ whose derivative has bounded variation is known from the theory of Besov spaces~\citep{oswald1992boundedness,bourdaud2006calcul}. We include a short proof for functions on the circle.

\begin{lemma}\label{lem:smooth}
Let $C_1$ be the constant from Lemma~\ref{lem:hardy}, let $V\ge0$, and let $\Lambda=2+V\sqrt{1+16C_1}$. For every Lipschitz continuous $u:\mathbb T\to\mathbb R$ and every $\varphi\in\mathcal A_V$,
\begin{equation*}
[(\varphi\circ u)']\le\Lambda\,[u'] .
\end{equation*}
\end{lemma}

\begin{proof}
We first consider $\varphi(\xi)=|\xi-\theta|$ with $\theta\in\mathbb R$. After replacing $u$ by $u-\theta$, we can assume that $\theta=0$. If $u$ has no zero, then $|u|'=u'$ or $|u|'=-u'$. Otherwise, let $Z$ be the set of zeros of $u$. Almost everywhere, $|u|'=\operatorname{sgn}(u)u'$, and $u'=0$ almost everywhere on $Z$. Therefore, $\bigl||u|'(s)-|u|'(r)\bigr|=|u'(s)-u'(r)|$ for almost all pairs $(s,r)$ with $u(s)u(r)\ge0$. If $u(s)u(r)<0$, every arc from $s$ to $r$ contains a zero of $u$, so that $d(s,r)\ge\max\{\operatorname{dist}(s,Z),\operatorname{dist}(r,Z)\}$. With $\bigl||u|'(s)-|u|'(r)\bigr|^2\le2|u'(s)|^2+2|u'(r)|^2$ and $\int_{d(s,r)\ge\rho}d(s,r)^{-3/2}\,dr\le4\rho^{-1/2}$, the pairs with $u(s)u(r)<0$ contribute at most
\begin{equation*}
4\int_{\mathbb T}|u'(s)|^2\,\frac4{\operatorname{dist}(s,Z)^{1/2}}\,ds\le16C_1[u']^2
\end{equation*}
to $[|u|']^2$. Hence, $[|u|']\le\sqrt{1+16C_1}\,[u']$.

Now let $\varphi\in\mathcal A_V$. There are a signed measure $\mu$ on $\mathbb R$ of total variation at most $V$ and a number $a$ with $|a|\le1$ such that $\varphi'(\xi)=a+\frac12\int_{\mathbb R}\operatorname{sgn}(\xi-\theta)\,d\mu(\theta)$ for almost every $\xi$, where $a$ is the mean of the limits of $\varphi'$ at $-\infty$ and $\infty$. Consequently, $(\varphi\circ u)'=a\,u'+\frac12\int_{\mathbb R}|u-\theta|'\,d\mu(\theta)$ almost everywhere, and Minkowski's inequality yields $[(\varphi\circ u)']\le\bigl(1+\frac V2\sqrt{1+16C_1}\bigr)[u']$.
\end{proof}

\begin{proof}[Proof of Theorem~\ref{thm:curved}]
Let $\vartheta(s)=\frac\ell2(1-\cos s)$ for $s\in\mathbb T$, and let $\nu(s)=n(\vartheta(s))$. In the proof of parts~(a) and~(b), let $y(s)=p(\vartheta(s))$ and $\tau=t$, and in the proof of part~(c), let $y(s)=p(\vartheta(s))-t\,\nu(s)$ and $\tau=2t$. In all cases, let $x(s)=y(s)+\tau\,\nu(s)$, so that $x(s)=p(\vartheta(s))+t\,\nu(s)$. The functions $x$ and $y$ are continuously differentiable on $\mathbb T$, and their derivatives are H\"older continuous with exponent $\alpha>\frac14$. Therefore, $M=[x']+[y']$ is finite. It is positive, because otherwise $x$ and $y$ would be constant, whereas $\nu$ is not constant. Since $\nu$ is continuously differentiable and not constant, $\frac1\delta\bigl(\int_{\mathbb T}\|\nu(s+\delta)-\nu(s)\|^2ds\bigr)^{1/2}$ converges to a positive number as $\delta\to0$. Hence, there are $\kappa>0$ and $\delta_0\in(0,1]$ with
\begin{equation}\label{eq:startcurve}
\Bigl(\int_{\mathbb T}\|\nu(s+\delta)-\nu(s)\|^2ds\Bigr)^{1/2}\ge\kappa\delta\qquad\text{for all }0<\delta\le\delta_0 .
\end{equation}

Let $f$ be a network of the form~\eqref{eq:network} with activation functions from $\mathcal A_V$, let $h_k(\cdot)$ be the output of its hidden layer $k$ with $h_0(\xi)=\xi$, and let $D_k(s)=h_k(x(s))-h_k(y(s))$. Then $D_0=\tau\,\nu$ and $f(x(s))-f(y(s))=\langle w,D_L(s)\rangle$, where $w^\top$ is the last weight matrix and $\|w\|\le1$. Let $\eta\in[0,1)$ be a number with
\begin{equation}\label{eq:assumecurve}
\langle w,D_L(s)\rangle\ge(1-\eta)\tau\qquad\text{for all }s\in\mathbb T .
\end{equation}
We show that
\begin{equation}\label{eq:etabound}
\eta\ge c_0\,\frac{\Lambda^{-8L}}L
\end{equation}
with the constant $\Lambda$ from Lemma~\ref{lem:smooth} and a constant $c_0>0$ that depends only on $V$, $\tau$, $M$, $\kappa$, and $\delta_0$.

\emph{Step 1: smoothness.} A weight matrix $W$ of spectral norm at most $1$ satisfies $[W v]\le[v]$ for every $v:\mathbb T\to\mathbb R^m$, and the biases do not affect the derivatives. By Lemma~\ref{lem:smooth}, applied to every neuron, $[(h_k\circ x)']\le \Lambda^k[x']$ and $[(h_k\circ y)']\le \Lambda^k[y']$. Hence, $[D_k']\le \Lambda^kM$ for $0\le k\le L$.

\emph{Step 2: lengths.} Let $Y_k=W_kD_{k-1}$ be the difference between the arguments of the activation functions in layer $k$, and let $\beta_k(s)=\|D_{k-1}(s)\|^2-\|Y_k(s)\|^2\ge0$. Since the activation functions are $1$-Lipschitz, every component satisfies $|D_{k,i}|\le|Y_{k,i}|$. We define the sign $\sigma_{k,i}(s)=-1$ if $D_{k,i}(s)Y_{k,i}(s)<0$ and $\sigma_{k,i}(s)=1$ otherwise, and we write $D_k=U_k+e_k$ with $U_{k,i}=\sigma_{k,i}Y_{k,i}$. Then $|e_{k,i}|=|Y_{k,i}|-|D_{k,i}|$ and hence $\|e_k\|^2\le\|Y_k\|^2-\|D_k\|^2$. Since $\|D_0\|=\tau$ and $\|D_L\|\ge\langle w,D_L\rangle\ge(1-\eta)\tau$, we obtain, for every $s$,
\begin{equation}\label{eq:totalloss}
\sum_{k=1}^L\bigl(\beta_k(s)+\|e_k(s)\|^2\bigr)\le\|D_0(s)\|^2-\|D_L(s)\|^2\le2\eta\tau^2 .
\end{equation}
In addition, $\|D_L(s)-\tau\,w\|^2\le\tau^2-2\tau\cdot(1-\eta)\tau+\tau^2=2\eta\tau^2$.

\emph{Step 3: differences between nearby points.} Let $0<\delta\le\delta_0$. For a function $F$ on $\mathbb T$, let $\Delta F(s)=F(s+\delta)-F(s)$, and let $\|F\|_2=(\int_{\mathbb T}\|F(s)\|^2ds)^{1/2}$. Since $Q=I-W_k^\top W_k$ is positive semidefinite, $\langle\Delta D_{k-1},Q\,\Delta D_{k-1}\rangle\le2\beta_k(s+\delta)+2\beta_k(s)$, so that
\begin{equation}\label{eq:affinediff}
\|\Delta Y_k\|_2^2\ge\|\Delta D_{k-1}\|_2^2-4\int_{\mathbb T}\beta_k .
\end{equation}
For every component, $(\Delta Y_{k,i}(s))^2-(\Delta U_{k,i}(s))^2$ is equal to $0$ if $\sigma_{k,i}(s)=\sigma_{k,i}(s+\delta)$ and to $-4Y_{k,i}(s)Y_{k,i}(s+\delta)$ otherwise. This difference is therefore positive only if $Y_{k,i}(s)Y_{k,i}(s+\delta)<0$, and it is then at most $(\Delta Y_{k,i}(s))^2$. In this case, $Y_{k,i}$ has a zero in $(s,s+\delta)$. Let $Z_{k,i}$ be the set of zeros of $Y_{k,i}$. Every point of $(s,s+\delta)$ then has distance at most $\delta$ from $Z_{k,i}$, so that
\begin{equation*}
(\Delta Y_{k,i}(s))^2\le\delta\int_s^{s+\delta}|Y_{k,i}'(r)|^2\,\mathbf 1\{\operatorname{dist}(r,Z_{k,i})\le\delta\}\,dr .
\end{equation*}
If $Y_{k,i}$ has no zero, the case $Y_{k,i}(s)Y_{k,i}(s+\delta)<0$ does not occur. Otherwise, since $Y_{k,i}'=0$ almost everywhere on $Z_{k,i}$, integrating over $s$ and applying Lemma~\ref{lem:hardy} to $Y_{k,i}$ yields
\begin{equation*}
\int_{\mathbb T}\Bigl((\Delta Y_{k,i})^2-(\Delta U_{k,i})^2\Bigr)ds\le\delta^2\cdot\delta^{1/2}\int_{\mathbb T}\frac{|Y_{k,i}'(r)|^2}{\operatorname{dist}(r,Z_{k,i})^{1/2}}\,dr\le C_1\delta^{5/2}[Y_{k,i}']^2 .
\end{equation*}
Summing over $i$ and using $[Y_k']\le[D_{k-1}']\le \Lambda^{k-1}M$, we obtain
\begin{equation}\label{eq:signdiff}
\|\Delta U_k\|_2^2\ge\|\Delta Y_k\|_2^2-C_1\delta^{5/2}\Lambda^{2(k-1)}M^2 .
\end{equation}
Since $\|\Delta D_k\|_2\ge\|\Delta U_k\|_2-2\|e_k\|_2$, it follows from~\eqref{eq:affinediff} and~\eqref{eq:signdiff} that
\begin{equation*}
\|\Delta D_{k-1}\|_2\le\|\Delta D_k\|_2+2\|e_k\|_2+2\Bigl(\int_{\mathbb T}\beta_k\Bigr)^{1/2}+\sqrt{C_1}\,\delta^{5/4}\Lambda^{k-1}M .
\end{equation*}

\emph{Step 4: conclusion.} We sum this inequality over $k=1,\dots,L$. By the Cauchy--Schwarz inequality and~\eqref{eq:totalloss}, the sum of $\|e_k\|_2+(\int \beta_k)^{1/2}$ is at most $\sqrt{2L}\,(4\pi\eta\tau^2)^{1/2}$. Since $\Lambda\ge2$, the sum of $\Lambda^{k-1}$ is at most $\Lambda^L$. By Step~2, $\|\Delta D_L\|_2\le2(4\pi\eta\tau^2)^{1/2}$. With $D_0=\tau\,\nu$ and~\eqref{eq:startcurve},
\begin{equation*}
\kappa\tau\delta\le\bigl(2+2\sqrt{2L}\bigr)(4\pi\eta)^{1/2}\tau+\sqrt{C_1}\,\delta^{5/4}\Lambda^LM\le C_2\sqrt{L\eta}\,\tau+\sqrt{C_1}\,\delta^{5/4}\Lambda^LM
\end{equation*}
with an absolute constant $C_2$. Let $c_1=\min\{\delta_0,(\kappa\tau/(2\sqrt{C_1}M))^4\}$ and $\delta=c_1\Lambda^{-4L}\le\delta_0$. Then $\sqrt{C_1}\,\delta^{1/4}\Lambda^LM\le\frac12\kappa\tau$, so that $C_2\sqrt{L\eta}\ge\frac12\kappa\delta$. This proves~\eqref{eq:etabound} with $c_0=\kappa^2c_1^2/(4C_2^2)$.

\emph{Part (a).} Let $f$ predict the same classes as the classifier. By the assumption on $B$ in Section~\ref{sec:segment}, every neighborhood of every point of $B$ contains inputs of both classes that do not belong to $B$, so that $f=0$ on $B$ by continuity. The inputs $x(s)$ do not belong to $B$, and $|g(x(s))|=t$. Let $m=\min_s|f(x(s))|$. The minimum is attained because $f$ and $x$ are continuous. If $m=0$, inequality~\eqref{eq:curved} holds for some $x(s)$. Otherwise, $f(x(s))$ has the same sign for all $s$, and after replacing $f$ by $-f$ if necessary, \eqref{eq:assumecurve} holds with $\eta=1-m/t$, where $\eta\ge0$ because $f$ is $1$-Lipschitz. Since $L\le2^L$, \eqref{eq:etabound} yields $m\le(1-c\,q^L)t$ with $q=\frac12\Lambda^{-8}$ and $c=\min\{c_0,1\}$. The constants in the proof of Lemma~\ref{lem:hardy} show that $C_1=1360$ is sufficient, so that $\Lambda\le2+148V$ and one can choose $q=\frac12(2+148V)^{-8}$.

\emph{Part (b).} The function $g$ has the same sign at all inputs $x(s)$, because it is continuous and does not vanish there. We can assume that $g(x(s))=t$. If $f$ approximates $g$ on the given set with error at most $\varepsilon$, then $\langle w,D_L(s)\rangle=f(x(s))-f(y(s))\ge t-2\varepsilon$. If $2\varepsilon<t$, \eqref{eq:etabound} with $\eta=2\varepsilon/t$ yields $\varepsilon\ge\frac t2c\,q^L$, and hence $L\ge(\ln\frac1\varepsilon-\ln\frac2{tc})/\ln\frac1q$. If $2\varepsilon\ge t$, the claimed inequality holds for sufficiently large $C$.

\emph{Part (c).} Let $p:[0,\ell]\to S$ and $n$ be the curve and the unit normal field from the proof of Lemma~\ref{lem:varying}(a), and let $b=p(r)$ with $r\in[0,\ell]$. A sufficiently small open ball with center $b$ is divided by $S$ into two connected open sets, which do not intersect $B$. The classifier predicts the same class at all inputs in each of these two sets, because a connected set that contains inputs of both classes intersects $B$. By assumption, the ball contains inputs of both classes that do not belong to $B$, so that the two sets belong to different classes. The set of all $r$ for which $n(r)$ is directed into the region of the class $1$ is therefore open and closed in $[0,\ell]$. After replacing $g$ by $-g$ and $f$ by $-f$ if necessary, we can assume that $n(r)$ is directed into this region for all $r$. The proof of Lemma~\ref{lem:varying}(a) applies to $n$ and to $-n$, so that there is a number $t>0$ such that $\operatorname{dist}(p(r)+t'n(r),B)=\operatorname{dist}(p(r)-t'n(r),B)=t'$ for all $t'\in(0,t]$ and all $r\in[0,\ell]$. The inputs $p(r)+t'n(r)$ with $0<t'\le t$ therefore belong to the same class, which is the class $1$, and the inputs $p(r)-t'n(r)$ belong to the other class. This yields $g(p(r)+t\,n(r))=t$ and $g(p(r)-t\,n(r))=-t$ for all $r\in[0,\ell]$.

Let $m$ be the minimum of $|f|$ over all inputs $x(s)$ and $y(s)$ with $s\in\mathbb T$. If $m=0$, inequality~\eqref{eq:curved} holds at one of these inputs. Otherwise, the assumption on $f$ yields $f(x(s))\ge m$ and $f(y(s))\le-m$ for all $s$. Hence, \eqref{eq:assumecurve} holds with $\tau=2t$ and $\eta=1-m/t$, where $\eta\ge0$ because $f$ is $1$-Lipschitz and $\|x(s)-y(s)\|=2t$. As in part~(a), \eqref{eq:etabound} yields $m\le(1-c\,q^L)t$ with $q=\frac12\Lambda^{-8}$ and $c=\min\{c_0,1\}$.
\end{proof}

\textbf{Errors close to the decision boundary.} The networks in Theorem~\ref{thm:boundary}(a) and in Theorem~\ref{thm:curved}(a) can also predict a different class at inputs close to $B$. The proofs use the predicted classes at these inputs only to show that $f=0$ at points of $B$. Let $p\in B$, let $x$ be an input with $f(x)\ge0$, and suppose that $f(\bar p)\le0$ holds at an input $\bar p$ of the other class with $\|\bar p-p\|\le s$. Then $f(p)\le s$, because $f$ is $1$-Lipschitz. By the assumption on $B$, such inputs $\bar p\notin B$ exist for every $s>0$. For Theorem~\ref{thm:boundary}(a), let $x$, $p$, $q$, $\theta$, and $c=\frac{1-\cos\theta}2$ be as in its proof. If $f$ predicts the class of the classifier at $x$ and at two inputs $\bar p$ and $\bar q$ of the other class with $\|\bar p-p\|\le s$ and $\|\bar q-q\|\le s$, then Proposition~\ref{prop:threeinputs} yields $|f(x)|-s\le(1-\frac c{L+2})|g(x)|$. For $s=\frac{c\,|g(x)|}{2(L+2)}$, it follows that $|f(x)|\le(1-\frac c{2(L+2)})|g(x)|$. If $p(r)=b$ for all $r$ in Theorem~\ref{thm:curved}(a), as for a corner, it is similarly sufficient that $f$ predicts the class of the classifier at the inputs $b+t\,n(r)$ and at one input of the other class whose distance to $b$ is at most $\frac12c\,q^L\,t$. In this case, $\langle w,D_L(s)\rangle\ge m-\frac12c\,q^Lt$ with $m=\min_s|f(x(s))|$, so that~\eqref{eq:etabound} yields $m\le(1-\frac c2q^L)\,t$.

\textbf{Spheres.} Let $d\ge2$, $R>0$, $0<\varepsilon<R$, and let $j=\lceil\log_2d\rceil$. There is a MaxMin network of depth $j\,\lceil\log_4(2jR/\varepsilon)\rceil$ that approximates the Euclidean norm on $\{x\in\mathbb R^d:\|x\|\le R\}$ with error at most $\varepsilon$. For $m\ge1$, we first construct a network $F_m:\mathbb R^2\to\mathbb R$ of depth $m$ in which every neuron applies the absolute value function or the identity such that
\begin{equation}\label{eq:foldnorm}
\cos\Bigl(\frac\pi{2^{m+1}}\Bigr)\|z\|\le F_m(z)\le\|z\|\qquad\text{for all }z\in\mathbb R^2 .
\end{equation}
The first hidden layer applies the absolute value function to both components of $z$, so that its output has an angle in $[0,\frac\pi2]$ and the same length as $z$. If the output of hidden layer $k$ has an angle in $[0,\frac\pi{2^k}]$, the rotation by $-\frac\pi{2^{k+1}}$ maps this angle into $[-\frac\pi{2^{k+1}},\frac\pi{2^{k+1}}]$, and applying the absolute value function to the second component yields an angle in $[0,\frac\pi{2^{k+1}}]$. After $m$ hidden layers, the angle belongs to $[0,\frac\pi{2^m}]$, and the inner product with the unit vector of angle $\frac\pi{2^{m+1}}$ satisfies~\eqref{eq:foldnorm}. For $d>2$, we append zeros to $x$ until the number of components is $2^j$. In each of $j$ successive steps, we then apply $F_m$ to disjoint pairs of components, which halves the number of components. The output map of one step and the first affine map of the next step are combined into one affine map whose weight matrix has spectral norm at most $1$, so that the resulting network has depth $jm$. Since the Euclidean norm is nondecreasing in the absolute value of every component, the output is between $\cos(\frac\pi{2^{m+1}})^j\|x\|$ and $\|x\|$. The error is therefore at most $Rj(1-\cos\frac\pi{2^{m+1}})\le\frac{\pi^2}8Rj4^{-m}\le2Rj4^{-m}$. By Proposition~\ref{prop:residual}, this network represents the same function as a MaxMin network of the same depth. For $d=2$, $R=1$, and $m=3$, we have $j=1$, and~\eqref{eq:foldnorm} shows that the difference $\|x\|-F_3(x)$ is between $0$ and $1-\cos\frac\pi{16}<0.0193$ on the unit disk. Adding half of this upper bound to the output yields a MaxMin network with three hidden layers and an error of less than $0.0097$, whereas elementwise monotone activation functions require at least $97$ hidden layers for an error of $0.01$ by Proposition~\ref{prop:segmentmain} and Corollary~\ref{cor:absdepth}(a). Since $g(x)=\|x\|-\rho$ is the signed distance function of the sphere with center $0$ and radius $\rho>0$, the network of depth $jm$ constructed above, with its last bias changed by $-\rho$, also approximates $g$ on the ball $\{x\in\mathbb R^d:\|x\|\le R\}$ for every $R>\rho$. Conversely, this sphere has varying normals by Lemma~\ref{lem:varying}(a), and the functions $p$ and $n$ can be chosen such that $n$ is directed toward the center and $t<\rho$, so that all points $p(r)$ and $p(r)+t\,n(r)$ belong to this ball. By Theorem~\ref{thm:curved}(b) and the construction above, the minimum depth of MaxMin for $g$ on this ball is therefore $\Theta(\log\frac1\varepsilon)$ as $\varepsilon\to0$, where the constants depend on $d$, $\rho$, and $R$. The same holds for the $\mathcal N$-activation, because a single neuron with this activation function represents the absolute value function or the identity, up to a constant, on a given bounded interval. In contrast, the minimum depth of elementwise monotone activation functions is at least the minimum depth in Corollary~\ref{cor:absdepth}(a), which is $\Theta(R/\varepsilon)$, because the restriction of the Euclidean norm to a line through the origin is the absolute value function.

The exponential dependence on the depth in Theorem~\ref{thm:curved}(c) cannot be improved for spheres either. Let $t\in(0,\rho)$, let $F$ be the network of depth $jm$ constructed above, whose error on the ball $\{x\in\mathbb R^d:\|x\|\le\rho+t\}$ is at most $\varepsilon_m=2j(\rho+t)4^{-m}$, and let $f=F-\rho$. If $\varepsilon_m<t$, then $f$ predicts the same class as the classifier at every input $x$ with $|g(x)|=t$ and satisfies $|f(x)|\ge t-\varepsilon_m=(1-2j(1+\rho/t)4^{-m})\,|g(x)|$ at these inputs. By Proposition~\ref{prop:residual}, $f$ represents the same function as a MaxMin network and as a residual network of the same depth.

\textbf{ReLU networks for spheres.} The lower bound for elementwise monotone activation functions is attained by ReLU networks up to a constant factor that depends only on the dimension. Let $d\ge2$, $R>0$, $0<\varepsilon\le R$, and $j=\lceil\log_2d\rceil$. We show that there is a ReLU network of depth at most $228\,j\sqrt d\,R/\varepsilon$ that approximates the Euclidean norm on $\{x\in\mathbb R^d:\|x\|\le R\}$ with error at most $\varepsilon$. The construction replaces every absolute value function in $F_m$ by a ReLU network from Theorem~\ref{thm:abs}. The intervals on which these absolute value functions are required become shorter by a factor of $\frac12$ in every layer of $F_m$, so that the depths of the ReLU networks can be chosen such that their sum is bounded by a multiple of $R/\varepsilon$.

\emph{Step 1: two components.} Let $0<\delta\le R$ and $m=\lceil\log_4(4R/\delta)\rceil\ge1$. By~\eqref{eq:foldnorm}, $0\le\|z\|-F_m(z)\le\frac{\pi^2}8R\,4^{-m}\le\frac\delta2$ for all $z\in\mathbb R^2$ with $\|z\|\le R$. We write $F_m(z)=\langle w,\Phi_m\circ\dots\circ\Phi_1(z)\rangle$ with a unit vector $w$, where $\Phi_1(z)=(|z_1|,|z_2|)$ and, for $2\le k\le m$, $\Phi_k(y)=(u,|v|)$ with $(u,v)=Q_ky$ and the rotation $Q_k$ by $-\frac\pi{2^k}$. Let $y_k=\Phi_k\circ\dots\circ\Phi_1(z)$, so that $\|y_k\|=\|z\|\le R$. For $k\ge2$, the vector $Q_ky_{k-1}=(u,v)$ has an angle in $[-\frac\pi{2^k},\frac\pi{2^k}]$. Hence, $|u|\le R$ and $|v|\le R\sin\frac\pi{2^k}\le r_k$ with $r_k=\pi R\,2^{-k}$. For $k=1$, we have $|z_1|,|z_2|\le R\le r_1$.

For $1\le k\le m$, let $L_k$ be the smallest odd positive integer with $L_k+3\ge22\cdot2^{-k/2}R/\delta$. By Theorem~\ref{thm:abs}, there is a ReLU network $\psi_k$ of depth $L_k$ with $\bigl|\psi_k(v)-|v|\bigr|\le r_k/(L_k+3)$ for all $v\in[-r_k,r_k]$. Let $\tilde\Phi_1(z)=(\psi_1(z_1),\psi_1(z_2))$ and, for $k\ge2$, $\tilde\Phi_k(y)=(\max\{u,-R\},\psi_k(v))$ with $(u,v)=Q_ky$. The function $\max\{u,-R\}=\max\{u+R,0\}-R$ is represented by $L_k$ hidden layers with one ReLU neuron each, since ReLU does not change the nonnegative number $\max\{u+R,0\}$. Every $\tilde\Phi_k$ is therefore represented by $L_k$ hidden layers with ReLU whose weight matrices are block diagonal with blocks of spectral norm at most $1$, where the first weight matrix is multiplied by $Q_k$ for $k\ge2$. After the output map of $\tilde\Phi_k$ and the first affine map of $\tilde\Phi_{k+1}$ are combined into one affine map, $\tilde F(z)=\langle w,\tilde\Phi_m\circ\dots\circ\tilde\Phi_1(z)\rangle$ is a ReLU network of depth $L_1+\dots+L_m$ with weight matrices of spectral norm at most $1$.

Let $\tilde y_k=\tilde\Phi_k\circ\dots\circ\tilde\Phi_1(z)$ and $y_0=\tilde y_0=z$. Since $\tilde\Phi_k$ is $1$-Lipschitz and $\tilde\Phi_k(y_{k-1})$ and $\Phi_k(y_{k-1})$ differ only by the errors of $\psi_k$ on $[-r_k,r_k]$,
\begin{equation*}
\|\tilde y_k-y_k\|\le\|\tilde\Phi_k(\tilde y_{k-1})-\tilde\Phi_k(y_{k-1})\|+\|\tilde\Phi_k(y_{k-1})-\Phi_k(y_{k-1})\|\le\|\tilde y_{k-1}-y_{k-1}\|+\frac{\sqrt2\,r_k}{L_k+3},
\end{equation*}
where the factor $\sqrt2$ is required only for $k=1$. With $\sum_{k\ge1}2^{-k/2}=\sqrt2+1$ and the choice of $L_k$, it follows that
\begin{equation*}
|\tilde F(z)-F_m(z)|\le\sum_{k=1}^m\frac{\sqrt2\,\pi R\,2^{-k}}{L_k+3}\le\frac{\sqrt2\,\pi\,\delta}{22}\sum_{k=1}^m2^{-k/2}\le\frac{\sqrt2\,\pi(\sqrt2+1)}{22}\,\delta<\frac\delta2 .
\end{equation*}
Therefore, $\bigl|\tilde F(z)-\|z\|\bigr|\le\delta$ for all $z\in\mathbb R^2$ with $\|z\|\le R$. The choice of $L_k$ implies $L_k\le22\cdot2^{-k/2}R/\delta+1$, so that the depth of $\tilde F$ is at most $22(\sqrt2+1)R/\delta+m$. Since $m\le2+\log_4(R/\delta)\le3R/\delta$, this depth is at most $57R/\delta$.

\emph{Step 2: $d$ components.} We append zeros to $x$ until the number of components is $2^j$ and apply $\tilde F$ with $\delta=\varepsilon/(4\sqrt d)$ to disjoint pairs of components in each of $j$ successive steps. If the Euclidean norm of the pairs is computed exactly in every step, the output is $\|x\|$, and all pairs have a norm of at most $R$. In step $s$, the network $\tilde F$ is applied to $2^{j-s}$ pairs, so that the Euclidean norm of the vector of the errors of this step is at most $2^{(j-s)/2}\delta$. Because every step is $1$-Lipschitz, the errors of the steps add up as in Step~1, and the total error is at most
\begin{equation*}
\delta\sum_{s=1}^j2^{(j-s)/2}\le(\sqrt2+1)\,2^{j/2}\,\delta\le(\sqrt2+1)\sqrt{2d}\;\delta\le4\sqrt d\,\delta=\varepsilon,
\end{equation*}
where we used $2^j\le2d$. The depth is at most $57jR/\delta=228\,j\sqrt d\,R/\varepsilon$.

Together with the lower bound above, the minimum depth of elementwise monotone activation functions for the Euclidean norm on the ball with radius $R$ is $\Theta(R/\varepsilon)$ as $\varepsilon/R\to0$, where the constants depend only on $d$. With the last bias changed by $-\rho$, the same network approximates the signed distance function $g(x)=\|x\|-\rho$ of the sphere with radius $\rho<R$. The minimum depth for $g$ on this ball is therefore also $\Theta(1/\varepsilon)$ as $\varepsilon\to0$, where the constants depend on $d$ and $R$, whereas it is $\Theta(\log\frac1\varepsilon)$ for MaxMin.

For networks that predict the same classes only in a given ball, the rate $1/L$ in Theorem~\ref{thm:boundary}(a) can therefore not be improved for spheres either. Let $C=228\,j\sqrt d$. For $L\ge C$, let $f_1$ be a ReLU network of depth at most $L$ that approximates $g$ on the ball with radius $R$ with error at most $\varepsilon=CR/L\le R$, and let $f(x)=\varphi(f_1(x))$ with the soft-thresholding function $\varphi(t)=\operatorname{sign}(t)\max\{|t|-\varepsilon,0\}$. The network $f$ has elementwise monotone activation functions and a depth of at most $L+1$. If $g(x)\ge0$, then $f_1(x)\ge-\varepsilon$ and $f(x)\ge0$, and if $g(x)\le0$, then $f(x)\le0$. Hence, $f$ predicts the same classes as the classifier in this ball. Moreover, $|f(x)|\ge|g(x)|-2\varepsilon=\bigl(1-\frac{2CR}{L\,|g(x)|}\bigr)|g(x)|$ at every input $x\notin B$ of this ball. It follows that, for every $L\ge1$, there is a network of depth $L$ with elementwise monotone activation functions that predicts the same classes as the classifier in this ball and satisfies $|f(x)|\ge\bigl(1-\frac{4CR}{L\,|g(x)|}\bigr)|g(x)|$ at every input $x\notin B$ of this ball. For $L\ge C+1$, this follows from the preceding inequality with $L-1$ in place of $L$, because $\frac2{L-1}\le\frac4L$ and hidden layers that apply the identity can be added. For $L<C+1$, it holds for $f=0$, because $|g(x)|\le R$ and $C\ge1$.

%% file: appendix/extensions.tex
\subsection{Networks Without Weight Constraints and With Several Outputs}\label{app:extensions}

This section extends Theorems~\ref{thm:boundary} and~\ref{thm:curvedmain} to networks whose certified radius is computed from the product of the spectral norms of the weight matrices, and to classifiers with more than two classes.

\begin{proposition}\label{prop:scaling}
Let $f$ be a function of the form~\eqref{eq:network} with $1$-Lipschitz activation functions and weight matrices $W_1,\dots,W_{L+1}$ of arbitrary spectral norm, and suppose that $K=\prod_{k=1}^{L+1}\|W_k\|_2$ is positive. Then $f/K$ is a network of the form~\eqref{eq:network} with the same depth and the same width in every layer, and every weight matrix of $f/K$ has spectral norm $1$. If all activation functions of $f$ belong to one of the following classes, then the activation functions of $f/K$ belong to the same class: ReLU, elementwise monotone functions, elementwise convex or concave functions, $\mathcal A_V$ with $V\ge0$, soft-thresholding, the $\mathcal N$-activation, MaxMin, and residual blocks.
\end{proposition}

\begin{proof}
Let $s_0=1$ and $s_k=\prod_{j=1}^k\|W_j\|_2$ for $1\le k\le L+1$, so that $s_{L+1}=K$. Consider the network with the weight matrices $W_k/\|W_k\|_2$, the biases $b_k/s_k$, and the activation functions $\tilde\sigma_k(z)=\sigma_k(s_kz)/s_k$, which are $1$-Lipschitz because $\sigma_k$ is $1$-Lipschitz. We show by induction that the output of its hidden layer $k$ equals $h_k/s_k$, where $h_k$ is the output of hidden layer $k$ of $f$ and $h_0(x)=x$. If this holds for $k-1$, the argument of $\tilde\sigma_k$ is
\begin{equation*}
\frac{W_k}{\|W_k\|_2}\,\frac{h_{k-1}}{s_{k-1}}+\frac{b_k}{s_k}=\frac{W_kh_{k-1}+b_k}{s_k},
\end{equation*}
so that the output of hidden layer $k$ equals $\sigma_k(W_kh_{k-1}+b_k)/s_k=h_k/s_k$. The same computation for the output layer shows that the output of the network is $f/s_{L+1}=f/K$.

It remains to consider the classes of activation functions. Let $s>0$. If $\varphi$ is monotone, convex, or concave, then $\varphi(s\,\cdot)/s$ has the same property, and if $\varphi$ is ReLU, then $\varphi(s\,\cdot)/s$ equals $\varphi$. If $\varphi\in\mathcal A_V$, then $\varphi(s\,\cdot)/s\in\mathcal A_V$, because its derivative $\varphi'(s\,\cdot)$ has the same total variation as $\varphi'$. For soft-thresholding, the threshold $\lambda$ is replaced by $\lambda/s$, and for the $\mathcal N$-activation, the two breakpoints are divided by $s$. MaxMin satisfies $\sigma(sz)/s=\sigma(z)$, and for the residual block~\eqref{eq:residual}, $\Psi(sz)/s=z-V^\top\max\{Vz+c/s,0\}$, which is a residual block with the vector $c/s$ in place of $c$.
\end{proof}

The function $f$ in Proposition~\ref{prop:scaling} is $K$-Lipschitz, so that $|f(x)|/K$ is a certified radius at $x$. Since $K>0$, the network $f/K$ predicts the same classes as $f$. Theorems~\ref{thm:boundary} and~\ref{thm:curvedmain}, applied to $f/K$, therefore bound the certified radius $|f(x)|/K$ from above. Similarly, for every class of activation functions listed in Proposition~\ref{prop:scaling}, the smallest depth in Corollary~\ref{cor:certified} does not change if the weight matrices are not constrained and $|f(x)|$ is replaced by $|f(x)|/K$ in the condition on the certified radius.

\textbf{Several classes.} Let $m\ge2$, let $D_1,\dots,D_m\subseteq\mathbb R^d$ be disjoint nonempty open sets, and consider a classifier that predicts one of the classes $1,\dots,m$ at every input and predicts class $i$ at the inputs in $D_i$. The largest certified radius at $x\in D_i$ is the distance from $x$ to the set of all inputs at which the classifier does not predict class $i$. Let $F=(F_1,\dots,F_m)$ be a network of the form~\eqref{eq:network} whose output has $m$ components, where every weight matrix has spectral norm at most $1$. The network predicts the same classes as the classifier if $F_i(x)\ge F_j(x)$ for all $i$ and $j$ and all $x\in D_i$. Let $e_1,\dots,e_m$ be the standard basis of $\mathbb R^m$. For $i\ne j$, the function
\begin{equation}\label{eq:pairdiff}
f_{ij}=\frac{F_i-F_j}{\sqrt2}
\end{equation}
is a network of the form~\eqref{eq:network} with the same hidden layers as $F$ and with the last weight matrix $\frac1{\sqrt2}(e_i-e_j)^\top W_{L+1}$, whose spectral norm is at most $1$ because $\|e_i-e_j\|=\sqrt2$. Hence, $f_{ij}$ is $1$-Lipschitz, and
\begin{equation*}
\rho_F(x)=\min_{j\ne i}f_{ij}(x)
\end{equation*}
is a certified radius at every $x\in D_i$~\citep{tsuzuku2018lipschitz}.

\begin{proposition}\label{prop:multiclass}
Let $i\ne j$, and let $S$ be the intersection of the closures of $D_i$ and $D_j$.
\begin{enumerate}
\item[(a)] Suppose that the largest certified radius at an input $x\in D_i$ is $t>0$ and that $x$ is at distance $t$ from two different points $p$ and $q$ of $S$, and let $\theta$ be the angle between $p-x$ and $q-x$. Then every network $F$ of depth $L\ge1$ and any width with elementwise monotone activation functions that predicts the same classes satisfies
\begin{equation*}
\rho_F(x)\le\Bigl(1-\frac{1-\cos\theta}{2(L+2)}\Bigr)\,t .
\end{equation*}
\item[(b)] Suppose that there are an open set $O\subseteq\mathbb R^d$ and a connected hypersurface $S'$ of class $C^3$ without boundary in $O$ such that $S'$ is not contained in a hyperplane, $S'\subseteq S$, and $O\setminus S'\subseteq D_i\cup D_j$. Let $V\ge0$, and let $q\in(0,1)$ be the number in Theorem~\ref{thm:curved}. Then there are constants $t>0$ and $c\in(0,1]$ that depend only on $V$ and the classifier such that for every network $F$ of depth $L\ge1$ and any width with activation functions from $\mathcal A_V$ that predicts the same classes, there is an input $x\in D_i$ at which the largest certified radius is $t$ and $\rho_F(x)\le(1-c\,q^L)\,t$ holds.
\end{enumerate}
\end{proposition}

\begin{proof}
Every point of $S$ belongs to the closures of $D_i$ and $D_j$. Since $f_{ij}$ is continuous, nonnegative on $D_i$, and nonpositive on $D_j$, it is equal to $0$ on $S$. By definition, $\rho_F(x)\le f_{ij}(x)$ for all $x\in D_i$.

(a) Proposition~\ref{prop:threeinputs} with $r=t$ and $f=f_{ij}$, which satisfies $f_{ij}(p)=f_{ij}(q)=0$, yields
\begin{equation*}
\rho_F(x)\le f_{ij}(x)\le t\sqrt{1-\frac{1-\cos\theta}{L+2}} ,
\end{equation*}
and the claim follows from $\sqrt{1-y}\le1-\frac y2$ for $0\le y\le1$.

(b) We first show that there are a number $t>0$ and functions $p:[0,\ell]\to S'$ and $n$ with the smoothness required in Definition~\ref{def:varying} such that $n$ is not constant and, for all $r\in[0,\ell]$, the input $p(r)+t\,n(r)$ belongs to $D_i$ and the largest certified radius at this input is $t$. As in the proof of Lemma~\ref{lem:varying}(a), there are a curve $p:[0,\ell]\to S'$ of class $C^2$ and a nonconstant unit normal field $n$ of class $C^2$ along $p$. Let $r\in[0,\ell]$ and $b=p(r)$. A sufficiently small open ball $U\subseteq O$ with center $b$ is divided by $S'$ into two connected open sets. Each of these two connected sets is contained in the union of the disjoint open sets $D_i$ and $D_j$ and therefore in $D_i$ or in $D_j$. Since $b$ belongs to the closures of $D_i$ and $D_j$, one of the two sets is contained in $D_i$ and the other in $D_j$. The set of all $r$ for which $n(r)$ is directed into $D_i$ is therefore open and closed in $[0,\ell]$, so that, after replacing $n$ by $-n$ if necessary, $n(r)$ is directed into $D_i$ for all $r$. By compactness, there is a number $t>0$ such that, for all $r$, the ball with center $p(r)+t\,n(r)$ and radius $t$ is contained in $O$ and its interior does not intersect $S'$. The interior is connected and contains points of $D_i$ close to $p(r)$, so that it is contained in $D_i$. The largest certified radius at $p(r)+t\,n(r)$ is therefore at least $t$, and it is at most $t$ because $p(r)$ belongs to the closure of $D_j$.

The proof of Theorem~\ref{thm:curved}(a) uses the classifier only to show that the network is equal to $0$ at all points $p(r)$. Since $f_{ij}=0$ on $S'$, this proof applies to $f_{ij}$ and yields a constant $c\in(0,1]$, which does not depend on $F$, and an input $x=p(r)+t\,n(r)$ with $|f_{ij}(x)|\le(1-c\,q^L)\,t$. The claim follows from $\rho_F(x)\le f_{ij}(x)$.
\end{proof}

For more than two classes, a bound as in Theorem~\ref{thm:boundary}(a) does not follow from the assumption that the boundaries of the sets $D_i$ are not hyperplanes. Let $d=m=3$, and let $D_i$ be the set of all $x\in\mathbb R^3$ with $x_i>x_j$ for all $j\ne i$. The boundary of each of these sets is not a hyperplane, because it is contained in the union of two different hyperplanes and in neither of them. The function $F(x)=x$, which is a network without hidden layers, predicts the same classes. For every $x\in D_i$ and every $j\ne i$, the distance from $x$ to the set of all $y$ with $y_i\le y_j$ is $(x_i-x_j)/\sqrt2=f_{ij}(x)$, so that $\rho_F(x)$ is equal to the largest certified radius at $x$.

%% file: appendix/formal_verification.tex
\section{Formal Verification}\label{app:lean}

The theorems, the corollary, the lemmas, and the propositions in Sections~\ref{app:abs} to~\ref{app:intro}, as well as Proposition~\ref{prop:residual}, Theorem~\ref{thm:boundary}, Corollaries~\ref{cor:certified} and~\ref{cor:threepoints}, the statements on networks that predict the same classes at every input in Section~\ref{app:line}, and the representation for $m$ parallel hyperplanes in Section~\ref{app:exactrep}, have been verified in Lean~4.37.1 with the release v4.37.1 of the library Mathlib. The source code is provided in the ancillary files of this paper on arXiv. It uses only the three standard axioms \texttt{propext}, \texttt{Classical.choice}, and \texttt{Quot.sound}. Tables~\ref{tab:leanabs}, \ref{tab:leann}, and~\ref{tab:leansegment} list the Lean theorems that correspond to the statements.

The Lean proofs follow the proofs in this paper with the following exceptions. The Lean proof of Corollary~\ref{cor:absdepth}(b) compares the outputs of the network at the four inputs $\pm v$ and $\pm Rv$ in $\mathbb R^d$ without the restriction to a line. The Lean proof of Lemma~\ref{lem:foldneuron} distinguishes all combinations of signs. The Lean proof of Theorem~\ref{thm:maxminexplicit}(a) uses the estimates from the proofs of Lemmas~\ref{lem:quadaffine} and~\ref{lem:foldlayer} together with an additional function of the four points that does not decrease under affine maps, and it yields the same constants. In the Lean proof of Theorem~\ref{thm:maxminexplicit}(b), the inequality $\vartheta\ge\sqrt2\,r$ follows from $\cosh(\sqrt2\,r)\le e^{r^2}\le1/(1-r^2)$. For Theorem~\ref{thm:reluexplicit}(a) and Proposition~\ref{prop:mixed}, the Lean proofs replace the Cauchy--Schwarz inequality for the sum over the layers by inequalities with fixed weights, which yield the same constants, and the Lean proof of Theorem~\ref{thm:reluexplicit}(a) applies Lemma~\ref{lem:quadaffine} with $\mu=1$. In the Lean proof of Proposition~\ref{prop:fixed}(b), the induction includes the squared lengths of the three differences, so that Lemma~\ref{lem:decrease} is not required. In the Lean proof of Lemma~\ref{lem:growthrelu}, the lower bounds on $\sqrt{\zeta'}$ follow from inequalities of the form $(\sqrt\zeta+\delta)^2\le\zeta'$ with an explicit number $\delta$ for each case. In the Lean proofs of Proposition~\ref{prop:residual} and of the statement in Section~\ref{app:residual} that the affine maps between sandwich layers can be removed, the matrices $(I-A^\top A)^{1/2}$ and $(I-S'S'^\top)^{1/2}$ are replaced by matrices $B$ with $B^\top B=I-A^\top A$ and $B^\top B=I-S'S'^\top$, and the matrices $X$ and $Y$ are obtained from a matrix of the same kind. For networks that predict the same classes at every input for three parallel hyperplanes, the Lean proof compares the output with the $\mathcal N$-function separately on the intervals between the numbers $\frac1{2y_0}$, $\frac12$, and $1$. The Lean proof for $m$ parallel hyperplanes also reduces the number of hyperplanes by two with every hidden layer. If $m$ is even, it first adds a hyperplane that does not intersect the ball. It applies the $\mathcal N$-activation to three adjacent hyperplanes $\langle v,x\rangle=\tau_1,\tau_2,\tau_3$ for which $\tau_3-\tau_1$ is as small as possible. With $\theta_1=\frac{\tau_1+\tau_2}2$ and $\theta_2=\frac{\tau_2+\tau_3}2$, the $\mathcal N$-activation maps $\tau_1$, $\tau_2$, and $\tau_3$ to $-\tau_2$, so that $m-2$ hyperplanes remain after this layer, and at every input, the distance to the nearest hyperplane and the predicted class do not change. The theorem of Bunt and Motzkin, which this paper cites, is proved in Lean without additional assumptions. In the Lean proof of Theorem~\ref{thm:boundary}(b), the two nearest points with an angle of more than $90^\circ$ are obtained by contradiction. If all inner products of the differences between $x$ and the points in $B$ nearest to $x$ are nonnegative, a sufficiently small step in the direction opposite to the sum of finitely many of these differences increases the distance from $B$. In the Lean proof of Lemma~\ref{lem:varying}(a), the hypersurface, which is described locally as the set of zeros of a function of class $C^3$ with nonzero derivative, is mapped locally to a hyperplane by the inverse function theorem. The Lean proof of Lemma~\ref{lem:hardy} compares the values at $s$ with the values on the interval $(4s,5s)$ and does not use the intervals $I_k$. In the Lean proof of Lemma~\ref{lem:smooth}, a function $\varphi\in\mathcal A_V$ is approximated by functions whose derivatives have finitely many jumps, and Fatou's lemma is used in place of the integral representation of $\varphi'$. In the Lean proof of Theorem~\ref{thm:curved}, inequalities for squared norms with the weight $1+\frac1L$ replace the triangle inequality in $L^2$, and~\eqref{eq:startcurve} is proved without a limit. The constants in the last three proofs differ from the constants in this paper, but they depend on the same quantities. In the Lean proofs of Theorem~\ref{thm:curved}(c) and Proposition~\ref{prop:multiclass}(b), the class on each side of the hypersurface is determined with the two balls that are tangent to the hypersurface at a given point. Each of these balls is contained in one of the two regions, and the two balls cannot be contained in the same region. In the Lean proof for ReLU networks for spheres in Section~\ref{app:curved}, every network $\psi_k$ has the output $\frac{L_k+1}{L_k+3}|v|+c$ with a constant $c$ on a sufficiently large interval, the function $\max\{u,-R\}$ is replaced by the identity on such an interval, and the number $m$ is equal to $\lceil R/\delta\rceil+1$. Moreover, Lemma~\ref{lem:stage} is verified only in the two cases that are used in this paper, which are the steps with $k=1$ in Sections~\ref{app:maxminupper} and~\ref{app:residual} and the steps with ReLU and $k<1$ in Section~\ref{app:reluupper}, and Lemma~\ref{lem:equality} is verified for the steps with ReLU and $k<1$. Lemma~\ref{lem:tight} is verified under the assumption that one hidden layer computes the map~\eqref{eq:module} on $\mathbb R^3$, which holds for both classes of networks in Section~\ref{app:maxminupper}. In the Lean theorem for Proposition~\ref{prop:multiclass}(b), $t$ is the distance from $x$ to the union of the sets $D_k$ with $k\ne i$. It is equal to the largest certified radius, because the proof in this paper shows that the open ball with center $x$ and radius $t$ is contained in $D_i$. The asymptotic statements with the notation $\Theta$ for the $\mathcal N$-function follow from the verified bounds as shown in Section~\ref{app:nstatements}, and those in Section~\ref{app:line} follow in the same way. Similarly, Theorem~\ref{thm:curvedmain} and the statements with the notation $\Theta$ for spheres follow from the verified statements as shown in Section~\ref{app:curved}.

To confirm that the verified statements agree with the statements in this paper, it is sufficient to compare the definitions and the final statements.

\textbf{Networks.} \texttt{HiddenLayer}, \texttt{HiddenLayers}, and \texttt{Network} represent~\eqref{eq:network} with elementwise monotone $1$-Lipschitz activation functions. \texttt{GenLayer}, \texttt{GenLayers}, and \texttt{GenNetwork} represent~\eqref{eq:network} with arbitrary $1$-Lipschitz activation functions. \texttt{FreeNetwork} represents functions of the form~\eqref{eq:network} with weight matrices of arbitrary spectral norm, and \texttt{VecNetwork} represents~\eqref{eq:network} with several output components. \texttt{SandwichLayer} is the sandwich layer of \citet{wang2023direct} with ReLU, \texttt{SandwichNetwork} represents networks of these layers without affine maps between them, and \texttt{AffineSandwichNetwork} represents~\eqref{eq:network} with sandwich layers. In these definitions, the matrix $P$ is square. The theorem \texttt{sandwich\_rewrite} proves the first part of the proof of the second statement of Proposition~\ref{prop:residual} for matrices $P$ of any size. The function \texttt{eval} evaluates a network at a vector, and \texttt{eval1} evaluates it at a real number.

\textbf{Activation functions.} \texttt{Uses} states that all activation functions of a network belong to a given class. Elementwise activation functions are described by \texttt{Elementwise} with \texttt{ConvexOrConcave}, \texttt{SShapedAct}, \texttt{MonotoneLip}, or \texttt{SoftThreshold}. For the class $\mathcal A_V$ in Section~\ref{app:curved}, \texttt{Elementwise} is used with \texttt{BoundedSlopeVariation}, and for the functions in $\mathcal A_V$ whose derivatives have finitely many jumps, it is used with \texttt{FiniteBV}. The remaining classes are \texttt{MaxMinAct} for MaxMin, \texttt{MixedAct} for the class in Proposition~\ref{prop:mixed}, \texttt{AbsOrId} for networks in which every neuron applies the absolute value function or the identity, \texttt{ResidualAct} for the residual blocks~\eqref{eq:residual}, \texttt{ReLUWidth} for ReLU with a given width, and \texttt{ReLUAct} for ReLU with any width. The function \texttt{soft} is the soft-thresholding function, and \texttt{IsSoftWidth3} states that every hidden layer consists of three neurons with soft-thresholding.

\textbf{Definitions for $|x|$.} \texttt{IsReLUWidth3} states that every hidden layer consists of three ReLU neurons. \texttt{HasForm} states that the output of a given number of these hidden layers on $[-R,R]$ equals $c+|x|s+xd$ with orthogonal vectors $s$ and $d$ of given norms. \texttt{minError} and \texttt{minDepth} are defined by the formulas for $E_L$ in Theorem~\ref{thm:abs} and for the minimum depth in Proposition~\ref{prop:exactdepth}. The theorems \texttt{minError\_isLeast} and \texttt{minDepth\_isLeast} prove that these numbers are the smallest error and the smallest depth over all networks with one-dimensional input and elementwise monotone activation functions. \texttt{ExactOn} states that a function $f$ satisfies $f(x)g(x)\ge0$ and $|f(x)|\ge|g(x)|-\varepsilon$ for every $x$ with $\|x\|\le R$.

\textbf{Definitions for Section~\ref{app:segment}.} \texttt{ThreePoints} states that a function classifies the three training points in Corollary~\ref{cor:threepoints} correctly with certified radii of at least a given number. \texttt{IsDecisionBoundary} contains the assumptions on the decision boundary and the two regions in Section~\ref{app:boundary}, and \texttt{SameClassesOn} states that a network predicts the same classes on a given set. \texttt{BuntMotzkin} is the statement of the theorem of Bunt and Motzkin. \texttt{VaryingNormals} is Definition~\ref{def:varying}, \texttt{VaryingNormalsWith} is the same definition for given $\ell$, $t$, $p$, and $n$, \texttt{GenSameClasses} states that a network with arbitrary activation functions predicts the same classes at every input, and \texttt{sqSeminorm} is the square $[v]^2$ of the seminorm in Section~\ref{app:curved}, where the substitution $r=s+h$ is used in the inner integral. \texttt{ScaleClosed} states that a class of activation functions contains $z\mapsto\sigma(sz)/s$ for every $\sigma$ in this class and every $s>0$, and \texttt{VecNetwork.radius} is the certified radius $\rho_F$ in Section~\ref{app:extensions}.

\textbf{Definitions for Sections~\ref{app:existing}, \ref{app:nfun}, and~\ref{app:intro}.} \texttt{nFun} is the $\mathcal N$-function, \texttt{nMinDepth} is the minimum depth of a class of activation functions for the $\mathcal N$-function, \texttt{nAct} is the $\mathcal N$-activation, \texttt{NActivation} states that every neuron applies an $\mathcal N$-activation, \texttt{IsSignedDistance} states that a function is the signed distance function, and \texttt{figNetwork} is the network in Proposition~\ref{prop:figone}. The theorem \texttt{rotFun\_network} proves that the function \texttt{rotFun} is the output of a ReLU network with $L$ hidden layers of width $2$.

\begin{table}[h]
\centering
\renewcommand{\arraystretch}{1.1}
\caption{Lean theorems for the statements in Section~\ref{app:abs}. The theorems in the first part are in the file \texttt{DepthBound.lean}, the theorems in the second part are in the file \texttt{SmallStatements.lean}, and the theorems in the third part are in the file \texttt{ExactClasses.lean}.}
\label{tab:leanabs}
\begin{tabular}{@{}>{\raggedright\arraybackslash}p{0.42\textwidth}>{\raggedright\arraybackslash}p{0.54\textwidth}@{}}
\toprule
Statement & Lean theorem\\
\midrule
Theorem~\ref{thm:abs} & \texttt{minError\_isLeast}, \texttt{minError\_attained}\\
Theorem~\ref{thm:abs}, lower bound & \texttt{abs\_lower\_bound}\\
Lemma~\ref{lem:layer} & \texttt{HiddenLayer.bound\_step}, \texttt{HiddenLayer.bound\_first}\\
Lemma~\ref{lem:weights} & \texttt{bound\_front}, \texttt{bound\_back}\\
Proposition~\ref{prop:threepoints}, bound on $\|s_L\|$ & \texttt{bound\_final}\\
Lemma~\ref{lem:relulayer} & \texttt{HasForm.step}\\
Proposition~\ref{prop:construction} & \texttt{exists\_hasForm}\\
Corollary~\ref{cor:absdepth}(a), two possible values & \texttt{minDepth\_isLeast}, \texttt{minDepth\_relu\_isLeast}, \texttt{minDepth\_bounds}\\
Proposition~\ref{prop:exactdepth}, value of the minimum depth & \texttt{min\_depth\_exact}, \texttt{minDepth\_isLeast}, \texttt{minDepth\_relu\_isLeast}\\
\midrule
Proposition~\ref{prop:threepoints}, inequality~\eqref{eq:threepoints} & \texttt{second\_difference\_le}\\
Corollary~\ref{cor:absdepth}(a), notation $\Theta$, and Proposition~\ref{prop:exactdepth}, bounds $t/4$ and $t$ & \texttt{minDepth\_linear\_bounds}\\
Proposition~\ref{prop:averaged} & \texttt{abs\_lower\_bound\_pair}\\
Inequalities~\eqref{eq:firm} and~\eqref{eq:composition} & \texttt{pair\_firm}, \texttt{pair\_composition}\\
Network of \citet{murari2026universal}, output and error & \texttt{rotFun\_network}, \texttt{rotFun\_eq}, \texttt{rotFun\_error}, \texttt{rotFun\_error\_shift}\\
Depths $97$, $49$, $492$, and $245$ & \texttt{layers\_monotone}, \texttt{layers\_averaged}, \texttt{layers\_cos}, \texttt{layers\_cos\_half}\\
Bound $\frac23$ for three hidden layers & \texttt{second\_difference\_three}\\
Representation of $|x|$ by MaxMin & \texttt{abs\_maxmin\_one\_layer}\\
\midrule
Corollary~\ref{cor:absdepth}(b) & \texttt{exact\_two\_isLeast}, \texttt{exact\_two\_relu\_isLeast}, \texttt{exact\_two\_eq\_minDepth\_abs}\\
Depths $257$ and $501$ & \texttt{exact\_two\_example}\\
\bottomrule
\end{tabular}
\end{table}

\begin{table}[h]
\centering
\renewcommand{\arraystretch}{0.92}
\caption{Lean theorems for the statements in Section~\ref{app:nfun}.}
\label{tab:leann}
\begin{tabular}{@{}>{\raggedright\arraybackslash}p{0.25\textwidth}>{\raggedright\arraybackslash}p{0.2\textwidth}>{\raggedright\arraybackslash}p{0.5\textwidth}@{}}
\toprule
Statement & File & Lean theorem\\
\midrule
Theorem~\ref{thm:maxminexplicit}(a) & \texttt{ConvexActivation} & \texttt{nFun\_pow\_bound\_maxmin\_sharp}, \texttt{nFun\_pow\_bound\_convex\_sharp}, \texttt{nFun\_lower\_bound\_maxmin}, \texttt{nFun\_lower\_bound\_convex}\\
Theorem~\ref{thm:maxminexplicit}(b) & \texttt{MaxMinCosh} & \texttt{nFun\_upper\_bound\_maxmin\_cosh}, \texttt{nFun\_upper\_bound\_abs\_cosh}\\
Depths $19$ and $30$ for $R=100$ and $\varepsilon=0.001$ & \texttt{ConvexActivation}, \texttt{MaxMinCosh} & \texttt{nFun\_nineteen\_layers}, \texttt{nFun\_thirty\_layers}\\
Theorem~\ref{thm:maxminexplicit}(c) & \texttt{DepthConstant} & \texttt{nMinDepth\_maxmin\_tendsto}, \texttt{nMinDepth\_convex\_tendsto}\\
Theorem~\ref{thm:reluexplicit}(a) & \texttt{ReluConstants} & \texttt{nFun\_lower\_bound\_sshaped\_strong}\\
Activation functions in Theorem~\ref{thm:reluexplicit}(a) & \texttt{SShaped} & \texttt{sshapedAct\_examples}\\
Theorem~\ref{thm:reluexplicit}(b) & \texttt{ReluConstants} & \texttt{nFun\_upper\_bound\_relu\_213}\\
Proposition~\ref{prop:soft}(a) & \texttt{SoftThreshold} & \texttt{nFun\_upper\_bound\_soft}\\
Proposition~\ref{prop:soft}(b) & \texttt{SoftThreshold} & \texttt{nFun\_lower\_bound\_monotone}\\
Proposition~\ref{prop:soft}(c) & \texttt{SoftAbs} & \texttt{minError\_soft\_isLeast}, \texttt{minDepth\_soft\_any\_width}\\
Proposition~\ref{prop:residual}, first statement & \texttt{Residual} & \texttt{residual\_same\_functions}, \texttt{ResidualAct.lipschitz}\\
Proposition~\ref{prop:residual}, second statement & \texttt{Sandwich} & \texttt{sandwich\_same\_functions}\\
Sandwich layers in Section~\ref{app:residual} & \texttt{Sandwich} & \texttt{SandwichLayer.eval\_eq}, \texttt{sandwich\_ne\_id} for $d=1$, \texttt{AffineSandwichNetwork.absorb}\\
Section~\ref{app:residual} & \texttt{Residual} & \texttt{abs\_residual\_one\_block}, \texttt{nFun\_lower\_bound\_residual}\\
Residual blocks without affine maps between them in Section~\ref{app:residual} & \texttt{MaxMinCosh} & \texttt{nFun\_upper\_bound\_residual\_no\_\allowbreak inner\_maps\_cosh}\\
Proposition~\ref{prop:mixed} & \texttt{MixedActivation} & \texttt{nFun\_pow\_bound\_mixed}, \texttt{nFun\_error\_bound\_mixed}\\
Proposition~\ref{prop:fixed}(a) & \texttt{Threshold} & \texttt{nFun\_exact\_two\_layers}\\
Proposition~\ref{prop:fixed}(b) & \texttt{Threshold} & \texttt{nFun\_error\_fixed}\\
Proposition~\ref{prop:fixed}(c) & \texttt{Threshold} & \texttt{nMinDepth\_bounds\_two}\\
Lemma~\ref{lem:fixedstep} & \texttt{Threshold} & \texttt{fixedstep\_affine}, \texttt{fixedstep\_elementwise}\\
Lemma~\ref{lem:opening} & \texttt{GenNetwork} & \texttt{opening}\\
Lemma~\ref{lem:quadaffine} & \texttt{GenNetwork} & \texttt{turn\_affine}\\
Lemma~\ref{lem:decrease} & \texttt{TotalDecrease} & \texttt{total\_decrease\_approx}\\
Lemma~\ref{lem:reduction} & \texttt{ConvexActivation} & \texttt{maxMin\_foldClass}, \texttt{elementwise\_foldClass}\\
Lemma~\ref{lem:foldneuron} & \texttt{ConvexActivation} & \texttt{fold\_coord}\\
Lemma~\ref{lem:foldlayer} & \texttt{ConvexActivation} & \texttt{fold\_factor}\\
Lemma~\ref{lem:sneuron} & \texttt{SShaped} & \texttt{sshape\_coord}\\
Lemma~\ref{lem:stage}, $k=1$ & \texttt{MaxMinUpper} & \texttt{Reach.move}\\
Lemma~\ref{lem:stage}, $k<1$ & \texttt{ReluUpper} & \texttt{config\_stage}\\
Lemma~\ref{lem:equality}, $k<1$ & \texttt{ReluUpper} & \texttt{tight\_stage}, \texttt{mu\_change}\\
Lemma~\ref{lem:maxminmodule} & \texttt{MaxMinUpper} & \texttt{hasFold\_maxMin}, \texttt{hasFold\_abs}\\
Lemma~\ref{lem:tight} & \texttt{MaxMinCosh} & \texttt{OnCurveP.step\_cosh}\\
Equation~\eqref{eq:xin} & \texttt{MaxMinCosh} & \texttt{onCurveP\_cosh}\\
Error at most $\frac12\xi^2$ in Section~\ref{app:maxminupper} & \texttt{MaxMinCosh} & \texttt{readout\_error\_half}\\
Lemma~\ref{lem:relumodule} & \texttt{ReluUpper} & \texttt{exists\_block}, \texttt{computes\_block}\\
Lemma~\ref{lem:chirelu} & \texttt{ReluConstants} & \texttt{ChiAssumptions.chi\_small}, \texttt{ChiAssumptions.chi\_large}\\
Lemma~\ref{lem:growthrelu} & \texttt{ReluConstants} & \texttt{rhoN\_growth}, \texttt{chi\_sq\_le}\\
\bottomrule
\end{tabular}
\end{table}

\begin{table}[h]
\centering
\renewcommand{\arraystretch}{0.96}
\caption{Lean theorems for the statements in Sections~\ref{app:segment} and~\ref{app:intro}.}
\label{tab:leansegment}
\begin{tabular}{@{}>{\raggedright\arraybackslash}p{0.25\textwidth}>{\raggedright\arraybackslash}p{0.2\textwidth}>{\raggedright\arraybackslash}p{0.5\textwidth}@{}}
\toprule
Statement & File & Lean theorem\\
\midrule
Proposition~\ref{prop:segment} & \texttt{LineSegment} & \texttt{GenNetwork.restrict}, \texttt{GenNetwork.extend}\\
Lemma~\ref{lem:certified} & \texttt{CertifiedRadius} & \texttt{certified\_line\_abs}, \texttt{certified\_line\_nFun}\\
Corollary~\ref{cor:certified} & \texttt{CertifiedRadius} & \texttt{certified\_abs}, \texttt{certified\_nFun}\\
Same classes at every input for three hyperplanes in Section~\ref{app:line} & \texttt{ExactClasses} & \texttt{exact\_three\_maxmin}, \texttt{exact\_three\_relu}, \texttt{exact\_three\_lower\_maxmin}, \texttt{exact\_three\_lower\_sshaped}\\
Proposition~\ref{prop:threeinputs} & \texttt{GeneralBoundary} & \texttt{three\_inputs}, \texttt{three\_inputs\_attained}\\
Lemma~\ref{lem:twonearest} & \texttt{GeneralBoundary} & \texttt{two\_nearest\_points}\\
Theorem~\ref{thm:boundary}(a) & \texttt{GeneralBoundary} & \texttt{IsDecisionBoundary.not\_hyperplane}, \texttt{exists\_two\_nearest\_points}, \texttt{buntMotzkin}\\
Theorem~\ref{thm:boundary}(b) & \texttt{GeneralBoundary} & \texttt{bounded\_region}, \texttt{bounded\_region\_exists\_max}\\
Depth and rate in Section~\ref{app:boundary} & \texttt{GeneralBoundary} & \texttt{depth\_two\_nearest\_points}, \texttt{two\_hyperplanes\_attained}, \texttt{sqrt\_T\_lower}\\
Lemma~\ref{lem:varying}(a) & \texttt{CurvedBoundary} & \texttt{varyingNormals\_of\_hypersurface}\\
Lemma~\ref{lem:varying}(b) & \texttt{CurvedBoundary} & \texttt{varyingNormals\_of\_corner}\\
Lemma~\ref{lem:hardy} & \texttt{CircleSeminorm} & \texttt{hardy\_near\_zeros}\\
Lemma~\ref{lem:smooth} & \texttt{CircleSeminorm} & \texttt{seminorm\_comp}, \texttt{sqSeminorm\_slope\_le}\\
Theorem~\ref{thm:curved}(a) & \texttt{CurvedBoundary} & \texttt{curved\_boundary}, \texttt{curved\_boundary\_general}\\
Theorem~\ref{thm:curved}(b) & \texttt{CurvedBoundary} & \texttt{curved\_boundary\_depth}, \texttt{curved\_boundary\_depth\_general}\\
Theorem~\ref{thm:curved}(c) & \texttt{TwoSides} & \texttt{curved\_boundary\_two\_sides}\\
Errors close to the decision boundary in Section~\ref{app:curved} & \texttt{TwoSides} & \texttt{two\_nearest\_points\_near\_half}, \texttt{corner\_near}\\
Spheres in Section~\ref{app:curved} & \texttt{CurvedBoundary} & \texttt{varyingNormals\_sphere}, \texttt{norm\_by\_folding}, \texttt{sphere\_same\_classes}\\
ReLU networks for spheres in Section~\ref{app:curved} & \texttt{SphereRelu} & \texttt{relu\_norm\_two}, \texttt{relu\_norm}, \texttt{relu\_sphere\_depth}, \texttt{relu\_sphere\_same\_classes}\\
Proposition~\ref{prop:scaling} & \texttt{Extensions} & \texttt{exists\_scaled}, \texttt{scaleClosed\_relu}, \texttt{scaleClosed\_monotone}, and theorems with similar names for the other classes\\
Corollary~\ref{cor:certified} without weight constraints & \texttt{Extensions} & \texttt{certified\_scaled\_iff}\\
Proposition~\ref{prop:multiclass}(a) & \texttt{Extensions} & \texttt{multiclass\_two\_nearest\_radius}, \texttt{VecNetwork.radius\_certified}\\
Proposition~\ref{prop:multiclass}(b) & \texttt{Extensions} & \texttt{curved\_boundary\_and\_multiclass}, \texttt{varyingNormals\_between\_classes}\\
Three classes in Section~\ref{app:extensions} & \texttt{Extensions} & \texttt{three\_classes\_network}\\
Corollary~\ref{cor:threepoints} & \texttt{ThreePoints} & \texttt{threePoints\_isGreatest}, \texttt{threePoints\_attained\_relu}, \texttt{threePoints\_maxmin}, \texttt{threePoints\_le\_of\_lipschitz}, \texttt{threePoints\_pos}, \texttt{threePoints\_odd}\\
Euclidean norm in Section~\ref{sec:general} & \texttt{LineSegment} & \texttt{norm\_lower\_bound}\\
Proposition~\ref{prop:figone} & \texttt{SmallStatements} & \texttt{figNetwork\_spec}\\
Section~\ref{app:exactrep} & \texttt{SmallStatements} & \texttt{abs\_relu\_unconstrained}, \texttt{nFun\_relu\_unconstrained}, \texttt{nFun\_maxmin\_infinity\_norm}, \texttt{abs\_nActivation\_one\_layer}, \texttt{nFun\_nActivation\_one\_layer}\\
Parallel hyperplanes in Section~\ref{app:exactrep} & \texttt{Parallel\allowbreak Hyperplanes} & \texttt{parallel\_hyperplanes}\\
\bottomrule
\end{tabular}
\end{table}